\documentclass{article}
\usepackage{iclr2027_conference,times}
\iclrfinalcopy

\usepackage{booktabs}
\usepackage{array}
\usepackage{etoolbox}
\usepackage{amsfonts,amsmath}
\usepackage{graphicx}
\usepackage{float}
\usepackage{xcolor}
\newsavebox{\discussiontablebox}
\newcommand{\discussiontable}[1]{%
  \sbox{\discussiontablebox}{#1}%
  \ifdim\wd\discussiontablebox>\linewidth
    \resizebox{\linewidth}{!}{\usebox{\discussiontablebox}}%
  \else\usebox{\discussiontablebox}\fi}
\usepackage{hyperref}
\hypersetup{hidelinks,pdftitle={Hardness Is Not Enough: What Contrastive Error Audits Identify},pdfauthor={Dimitrios Diakoloukas, Kyparissis Kyparissis, Theodoros Tsampouris, Dimitrios-Nikitas Nastos, Andreas L. Symeonidis}}
\usepackage{url}
\usepackage{tikz}
\usetikzlibrary{arrows.meta,positioning}

  {\par\medskip\noindent\def\resultkind{#1}%
   \ifx\resultkind\empty\textbf{Result #2} (#3)\textbf{.}%
   \else\textbf{#1} (Result~#2: #3)\textbf{.}\fi\itshape\ }%
  {\par\medskip}
\newenvironment{namedresult}[2]%
  {\par\medskip\noindent\textbf{#1} (#2)\textbf{.}\itshape\ }%
  {\par\medskip}

\newcommand{\DtRows}{6195}  %
\newcommand{\DtGroups}{1033}  %
\newcommand{\DtErrors}{4251}  %
\newcommand{\DtMde}{0.0426}  %
\newcommand{\DtDelta}{-0.022}  %
\newcommand{\DtCi}{[-0.041, -0.004]}  %
\newcommand{\DtCapCount}{912}  %
\newcommand{\DtMatched}{0.554}  %
\newcommand{\DtGeneric}{0.577}  %
\newcommand{\DtSupervised}{0.5702}  %
\newcommand{\DtUnbalanced}{0.6104}  %
\newcommand{\QaRefitDraws}{5000}  %
\newcommand{\QaRefitGenericCI}{[-0.015, 0.075]}  %
\newcommand{\QaRefitPermutedCI}{[0.032, 0.217]}  %
\newcommand{\QaFitGroups}{411}  %
\newcommand{\QaFitRows}{2388}  %
\newcommand{\QaFitErrors}{768}  %
\newcommand{\QaDevGroups}{184}  %
\newcommand{\QaTestGroups}{394}  %
\newcommand{\QaTestRows}{2305}  %
\newcommand{\QaTestErrors}{612}  %
\newcommand{\QaRefusalExclusions}{143}  %
\newcommand{\QaTruncatedExclusions}{24}  %
\newcommand{\QaMdeGeneric}{0.0380}  %
\newcommand{\QaMdePermuted}{0.0480}  %
\newcommand{\QaDevDeltaGeneric}{-0.0117}  %
\newcommand{\QaDeltaGeneric}{0.048}  %
\newcommand{\QaDeltaPermuted}{0.112}  %
\newcommand{\QaCiGeneric}{[0.021, 0.077]}  %
\newcommand{\QaCiPermuted}{[0.073, 0.151]}  %
\newcommand{\QaMatched}{0.732}  %
\newcommand{\QaGeneric}{0.684}  %
\newcommand{\QaSupervised}{0.744}  %
\newcommand{\QaUnbalanced}{0.761}  %
\newcommand{\QaSummaryMatched}{0.7007}  %
\newcommand{\QaSummaryGeneric}{0.6887}  %
\newcommand{\QaCapCount}{572}  %
\newcommand{\RagCrossGain}{0.0199}  %
\newcommand{\RagWithinGain}{0.0021}  %
\newcommand{\RagWithinConditional}{0.0157}  %
\newcommand{\RagWithinConditionalCI}{[-0.0089, 0.0412]}  %
\newcommand{\RagWithinPermuted}{0.0331}  %
\newcommand{\RagWithinPermutedCI}{[0.0037, 0.0623]}  %
\newcommand{\RagTruncated}{17}  %
\newcommand{\RagSelectedLambda}{0.25}  %
\newcommand{\RagConfirmCI}{[-0.0280, 0.0133]}  %
\newcommand{\RagConfirmMatchedLower}{0.5967}  %
\newcommand{\RagConfirmGenericLower}{0.6245}  %
\newcommand{\RagTestN}{900}  %
\newcommand{\RagTestGroups}{150}  %
\newcommand{\RagErrors}{204}  %
\newcommand{\RagDelta}{0.022}  %
\newcommand{\RagDeltaCI}{[0.005, 0.040]}  %
\newcommand{\RagMatched}{0.720}  %
\newcommand{\RagGeneric}{0.698}  %
\newcommand{\RagSupervised}{0.720}  %
\newcommand{\RagFitGroups}{478}  %
\newcommand{\RagFitErrors}{874}  %
\newcommand{\RagSelectGroups}{161}  %
\newcommand{\RagConfirmGroups}{152}  %
\newcommand{\EmmaNEval}{300}  %
\newcommand{\EmmaAucBase}{0.564}  %
\newcommand{\EmmaAucTypeOnly}{0.714}  %
\newcommand{\EmmaAucCorrected}{0.743}  %
\newcommand{\EmmaGain}{0.178}  %
\newcommand{\EmmaGainCI}{[0.088, 0.276]}  %
\newcommand{\EmmaBootstrapN}{5000}  %
\newcommand{\EmmaAucBaseUnw}{0.571}  %
\newcommand{\EmmaAucCorrectedUnw}{0.719}  %
\newcommand{\ScaleGainLo}{0.178}  %
\newcommand{\ScaleGainHi}{0.180}  %
\newcommand{\ScaleGainAtTen}{0.116}  %
\newcommand{\BaseRelRate}{0.744}  %
\newcommand{\EmmaMinusControl}{-0.002}  %
\newcommand{\EmmaMinusControlCI}{[-0.010, 0.008]}  %
\newcommand{\BaseNFitRows}{294}  %
\newcommand{\EarlyFreezeAucCorrected}{0.745}  %
\newcommand{\EarlyFreezeAucTypeOnly}{0.714}  %
\newcommand{\EarlyFreezeGain}{0.180}  %
\newcommand{\EarlyFreezeGainCI}{[0.090, 0.279]}  %
\newcommand{\EpsilonGeneric}{0.725}  %
\newcommand{\EpsilonMatched}{0.212}  %
\newcommand{\MarginBand}{0.335}  %
\newcommand{\MarginBandOffdiag}{0.059}  %
\newcommand{\RegretPiFreeMatched}{0.000}  %
\newcommand{\RegretPiFreeGeneric}{0.000}  %
\newcommand{\RegretStepPi}{0.26}  %
\newcommand{\RegretStepGeneric}{0.428}  %
\newcommand{\RegretStepPiHi}{0.28}  %
\newcommand{\RegretStepMatchedHi}{0.013}  %
\newcommand{\BudgetEpsQuarter}{400}  %
\newcommand{\BudgetClaimsTwoHundred}{429}  %
\newcommand{\OrderRecoveryHundred}{93.2}  %
\newcommand{\OrderRecoveryTwoHundred}{99.0}  %
\newcommand{\BudgetTrials}{400}  %
\newcommand{\EpsPHundred}{0.558}  %
\newcommand{\EpsPTwoHundred}{0.344}  %
\newcommand{\SweepAtMatch}{0.832}  %
\newcommand{\SweepTrials}{400}  %
\newcommand{\SweepAtHardest}{0.632}  %
\newcommand{\PctReversed}{76}  %
\newcommand{\IdentConstructions}{2000}  %
\newcommand{\IdentFailures}{0}  %
\newcommand{\RegimeFloorFiresLo}{73}  %
\newcommand{\RegimeFloorFiresHi}{100}  %
\newcommand{\RegimeBiasFiveLo}{31}  %
\newcommand{\RegimeBiasFiveHi}{38}  %
\newcommand{\RegimeBiasTwentyLo}{3}  %
\newcommand{\RegimeBiasTwentyHi}{12}  %
\newcommand{\HumanQmatched}{0.826}  %
\newcommand{\HumanDelta}{0.304}  %
\newcommand{\HumanSeeds}{10}  %
\newcommand{\HumanRidge}{0.01}  %
\newcommand{\HumanIters}{200}  %
\newcommand{\HumanNNeg}{4000}  %
\newcommand{\HumanAlpha}{0.5}  %
\newcommand{\HumanBoot}{5000}  %
\newcommand{\HumanSeedsAllPositive}{10}  %
\newcommand{\HumanDeltaCI}{[0.253, 0.357]}  %
\newcommand{\HumanDeltaCIRegistered}{[0.282, 0.328]}  %
\newcommand{\HumanPermuted}{0.136}  %
\newcommand{\HumanPermN}{20}  %
\newcommand{\HumanLabelGain}{0.168}  %
\newcommand{\HumanPermMax}{0.144}  %
\newcommand{\HumanSmoothOnly}{0.148}  %
\newcommand{\HumanSmoothMass}{0.89}  %
\newcommand{\HumanRelPrior}{0.879}  %
\newcommand{\HumanMatchedMinusPrior}{0.053}  %
\newcommand{\ConllInterQrandom}{0.729}  %
\newcommand{\ConllInterQmatched}{0.750}  %
\newcommand{\ConllInterQtype}{0.655}  %
\newcommand{\ConllInterDelta}{0.0212}  %
\newcommand{\ConllInterDeltaCI}{[-0.0145, 0.0572]}  %
\newcommand{\ConllInterPositive}{7}  %
\newcommand{\ConllInterSeeds}{10}  %
\newcommand{\ConllInterDraws}{5000}  %
\newcommand{\ConllInterDocs}{231}  %
\newcommand{\ConllInterAsserted}{5648}  %
\newcommand{\ConllInterErrors}{142}  %
\newcommand{\ConllInterMaxiter}{2000}  %
\newcommand{\OodDnRes}{0.301}  %
\newcommand{\OodDnResLo}{0.290}  %
\newcommand{\OodDnResCI}{[0.292, 0.311]}  %
\newcommand{\OodDdRes}{0.044}  %
\newcommand{\OodDdResLo}{0.034}  %
\newcommand{\OodDdResCI}{[0.036, 0.053]}  %
\newcommand{\OodDnWrn}{0.324}  %
\newcommand{\OodDnWrnLo}{0.313}  %
\newcommand{\OodDnWrnCI}{[0.314, 0.332]}  %
\newcommand{\OodDdWrn}{0.067}  %
\newcommand{\OodDdWrnLo}{0.056}  %
\newcommand{\OodDdWrnCI}{[0.057, 0.077]}  %
\newcommand{\OodDilutionMaxShift}{0.1688}  %
\newcommand{\OodDilutionMinRank}{0.5270}  %
\newcommand{\OodMinEffect}{0.05}  %
\newcommand{\OodDraws}{20000}  %
\newcommand{\OodPretrain}{20000}  %
\newcommand{\OodConfResNatural}{0.8997}  %
\newcommand{\OodConfResLetter}{0.8998}  %
\newcommand{\OodConfWrnNatural}{0.9547}  %
\newcommand{\OodConfWrnLetter}{0.9499}  %
\newcommand{\OodConfResCI}{[-0.0048, 0.0047]}  %
\newcommand{\OodConfWrnCI}{[0.0019, 0.0078]}  %
\newcommand{\OodTolerance}{0.02}  %
\newcommand{\InvCagedBench}{0.037}  %
\newcommand{\InvAdkgdReal}{0.008}  %
\newcommand{\InvAdkgdRealSeedLo}{0.0027}  %
\newcommand{\InvAdkgdRealSeedHi}{0.0190}  %
\newcommand{\TransferCorpusAuc}{0.859}  %
\newcommand{\TransferCorpusRef}{0.885}  %
\newcommand{\TransferCorpusErrors}{148}  %
\newcommand{\RepairAttested}{7.7}  %
\newcommand{\PriorAucPublished}{0.954}  %
\newcommand{\AnnotDDGain}{0.179}  %
\newcommand{\AnnotDNGain}{0.252}  %
\newcommand{\AnnotTTGain}{0.181}  %
\newcommand{\CoarsenRelation}{0.202}  %
\newcommand{\AuditBaseThirty}{16.0}  %
\newcommand{\AuditCorrThirty}{11.3}  %
\newcommand{\AveritecLambda}{0.0416}  %
\newcommand{\AveritecLambdaCI}{[0.0069, 0.0762]}  %
\newcommand{\AveritecN}{2591}  %
\newcommand{\SurveyN}{4}  %
\newcommand{\SurveyShortcut}{3}  %
\newcommand{\ScitailLambda}{0.082}  %
\newcommand{\ScitailLambdaCI}{[0.061, 0.102]}  %
\newcommand{\ScitailN}{2126}  %
\newcommand{\ScitailNull}{0.020}  %
\newcommand{\ScitailPlugAuc}{0.586}  %
\newcommand{\RteLambda}{0.012}  %
\newcommand{\RteLambdaCI}{[-0.021, 0.046]}  %
\newcommand{\RteN}{2490}  %
\newcommand{\RteNull}{0.013}  %
\newcommand{\AttainTrials}{40000}  %
\newcommand{\AttainOffdiag}{99.7}  %
\newcommand{\AttainPlain}{90.2}  %
\newcommand{\CoverageMin}{0.913}  %
\newcommand{\CoverageNominal}{0.95}  %
\newcommand{\CoverageSecondWorst}{0.963}  %
\newcommand{\CoverageMax}{0.997}  %
\newcommand{\CoverageScenarios}{8}  %
\newcommand{\SplitFitRate}{36.6}  %
\newcommand{\SplitEvalRate}{25.6}  %
\newcommand{\SplitGap}{11.0}  %
\newcommand{\SplitGapCI}{[3.3, 18.6]}  %
\newcommand{\SplitComposition}{0.06}  %
\newcommand{\SplitLevel}{11.0}  %
\newcommand{\SplitOrderP}{0.042}  %
\newcommand{\SplitLogitSpread}{0.323}  %
\newcommand{\ConllLambda}{0.183}  %
\newcommand{\ConllLambdaCI}{[0.119, 0.247]}  %
\newcommand{\ConllCellAuc}{0.683}  %
\newcommand{\ConllAsserted}{5648}  %
\newcommand{\ConllErrors}{142}  %
\newcommand{\ConllRateHi}{6.6}  %
\newcommand{\ConllRateLo}{0.9}  %
\newcommand{\ConllTransferAuc}{0.717}  %
\newcommand{\ConllTransferRef}{0.718}  %
\newcommand{\ConllSentChanged}{5.39}  %
\newcommand{\CrossAuc}{0.882}  %
\newcommand{\CrossN}{150}  %
\newcommand{\CrossRateAssocFit}{0.229}  %
\newcommand{\CrossRateAssocNew}{0.011}  %
\newcommand{\ShrinkCap}{15}  %
\newcommand{\Shrinkage}{3.5}  %
\newcommand{\LambdaSnli}{0.1231}  %
\newcommand{\LambdaSnliPlugAuc}{0.627}  %
\newcommand{\LambdaSnliCells}{57}  %
\newcommand{\PairMnli}{0.179}  %
\newcommand{\PairHans}{0.000}  %
\newcommand{\PairFever}{0.070}  %
\newcommand{\PairFeverSymmetric}{0.000}  %
\newcommand{\PairFeverOwnBest}{0.151}  %
\newcommand{\PairVitaminC}{0.0389}  %
\newcommand{\VitCBothShare}{69.1}  %
\newcommand{\VitCBalancedShare}{68.9}  %
\newcommand{\FeverSymmetricN}{708}  %
\newcommand{\LambdaBenchmarkRows}{10}  %
\newcommand{\LambdaCagedFb}{0.221}  %
\newcommand{\LambdaCagedWn}{0.226}  %
\newcommand{\LambdaMatchedWn}{0.000}  %
\newcommand{\CcaInteraction}{0.033}  %
\newcommand{\CcaPublishedDrop}{0.020}  %
\newcommand{\CcaWithinGain}{0.013}  %
\newcommand{\CcaNSeeds}{five}  %
\newcommand{\CcaSignTestP}{0.031}  %
\newcommand{\LambdaRedocred}{0.390}  %
\newcommand{\LambdaGoldRows}{594}  %
\newcommand{\LambdaMatchedFbBracket}{[0.012, 0.041]}  %
\newcommand{\ProbeAccounts}{7}  %
\newcommand{\ProbeN}{144}  %
\newcommand{\MatchedGainFb}{0.191}  %
\newcommand{\MatchedInteractionFb}{0.647}  %
\newcommand{\MatchedSeedsFb}{four}  %
\newcommand{\MatchedRatioFb}{2.42}  %
\newcommand{\MatchedRatioWn}{1.69}  %
\newcommand{\PubAttestedFb}{2.1}  %
\newcommand{\PubAttestedWn}{15.0}  %
\newcommand{\PubSchemaViolFb}{68.7}  %
\newcommand{\WithinAttestedFb}{100}  %
\newcommand{\CcaBenchmarkTypePreserving}{62.1}  %
\newcommand{\CcaTrainingTypePreserving}{7.7}  %
\newcommand{\CcaBatch}{512}  %
\newcommand{\CcaDraws}{16}  %
\newcommand{\CcaTypeBefore}{9.9}  %
\newcommand{\CcaTypeAfter}{100.0}  %
\newcommand{\CcaEffectiveNeg}{235.7}  %
\newcommand{\CcaEffectiveShare}{46.0}  %
\newcommand{\CcaCollisionRate}{2.1}  %
\newcommand{\CcaPatchSamples}{2000}  %
\newcommand{\CcaBuildSeed}{20260830}  %
\newcommand{\CcaProtocolMetric}{Precision@5\% at epoch 20}  %
\newcommand{\CagedPublishedFb}{0.658}  %
\newcommand{\PriorArgIdWn}{0.200}  %
\newcommand{\PriorNSeedsWn}{five}  %
\newcommand{\PriorExactCont}{0.680}  %
\newcommand{\PriorExactContSd}{0.002}  %
\newcommand{\PriorExactContAuc}{0.943}  %
\newcommand{\PriorExactOrig}{0.707}  %
\newcommand{\PriorExactOrigSd}{0.002}  %
\newcommand{\PriorExactNSeeds}{four}  %
\newcommand{\PriorExactMinusCaged}{0.022}  %
\newcommand{\PriorExactMinusCagedMin}{0.018}  %
\newcommand{\PriorExactMinusAdkgd}{0.059}  %
\newcommand{\PriorExactMinusAdkgdMin}{0.041}  %
\newcommand{\CagedPublishedFbSd}{0.003}  %
\newcommand{\AdkgdPublishedFbSd}{0.011}  %
\newcommand{\FallbackFb}{2.6}  %
\newcommand{\FallbackWn}{0.0}  %
\newcommand{\AdkgdPublishedFb}{0.621}  %
\newcommand{\CagedPublishedWn}{0.495}  %
\newcommand{\CagedPublishedWnSd}{0.011}  %
\newcommand{\MatchedOffDiagFb}{0.456}  %
\newcommand{\RepairU}{0.923}  %
\newcommand{\RepairIndicatorAuc}{0.9615}  %
\newcommand{\RteValNull}{0.040}  %
\newcommand{\DoseAucLo}{0.521}  %
\newcommand{\DoseAucHi}{0.955}  %
\newcommand{\DoseLambdaLo}{0.019}  %
\newcommand{\DoseLambdaHi}{0.116}  %
\newcommand{\KappaFit}{0.868}  %
\newcommand{\KappaEval}{0.823}  %
\newcommand{\DisagreeFit}{9.3}  %
\newcommand{\DisagreeEval}{12.3}  %
\newcommand{\DisagreeCross}{18.0}  %
\newcommand{\KappaProbe}{0.826}  %
\newcommand{\DeclinedCrossfit}{0.054}  %
\newcommand{\DeclinedFloor}{0.296}  %
\newcommand{\SimRecoverTwentyFive}{87.1}  %
\newcommand{\SimRecoverFifty}{94.3}  %
\newcommand{\SimRecoverHundred}{96.6}  %
\newcommand{\SimRegretTwentyFive}{0.019}  %
\newcommand{\SimRegretHundred}{0.004}  %
\newcommand{\RedocredPriorAuc}{0.881}  %
\newcommand{\RedocredAdded}{58787}  %
\newcommand{\RedocredRemoved}{275}  %
\newcommand{\RedocredConcentration}{69.5}  %
\newcommand{\TransferWithin}{0.179}  %
\newcommand{\TransferCross}{0.188}  %
\newcommand{\NliAuc}{0.653}  %
\newcommand{\NliGain}{0.068}  %
\newcommand{\NliGainCI}{[0.020, 0.117]}  %
\newcommand{\EmmaMinusNli}{0.090}  %
\newcommand{\EmmaMinusNliCI}{[0.015, 0.164]}  %
\newcommand{\LlmAuc}{0.720}  %
\newcommand{\LlmAucCI}{[0.650, 0.786]}  %
\newcommand{\LlmAucCorrected}{0.774}  %
\newcommand{\LlmPriorRate}{0.774}  %
\newcommand{\LlmMinusPrior}{-0.0005}  %
\newcommand{\LlmMinusPriorCI}{[-0.0094, 0.0084]}  %
\newcommand{\LlmGainCI}{[0.017, 0.093]}  %
\newcommand{\LlmVotes}{3}  %
\newcommand{\SpearmanTiltNaive}{1.00}  %

\newcommand{\TableLambdaMeasured}{%
\begin{tabular}{lrrrl}
\toprule
setting & $n$ & cells & $\widehat\Lambda_{\mathrm{cf}}$ & sensitivity range \\
\midrule
FB15k-237 caged (head type) & 325,620 & 94 & 0.112 & [0.105, 0.119] \\
FB15k-237 within-type (head type) & 325,621 & 93 & 0.019 & [0.012, 0.026] \\
real errors (relation type) & 100 & 4 & 0.279 & [0.137, 0.420] \\
real errors (head,rel,tail types) & 100 & 39 & \emph{declined} & bracket [0.296, 0.427] \\
gold 600, nominally weighted (relation type) & 594 & 4 & 0.202 & [0.129, 0.274] \\
gold 600, nominally weighted (head,rel,tail types) & 594 & 113 & \emph{declined} & bracket [0.116, 0.323] \\
\bottomrule
\end{tabular}
}

\newcommand{\TableLambdaWorked}{%
\begin{tabular}{lrr}
\toprule
cell $a$ & error mass $e_a$ & correct mass $c_a$ \\
\midrule
associated with & 0.332 & 0.685 \\
causes & 0.348 & 0.108 \\
part of & 0.122 & 0.126 \\
role of & 0.198 & 0.082 \\
\midrule
\multicolumn{3}{l}{$\Lambda$ plug-in 0.2029, cross-fitted 0.2018} \\
\bottomrule
\end{tabular}
}

\newcommand{\TableBudgetCurve}{%
\begin{tabular}{rrr}
\toprule
annotated errors & order recovery & $\varepsilon$ 95th pct \\
\midrule
25 & 49.5\% & 1.376 \\
50 & 75.0\% & 0.989 \\
100 & 93.2\% & 0.558 \\
200 & 99.0\% & 0.344 \\
400 & 99.8\% & 0.247 \\
800 & 100.0\% & 0.184 \\
1,600 & 100.0\% & 0.131 \\
3,200 & 100.0\% & 0.091 \\
\bottomrule
\end{tabular}
}

\newcommand{\TableAuditCurve}{%
\begin{tabular}{rrrrrl}
\toprule
budget & random & base & corrected & oracle & base $-$ corrected \\
\midrule
5\% & 0.246 & 0.241 & 0.220 & 0.206 & +0.020 [0.005, 0.035]$^{*}$ \\
10\% & 0.233 & 0.216 & 0.193 & 0.156 & +0.025 [0.003, 0.045]$^{*}$ \\
20\% & 0.213 & 0.189 & 0.156 & 0.056 & +0.032 [0.002, 0.061]$^{*}$ \\
30\% & 0.188 & 0.160 & 0.113 & 0.000 & +0.048 [0.012, 0.081]$^{*}$ \\
40\% & 0.164 & 0.131 & 0.081 & 0.000 & +0.051 [0.013, 0.086]$^{*}$ \\
50\% & 0.136 & 0.102 & 0.055 & 0.000 & +0.048 [0.016, 0.079]$^{*}$ \\
75\% & 0.060 & 0.060 & 0.023 & 0.000 & +0.036 [0.013, 0.057]$^{*}$ \\
100\% & 0.000 & 0.000 & 0.000 & 0.000 & +0.000 [0.000, 0.000] \\
\bottomrule
\end{tabular}
}

\newcommand{\TableLambdaBenchmarks}{%
\begin{tabular}{llrl}
\toprule
benchmark & construction & cells & $\widehat\Lambda_{\mathrm{cf}}$ \\
\midrule
FB15k-237 & published (uniform replacement) & 237 & \textbf{0.2213} \\
FB15k-237 & published (uniform replacement) & 15,643 & \emph{declined} \\
FB15k-237 & matched (within-type replacement) & 237 & \emph{declined} \\
FB15k-237 & matched (within-type replacement) & 4,236 & \textbf{0.0771} \\
WN18RR & published (uniform replacement) & 11 & \textbf{0.2261} \\
WN18RR & matched (within-type replacement) & 11 & \textbf{0.0000} \\
FB15k-237 & mixed anomalies, authors' generator & 237 & \textbf{0.0502} [0.043, 0.057] \\
FB15k-237 & mixed anomalies, authors' generator & 8,043 & \emph{declined} \\
Re-DocRED & DocRED $\to$ Re-DocRED diff & 96 & \textbf{0.3897} [0.368, 0.411] \\
EMMA gold 600 & LLM extraction, human audit & 4 & \textbf{0.2018} [0.129, 0.274] \\
\midrule
\multicolumn{4}{l}{at the relation key, changing only the corruption:} \\
\multicolumn{4}{l}{\quad WN18RR 0.2261 $\to$ 0.0000, and FB15k-237 0.2213 $\to$ declined, [0.012, 0.041]} \\
\bottomrule
\end{tabular}
}

\newcommand{\TableBenchmarkPairs}{%
\begin{tabular}{llrrl}
\toprule
published & de-artifacted counterpart & $\widehat\Lambda_{\mathrm{cf}}$ & $\widehat\Lambda'_{\mathrm{cf}}$ & expectation \\
\midrule
MNLI & HANS & 0.179 & 0.000 & counterpart near zero: met \\
FEVER & FEVER-Symmetric & 0.070 & 0.000 & counterpart lower: met \\
FEVER & VitaminC & 0.151 & 0.039 & counterpart lower: met \\
ANLI-R1 & ANLI-R3 & 0.128 & 0.086 & counterpart lower: met \\
ANLI R1 & R2, R3 & \multicolumn{2}{l}{0.128 $\to$ 0.049 $\to$ 0.086} & monotone decline: \emph{not met} \\
\bottomrule
\end{tabular}
}

\newcommand{\TableLambdaSurvey}{%
\begin{tabular}{llrlrrl}
\toprule
benchmark & split & $n$ & partial-input scheme & $\widehat\Lambda_{\mathrm{cf}}$ & null p95 & sensitivity range \\
\midrule
AVeriTeC & dev & 427 & negation + length & 0.082 & 0.048 & [-0.003, 0.166] \\
AVeriTeC & train & 2591 & negation + length & 0.042 & 0.021 & [0.007, 0.076] \\
Climate-FEVER & test & 907 & negation + length & 0.153 & 0.036 & [0.091, 0.214] \\
SciTail & test & 2126 & PMI word + negation & 0.082 & 0.020 & [0.061, 0.102] \\
SciTail & train & 23596 & negation + length & 0.025 & 0.007 & [0.014, 0.037] \\
GLUE-RTE & validation & 277 & length & 0.000 & 0.040 & [-0.121, 0.080] \\
GLUE-RTE & train & 2490 & negation + length & 0.012 & 0.013 & [-0.021, 0.046] \\
\bottomrule
\end{tabular}
}

\newcommand{\TableIntervalCoverage}{%
\begin{tabular}{lrrrr}
\toprule
scenario & true $\Lambda$ & per cell & empirical coverage & mean width \\
\midrule
null, 4 types, n=100 & 0.000 & 25 & 0.993 & 0.326 \\
null, 20 types, n=100 & 0.000 & 5 & 0.997 & 0.287 \\
null, 50 types, n=200 & 0.000 & 4 & 0.993 & 0.190 \\
near-null, 2 types, n=100 & 0.010 & 50 & 0.913 & 0.273 \\
mild, 8 types, n=200 & 0.074 & 25 & 0.967 & 0.233 \\
mild, 8 types, n=2000 & 0.074 & 250 & 0.963 & 0.076 \\
strong, 8 types, n=200 & 0.237 & 25 & 0.970 & 0.201 \\
strong, 8 types, n=2000 & 0.237 & 250 & 0.997 & 0.066 \\
\midrule
\multicolumn{5}{l}{reference coverage target 0.95, 300 trials per scenario, worst 0.913} \\
\bottomrule
\end{tabular}
}

\newcommand{\TableMatchedEval}{%
\begin{tabular}{lrl}
\toprule
score & calibrated AUC & sensitivity range \\
\midrule
base auditor $1-r$ (structural reliability alone) & 0.564 & [0.483, 0.643] \\
frozen correction alone ($\theta^\top\varphi$, relation type) & 0.714 & [0.643, 0.792] \\
\textbf{EMMA-corrected} ($1-r+\theta^\top\varphi$) & 0.743 & [0.668, 0.817] \\
\midrule
gain over the base auditor (bootstrap mean) & $+$0.179 & [0.088, 0.276] \\
\bottomrule
\end{tabular}
}

\newcommand{\TableMatchedNegativesFb}{%
\begin{tabular}{lrr}
\toprule
Evaluation errors & Published negatives & Within-type negatives \\
\midrule
Published construction & \textbf{0.6583 $\pm$ 0.0031} & 0.2025 $\pm$ 0.0064 \\
Within-type construction & 0.1346 $\pm$ 0.0014 & \textbf{0.3255 $\pm$ 0.0056} \\
\bottomrule
\end{tabular}
}

\newcommand{\TableMatchedNegativesWn}{%
\begin{tabular}{lrr}
\toprule
Evaluation errors & Published negatives & Within-type negatives \\
\midrule
Published construction & \textbf{0.4947 $\pm$ 0.0115} & 0.3182 $\pm$ 0.0209 \\
Within-type construction & 0.1974 $\pm$ 0.0127 & \textbf{0.3346 $\pm$ 0.0192} \\
\bottomrule
\end{tabular}
}

\newcommand{\TableAdkgdNegativesFb}{%
\begin{tabular}{lrr}
\toprule
Evaluation errors & Published negatives & Within-type negatives \\
\midrule
Published construction & \textbf{0.6210 $\pm$ 0.0108} & 0.2804 $\pm$ 0.0064 \\
Within-type construction & 0.1424 $\pm$ 0.0076 & \textbf{0.3176 $\pm$ 0.0209} \\
\bottomrule
\end{tabular}
}

\newcommand{\TableAdkgdNegativesWn}{%
\begin{tabular}{lrr}
\toprule
Evaluation errors & Published negatives & Within-type negatives \\
\midrule
Published construction & \textbf{0.5427 $\pm$ 0.0170} & 0.4482 $\pm$ 0.0169 \\
Within-type construction & 0.2381 $\pm$ 0.0078 & \textbf{0.4663 $\pm$ 0.0428} \\
\bottomrule
\end{tabular}
}

\newcommand{\TableCcaTwoByTwo}{%
\begin{tabular}{lrr}
\toprule
Evaluation errors & Control negatives & Matched negatives \\
\midrule
Published construction & 0.4753 $\pm$ 0.0054 & 0.4548 $\pm$ 0.0037 \\
Within-type construction & 0.4556 $\pm$ 0.0063 & 0.4683 $\pm$ 0.0038 \\
\midrule
\multicolumn{3}{l}{\footnotesize interaction per seed: +0.0500 +0.0261 +0.0346 +0.0308 +0.0245} \\
\bottomrule
\end{tabular}
}

\newcommand{\TableQwenPriorControls}{%
\begin{tabular}{lrrl}
\toprule
score & weighted AUC & Qwen$+$EMMA $-$ row & sensitivity range \\
\midrule
Qwen judge alone (fraction of wrong votes) & 0.7202 & -- & -- \\
Qwen $+$ \textbf{EMMA} ($\theta^\top\varphi$) & 0.7737 & -- & -- \\
Qwen $+$ fitting-set relation rate $\widehat p_{r,0}$ & 0.7742 & -0.0005 & [-0.0094, 0.0084] \\
Qwen $+$ smoothed relation rate $\widehat p_{r,1/2}$ & 0.7742 & -0.0005 & [-0.0094, 0.0084] \\
Qwen $+$ relation log-odds, $\alpha=0$ & 0.7720 & 0.0017 & [-0.0179, 0.0204] \\
Qwen $+$ relation log-odds, $\alpha=1/2$ & 0.7720 & 0.0017 & [-0.0179, 0.0204] \\
\bottomrule
\end{tabular}
}

\newcommand{\TableQwenScaleSensitivity}{%
\begin{tabular}{lrrrrr}
\toprule
correction & $k=0.25$ & $k=0.5$ & $k=1.0$ & $k=2.0$ & $k=4.0$ \\
\midrule
\textbf{EMMA} ($\theta^\top\varphi$) & 0.773 & 0.774 & 0.774 & 0.770 & 0.762 \\
fitting-set relation rate $\widehat p_{r,0}$ & 0.773 & 0.773 & 0.774 & 0.776 & 0.772 \\
smoothed relation rate $\widehat p_{r,1/2}$ & 0.773 & 0.773 & 0.774 & 0.776 & 0.772 \\
relation log-odds, $\alpha=0$ & 0.775 & 0.775 & 0.772 & 0.762 & 0.762 \\
relation log-odds, $\alpha=1/2$ & 0.775 & 0.775 & 0.772 & 0.762 & 0.762 \\
\bottomrule
\end{tabular}
}

\newcommand{\TableOodDilutionRes}{%
\begin{tabular}{rcccc}
\toprule
& \multicolumn{2}{c}{Natural auxiliary} & \multicolumn{2}{c}{Letter auxiliary} \\
$\lambda$ & CIFAR-100 & SVHN & CIFAR-100 & SVHN \\
\midrule
0.25 & 0.8330 & 0.7084 & 0.5332 & 0.7650 \\
0.30 & 0.8349 & 0.7116 & 0.5345 & 0.7691 \\
0.35 & 0.8367 & 0.7149 & 0.5358 & 0.7731 \\
0.40 & 0.8383 & 0.7184 & 0.5370 & 0.7772 \\
0.45 & 0.8399 & 0.7220 & 0.5382 & 0.7815 \\
0.50 & 0.8413 & 0.7258 & 0.5395 & 0.7861 \\
0.55 & 0.8427 & 0.7298 & 0.5408 & 0.7910 \\
0.60 & 0.8440 & 0.7341 & 0.5422 & 0.7965 \\
0.65 & 0.8452 & 0.7387 & 0.5437 & 0.8026 \\
0.70 & 0.8464 & 0.7436 & 0.5455 & 0.8096 \\
0.75 & 0.8475 & 0.7489 & 0.5474 & 0.8177 \\
0.80 & 0.8486 & 0.7547 & 0.5496 & 0.8274 \\
0.85 & 0.8495 & 0.7609 & 0.5524 & 0.8391 \\
0.90 & 0.8503 & 0.7677 & 0.5559 & 0.8538 \\
0.95 & 0.8509 & 0.7751 & 0.5612 & 0.8717 \\
1.00 & 0.8510 & 0.7832 & 0.5121 & 0.8497 \\
\bottomrule
\end{tabular}%
}
\newcommand{\TableOodDilutionWrn}{%
\begin{tabular}{rcccc}
\toprule
& \multicolumn{2}{c}{Natural auxiliary} & \multicolumn{2}{c}{Letter auxiliary} \\
$\lambda$ & CIFAR-100 & SVHN & CIFAR-100 & SVHN \\
\midrule
0.25 & 0.8374 & 0.5785 & 0.5551 & 0.7271 \\
0.30 & 0.8398 & 0.5811 & 0.5550 & 0.7274 \\
0.35 & 0.8420 & 0.5837 & 0.5548 & 0.7278 \\
0.40 & 0.8440 & 0.5864 & 0.5546 & 0.7281 \\
0.45 & 0.8460 & 0.5892 & 0.5543 & 0.7285 \\
0.50 & 0.8479 & 0.5922 & 0.5539 & 0.7290 \\
0.55 & 0.8497 & 0.5955 & 0.5535 & 0.7295 \\
0.60 & 0.8515 & 0.5993 & 0.5530 & 0.7302 \\
0.65 & 0.8534 & 0.6035 & 0.5524 & 0.7311 \\
0.70 & 0.8552 & 0.6085 & 0.5517 & 0.7323 \\
0.75 & 0.8572 & 0.6144 & 0.5508 & 0.7339 \\
0.80 & 0.8593 & 0.6217 & 0.5495 & 0.7365 \\
0.85 & 0.8615 & 0.6310 & 0.5478 & 0.7406 \\
0.90 & 0.8639 & 0.6430 & 0.5451 & 0.7480 \\
0.95 & 0.8664 & 0.6590 & 0.5395 & 0.7654 \\
1.00 & 0.8687 & 0.6807 & 0.5103 & 0.8886 \\
\bottomrule
\end{tabular}%
}

\newcommand{\TableRagtruth}{%
\begin{tabular}{lccc}
\toprule
Score & AUC & $95\%$ interval & P@5\% \\
\midrule
Generic mismatches & 0.6982 & [0.6599, 0.7369] & 0.5556 \\
Human-error matched & 0.7202 & [0.6833, 0.7577] & 0.5333 \\
Permuted-label matched & 0.7171 & [0.6803, 0.7545] & 0.5556 \\
Supervised, same labels & 0.7200 & [0.6831, 0.7576] & 0.5333 \\
Length + generator/source prior & 0.7999 & [0.7679, 0.8331] & 0.5778 \\
Frozen NLI baseline & 0.6552 & [0.6168, 0.6944] & 0.4000 \\
\bottomrule
\end{tabular}}
\newcommand{\TableRagtruthByModel}{%
\begin{tabular}{lrrrr}
\toprule
Generator & Rows & Errors & Generic AUC & Matched AUC \\
\midrule
gpt-3.5-turbo-0613 & 150 & 4 & 0.7774 & 0.7414 \\
gpt-4-0613 & 150 & 6 & 0.6852 & 0.6759 \\
llama-2-13b-chat & 150 & 33 & 0.6384 & 0.6408 \\
llama-2-70b-chat & 150 & 24 & 0.6194 & 0.6587 \\
llama-2-7b-chat & 150 & 51 & 0.6564 & 0.6730 \\
mistral-7B-instruct & 150 & 86 & 0.6648 & 0.6855 \\
\bottomrule
\end{tabular}}
\newcommand{\TableRagtruthSensitivity}{%
\begin{tabular}{lcc}
\toprule
Score & Macro generator AUC & Alternative-label AUC \\
\midrule
Generic mismatches & 0.6736 & 0.6953 \\
Human-error matched & 0.6792 & 0.7140 \\
Permuted-label matched & 0.6391 & 0.7122 \\
Supervised, same labels & 0.6806 & 0.7138 \\
Length + generator/source prior & 0.5936 & 0.7932 \\
Frozen NLI baseline & 0.6177 & 0.6547 \\
\bottomrule
\end{tabular}}

\newcommand{\TableRagtruthDecomposition}{%
\begin{tabular}{llrrr}
\toprule
Stratum & Matched minus & Within & Across & Total \\
\midrule
Generator & Generic & +0.0021 & +0.0199 & +0.0220 \\
Generator & Permuted & +0.0044 & -0.0013 & +0.0031 \\
Generator & Supervised & +0.0001 & +0.0001 & +0.0002 \\
Generator & Prior & +0.0159 & -0.0956 & -0.0797 \\
Generator & NLI & +0.0063 & +0.0587 & +0.0650 \\
Gen.+source & Generic & +0.0015 & +0.0206 & +0.0220 \\
Gen.+source & Permuted & +0.0025 & +0.0005 & +0.0031 \\
Gen.+source & Supervised & +0.0001 & +0.0001 & +0.0002 \\
Gen.+source & Prior & +0.0088 & -0.0885 & -0.0797 \\
Gen.+source & NLI & +0.0027 & +0.0623 & +0.0650 \\
\bottomrule
\end{tabular}}
\newcommand{\TableRagtruthConditional}{%
\begin{tabular}{llrr}
\toprule
Stratum & Matched minus & AUC difference & $95\%$ interval \\
\midrule
Generator & Generic & +0.0157 & [-0.0089, +0.0412] \\
Generator & Permuted & +0.0331 & [+0.0037, +0.0623] \\
Generator & Supervised & +0.0007 & [-0.0042, +0.0053] \\
Generator & Prior & +0.1197 & [+0.0485, +0.1859] \\
Generator & Nli & +0.0477 & [+0.0020, +0.0951] \\
Gen.+source & Generic & +0.0192 & [-0.0077, +0.0460] \\
Gen.+source & Permuted & +0.0334 & [+0.0017, +0.0662] \\
Gen.+source & Supervised & +0.0012 & [-0.0044, +0.0066] \\
Gen.+source & Prior & +0.1152 & [+0.0426, +0.1859] \\
Gen.+source & Nli & +0.0355 & [-0.0092, +0.0794] \\
\bottomrule
\end{tabular}}

\newcommand{\TableQaConditional}{%
\begin{tabular}{lrrrr}
\toprule
Score & Conditional AUC & $95\%$ interval & Pooled AUC & P@5\% \\
\midrule
Balanced matched & 0.7317 & [0.7031, 0.7603] & 0.7913 & 0.7223 \\
Generic mismatches & 0.6839 & [0.6530, 0.7144] & 0.7446 & 0.5488 \\
Balanced permutation & 0.6199 & [0.5901, 0.6506] & 0.6865 & 0.3991 \\
Balanced supervised & 0.7444 & [0.7159, 0.7730] & 0.8044 & 0.7831 \\
Balanced length/stratum prior & 0.6566 & [0.6230, 0.6902] & 0.6495 & 0.5813 \\
Unbalanced matched & 0.7614 & [0.7342, 0.7892] & 0.8223 & 0.8503 \\
Frozen NLI & 0.6274 & [0.5982, 0.6560] & 0.6895 & 0.3839 \\
Summary-trained matched & 0.7007 & [0.6706, 0.7309] & 0.7693 & 0.5054 \\
Summary-trained generic & 0.6887 & [0.6592, 0.7184] & 0.7520 & 0.3059 \\
\bottomrule
\end{tabular}}
\newcommand{\TableQaStrata}{%
\begin{tabular}{lrrrrr}
\toprule
Generator & Rows & Errors & Matched & Generic & Permuted \\
\midrule
gpt-3.5-turbo-0613 & 374 & 24 & 0.8261 & 0.7513 & 0.7404 \\
gpt-4-0613 & 383 & 18 & 0.5855 & 0.5559 & 0.5148 \\
llama-2-13b-chat & 393 & 135 & 0.7146 & 0.6963 & 0.6030 \\
llama-2-70b-chat & 392 & 121 & 0.7542 & 0.6755 & 0.6893 \\
llama-2-7b-chat & 391 & 184 & 0.6981 & 0.6950 & 0.5143 \\
mistral-7B-instruct & 372 & 130 & 0.7734 & 0.6744 & 0.6841 \\
\bottomrule
\end{tabular}}
\newcommand{\TableQaSensitivity}{%
\begin{tabular}{lrr}
\toprule
Score & Macro stratum AUC & Alternative conditional AUC \\
\midrule
Balanced matched & 0.7253 & 0.7229 \\
Generic mismatches & 0.6747 & 0.6949 \\
Balanced permutation & 0.6243 & 0.6041 \\
Balanced supervised & 0.7362 & 0.7380 \\
Balanced length/stratum prior & 0.6476 & 0.6322 \\
Unbalanced matched & 0.7505 & 0.7406 \\
Frozen NLI & 0.6321 & 0.6100 \\
Summary-trained matched & 0.6903 & 0.7009 \\
Summary-trained generic & 0.6802 & 0.6981 \\
\bottomrule
\end{tabular}}

\newcommand{\TableQaRefit}{%
\begin{tabular}{lrrll}
\toprule
Score or contrast & Original & Level & Fitting only & Fitting + evaluation \\
\midrule
Balanced matched & 0.7317 & $95\%$ & [0.6866, 0.7403] & [0.6730, 0.7531] \\
Generic mismatches & 0.6839 & $95\%$ & [0.6780, 0.6891] & [0.6524, 0.7143] \\
Balanced permutation & 0.6199 & $95\%$ & [0.5249, 0.6583] & [0.5175, 0.6646] \\
Balanced supervised & 0.7444 & $95\%$ & [0.7148, 0.7521] & [0.6995, 0.7670] \\
Unbalanced matched & 0.7614 & $95\%$ & [0.7493, 0.7636] & [0.7286, 0.7852] \\
\midrule
Matched minus generic & 0.0478 & $97.5\%$ & [-0.0023, 0.0606] & [-0.0155, 0.0752] \\
Matched minus permutation & 0.1118 & $97.5\%$ & [0.0419, 0.2030] & [0.0316, 0.2172] \\
\bottomrule
\end{tabular}}

\newcommand{\TableDataTransferConditional}{%
\begin{tabular}{lrrrr}
\toprule
Score & Conditional AUC & $95\%$ interval & Pooled AUC & P@5\% \\
\midrule
Balanced matched & 0.5545 & [0.5333, 0.5752] & 0.5815 & 0.8999 \\
Generic mismatches & 0.5767 & [0.5558, 0.5971] & 0.7339 & 0.9064 \\
Balanced permutation & 0.5535 & [0.5331, 0.5736] & 0.6053 & 0.7256 \\
Balanced supervised & 0.5702 & [0.5488, 0.5908] & 0.6037 & 0.8870 \\
Balanced length/stratum prior & 0.5840 & [0.5633, 0.6043] & 0.3126 & 0.2647 \\
Unbalanced matched & 0.6104 & [0.5899, 0.6308] & 0.6621 & 0.9322 \\
Frozen NLI & 0.5412 & [0.5212, 0.5620] & 0.5414 & 0.7232 \\
Summary-trained matched & 0.6037 & [0.5832, 0.6242] & 0.7408 & 0.9387 \\
Summary-trained generic & 0.5814 & [0.5604, 0.6019] & 0.7333 & 0.9128 \\
\bottomrule
\end{tabular}}
\newcommand{\TableDataTransferStrata}{%
\begin{tabular}{lrrrrr}
\toprule
Generator & Rows & Errors & Matched & Generic & Permuted \\
\midrule
gpt-3.5-turbo-0613 & 1033 & 272 & 0.5680 & 0.6037 & 0.5601 \\
gpt-4-0613 & 1033 & 290 & 0.4688 & 0.5445 & 0.5829 \\
llama-2-13b-chat & 1032 & 982 & 0.5310 & 0.5528 & 0.5353 \\
llama-2-70b-chat & 1033 & 863 & 0.6172 & 0.6414 & 0.5748 \\
llama-2-7b-chat & 1032 & 887 & 0.5793 & 0.5526 & 0.5096 \\
mistral-7B-instruct & 1032 & 957 & 0.6158 & 0.5235 & 0.4941 \\
\bottomrule
\end{tabular}}
\newcommand{\TableDataTransferSensitivity}{%
\begin{tabular}{lrr}
\toprule
Score & Macro stratum AUC & Alternative conditional AUC \\
\midrule
Balanced matched & 0.5634 & 0.5503 \\
Generic mismatches & 0.5697 & 0.5663 \\
Balanced permutation & 0.5428 & 0.5503 \\
Balanced supervised & 0.5828 & 0.5687 \\
Balanced length/stratum prior & 0.6052 & 0.5905 \\
Unbalanced matched & 0.6213 & 0.6108 \\
Frozen NLI & 0.5534 & 0.5357 \\
Summary-trained matched & 0.6058 & 0.5985 \\
Summary-trained generic & 0.5728 & 0.5714 \\
\bottomrule
\end{tabular}}

\newcommand{\FrankEntN}{323}
\newcommand{\FrankOutN}{414}
\newcommand{\FrankCorrectN}{810}
\newcommand{\FrankCorrupted}{1948}
\newcommand{\FrankDraws}{2000}
\newcommand{\FrankInteraction}{0.206}
\newcommand{\FrankInteractionCI}{[0.121, 0.297]}
\newcommand{\FrankEntDiff}{0.011}
\newcommand{\FrankEntDiffCI}{[-0.026, 0.049]}
\newcommand{\FrankOutDiff}{0.196}
\newcommand{\FrankOutDiffCI}{[0.105, 0.288]}
\newcommand{\FrankDifficultyWithin}{0.652}
\newcommand{\FrankDifficultyCross}{0.704}

\newcommand{\TableFrankCrossed}{%
\begin{tabular}{llrl}
\toprule
Evaluated human errors & Training auxiliary & Conditional AUC & $95\%$ interval \\
\midrule
Entity errors & Within-article swap & 0.6353 & [0.5807, 0.6882] \\
Entity errors & Cross-article swap & 0.6244 & [0.5708, 0.6744] \\
Out-of-article errors & Within-article swap & 0.5602 & [0.4771, 0.6276] \\
Out-of-article errors & Cross-article swap & 0.7558 & [0.6789, 0.8132] \\
\midrule
\multicolumn{2}{l}{Entity row: within minus cross} & 0.0109 & [-0.0264, 0.0492] \\
\multicolumn{2}{l}{Out-of-article row: cross minus within} & 0.1956 & [0.1047, 0.2877] \\
\multicolumn{2}{l}{Interaction (primary)} & 0.2064 & [0.1210, 0.2967] \\
\bottomrule
\end{tabular}}

\newcommand{\TableProofMap}{%
\begin{tabular}{@{}>{\raggedright\arraybackslash}p{.16\textwidth}>{\raggedright\arraybackslash}p{.27\textwidth}>{\raggedright\arraybackslash}p{.16\textwidth}>{\raggedright\arraybackslash}p{.30\textwidth}@{}}
\toprule
Result & Proof idea & Classical ingredient & Machine checks \\
\midrule
Result 1 & Bayes rule for the population classifier & NCE optimum & random pools, four increasing transforms (2) \\
Result 1a & normalizing $q e^{-d_q}$ & none & random pools, derivative sign of the $\sqrt\rho$ example (2) \\
Result 1b & explicit perturbation of the pool & mixture non-identifiability & random constructions, every order with ties (3) \\
Result 1c & bounded monotone transform of the score & none & extreme finite scores, continuous pool with unbounded score (2) \\
Result 1d (finite, uniform) & bijection of tests under permutation & equivalence of binary experiments & all permutations to five cells, all priors and costs (4) \\
Corollary to 1d & equal regions, opposite AUCs & none & via the region and AUC checks of 1d (2) \\
Result 1d (atomless) & distributional transform with a measurable tie breaker & distributional transform, measure isomorphism & symbolic pool with tied and continuous posteriors, grid integration, budgets (5) \\
Result 1d (finite, ties) & region determines the ratio law, cut-point partition & Neyman--Pearson & all weak orders on 774 small pools with ties, symmetric and asymmetric profiles (6) \\
Complexity corollary & reduction from Partition & NP-completeness of Partition & subset enumeration on every weight vector to length six (1) \\
Result 1e & likelihood-ratio AUC identity with ties & likelihood-ratio optimality & exact pools with ties and zero class mass, accuracy identity (3) \\
Result 1f & threshold exchange argument & Neyman--Pearson & exhaustive feasible vertices, symbolic pool (2) \\
Minimax consequence & constant score and degenerate decomposition & none & every score on random pools (1) \\
Result 1g & two-point testing, KL chain rule, Pinsker & Le Cam two-point method & exact risks to six labels, every adaptive policy to six queries (2) \\
Results 2 and 3 & conditioning on both cells & none & random marginals and scores (1) \\
Result 4 & pairwise maximization, prefix sums & categorical maximum AUC & every weak order of the cells, weighted, quadratic definition, exhaustive held-out ratio order (3) \\
Result 4a & nested score classes & none & random refinements (1) \\
Result 4b & Lipschitz bound, Hoeffding, union bound & Hoeffding inequality & simplex boundary, exact binomial coverage (2) \\
Result 3a & indicator of one-class cells & none & random counts, weighted floor below $\Lambda$ (2) \\
Result 5 & pairs lose credit only inside the margin band & none & random pools with exact regret (1) \\
Result 5a & charge pairs outside $B$ in full & none & trimmed bound on the same instances (1) \\
Result 5b & guaranteed diagonal ties & none & wide attainment search, stated counterexample (3) \\
Result 5c & threshold split and Markov inequality & Markov inequality & ties and score shifts (1) \\
Result 5d & bounded kernel transfer, mixture AUC identity & none & all three-cell orderings, exact $d_{\mathcal G}$, matching law (3) \\
Result 5e & per-stratum Result 5d & none & imperfect shared scores, balanced oracle (2) \\
Balanced-permutation control & exact expectation over permutations & none & every within-stratum permutation (1) \\
Result 5f & kernel triangle inequality & none & independent pair sums, stated counterexample (2) \\
Result 6 & convex exponential family, moment equation & exponential families & finite differences, convexity, moment matching, known tilts (5) \\
Results 7 and 7a & pairwise optimality of the likelihood-ratio order & bipartite ranking optimality & random pools, the equal-ratio example (2) \\
\bottomrule
\end{tabular}}

\newcommand{\DscFrankDeltaHSigned}{-0.053}
\newcommand{\DscFrankDeltaHCI}{[-0.069, -0.038]}
\newcommand{\DscFrankJointShare}{100}
\newcommand{\DscFrankReps}{2{,}000}
\newcommand{\DscGapWithinEnt}{0.050}
\newcommand{\DscGapWithinEntCI}{[0.018, 0.083]}
\newcommand{\DscOnErrorsWithinEnt}{0.601}
\newcommand{\DscGapWithinOut}{0.201}
\newcommand{\DscGapWithinOutCI}{[0.151, 0.246]}
\newcommand{\DscOnErrorsWithinOut}{0.451}
\newcommand{\DscGapCrossOut}{0.077}
\newcommand{\DscGapCrossOutCI}{[0.046, 0.109]}
\newcommand{\DscOnErrorsCrossOut}{0.627}
\newcommand{\DscGapCrossEnt}{0.201}
\newcommand{\DscGapCrossEntCI}{[0.166, 0.233]}
\newcommand{\DscOnErrorsCrossEnt}{0.504}
\newcommand{\DscTheoryChecks}{17}
\newcommand{\DscRedocHRandom}{0.818}
\newcommand{\DscRedocHType}{0.747}
\newcommand{\DscRedocHMatched}{0.925}
\newcommand{\DscRedocARandom}{0.522}
\newcommand{\DscRedocAType}{0.436}
\newcommand{\DscRedocAMatched}{0.826}
\newcommand{\DscRedocDeltaH}{-0.071}
\newcommand{\DscRedocDeltaHCI}{[-0.075, -0.067]}
\newcommand{\DscRedocDeltaA}{-0.086}
\newcommand{\DscRedocDeltaACI}{[-0.121, -0.052]}
\newcommand{\DscRedocSeedsHarder}{10}
\newcommand{\DscRedocSeedsWorse}{9}
\newcommand{\DscRedocSeeds}{10}
\newcommand{\DscRedocDraws}{20000}
\newcommand{\DscRedocBoot}{5000}
\newcommand{\DscRedocDrawGap}{0.001}

\newcommand{\DscInstAPlusFRANK}{0.85}
\newcommand{\DscInstAMinusFRANK}{0.14}

\newcommand{\DscInstPassed}{13}
\newcommand{\DscInstTotal}{15}
\newcommand{\DscInstDraws}{2000}
\newcommand{\DscInstPopH}{0.650}

\newcommand{\DscPrevDDResHi}{0.397}

\newcommand{\DscPrevPiLo}{0.01}
\newcommand{\DscPrevPiHi}{0.5}

\newcommand{\DscPrevIdentityGap}{3.4\times10^{-7}}

\newcommand{\DscPrevWrnPositive}{7}
\newcommand{\DscPrevGrid}{7}

\newcommand{\DscMatchedPassed}{11}
\newcommand{\DscMatchedTotal}{14}
\newcommand{\DscMatchedInterResLo}{0.237}
\newcommand{\DscMatchedInterResHi}{0.697}
\newcommand{\DscMatchedInterWrnLo}{0.318}
\newcommand{\DscMatchedInterWrnHi}{0.655}
\newcommand{\DscMatchedResNegHi}{0.025}
\newcommand{\DscMatchedResPosLo}{0.1}

\newcommand{\DscMatchedIdentityAuc}{1.4\times10^{-7}}
\newcommand{\DscMatchedIdentityCoef}{1.5\times10^{-6}}

\newcommand{\DscMatchedLambdaCount}{16}

\newcommand{\DscTieTotal}{14}
\newcommand{\DscTieInterResLo}{0.236}
\newcommand{\DscTieInterResHi}{0.617}
\newcommand{\DscTieInterWrnLo}{0.292}
\newcommand{\DscTieInterWrnHi}{0.536}
\newcommand{\DscTieResNegHi}{0.05}
\newcommand{\DscTieResPosLo}{0.1}
\newcommand{\DscTieWidest}{0.006}

\newcommand{\DscSumDH}{-0.382}
\newcommand{\DscSumDHCI}{[-0.408, -0.356]}

\newcommand{\DscQaDH}{-0.397}
\newcommand{\DscQaDHCI}{[-0.434, -0.359]}

\newcommand{\DscConllDH}{+0.008}
\newcommand{\DscConllDHCI}{[0.005, 0.010]}
\newcommand{\DscConllDA}{+0.021}
\newcommand{\DscConllDACI}{[-0.014, 0.058]}
\newcommand{\DscConllSplits}{10}
\newcommand{\DscRedocHMatchedCI}{[0.920, 0.929]}
\newcommand{\DscRedocHRandomCI}{[0.814, 0.820]}
\newcommand{\DscLabelStudies}{4}
\newcommand{\DscLabelResolved}{3}
\newcommand{\DscSelReps}{1000}
\newcommand{\DscSelControlReps}{200}
\newcommand{\DscSelProxyPool}{2000}
\newcommand{\DscSelFrankOutRows}{100}
\newcommand{\DscSelFrankOutErrors}{18}
\newcommand{\DscSelFrankOutP}{94}

\newcommand{\DscSelProxyGap}{0.006}
\newcommand{\DscSelSettings}{9}
\newcommand{\DscSelCtrlAll}{6}
\newcommand{\DscSelCandAll}{1}
\newcommand{\DscMenuShortLast}{0.009}
\newcommand{\DscMenuShortFirst}{0.079}
\newcommand{\DscMenuShortFirstErrors}{3}
\newcommand{\DscMenuUnderMax}{0.001}
\newcommand{\DscMenuGainMax}{0.352}
\newcommand{\DscMenuFrankOutRows}{100}
\newcommand{\DscMenuFrankOutMenu}{0.949}

\newcommand{\DscMenuWrnNatMenu}{0.839}
\newcommand{\DscMenuWrnNatSel}{0.854}
\newcommand{\DscMenuWrnNatFit}{0.699}
\newcommand{\DscKgInterCagedLo}{0.522}
\newcommand{\DscKgInterCagedHi}{0.724}
\newcommand{\DscKgInterAdkgdLo}{0.427}

\newcommand{\DscKgInterAdkgdHi}{0.557}
\newcommand{\DscKgRatioLo}{0.01}
\newcommand{\DscKgRatioHi}{0.20}
\newcommand{\DscKgPiLo}{0.010}
\newcommand{\DscKgPiHi}{0.167}
\newcommand{\DscKgRatios}{4}
\newcommand{\DscKgReversals}{3}
\newcommand{\DscKgRuns}{98}
\newcommand{\TableDscInstantiate}{%
\begin{tabular}{@{}llrrrlrrr@{}}
\toprule
Setting & $g$ & Pop.\ $H$ & $H_+$ & $H_-$ & $H_+-H_-$, $90\%$ & $A_+$ & $A_-$ & Ref. \\
\midrule
Summary & $\delta=0.5$ & 0.583 & 0.583 & 0.583 & $[-0.003, 0.004]$ & 0.717 & 0.287 & 0.720 \\
Summary & $\delta=0.9$ & 0.650 & 0.649 & 0.647 & $[-0.011, 0.014]$ & 0.718 & 0.290 & 0.720 \\
Summary & $4u^3$ & 0.800 & 0.798 & 0.796 & $[-0.020, 0.025]$ & 0.717 & 0.290 & 0.720 \\
QA & $\delta=0.5$ & 0.583 & 0.583 & 0.583 & $[-0.002, 0.002]$ & 0.824 & 0.175 & 0.825 \\
QA & $\delta=0.9$ & 0.650 & 0.649 & 0.648 & $[-0.005, 0.007]$ & 0.822 & 0.175 & 0.825 \\
QA & $4u^3$ & 0.800 & 0.799 & 0.798 & $[-0.010, 0.012]$ & 0.823 & 0.176 & 0.825 \\
FRANK & $\delta=0.5$ & 0.583 & 0.583 & 0.583 & $[-0.004, 0.004]$ $[-0.005, 0.004]$ & 0.854 & 0.142 & 0.860 \\
FRANK & $\delta=0.9$ & 0.650 & 0.648 & 0.649 & $[-0.016, 0.014]$ $[-0.016, 0.012]$ & 0.852 & 0.141 & 0.860 \\
FRANK & $4u^3$ & 0.800 & 0.799 & 0.799 & $[-0.028, 0.029]$ $[-0.028, 0.026]$ & 0.855 & 0.143 & 0.860 \\
Images, ResNet-18 & $\delta=0.5$ & 0.583 & 0.582 & 0.582 & $[-0.001, 0.000]$ & 0.918 & 0.083 & 0.926 \\
Images, ResNet-18 & $\delta=0.9$ & 0.650 & 0.647 & 0.648 & $[-0.004, 0.001]$ & 0.915 & 0.085 & 0.926 \\
Images, ResNet-18 & $4u^3$ & 0.800 & 0.794 & 0.796 & $[-0.006, 0.003]$ & 0.915 & 0.086 & 0.926 \\
Images, WRN-28-10 & $\delta=0.5$ & 0.583 & 0.582 & 0.583 & $[-0.001, 0.000]$ & 0.935 & 0.055 & 0.951 \\
Images, WRN-28-10 & $\delta=0.9$ & 0.650 & 0.647 & 0.649 & $[-0.004, 0.000]$ & 0.928 & 0.055 & 0.951 \\
Images, WRN-28-10 & $4u^3$ & 0.800 & 0.795 & 0.798 & $[-0.007, 0.002]$ & 0.934 & 0.056 & 0.951 \\
\bottomrule
\end{tabular}}
\newcommand{\TableDscPrevalence}{%
\begin{tabular}{@{}rllllllll@{}}
\toprule
$\pi$ & $D_N$ & $D_D$ & $A^{\mathrm{nat}}_{D}$ & $A^{\mathrm{let}}_{D}$ & $H^{\mathrm{nat}}$ & $H^{\mathrm{let}}$ & P@5\%, nat, let & Ceil. \\
\midrule
\multicolumn{9}{@{}l}{\textbf{ResNet-18}} \\
0.01 & $+0.265$ $[0.257, 0.274]$ & $-0.028$ $[-0.032, -0.024]$ & 0.963 & 0.935 & 0.917 & 0.900 & 0.116, 0.068 & 0.20 \\
0.025 & $+0.277$ $[0.268, 0.285]$ & $-0.025$ $[-0.030, -0.020]$ & 0.939 & 0.914 & 0.912 & 0.900 & 0.232, 0.134 & 0.50 \\
0.05 & $+0.289$ $[0.279, 0.297]$ & $-0.008$ $[-0.014, -0.001]$ & 0.889 & 0.881 & 0.906 & 0.900 & 0.281, 0.201 & 1.00 \\
0.1 & $+0.301$ $[0.292, 0.310]$ & $+0.044$ $[0.036, 0.052]$ & 0.783 & 0.827 & 0.899 & 0.900 & 0.358, 0.292 & 1.00 \\
0.2 & $+0.311$ $[0.302, 0.321]$ & $+0.151$ $[0.140, 0.160]$ & 0.608 & 0.758 & 0.887 & 0.900 & 0.525, 0.430 & 1.00 \\
0.3 & $+0.314$ $[0.304, 0.323]$ & $+0.244$ $[0.234, 0.254]$ & 0.473 & 0.718 & 0.877 & 0.900 & 0.644, 0.537 & 1.00 \\
0.5 & $+0.306$ $[0.296, 0.316]$ & $+0.397$ $[0.387, 0.407]$ & 0.274 & 0.670 & 0.857 & 0.900 & 0.785, 0.698 & 1.00 \\
\multicolumn{9}{@{}l}{\textbf{WRN-28-10}} \\
0.01 & $+0.299$ $[0.290, 0.307]$ & $+0.010$ $[0.005, 0.014]$ & 0.927 & 0.937 & 0.961 & 0.950 & 0.097, 0.080 & 0.20 \\
0.025 & $+0.310$ $[0.301, 0.318]$ & $+0.017$ $[0.010, 0.024]$ & 0.860 & 0.877 & 0.959 & 0.950 & 0.157, 0.154 & 0.50 \\
0.05 & $+0.318$ $[0.309, 0.327]$ & $+0.030$ $[0.022, 0.038]$ & 0.782 & 0.812 & 0.957 & 0.950 & 0.225, 0.239 & 1.00 \\
0.1 & $+0.324$ $[0.315, 0.333]$ & $+0.067$ $[0.057, 0.077]$ & 0.681 & 0.748 & 0.953 & 0.950 & 0.358, 0.361 & 1.00 \\
0.2 & $+0.324$ $[0.315, 0.334]$ & $+0.148$ $[0.138, 0.159]$ & 0.554 & 0.702 & 0.946 & 0.950 & 0.537, 0.529 & 1.00 \\
0.3 & $+0.321$ $[0.311, 0.330]$ & $+0.223$ $[0.212, 0.234]$ & 0.463 & 0.686 & 0.941 & 0.950 & 0.647, 0.636 & 1.00 \\
0.5 & $+0.305$ $[0.296, 0.315]$ & $+0.350$ $[0.340, 0.361]$ & 0.321 & 0.671 & 0.932 & 0.950 & 0.783, 0.773 & 1.00 \\
\bottomrule
\end{tabular}}
\newcommand{\TableDscPrevMatched}{%
\begin{tabular}{@{}rlllllllll@{}}
\toprule
$\pi$ & $\lambda$, nat, let & $H^{\mathrm{nat}}$ & $H^{\mathrm{let}}$ & $H$ difference & Matched & $D_N$ & $D_D$ & $D_D>0$ & Interaction \\
\midrule
\multicolumn{10}{@{}l}{\textbf{ResNet-18}} \\
0.01 & 1.0, 0.85 & 0.918 & 0.925 & $[-0.012, -0.003]$ & yes & $+0.262$ $[0.253, 0.271]$ & $-0.024$ $[-0.028, -0.020]$ & 0 & $+0.237$ \\
0.025 & 1.0, 0.85 & 0.913 & 0.925 & $[-0.016, -0.007]$ & yes & $+0.273$ $[0.264, 0.282]$ & $-0.020$ $[-0.025, -0.015]$ & 0 & $+0.253$ \\
0.05 & 1.0, 0.85 & 0.908 & 0.925 & $[-0.022, -0.013]$ & no & $+0.285$ $[0.276, 0.294]$ & $+0.001$ $[-0.006, 0.007]$ & 6 & $+0.286$ \\
0.1 & 1.0, 0.8 & 0.900 & 0.900 & $[-0.005, 0.005]$ & yes & $+0.301$ $[0.292, 0.310]$ & $+0.044$ $[0.036, 0.052]$ & 10 & $+0.346$ \\
0.2 & 1.0, 0.8 & 0.887 & 0.900 & $[-0.018, -0.007]$ & yes & $+0.311$ $[0.302, 0.321]$ & $+0.151$ $[0.140, 0.160]$ & 10 & $+0.462$ \\
0.3 & 1.0, 0.75 & 0.875 & 0.875 & $[-0.006, 0.007]$ & yes & $+0.314$ $[0.304, 0.324]$ & $+0.236$ $[0.225, 0.246]$ & 10 & $+0.550$ \\
0.5 & 1.0, 0.75 & 0.853 & 0.874 & $[-0.030, -0.013]$ & no & $+0.306$ $[0.296, 0.316]$ & $+0.391$ $[0.381, 0.402]$ & 10 & $+0.697$ \\
\multicolumn{10}{@{}l}{\textbf{WRN-28-10}} \\
0.01 & 1.0, 0.95 & 0.964 & 0.975 & $[-0.014, -0.009]$ & yes & $+0.303$ $[0.294, 0.312]$ & $+0.015$ $[0.010, 0.020]$ & 10 & $+0.318$ \\
0.025 & 1.0, 0.95 & 0.962 & 0.975 & $[-0.016, -0.011]$ & yes & $+0.314$ $[0.305, 0.323]$ & $+0.030$ $[0.023, 0.037]$ & 10 & $+0.344$ \\
0.05 & 1.0, 0.95 & 0.959 & 0.975 & $[-0.019, -0.013]$ & yes & $+0.323$ $[0.314, 0.332]$ & $+0.048$ $[0.040, 0.056]$ & 10 & $+0.371$ \\
0.1 & 1.0, 0.9 & 0.955 & 0.950 & $[0.002, 0.008]$ & yes & $+0.324$ $[0.315, 0.333]$ & $+0.067$ $[0.057, 0.077]$ & 10 & $+0.391$ \\
0.2 & 1.0, 0.9 & 0.947 & 0.950 & $[-0.006, 0.001]$ & yes & $+0.324$ $[0.315, 0.334]$ & $+0.148$ $[0.138, 0.159]$ & 10 & $+0.473$ \\
0.3 & 1.0, 0.9 & 0.941 & 0.950 & $[-0.013, -0.004]$ & yes & $+0.321$ $[0.311, 0.330]$ & $+0.223$ $[0.212, 0.234]$ & 10 & $+0.543$ \\
0.5 & 1.0, 0.9 & 0.931 & 0.950 & $[-0.025, -0.013]$ & no & $+0.305$ $[0.296, 0.315]$ & $+0.350$ $[0.340, 0.361]$ & 10 & $+0.655$ \\
\bottomrule
\end{tabular}}
\newcommand{\TableDscTiebreak}{%
\begin{tabular}{@{}rllllll@{}}
\toprule
$\pi$ & $\lambda$, nat, let & $H$ difference & $D_N$ & $D_D$ & $D_D>0$ & Interaction \\
\midrule
\multicolumn{7}{@{}l}{\textbf{ResNet-18}} \\
0.01 & 0.6, 0.5 & $[-0.002, 0.003]$ & $+0.274$ $[0.265, 0.284]$ & $-0.038$ $[-0.042, -0.033]$ & 0 & $+0.236$ \\
0.025 & 0.85, 0.7 & $[-0.002, 0.006]$ & $+0.281$ $[0.272, 0.290]$ & $-0.029$ $[-0.034, -0.024]$ & 0 & $+0.252$ \\
0.05 & 0.55, 0.45 & $[-0.003, 0.002]$ & $+0.295$ $[0.286, 0.304]$ & $-0.014$ $[-0.021, -0.006]$ & 0 & $+0.281$ \\
0.1 & 0.5, 0.4 & $[-0.003, 0.002]$ & $+0.304$ $[0.295, 0.314]$ & $+0.051$ $[0.042, 0.060]$ & 10 & $+0.356$ \\
0.2 & 0.9, 0.7 & $[-0.005, 0.004]$ & $+0.313$ $[0.304, 0.323]$ & $+0.153$ $[0.142, 0.163]$ & 10 & $+0.466$ \\
0.3 & 0.4, 0.3 & $[-0.003, 0.002]$ & $+0.309$ $[0.299, 0.318]$ & $+0.232$ $[0.221, 0.243]$ & 10 & $+0.541$ \\
0.5 & 0.35, 0.25 & $[-0.005, 0.001]$ & $+0.299$ $[0.289, 0.310]$ & $+0.318$ $[0.307, 0.328]$ & 10 & $+0.617$ \\
\multicolumn{7}{@{}l}{\textbf{WRN-28-10}} \\
0.01 & 0.65, 0.6 & $[-0.000, 0.003]$ & $+0.282$ $[0.273, 0.290]$ & $+0.011$ $[0.005, 0.016]$ & 10 & $+0.292$ \\
0.025 & 0.6, 0.55 & $[0.000, 0.003]$ & $+0.290$ $[0.281, 0.298]$ & $+0.035$ $[0.027, 0.043]$ & 10 & $+0.325$ \\
0.05 & 0.6, 0.55 & $[-0.001, 0.002]$ & $+0.296$ $[0.287, 0.305]$ & $+0.075$ $[0.066, 0.084]$ & 10 & $+0.371$ \\
0.1 & 0.5, 0.45 & $[0.000, 0.003]$ & $+0.294$ $[0.285, 0.303]$ & $+0.136$ $[0.126, 0.147]$ & 10 & $+0.430$ \\
0.2 & 0.95, 0.85 & $[-0.002, 0.005]$ & $+0.319$ $[0.309, 0.328]$ & $+0.158$ $[0.147, 0.169]$ & 10 & $+0.476$ \\
0.3 & 0.4, 0.35 & $[-0.000, 0.003]$ & $+0.276$ $[0.267, 0.286]$ & $+0.211$ $[0.201, 0.222]$ & 10 & $+0.487$ \\
0.5 & 0.75, 0.65 & $[-0.004, 0.005]$ & $+0.280$ $[0.270, 0.290]$ & $+0.256$ $[0.246, 0.267]$ & 10 & $+0.536$ \\
\bottomrule
\end{tabular}}
\newcommand{\TableDscHardnessAcross}{%
\begin{tabular}{@{}llrrllll@{}}
\toprule
Study & Contrast & $H_1$ & $H_0$ & $H_1-H_0$ & Audit difference & Hardness & Audit \\
\midrule
Re-DocRED & matched/uniform & 0.925 & 0.818 & $+0.107$ & $+0.304$ & easier & better \\
Re-DocRED & type/uniform & 0.747 & 0.818 & $-0.071$ $[-0.075, -0.067]$ & $-0.086$ $[-0.121, -0.052]$ & harder & worse \\
CoNLL++ & matched/uniform & 0.955 & 0.948 & $+0.008$ $[0.005, 0.010]$ & $+0.021$ $[-0.014, 0.058]$ & easier & unresolved \\
Summary & matched/generic & 0.617 & 0.999 & $-0.382$ $[-0.408, -0.356]$ & $+0.022$ $[0.005, 0.040]$ & harder & better \\
QA & matched/generic & 0.598 & 0.996 & $-0.397$ $[-0.434, -0.359]$ & $+0.048$ $[0.021, 0.077]$ & harder & better \\
\bottomrule
\end{tabular}}
\newcommand{\TableDscSelection}{%
\begin{tabular}{@{}rrrrrrrrr@{}}
\toprule
Rows & Errors & P(best) & Selected & Proxy & Hindsight & Lower $H$ & Control & Menu \\
\midrule
\multicolumn{9}{@{}l}{\textbf{Images, ResNet-18: natural images, $\pi=0.050$}} \\
100 & 5.0 & 0.95 & 0.835 & 0.834 & 0.851 & 0.851 & 0.591 & 0.816 \\
200 & 9.9 & 0.99 & 0.848 & 0.848 & 0.851 & 0.851 & 0.659 & 0.840 \\
400 & 19.7 & 1.00 & 0.851 & 0.851 & 0.851 & 0.851 & 0.732 & 0.850 \\
1000 & 49.7 & 1.00 & 0.851 & 0.851 & 0.851 & 0.851 & 0.795 & 0.851 \\
2000 & 99.6 & 1.00 & 0.851 & 0.851 & 0.851 & 0.851 & 0.828 & 0.851 \\
4000 & 199.2 & 1.00 & 0.851 & 0.851 & 0.851 & 0.851 & 0.849 & 0.851 \\
\multicolumn{9}{@{}l}{\textbf{Images, ResNet-18: digits, $\pi=0.050$}} \\
100 & 5.0 & 0.66 & 0.812 & 0.812 & 0.827 & 0.783 & 0.969 & 0.951 \\
200 & 10.0 & 0.71 & 0.815 & 0.814 & 0.827 & 0.783 & 0.986 & 0.981 \\
400 & 20.1 & 0.76 & 0.817 & 0.817 & 0.827 & 0.783 & 0.992 & 0.992 \\
1000 & 50.3 & 0.89 & 0.822 & 0.822 & 0.827 & 0.783 & 0.995 & 0.995 \\
2000 & 99.8 & 0.96 & 0.826 & 0.825 & 0.827 & 0.783 & 0.997 & 0.997 \\
4000 & 199.7 & 0.99 & 0.827 & 0.826 & 0.827 & 0.783 & 0.998 & 0.998 \\
\multicolumn{9}{@{}l}{\textbf{Images, WRN-28-10: natural images, $\pi=0.050$}} \\
100 & 5.1 & 0.97 & 0.859 & 0.858 & 0.869 & 0.545 & 0.699 & 0.839 \\
200 & 10.0 & 1.00 & 0.868 & 0.867 & 0.869 & 0.545 & 0.741 & 0.861 \\
400 & 20.0 & 1.00 & 0.869 & 0.869 & 0.869 & 0.545 & 0.792 & 0.866 \\
1000 & 49.8 & 1.00 & 0.869 & 0.869 & 0.869 & 0.545 & 0.845 & 0.868 \\
2000 & 99.9 & 1.00 & 0.869 & 0.869 & 0.869 & 0.545 & 0.871 & 0.869 \\
4000 & 199.4 & 1.00 & 0.869 & 0.869 & 0.869 & 0.545 & 0.889 & 0.880 \\
\multicolumn{9}{@{}l}{\textbf{Images, WRN-28-10: digits, $\pi=0.050$}} \\
100 & 5.0 & 0.66 & 0.725 & 0.725 & 0.748 & 0.748 & 0.995 & 0.985 \\
200 & 10.1 & 0.71 & 0.729 & 0.728 & 0.748 & 0.748 & 0.998 & 0.998 \\
400 & 20.1 & 0.79 & 0.734 & 0.733 & 0.748 & 0.748 & 0.999 & 0.999 \\
1000 & 50.2 & 0.90 & 0.742 & 0.741 & 0.748 & 0.748 & 0.999 & 0.999 \\
2000 & 100.2 & 0.97 & 0.746 & 0.745 & 0.748 & 0.748 & 0.999 & 0.999 \\
4000 & 199.8 & 1.00 & 0.748 & 0.747 & 0.748 & 0.748 & 1.000 & 1.000 \\
\multicolumn{9}{@{}l}{\textbf{FRANK: out-of-article, $\pi=0.338$}} \\
25 & 4.6 & 0.72 & 0.637 & -- & 0.695 & 0.490 & 0.930 & 0.860 \\
50 & 9.2 & 0.85 & 0.662 & -- & 0.695 & 0.490 & 0.945 & 0.937 \\
100 & 18.4 & 0.94 & 0.683 & -- & 0.695 & 0.490 & 0.949 & 0.949 \\
200 & 36.9 & 0.99 & 0.693 & -- & 0.695 & 0.490 & 0.957 & 0.957 \\
400 & 73.8 & 1.00 & 0.694 & -- & 0.695 & 0.490 & 0.961 & 0.961 \\
800 & 147.6 & 1.00 & 0.695 & -- & 0.695 & 0.490 & 0.964 & 0.964 \\
\multicolumn{9}{@{}l}{\textbf{FRANK: entity, $\pi=0.285$}} \\
25 & 3.5 & 0.71 & 0.620 & -- & 0.645 & 0.645 & 0.707 & 0.676 \\
50 & 7.1 & 0.72 & 0.620 & -- & 0.645 & 0.645 & 0.750 & 0.699 \\
100 & 14.2 & 0.79 & 0.625 & -- & 0.645 & 0.645 & 0.788 & 0.747 \\
200 & 28.6 & 0.86 & 0.632 & -- & 0.645 & 0.645 & 0.817 & 0.809 \\
400 & 57.5 & 0.95 & 0.640 & -- & 0.645 & 0.645 & 0.832 & 0.832 \\
800 & 115.2 & 0.99 & 0.644 & -- & 0.645 & 0.645 & 0.840 & 0.840 \\
\multicolumn{9}{@{}l}{\textbf{FRANK: any error, $\pi=0.639$}} \\
25 & 16.0 & 0.59 & 0.582 & 0.581 & 0.597 & 0.562 & 0.800 & 0.757 \\
50 & 32.1 & 0.63 & 0.583 & 0.581 & 0.597 & 0.562 & 0.826 & 0.809 \\
100 & 64.2 & 0.68 & 0.585 & 0.582 & 0.597 & 0.562 & 0.841 & 0.840 \\
200 & 128.4 & 0.75 & 0.587 & 0.583 & 0.597 & 0.562 & 0.850 & 0.850 \\
400 & 256.1 & 0.86 & 0.591 & 0.585 & 0.597 & 0.562 & 0.855 & 0.855 \\
800 & 511.8 & 0.95 & 0.595 & 0.589 & 0.597 & 0.562 & 0.859 & 0.859 \\
\multicolumn{9}{@{}l}{\textbf{QA: any span, $\pi=0.266$}} \\
25 & 6.6 & 0.68 & 0.727 & 0.725 & 0.745 & -- & 0.713 & 0.723 \\
50 & 13.2 & 0.75 & 0.730 & 0.728 & 0.745 & -- & 0.752 & 0.739 \\
100 & 26.3 & 0.83 & 0.735 & 0.732 & 0.745 & -- & 0.785 & 0.762 \\
200 & 52.9 & 0.92 & 0.740 & 0.737 & 0.745 & -- & 0.806 & 0.796 \\
400 & 106.2 & 0.98 & 0.744 & 0.742 & 0.745 & -- & 0.816 & 0.815 \\
800 & 212.5 & 1.00 & 0.745 & 0.744 & 0.745 & -- & 0.821 & 0.821 \\
\multicolumn{9}{@{}l}{\textbf{Re-DocRED: removals, $\pi=0.007$}} \\
500 & 3.1 & 0.74 & 0.514 & 0.514 & 0.532 & 0.439 & 0.794 & 0.714 \\
1000 & 6.3 & 0.81 & 0.520 & 0.520 & 0.532 & 0.439 & 0.839 & 0.812 \\
2000 & 12.6 & 0.87 & 0.526 & 0.526 & 0.532 & 0.439 & 0.863 & 0.859 \\
5000 & 31.8 & 0.89 & 0.528 & 0.528 & 0.532 & 0.439 & 0.877 & 0.877 \\
10000 & 63.5 & 0.92 & 0.529 & 0.529 & 0.532 & 0.439 & 0.881 & 0.881 \\
\bottomrule
\end{tabular}}
\newcommand{\TableDscKg}{%
\begin{tabular}{@{}lrrrrrrrrrr@{}}
\toprule
 & & & \multicolumn{2}{c}{Published errors} & \multicolumn{2}{c}{Within-type errors} & \multicolumn{4}{c}{Effects} \\
\cmidrule(lr){4-5}\cmidrule(lr){6-7}\cmidrule(l){8-11}
Detector & $r$ & $\pi$ & pub.\ neg. & w.-t.\ neg. & pub.\ neg. & w.-t.\ neg. & within row & published row & interaction & at 1\% \\
\midrule
CAGED & 0.01 & 0.010 & 0.518 & 0.111 & 0.057 & 0.172 & $+0.115$ & $-0.407$ & $+0.522$ & $+0.522$ \\
CAGED & 0.05 & 0.048 & 0.658 & 0.202 & 0.135 & 0.325 & $+0.191$ & $-0.456$ & $+0.647$ & $+1.045$ \\
CAGED & 0.10 & 0.091 & 0.715 & 0.230 & 0.200 & 0.402 & $+0.201$ & $-0.485$ & $+0.686$ & $+1.129$ \\
CAGED & 0.20 & 0.167 & 0.768 & 0.261 & 0.281 & 0.498 & $+0.217$ & $-0.507$ & $+0.724$ & $+1.158$ \\
ADKGD & 0.01 & 0.010 & 0.467 & 0.135 & 0.063 & 0.159 & $+0.096$ & $-0.331$ & $+0.427$ & $+0.427$ \\
ADKGD & 0.05 & 0.048 & 0.621 & 0.280 & 0.142 & 0.318 & $+0.175$ & $-0.341$ & $+0.516$ & $+0.885$ \\
ADKGD & 0.10 & 0.091 & 0.676 & 0.323 & 0.196 & 0.407 & $+0.211$ & $-0.353$ & $+0.564$ & $+0.971$ \\
ADKGD & 0.20 & 0.167 & 0.739 & 0.388 & 0.289 & 0.495 & $+0.206$ & $-0.351$ & $+0.557$ & $+0.997$ \\
\bottomrule
\end{tabular}}
\newcommand{\TableDscKgMargin}{%
\begin{tabular}{@{}rrrrrl@{}}
\toprule
 & \multicolumn{2}{c}{$K=rN_0$} & \multicolumn{2}{c}{$K=0.01N_0$} & \\
\cmidrule(lr){2-3}\cmidrule(lr){4-5}
$r$ & published & within-type & published & within-type & Reversal at $K=rN_0$ \\
\midrule
0.01 & $+0.051$ & $-0.006$ & $+0.051$ & $-0.006$ & yes \\
0.05 & $+0.037$ & $-0.008$ & $-0.026$ & $-0.036$ & yes \\
0.10 & $+0.038$ & $+0.004$$^{*}$ & $-0.014$ & $-0.046$ & no \\
0.20 & $+0.028$ & $-0.008$ & $-0.011$ & $-0.056$ & yes \\
\bottomrule
\end{tabular}}

\patchcmd{\TableLambdaMeasured}{caged}{CAGED}{}{\errmessage{Missing CAGED table label}}
\patchcmd{\TableRagtruthConditional}{Nli}{NLI}{}{\errmessage{Missing first NLI table label}}
\patchcmd{\TableRagtruthConditional}{Nli}{NLI}{}{\errmessage{Missing second NLI table label}}

\title{\hyphenpenalty=10000 \exhyphenpenalty=10000 \relax
Hardness Is Not Enough: What Contrastive Error Audits Identify}
\author{Dimitrios Diakoloukas, Kyparissis Kyparissis, Theodoros Tsampouris,\\
\textbf{Dimitrios-Nikitas Nastos \& Andreas L.\ Symeonidis}\\
Aristotle University of Thessaloniki, Greece}
\date{}

\begin{document}
\maketitle
\lhead{}
\renewcommand{\headrulewidth}{0pt}

\begin{abstract}
Contrastive error auditors rank pool items by their resemblance to synthetic
corruptions, and harder, more plausible corruptions are generally preferred. We prove that no
criterion computed from population testing difficulty can certify how well such an auditor
ranks real errors. With the pool, error prevalence, representation and real error process held
fixed, two corruptions can share the complete binary testing region, and hence the optimal ROC
curve, every binary Bayes risk and every $f$-divergence, while their optimal scores rank the
real errors optimally and in exact reverse. This holds on every atomless pool with a
nonconstant error posterior, at every continuous difficulty level, and an exact criterion decides it on finite pools. Fidelity, in
contrast, is sufficient: audit regret is bounded by the ranking discrepancy, at most total variation,
between the corruption and the error distribution plus the contrastive AUC shortfall.
Representative error labels support selection among independently fixed auditors. Crossed detector interventions,
including a prespecified replication, show error-dependent corruption preferences. For two detectors on FB15k-237, these persist at every tested
anomaly ratio and in every seed. Image experiments show the dependence at matched measured difficulty.
Across human-error studies, harder corruptions audit worse in some and better in others.
Synthetic corruptions should therefore be justified against the target error process and evaluated on
held-out target errors beside controls fitted with the same labels.
\end{abstract}

\section{Introduction}
\label{sec:intro}

An error auditor ranks the items of a data pool, such as claims extracted into a knowledge
graph or generated summaries, so that erroneous items appear first. Because labelled errors are
scarce, a common approach trains a classifier to distinguish the pool from synthetic
corruptions of it and ranks items by their resemblance to the corruptions. Replacing an entity in a knowledge-graph claim at random,
or with an entity of the same type, yields different training tasks and, when used for
evaluation, different benchmarks \citep{caged2022,cca2024}. Harder, more plausible corruptions
are generally preferred, as contrastive training negatives
\citep{robinson2021hard,kalantidis2020mochi} and as the plausible false items that define
anomaly and evaluation benchmarks \citep{cca2024,safavi2020codex,zellers2018swag}.
Summary-factuality auditors are likewise trained on rule-based corruptions
\citep{kryscinski2020factcc}, although such synthetic errors can differ from the errors
systems make \citep{goyal2021factuality}.

We ask whether this difficulty, which we term \emph{contrastive hardness}, determines how well
the resulting auditor ranks real errors, and prove that it does not. Theorem~1 fixes the pool,
the error prevalence, the representation and the latent error process (the unknown
distribution of the real errors), and constructs two corruptions with identical complete
binary-testing regions: every achievable pair of false- and true-positive rates coincides.
Their optimal contrastive scores nevertheless rank the errors in opposite orders, one
optimally and one in reverse, so no criterion computed from their testing regions, with any
amount of data or training, can determine which corruption to trust. The two corruptions remain
different distributions, so criteria that use their semantics, geometry or target labels are
not ruled out.

\paragraph{Significance of the complete testing region.}
Noise-contrastive estimation already implies that corruption choice changes the optimal score.
Our result addresses a stronger question: can testing difficulty certify the resulting error ranking?
Even the complete testing region cannot: with the errors fixed on an atomless pool, identical regions
permit optimal and reversed audits. The construction equates the optimal ROC curve, every binary Bayes risk and every
$f$-divergence, rather than one chosen hardness metric. The unconstrained construction does not establish
failure for every practical family. A hardness-based justification therefore needs assumptions linking the
corruption family to the target. Section~\ref{sec:validation} characterizes this boundary and gives a
validation procedure using representative error labels.

\begin{figure}[t]
\centering
\includegraphics[width=\textwidth]{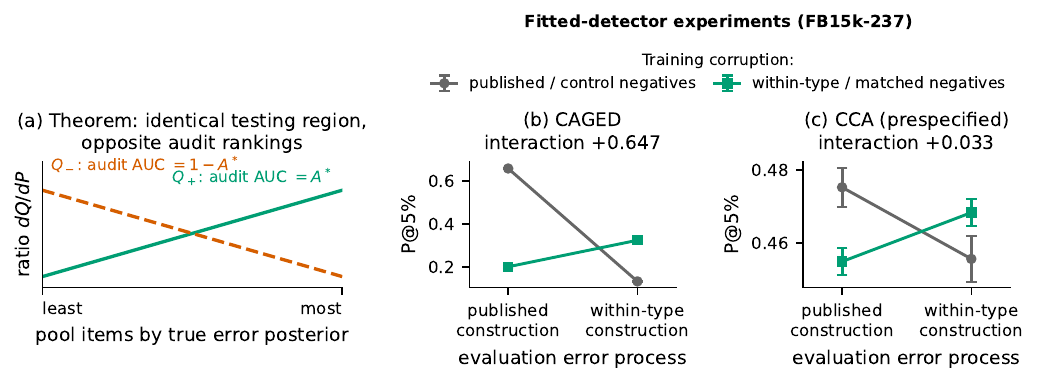}
\caption{\textbf{Population non-identification and corruption dependence in fitted detectors.}
(a) Theorem~1: the corruption-to-pool ratios $g(U)$ and $g(1-U)$ have the same distribution
under the pool, yielding identical complete testing regions but optimal and reversed audit
rankings.
(b--c) Crossed experiments with CAGED and the prespecified CCA replication on FB15k-237 show
that the preferred training corruption depends on the evaluated error construction. These
panels do not match contrastive difficulty. P@5\% is the error fraction among the $K$ highest-scored items, with $K$ equal to
$5\%$ of the pre-injection graph for CAGED and of the ranked pool for CCA (their upstream
conventions). Points show means, and error bars show standard deviations over \MatchedSeedsFb{} and
\CcaNSeeds{} seeds. \textbf{Panels (b) and (c) use different vertical scales.}}
\label{fig:headline}
\end{figure}

\paragraph{Contributions.} Theorem~1 is the central result. Theorem~2 gives a sufficient condition,
and the experiments assess its practical consequences.
\begin{itemize}
\item \textbf{Hardness cannot certify audit fidelity (\S\ref{sec:hardness}).} With the pool,
prevalence, representation and latent errors fixed, two corruptions with identical complete
testing regions have optimal scores attaining audit AUC $A^*$ and $1-A^*$ (Theorem~1) and the
best and worst precision at every inspection budget (Result~1f). On finite pools the reversal
can fail, and an exact mass-partition criterion decides when.
\item \textbf{When fidelity suffices and what scarce labels can do
(\S\S\ref{sec:fidelity}--\ref{sec:validation}).} Audit regret is bounded by a
corruption-to-error ranking discrepancy, at most their total variation, plus contrastive AUC
shortfall (Theorem~2). Unlimited unlabelled data leave positive worst-case regret.
Representative verified errors validate fixed candidates (Proposition~2). Rank-conflicting families do not
resolve corruption choice (Proposition~3). With class laws and corruption fixed, optimal contrastive audit AUC
never increases with prevalence (Result~9).
\item \textbf{Measured consequences (\S\ref{sec:exp}).} Fitting the construction yields
near-equal measured hardness and approximately mirrored audits. Harder corruptions audit worse in some
human-error studies and better in others. Crossed detector comparisons retain crossovers at every tested anomaly ratio.
Images show corruption dependence at matched measured difficulty and an interaction increasing with prevalence
(Table~\ref{tab:evidence} and \S\ref{sec:exp-prev}). As review budgets grow, a cross-fitted menu approaches the better of fixed
candidates and a same-label fit in mean AUC (\S\ref{sec:exp-select}). Label-informed matching does not outperform same-label controls.
\item \textbf{A reporting protocol for benchmark construction (\S\ref{sec:exp-lambda}).} A known
maximum-AUC identity becomes a diagnostic of what a construction lets a cell-only score achieve,
and a learning-free schema-type prior exceeds both detectors' P@5\% on their own FB15k-237 pools
in every seed, so detector results should be reported beside such priors.
\end{itemize}

\section{Related Work}
\label{sec:related}

\paragraph{Fixed-target identification, not negative-sampling dependence.}
Closely related recent work examines objective misalignment in supervised
out-of-distribution detection \citep{li2025wrongquestions} and risk bounds under auxiliary
shift \citep{wang2025wdoe}. Theorem~1 instead concerns identification: it fixes the latent
target and the representation and equates the complete testing region. Theorem~2 is a
population AUC-regret transfer bound, not a finite-sample risk guarantee. We inherit the NCE optimum \citep{gutmann2010}, mixture
non-identifiability \citep{bekker2020pu}, density-ratio reweighting
\citep{sugiyama2007kliep}, likelihood-ratio AUC optimality
\citep{clemencon2008ranking,menon2016bipartite}, binary-experiment equivalences
\citep{reid2011information}, the distributional transform
\citep{rueschendorf2009distributional} and the categorical maximum AUC
\citep[Observation~3]{chen2021featurecross}.

\paragraph{Benchmark artifacts.}
Partial-input and heuristic baselines expose construction cues in natural-language
inference and fact verification
\citep{gururangan2018artifacts,poliak2018hypothesis,mccoy2019,schuster2019}. Adversarial filtering removes easy examples
\citep{zellers2018swag,sakaguchi2020winogrande}. Our question is whether the resulting error
process matches the audit target. Where a partial-input baseline measures one trained model,
the diagnostic of \S\ref{sec:exp-lambda} bounds every score that uses only a stated partition
of the items.

\paragraph{Contrastive learning and error detection.}
Negative-sampling studies examine optimization, mining, hard negatives and false negatives
\citep{yang2020negsampling,negsampling_survey2026,robinson2021hard,kalantidis2020mochi,chuang2020}.
CAGED and CCA \citep{caged2022,cca2024}, contrastive detectors of erroneous knowledge-graph
triples, provide our settings. CCA already motivates semantically plausible anomalies, but it
builds benchmark anomalies and training negatives differently
(Appendix~\ref{app:matched-negatives}), which motivates our crossed interventions.

\paragraph{Density models and auxiliary outliers.}
Auxiliary composition already matters in outlier exposure and its extensions
\citep{hendrycks2019oe,chen2021atom,choi2024dcm,yao2024diversemix}, and CRAFT avoids auxiliary
outliers \citep{karunanayake2025craft}. Perfect density estimation need not detect anomalies
\citep{lelan2021perfect} (Appendix~\ref{app:related}).

\section{What Contrastive Training Identifies}
\label{sec:theory}

\subsection{Contrastive and audit targets}

\paragraph{Two rankings.}
Let $p$ be the density of the observed pool, $q$ that of the synthetic corruption, and
$p_{\mathrm{err}}$, $p_{\mathrm{pos}}$ those of the errors and the correct items inside the pool.
We write $P$, $Q$, $E$ and $C$ for the corresponding probability laws, and call $Q$ the
\emph{auxiliary}. The population-optimal
contrastive anomaly score orders items by $q/p$ \citep{gutmann2010}, whereas the audit
should order them by the likelihood ratio of the error class,
\begin{equation}
 \boxed{\;\text{contrastive training ranks by }\ r^{q}_{\mathrm{ctr}}(x)=\frac{q(x)}{p(x)},
 \qquad \text{an audit needs }\ r_{\mathrm{audit}}(x)=\frac{p_{\mathrm{err}}(x)}{p_{\mathrm{pos}}(x)}.\;}
 \label{eq:two-rankings}
\end{equation}
The corruption enters the first ratio and not the second.

An item $X$ has latent label $Y\in\{0,1\}$, with $Y=1$ denoting error. Let
$\pi=\Pr(Y=1)\in(0,1)$. Densities below share a reference measure, and we write
\begin{equation}
 p=(1-\pi)p_{\mathrm{pos}}+\pi p_{\mathrm{err}},\qquad
 \rho(x)=\frac{p_{\mathrm{err}}(x)}{p_{\mathrm{pos}}(x)},\qquad
 \frac{\Pr(Y=1\mid x)}{\Pr(Y=0\mid x)}=\frac{\pi}{1-\pi}\rho(x).
 \label{eq:target}
\end{equation}
Where only the correct-class density is zero, take $\rho=+\infty$ and posterior
error probability one. Ignore sets with zero pool mass. Thus $\rho$, the audit ratio
$r_{\mathrm{audit}}$ of \eqref{eq:two-rankings}, and the posterior $\eta(x)=\Pr(Y=1\mid x)$
induce the same ordering. Higher anomaly scores mean more likely errors. For laws $F,G$ write
$A(s,F,G)=\Pr(s(X)>s(X'))+\tfrac12\Pr(s(X)=s(X'))$, with $X\sim F$ and $X'\sim G$
independent, for the tie-aware AUC of a score $s$. The audit AUC is
$\mathrm{AUC}(s)=A(s,E,C)$, and $A^*$ is its maximum over measurable scores.
A corruption's \emph{measured hardness} is $A(s,Q,P)$ on held-out data for the fitted score $s$, lower meaning
harder. Appendix~\ref{app:notation} collects the notation and explains every numbered equation.
Appendices~\ref{app:discussion} and~\ref{app:proofs} give the proofs, with corroborating machine checks
in the supplement. Appendix-only results keep their numbers, such as
Result~1e.

\paragraph{Representation and support.}
All laws refer to the information a score retains: for a feature map $\psi$, each law is
that of $\psi(X)$. Ranking by $q/p$ is defined $P$-almost surely (zero where $q=0$), but a
finite log-ratio score and density recovery need $q>0$ $P$-almost surely, which published
detectors can violate: CAGED rejects corruptions that coincide with real graph triples. We
therefore do not equate a fitted neural score with a density ratio.

\begin{namedresult}{Proposition 1}{contrastive score and matched ordering}
At the population optimum, after removing the training-class-prior constant,
a classifier separating pool $p$ from corruption $q$ has logit
$\ell_q(x)=\log[p(x)/q(x)]$. Its anomaly score is
$d_q=-\ell_q$. If $q=p_{\mathrm{err}}$, then
$q/p=\rho/[(1-\pi)+\pi\rho]$, which is strictly increasing in $\rho$. More generally, any normalizable
$q\propto p\,h(\rho)$ with positive, strictly increasing $h$ gives the oracle ordering.
\end{namedresult}

\subsection{A two-item example}
\label{sec:nonid}

Let two item values $a,b$ have pool law $P=(0.5,0.5)$. Fix prevalence $\pi=0.5$,
error law $E=(0.8,0.2)$ and correct-item law $C=(0.2,0.8)$, so
$P=\pi E+(1-\pi)C$ and $a$ is more likely to be an error.
Choosing $Q_+=E$ gives contrastive ratios $Q_+/P=(1.6,0.4)$, which rank $a$ first
and attain audit AUC $0.8$. Choosing $Q_-=C$ reverses the scores and gives audit AUC $0.2$.
Both training tasks have optimal contrastive AUC $0.65$. More strongly, swapping $a$ and
$b$ preserves $P$ and maps $Q_+$ to $Q_-$, mapping every randomized test to one with
identical class-conditional acceptance rates. Thus the complete testing regions coincide.

\subsection{Same hardness, opposite audit rankings}
\label{sec:hardness}

For a pool law $P$ and auxiliary $Q$, the \emph{testing region} $\mathcal T(P,Q)$ contains
all achievable false-positive and true-positive rate pairs for telling $Q$ from $P$. Formally, it is the set of pairs $(\mathbb E_P\phi,\mathbb E_Q\phi)$ over randomized tests $\phi$ with values in
$[0,1]$. It determines the optimal ROC curve, every binary Bayes risk and every
$f$-divergence \citep{reid2011information}. It thus captures population difficulty for
unrestricted tests, leaving feature geometry, model classes and optimization aside.

\begin{namedresult}{Theorem 1}{same hardness, opposite audit rankings}
Let $P=\pi E+(1-\pi)C$, where $E$ and $C$ are the error and correct-item laws, be
atomless (no individual item has positive probability mass) on a standard Borel space
(such as $\mathbb R^d$ with its Borel sets), with posterior $\eta$ not $P$-almost surely
constant, and let $g$ be any strictly increasing probability density on $(0,1)$. There is a
function $U$ of the item, uniform under $P$ and nondecreasing in $\eta$, such that
$dQ_+/dP=g(U)$ and $dQ_-/dP=g(1-U)$ satisfy
\begin{equation}
 \mathcal T(P,Q_+)=\mathcal T(P,Q_-),\qquad
 \mathrm{AUC}(dQ_+/dP)=A^*>\tfrac12,\qquad
 \mathrm{AUC}(dQ_-/dP)=1-A^*.
 \label{eq:same-hardness}
\end{equation}
\end{namedresult}
\emph{Proof idea.} $U$ is the item's quantile position under the posterior $\eta$ (its
distributional transform), with a measurable tie breaker on posterior level sets. Every test on $(P,Q_\pm)$ may be replaced by its
conditional expectation given $U$, and $u\mapsto1-u$ maps the tests of one experiment
bijectively onto those of the other, so the regions coincide. $U$ orders pairs with
different posteriors as $\eta$ does, and pairs on one level set with probability one half,
matching the tie credit. Reversing a score maps AUC $A$ to $1-A$
(Appendix~\ref{res:atomless}).

The density $g$ sets the common difficulty: the closer it is to $1$, the harder both
corruptions are to distinguish from the pool. Conversely, any pair $(P',Q')$ with $Q'\ll P'$ ($Q'$ puts no mass where $P'$ has none)
whose ratio $dQ'/dP'$ has an atomless law has the testing region of some $g$, so the reversal
is available at every continuous difficulty level. Any certificate computed from the testing
region, such as optimal contrastive AUC, a divergence or a Bayes risk, therefore returns the
same verdict for an optimal and a reversed audit, and any non-abstaining verdict about the sign
of audit advantage is wrong for one of them (Appendix~\ref{cor:hardness-certificate}). The quantile rearrangement is classical \citep{rueschendorf2009distributional}.
Here it keeps the latent target fixed while equating complete testing regions and reversing audit orders
on every atomless pool. Unlike the swap in \S\ref{sec:nonid}, it requires no symmetry.
Indivisible item masses can prevent the construction.

\paragraph{Exact finite-pool characterization.}
Indivisible pool masses $m_1,\ldots,m_k$ of the $k$ items can prevent reversal. List the
distinct posterior levels in increasing order, form their cumulative pool masses $S_\ell$
($S_0=0$), and cut $[0,1]$ at every $S_\ell$ and $1-S_\ell$. A pair $Q_\pm$ with identical
testing regions attaining $A^*$ and $1-A^*$ exists if and only if the items of each level
$\ell$ can be grouped into sets whose masses equal the lengths of the cut intervals inside
$[S_{\ell-1},S_\ell]$. With distinct posteriors this reduces to $m_i=m_{k+1-i}$ in posterior
order, and ties admit further solutions. With two posterior levels, deciding feasibility is weakly NP-complete
and admits a pseudo-polynomial algorithm
(Appendix~\ref{res:finite-ties}). Two
results extend the reversal beyond these pools. On any
pool, Result~1e constructs a pair with equal optimal contrastive AUC, total variation and
$\chi^2$ divergence, though not an equal full region. Result~1f shows that such pairs,
like the atomless pair, attain the best and worst precision at every inspection budget, the
population analogue of P@5\%.

\paragraph{Scope of the results.}
Hard negatives are not claimed harmful: successful contrastive ranking is part of the
sufficient condition below. $Q_+$ and $Q_-$ are different distributions, so methods using
semantic structure, feature geometry or target labels escape this obstruction.
Theorem~1 is an existence result using the latent posterior. It gives no selection rule and
imposes no locality or semantic-edit constraint, and \S\ref{sec:validation} takes up both.

\subsection{When corruption fidelity guarantees accurate auditing}
\label{sec:fidelity}

\begin{namedresult}{Theorem 2}{fidelity bounds audit regret}
For an auxiliary $Q\ll P$ and any score $s$, let
$\epsilon_{\mathrm{ctr}}(s)=\sup_vA(v,Q,P)-A(s,Q,P)$ be its contrastive AUC shortfall, with
suprema over measurable scores $v$. The audit regret $\mathcal R(s)=A^*-\mathrm{AUC}(s)$, the AUC lost relative to the
optimal error ranking, satisfies
\begin{equation}
 \mathcal R(s)\le\min\left\{1,
 \frac{2d_{\mathcal G}(E,Q)+\epsilon_{\mathrm{ctr}}(s)}{1-\pi}\right\},
 \label{eq:tv-regret-main}
\end{equation}
where $d_{\mathcal G}(E,Q)=\sup_v|A(v,E,P)-A(v,Q,P)|\le\mathrm{TV}(E,Q)$ and
$\mathrm{TV}(F,G)=\sup_B|F(B)-G(B)|$ over measurable $B$.
\end{namedresult}
The discrepancy measures target mismatch through the largest change in any score's AUC against the pool
when errors are replaced by corruptions. Indicator scores
give $d_{\mathcal G}\ge\tfrac12\mathrm{TV}(E,Q)$, so total variation loses at most a factor of
two. The second term is contrastive ranking error, which better fitting reduces without
controlling the first, so training performance alone cannot certify the bound. $Q$ need not
be a compatible error component. The bound is informative only when
$2d_{\mathcal G}(E,Q)+\epsilon_{\mathrm{ctr}}(s)<1-\pi$, that is, for auxiliaries already close
to the errors.

\emph{Proof idea.} Since $A(s,E,E)=\tfrac12$, the mixture gives
$A(s,E,P)=(1-\pi)A(s,E,C)+\pi/2$ for every score and for the optima. Replacing $E$ by $Q$
moves this functional by at most $d_{\mathcal G}(E,Q)$ for every score, and hence moves its
supremum by at most as much. Adding the two changes and the shortfall gives
$(1-\pi)\mathcal R(s)\le2d_{\mathcal G}(E,Q)+\epsilon_{\mathrm{ctr}}(s)$.

Results~5e and~5f extend the bound to AUC within observed strata, when the auxiliary matches the pool's
stratum masses, and to a change of pool
between training and deployment, whose term cannot be dropped: an auxiliary equal to the error
law, with zero shortfall on its training pool, still reverses the ranking when that pool differs
from the target.

\paragraph{Limits of unlabelled contrastive data.}
If the target is unknown, the observables $(P,Q,\pi)$ admit every measurable score ordering
through different splits of the pool into errors and correct items (Results~1b--1c).
Result~1g quantifies this for two worlds that share pool and prevalence but order the errors oppositely: unlimited unlabelled samples leave worst-case regret $\kappa>0$. With $n$
annotated labels it is at least
$\kappa\max\{0,1-\sqrt{nK/2}\}$, for explicit constants $\kappa,K>0$
(Appendix~\ref{res:annotation-lower}).

\begin{center}
\fbox{\begin{minipage}{0.95\columnwidth}
\textbf{Summary.} Hardness alone cannot certify audit fidelity. Fidelity to the target
errors, together with successful contrastive ranking, is sufficient for small audit regret.
In general, fidelity cannot be checked from unlabelled data, but a representative sample of
verified errors can validate fixed candidates (\S\ref{sec:validation}).
\end{minipage}}
\end{center}

\subsection{What scarce target labels can and cannot do}
\label{sec:validation}

Theorem~2's mismatch term depends on the unknown error law. Representative verified errors permit
comparison of fixed auditors without estimating that law or knowing prevalence. The identity below is the
standard positive-unlabelled AUC correction \citep{jain2017pu,menon2015corrupted}, also used in Theorem~2's proof.

\begin{namedresult}{Proposition 2}{validating fixed candidates}
For scores $s_1,\ldots,s_K$ fixed independently of validation, $A(s_j,E,P)=(1-\pi)A(s_j,E,C)+\pi/2$, so
error-versus-pool AUC orders the candidates as audit AUC does, at every prevalence. Given $m$
i.i.d.\ verified errors and an independent sample of $n$ i.i.d.\ pool draws, with probability at least $1-\delta$ the
empirically best candidate's audit AUC is within $\min\{1,2\epsilon_\delta/(1-\pi)\}$ of the best
candidate's, where $\epsilon_\delta^2=\tfrac12(\tfrac1m+\tfrac1n)\log(2K/\delta)$.
\end{namedresult}
The guarantee compares a fixed set of candidates, or \emph{menu}, rather than the unrestricted oracle.
It requires representative errors, the binary $E/C$ pool mixture and candidates fixed independently of validation.
Errors selected from one auditor's top scores generally do not represent $E$. Random review takes about
$m/\pi$ items to discover $m$ errors. For a fixed finite score class, representative errors and independent unlabelled samples estimate discrepancy
and contrastive shortfall (Result~5g). Evaluating the numerical regret bound also requires $\pi$ or a valid
upper bound below one.
The measured gap $|A(s,Q,P)-A(s,E,P)|$ lower-bounds discrepancy, allowing rejection of a proposed fidelity
tolerance, subject to sampling uncertainty (Result~5h). A small gap does not certify closeness.
Appendix~\ref{app:validation} gives the procedure and its sampling assumptions.

\begin{namedresult}{Proposition 3}{restricting the corruptions does not restore identification}
In any corruption family, if $dQ_1/dP$ and $dQ_2/dP$ strictly disagree on a set of pairs of positive
$P\otimes P$ mass, there are decompositions of the same $P$ at the same $\pi$ in
which each is the optimal audit and strictly beats the other.
\end{namedresult}
No rule using only $(P,Q_1,Q_2,\pi)$ therefore guarantees the better choice in both worlds.
Where Theorem~1 fixes the target and varies the corruptions, Proposition~3 fixes a rank-conflicting pair and varies
the target. An explicit source-dependent, single-slot within-type replacement gives a local reversal
(Appendix~\ref{app:restricted}). In contrast, ratios that are strictly increasing functions of one fixed
statistic share the same audit ordering. Such families include pool dilution and tempered tilts of the pool by a frozen
score: changing hardness alone leaves their population audit unchanged. Informative hardness requires a link
between the family and the target. Classification of rejection-aware samplers at a fixed representation remains open.

\section{Corruption Choice Changes Audit Conclusions}
\label{sec:exp}

Theorem~1 establishes population non-identification. The experiments test whether corruption dependence
occurs in fitted systems, without claiming that semantic matching generally improves auditing.
They first fit the theorem's own construction (\S\ref{sec:exp-inst}), then ask whether the dependence persists at
matched measured difficulty (\S\ref{sec:exp-ood}), whether hardness predicts the audit on human-identified errors
(\S\ref{sec:exp-human}) and whether the preferred corruption depends on the injected errors (\S\ref{sec:exp-e8}). They
then vary prevalence (\S\ref{sec:exp-prev}), select among candidates with a small review budget
(\S\ref{sec:exp-select}) and compare label-informed matching with same-label controls (\S\ref{sec:exp-label}).
\emph{Summary} and \emph{QA} denote RAGTruth's summarization and question-answering studies.
Table~\ref{tab:evidence} separates synthetic, natural-image and human-error evidence, and
Appendix~\ref{app:claim-boundaries} states each study's scope. Results marked $^{\ddagger}$ come from post hoc
analyses of previously analysed data, reported in full in Appendix~\ref{app:discussion}.

A crossed design pairs two training corruptions (columns) with two evaluated error processes
(rows). A within-row contrast is the effect of changing corruption. An interaction means that this
effect differs between rows, and a crossover additionally requires the preferred corruption to
reverse. A result is \emph{positive} when its prespecified interval excludes zero in the predicted
direction, and \emph{strong} when its effect also reaches a prespecified size.

\begin{table}[t]
\centering\footnotesize\setlength{\tabcolsep}{2.75pt}
\caption{Evidence grouped by evaluated errors. Effects are AUC differences, except detector
precision differences on FB15k-237: P@5\%, or at $K=rN_0$ in sweeps over anomaly ratio $r$, with $N_0$
the pre-injection graph size. Each detector effect has one sign across seeds (\MatchedSeedsFb{} for CAGED and ADKGD,
\CcaNSeeds{} for CCA, with $p$ the prespecified exact sign test). The system margin is ADKGD minus CAGED on published,
then within-type, errors. $H$ is measured hardness, lower meaning harder. Intervals are $95\%$, except QA's Bonferroni
$97.5\%$. $^{\ddagger}$Post hoc analysis. $^{\dagger}$Both backbones prefer the matching auxiliary at this prevalence,
but a protocol crossover requires every effect to reach $\OodMinEffect$.}
\label{tab:evidence}
\vspace{2pt}
\begin{tabular}{@{}lllll@{}}
\toprule
Study & Evaluated errors & Contrast & Effect & Outcome \\
\midrule
\multicolumn{5}{@{}l}{\emph{Injected synthetic errors}} \\
CAGED & two injected & interaction & $+\MatchedInteractionFb$ & crossover \\
CCA & two injected & interaction & $+\CcaInteraction$, $p=\CcaSignTestP$ & crossover \\
Detectors & two injected & system margin & $-\InvCagedBench$, then $+\InvAdkgdReal$ & order reverses \\
CAGED$^{\ddagger}$ & $r=\DscKgRatioLo$ to $\DscKgRatioHi$ & interaction & $+\DscKgInterCagedLo$ to $+\DscKgInterCagedHi$ & crossover at every $r$ \\
ADKGD$^{\ddagger}$ & same ratios & interaction & $+\DscKgInterAdkgdLo$ to $+\DscKgInterAdkgdHi$ & crossover at every $r$ \\
\multicolumn{5}{@{}l}{\emph{Natural image errors}} \\
Images & two natural & matched$-$other & $+\OodDdRes$ to $+\OodDnWrn$ & positive interaction$^{\dagger}$ \\
\multicolumn{5}{@{}l}{\emph{Human-identified errors: corruption dependence and hardness}} \\
FRANK & two human & interaction & $+\FrankInteraction$ $\FrankInteractionCI$ & positive, no crossover \\
FRANK$^{\ddagger}$ & (hardness) & within$-$cross, $H$ & $\DscFrankDeltaHSigned$ $\DscFrankDeltaHCI$ & worse on one row \\
Re-DocRED$^{\ddagger}$ & (hardness) & type$-$uniform, $H$ & $\DscRedocDeltaH$ $\DscRedocDeltaHCI$ & resolved harder \\
Re-DocRED$^{\ddagger}$ & human removals & harder$-$easier & $\DscRedocDeltaA$ $\DscRedocDeltaACI$ & harder is worse \\
Summary, QA$^{\ddagger}$ & (hardness) & matched$-$generic, $H$ & $\DscSumDH$, $\DscQaDH$ & fixed-head gain \\
\multicolumn{5}{@{}l}{\emph{Label-informed matching on human errors}} \\
Re-DocRED & human removals & matched$-$random & $+\HumanDelta$ $\HumanDeltaCI$ & positive, prior higher \\
CoNLL++ & human revisions & matched$-$random & $+\ConllInterDelta$ $\ConllInterDeltaCI$ & unresolved \\
Summary & human spans & matched$-$generic & $+\RagDelta$ $\RagDeltaCI$ & positive, not strong \\
QA & human spans & matched$-$generic & $+\QaDeltaGeneric$ $\QaCiGeneric$ & strong, fixed heads \\
QA (refit) & same sample & same contrast & $+\QaDeltaGeneric$ $\QaRefitGenericCI$ & unresolved \\
Data2txt & human spans & matched$-$generic & $\DtDelta$ $\DtCi$ & transfer fails \\
\bottomrule
\end{tabular}
\end{table}

\subsection{What does the theorem's construction do under fitting?}
\label{sec:exp-inst}

It gives near-equal measured hardness and approximately mirrored audits.$^{\ddagger}$ This demonstration uses labels and supplies no selection method. A supervised fitting head estimates the posterior quantile $U$.
Contrastive heads then fit $g(U)$ and $g(1-U)$. At $g(u)=1+0.9(2u-1)$, with population hardness
$\DscInstPopH$, FRANK's audit AUCs are $\DscInstAPlusFRANK$ and $\DscInstAMinusFRANK$.
Table~\ref{tab:dsc-inst} in Appendix~\ref{app:discussion-results} gives the corresponding Summary, QA and image results.
The paired $90\%$ hardness interval lies within $\pm\OodTolerance$ in $\DscInstPassed$ of $\DscInstTotal$
setting-and-level pairs. The strongest $g$ fails on Summary and FRANK, the smallest held-out sets.
Matching this measured proxy does not establish complete testing-region equality.

\subsection{Does the dependence persist at matched measured difficulty?}
\label{sec:exp-ood}

At matched measured difficulty, changing the evaluated error type reverses the preferred auxiliary. The image study uses label-free
auxiliaries. A contaminated pool ($0.90$ CIFAR-10, $0.05$ each CIFAR-100
natural and SVHN digit images) is audited by linear heads separating it from Tiny ImageNet
objects or EMNIST letters, on frozen CIFAR-10-trained features
\citep{cifar2009,svhn2011,tinyimagenet2015,emnist2017}. Each auxiliary $Q$ is diluted with pool
images, $Q_\lambda=(1-\lambda)P+\lambda Q$, until the two heads' held-out pool-versus-auxiliary
AUCs agree within $\pm\OodTolerance$: $(\OodConfResNatural,\OodConfResLetter)$ for objects and
letters with ResNet-18 \citep{resnet2016} and $(\OodConfWrnNatural,\OodConfWrnLetter)$ with
WRN-28-10 \citep{wideresnet2016}, with paired $90\%$ difference intervals $\OodConfResCI$ and
$\OodConfWrnCI$, a measured proxy rather than the population testing region. Semantic fidelity is not
isolated from other differences between the sources. At matched difficulty the auxiliary resembling
each error type (objects for natural images, letters for digits) leads on all four comparisons, by
$\OodDnRes$ and $\OodDdRes$ AUC on natural and digit errors for ResNet-18 and by $\OodDnWrn$ and
$\OodDdWrn$ for WRN-28-10, with every Bonferroni lower bound above zero. The frozen protocol reserves
\emph{crossover} for a reversal in which every effect reaches $\OodMinEffect$. ResNet-18's digit effect
misses that size, so the protocol records a positive interaction without a crossover
(Appendix~\ref{app:ood}).

\subsection{Does hardness predict the audit on human-identified errors?}
\label{sec:exp-human}

Hardness gives no consistent direction across human-error studies: harder corruptions can audit worse or better.
FRANK \citep{pagnoni2021frank} annotates entity errors and out-of-article errors in summaries from nine
pre-large-language-model systems. Two label-free auxiliaries swap a name or number for one from the same
article or from another, which predicts the preferred auxiliary for each error type. Under a prospective
protocol, with every head refitted in each bootstrap replicate, the interaction is $\FrankInteraction$
$\FrankInteractionCI$, carried by out-of-article errors, where the cross-article swap leads by $\FrankOutDiff$
$\FrankOutDiffCI$ (Appendix~\ref{app:frank}). The within-article swap is harder: its signed hardness difference is
$\DscFrankDeltaHSigned$ $\DscFrankDeltaHCI$.$^{\ddagger}$ Each head has a smaller AUC gap to its intended error type
(Appendix~\ref{app:discussion-results}, Table~\ref{tab:dsc-gaps}). These lower bounds (Result~5h) do not establish comparative fidelity.

On Re-DocRED \citep{redocred2022}, whose removed assertions supply the errors (\S\ref{sec:exp-label}),
type-preserving replacements are harder than uniform ones in all $\DscRedocSeedsHarder$ splits, with heads fixed.
Mean hardness is $\DscRedocHType$ against $\DscRedocHRandom$ (difference $\DscRedocDeltaH$ $\DscRedocDeltaHCI$),
and audit AUC is lower, $\DscRedocAType$ against $\DscRedocARandom$ (difference
$\DscRedocDeltaA$ $\DscRedocDeltaACI$).$^{\ddagger}$

Across $\DscLabelStudies$ label-informed fitting studies, the matched arm has higher audit point estimates,
with $\DscLabelResolved$ primary intervals excluding zero.$^{\ddagger}$ It is harder on Summary and QA, but easier
on Re-DocRED and CoNLL++ (Appendix~\ref{app:discussion-results}, Table~\ref{tab:dsc-hardness-across} and
Figure~\ref{fig:dsc-hardness-across}).
QA's audit contrast becomes unresolved under refitting. These hardness values are fitted-score proxies, not complete
testing regions, and only FRANK's intervals include refitting.

\subsection{Does the preferred corruption depend on the injected errors?}
\label{sec:exp-e8}

Every crossed detector comparison reverses the preferred training corruption when the evaluated errors change.
The matching direction is expected, so its magnitude measures benchmark sensitivity at unmatched difficulty rather than testing
Theorem~1's equal-difficulty condition. CAGED uses one generator for injected anomalies and
training negatives, and we cross the two choices. The published generator replaces one uniformly drawn slot
with a uniformly drawn filler, and half its anomalies are wholly random triples. The within-type generator
draws the replacement from entities attested in that slot for that relation. On FB15k-237 \citep{toutanova2015fb237}, within-type negatives raise P@5\% on the within-type row by
$\MatchedGainFb$ and lower it on the published row by $\MatchedOffDiagFb$ (Figure~\ref{fig:headline}b), with
every within-row contrast in the same direction across seeds. The same crossing appears on WN18RR
\citep{dettmers2018conve} and in ADKGD, a dual-channel detector \citep{adkgd2025}
(Appendix~\ref{app:matched-negatives}).

\paragraph{Prespecified replication in an independent architecture.}
CAGED and ADKGD share corruption code, so we test the interaction in CCA under a protocol frozen before any
outcome existed. CCA swaps entities within a batch, so its matched arm reweights these candidates toward entities
attested in that slot of that relation, using no error label. Matching raises within-type P@5\% by $\CcaWithinGain$ and
lowers published-error P@5\% by $\CcaPublishedDrop$, each with that sign in all \CcaNSeeds{} seeds. The
interaction is $\CcaInteraction$, positive in every seed (Figure~\ref{fig:headline}c), with one-sided exact
sign-test $p=\CcaSignTestP$, the smallest attainable, conditional on this graph, anomaly draw and pretraining
checkpoint. Architectures, negatives and cutoffs differ from CAGED's, so the replication concerns
direction, not magnitude.

\paragraph{A reversed system comparison.}
With published training negatives, changing only the injected error construction reverses the CAGED--ADKGD
ordering on FB15k-237. CAGED leads the published benchmark by $\InvCagedBench$ and ADKGD leads on within-type
errors by $\InvAdkgdReal$, each on all four seeds. This margin is small and WN18RR does not invert.

\subsection{How does error prevalence change these effects?}
\label{sec:exp-prev}

Prevalence changes both corruption effects and detector rankings.$^{\ddagger}$ With $E$, $C$ and $Q$ fixed, Result~9
shows that the population-optimal contrastive score's audit never increases with prevalence, while an exactly faithful
corruption's audit stays constant, so the faithful corruption's advantage over any other never decreases.
Fitted interactions are evaluated separately.

On FB15k-237, the crossed comparison remains a crossover at every anomaly ratio from $\DscKgRatioLo$ to
$\DscKgRatioHi$ ($\pi=r/(1+r)$ from $\DscKgPiLo$ to $\DscKgPiHi$), in every seed for both detectors.
Both interactions are larger at the highest than at the lowest ratio (Table~\ref{tab:evidence}),
although ADKGD's intermediate values are not monotone.
At $K=rN_0$ the detector ranking reverses at $\DscKgReversals$ of $\DscKgRatios$ ratios. The fixed-cutoff ranking
differs (Appendix~\ref{app:discussion-results}, Table~\ref{tab:dsc-kg-margin}).

Across image prevalences $\DscPrevPiLo$ to $\DscPrevPiHi$, the interaction increases at every step on both backbones.
Reapplying the original matching rule preserves this rise and confirms equivalence at $\DscMatchedPassed$ of
$\DscMatchedTotal$ points. A post-outcome closest-pair sensitivity confirms all $\DscTieTotal$.
Under this sensitivity rule at confirmed matched difficulty, ResNet-18 prefers objects for digit errors at $\pi\le\DscTieResNegHi$ and letters
from $\pi=\DscTieResPosLo$, in every replicate (Appendix~\ref{app:discussion-results}).

\subsection{Can a small review budget choose among fitted candidates?}
\label{sec:exp-select}

As budgets grow, a cross-fitted menu nears the better of candidate selection and a same-label fit.$^{\ddagger}$
On fixed menus built without the evaluated labels, we review a random prefix of half the sources, keep the
candidate with higher AUC there, and score it on the other half
(Appendix~\ref{app:discussion-results}). On FRANK's out-of-article errors, $\DscSelFrankOutRows$ reviewed rows
hold about $\DscSelFrankOutErrors$ errors and select the better head in $\DscSelFrankOutP\%$ of repetitions. A
supervised head or relation prior fitted on the same rows leads at every budget in $\DscSelCtrlAll$ of
$\DscSelSettings$ settings. The selected candidate does so only on ResNet-18 natural images, so neither dominates. Adding
the fit and choosing by cross-fitting on the reviewed rows gives mean AUC within $\DscMenuShortLast$ of the better
of the two in all $\DscSelSettings$ settings at the largest budget, and across tested budgets at most $\DscMenuUnderMax$ below the weaker. The largest mean shortfall is $\DscMenuShortFirst$, with about $\DscMenuShortFirstErrors$ reviewed errors.
Proposition~2 covers only fixed candidates, so the cross-fitted control and its final refit are evaluated empirically.

\subsection{Does label-informed matching add value beyond same-label controls?}
\label{sec:exp-label}
\label{sec:exp-ragtruth}
\label{sec:exp-qa}

Matching yields resolved gains over random or generic corruptions in three of four studies,
while same-label priors and supervision match or exceed it.

\paragraph{Human revisions of relation annotations.}
Re-DocRED, a human revision of DocRED \citep{docred2019} made mainly to add relations, supplies the
errors: the original assertions it removed, with those it retained as correct. One contrastive detector is fixed
in every arm over $\HumanSeeds$ seeds of document-disjoint halves, with a disclosed post-outcome correction to tie
handling and to the bootstrap over documents shared across splits (Appendix~\ref{app:human}). The matched arm
reweights uniform candidates so that their marginal over schema cells (relation, head type, tail type) matches the
Jeffreys-smoothed distribution of the removed triples in the fitting half. It reaches $\HumanQmatched$, a gain of
$\HumanDelta$, positive in all $\HumanSeedsAllPositive$ seeds. Post-hoc controls qualify this. The
smoothing alone, with no labels, gives a gain of $\HumanSmoothOnly$. Permuted labels give $\HumanPermuted$ on
average, so the labels add $\HumanLabelGain$ beyond permutation, and a relation prior fitted to the same labels
reaches $\HumanRelPrior$, above matching. On CoNLL++ \citep{wang2019crossweigh}, whose errors are the entity labels
changed by a hand-corrected reannotation of CoNLL-2003 \citep{tjongkimsang2003conll}, the prespecified contrast
is unresolved (Appendix~\ref{app:conllnull}).

\paragraph{Summaries and question answering.}
On RAGTruth summaries \citep{niu2024ragtruth}, identical linear heads on frozen natural-language-inference (NLI) and
lexical features, trained under a prospective protocol against generic mismatches or the human-labelled training
errors, raise AUC on \RagTestN{} official-test responses from $\RagGeneric$ to $\RagMatched$, positive but not strong
and without confirmed equal hardness. Same-label supervision reaches $\RagSupervised$, and most of the gain comes from
cross-generator comparisons (Appendix~\ref{app:ragtruth}). A prospective QA study gives every auxiliary the pool's
generator/source composition and scores AUC within generator-and-source groups (Result~5e). On \QaTestRows{} responses
from \QaTestGroups{} held-out source groups, matching reaches $\QaMatched$ against $\QaGeneric$ generic, clearing the
$0.03$ strong criterion with the fitted heads held fixed. Same-label supervision reaches $\QaSupervised$, and refitting
the heads in the bootstrap leaves the contrast unresolved (Appendices~\ref{app:qa-conditional}
and~\ref{app:qa-refit}). Unchanged heads do not transfer to \DtRows{} Data2txt descriptions
(Appendix~\ref{app:data2txt-transfer}).

\section{A Supporting Benchmark Diagnostic}
\label{sec:exp-lambda}

\label{sec:estimating}

Several priors above rank items by a coarse property alone, such as a claim's relation or
entity types. This section bounds what any such score can achieve. A
\emph{cell map} $T$ partitions items into $k$ groups, such as relations, type signatures,
or bins of lexical features. A cell-only score assigns one value $s_a$ to every item
in cell $a$. Define the class-conditional cell probabilities
$e_a=\Pr(T(X)=a\mid Y=1)$ and $c_a=\Pr(T(X)=a\mid Y=0)$.
For $h_{ab}=\mathbf{1}[s_a>s_b]+\tfrac12\mathbf{1}[s_a=s_b]$,
a cell-only score has $\mathrm{AUC}(s)=\sum_{a,b}e_a c_b h_{ab}$.
The $e_a,c_a$ are cell probabilities within each class, not error rates within cells.

\begin{namedresult}{Proposition 4}{balanced cells remove the shortcut}
If $e=c$, every cell-only score has AUC $\tfrac12$.
\end{namedresult}

\begin{namedresult}{Proposition 5}{maximum cell-only AUC}
Let $D_{ab}=e_a c_b-e_b c_a$ and define
\begin{equation}
 \Lambda(e,c)=\frac12\sum_{a<b}|D_{ab}|.
 \label{eq:lambda}
\end{equation}
Every cell-only score satisfies $|\mathrm{AUC}(s)-\tfrac12|\le\Lambda$.
Ordering by $e_a/c_a$ attains $\tfrac12+\Lambda$
\citep[Observation~3]{chen2021featurecross}, as does ordering nonempty cells by
$e_a/(e_a+c_a)$, which allows $c_a=0$.
\end{namedresult}

We contribute the estimation and reporting procedure for this known identity, used as a diagnostic. A finer partition cannot reduce $\Lambda$ (Result~4a), but a coarse
map cannot bound a richer score.

\paragraph{Estimation and reporting.}
The plug-in $\widehat\Lambda_{\mathrm{plug}}$ can overestimate population separation, so we also
cross-fit. With fitting coverage, $\tfrac12+\widehat\Lambda_{\mathrm{cf}}$ is the mean held-out prior AUC,
not a population ceiling (Appendix~\ref{app:estimation}). We recommend reporting the map and how it was selected, labelled cell
counts, the plug-in maximum with its support floor (Result~3a), and a prior on the same map, defined
without the evaluated labels, beside the detector. On NLI and fact-verification
benchmarks built to remove known artifacts its results are mixed, so it is not an externally
validated artifact detector, and not every surveyed map was selected before
evaluation-label access (Appendices~\ref{app:diagnostic-survey}, \ref{app:lambda-measured} and~\ref{app:datasheet}).

\paragraph{A learning-free prior against published detectors.}
A schema-type prior types each entity by the Freebase type it most often heads and scores a
triple by how rarely the graph pairs its relation with its head's and tail's types, excluding the
triple's own support. It uses only the contaminated graph and no labels. On the detectors' own
FB15k-237 pools, identical triple for triple at their \PriorExactNSeeds{} seeds, it reaches P@5\%
$\PriorExactCont$ against CAGED's $\CagedPublishedFb$ and ADKGD's $\AdkgdPublishedFb$, and
leads both in every seed, by $\PriorExactMinusCaged$ and $\PriorExactMinusAdkgd$ on average. On WN18RR, whose relation names carry no schema, CAGED leads an
argument-identity prior, $\CagedPublishedWn\pm\CagedPublishedWnSd$ against $\PriorArgIdWn$
(Appendix~\ref{app:dose}).

\section{Discussion and Limitations}
\label{sec:limitations}
\label{sec:conclusion}

\textbf{Implications for published work.} CCA motivates semantically plausible anomalies, yet
$\CcaBenchmarkTypePreserving\%$ of its benchmark's replacement anomalies are type-preserving
against $\CcaTrainingTypePreserving\%$ of its argument-replacement training negatives (Appendix~\ref{app:matched-negatives}).

\textbf{Limitations.} Theorem~1 is a population result. Each empirical study is assessed against its own prespecified
criteria (Table~\ref{tab:evidence}). The post hoc analyses
were specified after the primary results were known, use data analysed earlier, and are not prospective. The image
and Summary effects are positive but miss their strong thresholds. FRANK's
interaction rests on one of its two rows. QA shares its annotation pipeline and generator
families with Summary, and its generic contrast is unresolved once heads are refitted.
The CoNLL++ interval spans zero, and unchanged QA heads do not transfer to Data2txt. On
Re-DocRED a same-label relation prior is stronger (\S\ref{sec:exp-label}), and on a private
corpus of claims a language model extracted from social-media posts, an exponential tilt
fitted to three annotators' error labels does not beat a relation rate fitted to the
same labels, with non-blind model selection (Appendices~\ref{sec:method} and~\ref{app:freeze}).

\textbf{Conclusion.} Identical complete testing difficulty is compatible with the best and
worst audit rankings of one fixed error process, and restricting the corruptions does not restore
identification without an assumption about the target. On human-identified errors hardness
does not fix the direction of the audit difference. Representative target labels support comparison
of fitted auditors, including same-label controls. Contrastive audits should justify the error process they
approximate and evaluate correction gains against controls fitted with the same labels.

\section*{Reproducibility Statement}

Proofs and checks are in Appendices~\ref{app:discussion} and~\ref{app:proofs}, estimator
specifications in Appendix~\ref{app:estimation}, and experimental designs, amendments and
failed criteria in the corresponding study appendices. Appendix~\ref{app:freeze} records
model-selection chronology. Reported numerical results are generated from recorded
artifacts and checked for agreement. The diagnostic tool is attached to this arXiv paper
as ancillary files. The supplement, available with this paper on OpenReview, contains nine
de-identified packages, each with its own verifier: every machine check of the proof map, the
per-seed detector results behind Figure~\ref{fig:headline} and Table~\ref{tab:evidence} with the
CCA sign test, intervention source and the prior's paired comparison on the detectors' pools, the protocol and model checksums, and calculation audits and
frozen-input replays of Summary, QA, Data2txt and FRANK, including every refitted QA head
and optional refitting of all FRANK bootstrap heads. The ninth holds the theory
checks, protocol and result files of Appendix~\ref{app:discussion}.
They do not reproduce every upstream training run or the private annotations. Source code for all experiments will be released upon publication.
Appendix~\ref{app:reproducibility} details these boundaries.

\section*{Ethics Statement}

\textbf{Annotation.} Three annotators judged every row of all three gold sheets, the
annotated claims from our private extraction corpus (Appendix~\ref{sec:method}). All three are
authors of this paper. They participated
voluntarily and were not compensated. Annotation was performed manually under a
written protocol committed before annotation. The protocol permitted one language-model
check of each annotator's completed sheet to flag rows for re-reading. The model
supplied no labels or proposed verdicts. Annotators reconsidered flagged rows only
by re-reading the evidence and retained responsibility for every verdict, channel
and note. The protocol also let annotators translate evidence sentences in languages they
did not read into English with a general-purpose LLM chatbot. Every translated row was
marked, and its verdict remained the annotator's own. Disagreement rates were $\DisagreeFit\%$, $\DisagreeEval\%$ and
$\DisagreeCross\%$ on the fitting, evaluation and second-extractor sheets.
No ethics review was sought for the annotation, which involved members of the research team
labelling text from an already-collected corpus rather than human-subjects research.
All three annotators are authors, a potential source of bias. Refitting the label-informed correction's parameters $\theta$ separately
with each annotator's labels gives fitting-disjoint gain sensitivity ranges excluding zero:
$\AnnotDDGain$ for the first author and $\AnnotDNGain$ and $\AnnotTTGain$ for the other
annotators. These analyses assess sensitivity to annotator choice on shared examples,
not independent corpus replication.

\textbf{Data.} The private-corpus claims are extracted from public posts collected through X's public
API and stored locally. The corpus concerns political discourse and the accounts in it are
public and identifiable. Neither the corpus nor the raw
annotation sheets are redistributed. The supplementary audit contains only de-identified derived
sufficient statistics with pseudonymous rows and no post text or source identifiers. No
attempt was made to identify or profile the authors of posts, and no claim in this
paper is about any individual or any account. The analysis concerns extraction errors and makes no individual-level claims.

\textbf{Use.} $\Lambda$ quantifies label information available on a stated benchmark
partition. A large value indicates that a score using that partition can perform
well. It does not establish negligent benchmark design or invalidate a detector.
The diagnostic supports explicit comparison with partition-based priors.

\section*{AI Use Statement}

\textbf{Uses requiring disclosure.} The research questions, central ideas and all theorems
were developed by the authors. We used generative AI tools to implement methods and
experiment code, to design and give feedback on experimental protocols and statistical
analyses, and to help interpret results. On specific technical problems, these tools suggested
alternative approaches and corrections to author-written proofs. They also proposed and
assisted in proving supporting mathematical statements, including the comparison
$\tfrac12\mathrm{TV}\le d_{\mathcal G}$ after Theorem~2. The authors independently checked
all such contributions, with the supplement's computational checks providing additional
corroboration. During annotation, annotators used a
general-purpose LLM chatbot to translate non-English evidence sentences into English, as
described in the Ethics Statement. The private corpus's claims were extracted by open-weight
language models because such extraction is the object of the audit (Appendix~\ref{sec:method}).
We did not use generative AI tools to generate synthetic datasets, or to produce, revise or
adjudicate any label: three human annotators supplied and adjudicated every in-house gold
label, with the flagging and translation assistance described in the Ethics Statement.

\textbf{Other uses.} The manuscript was initially drafted by the authors. AI assisted with
subsequent revision, principally clarity, language and the organization of existing material,
including redrafting passages such as the abstract and adjusting the layout of figures, under
the authors' direction. The authors carried out the literature search. AI suggested a few
additional related works and checked citation details, and every cited source was checked
against its primary publication.

\textbf{Verification and responsibility.} All reported claims were verified against primary
sources, behavioral tests, frozen-input replays or independent numerical implementations as
appropriate, which is not a substitute for independent human review. Corrected and withdrawn
analyses are documented where they affect the reported results
(Appendices~\ref{app:freeze} and~\ref{app:probe}). Every reported number is emitted from a
committed artifact by the verification pipeline, not by a language model. The authors
reviewed all AI-assisted work and take full responsibility for the final content, including
text, claims and artifacts produced with the aid of generative AI.

\bibliographystyle{iclr2027_conference}
\bibliography{reference}

\clearpage
\appendix
\makeatletter
\newcommand*\emma@appletter[1]{%
  \ifcase\numexpr#1\relax\or A\or B\or C\or D\or E\or F\or G\or H\or I\or J\or K%
  \or L\or M\or N\or O\or P\or Q\or R\or S\or T\or U\or V\or W\or X\or Y\or Z\fi}
\newcommand*\emma@appalph[1]{%
  \ifnum#1>26 A\emma@appletter{\numexpr#1-26\relax}\else\emma@appletter{#1}\fi}
\renewcommand\thesection{\emma@appalph{\c@section}}
\makeatother

\section{Notation and reading guide}
\label{app:notation}

\paragraph{Guide to the appendices.}
\begin{itemize}
\setlength{\itemsep}{2pt}\setlength{\parsep}{0pt}\setlength{\topsep}{3pt}\setlength{\parskip}{0pt}
\item \textbf{Reading aids.} This appendix fixes the notation, \S\ref{app:equations-in-words}
interprets every numbered equation, Appendix~\ref{app:claim-boundaries} separates each
claim from its classical ingredient and states its boundary, and
Appendix~\ref{app:related} places the work against the literature in full.
\item \textbf{Reproducibility scope.} Appendix~\ref{app:reproducibility} states what can be
checked from the paper, what the released packages recompute, and what is not redistributable.
\item \textbf{Additional theory and analyses.} Appendix~\ref{app:discussion} proves Propositions~2 and~3 and Results~5g, 5h and~9, and reports the additional measurements.
\item \textbf{Theory.} Appendix~\ref{app:proofs} states and proves the original results and opens with
a table mapping each one to the checks that exercise it. Appendix~\ref{app:estimation} gives
the estimators, intervals and reporting conventions for $\Lambda$.
\item \textbf{Controlled detector interventions.} Appendix~\ref{app:matched-negatives} holds the
complete CAGED/ADKGD comparisons on both graphs and the CCA replication,
Appendix~\ref{app:dose} the schema-prior dose-response, and Appendix~\ref{app:baselines} the
language-model and NLI baselines.
\item \textbf{Human-identified error processes.} Appendix~\ref{app:human} is the prospectively specified
Re-DocRED design, Appendix~\ref{app:frank} the two FRANK error processes,
Appendix~\ref{app:conllnull} the CoNLL++ null, and Appendix~\ref{app:matched-eval} the
per-score result on our own annotated sheet. Appendix~\ref{app:baseline-fig} compares each
correction with its prior control, and Appendix~\ref{app:generality} gives the transfer
analyses across graphs, languages and extractors.
\item \textbf{Cross-domain studies.} Appendices~\ref{app:ragtruth}
and~\ref{app:ragtruth-mechanism} cover summary grounding errors,
Appendices~\ref{app:qa-conditional} and~\ref{app:qa-refit} the prospective question-answering
study and its post-hoc refit, Appendix~\ref{app:data2txt-transfer} the failed frozen-head
transfer, and Appendix~\ref{app:ood} the image intervention with its protocol amendment.
\item \textbf{The diagnostic.} Appendix~\ref{app:lambda-measured} reports the full survey,
Appendix~\ref{app:vitc} the VitaminC case, and Appendix~\ref{app:datasheet} the datasheet
protocol and released tool output.
\item \textbf{Audit trail.} Appendix~\ref{app:freeze} records the model-selection chronology,
including where selection was not blind, Appendix~\ref{app:probe} the withdrawn held-out-account
probe, Appendix~\ref{app:shift} the shifted-split analysis, Appendices~\ref{app:budget}
and~\ref{app:curve} the annotation-budget studies, and Appendix~\ref{app:sim} the simulation
detail.
\end{itemize}

Higher scores always mean more anomalous. Errors are the positive class for AUC. The
subscript ``pos'' in $p_{\mathrm{pos}}$ instead retains the conventional meaning of a
\emph{correct} claim in contrastive training. We use $e$ and $c$ for cell marginals to
avoid confusing these conventions.

\begin{table}[htbp]
\centering\small
\begin{tabular}{@{}p{.24\textwidth}p{.72\textwidth}@{}}
\toprule
Symbol & Meaning \\
\midrule
$X,x,\ Y$ & Random item, its realization, error indicator ($1$ error, $0$ correct). \\
$P,E,C,Q,\mu$ & Pool, error, correct-item and auxiliary probability laws, with common reference measure $\mu$. \\
$p,p_{\mathrm{err}},p_{\mathrm{pos}},q$ & Corresponding densities relative to $\mu$, at the stated resolution. \\
$\pi,\ \eta(x)$ & Error prevalence $\Pr(Y=1)$, posterior error probability $\Pr(Y=1\mid X=x)$. \\
$\rho(x)$ & Likelihood ratio $p_{\mathrm{err}}(x)/p_{\mathrm{pos}}(x)$, posterior odds are $\pi\rho/(1-\pi)$. \\
$q_0,q_\theta$ & Original corruption density and its fitted exponential tilt. \\
$\psi$ & Information retained by an analysis or score. Distributional statements can be applied to $\psi(X)$. \\
$\ell_q,d_q,\ d^*,d_\theta$ & Contrastive logit and its anomaly orientation, oracle and modelled anomaly scores. \\
$T,k,\ a,b$ & Cell map and its number of cells, cell indices. \\
$e_a,c_a$ & Cell probabilities conditional on error and correctness, respectively. Both vectors sum to one. \\
$s_a,h_{ab}$ & Score in cell $a$, pair comparison with one-half credit for a tie. \\
$D_{ab},\ w_{ab}$ & Signed pair asymmetry $e_a c_b-e_b c_a$, ordered pair mass $e_a c_b$. \\
$S_{ab}$ & Sign of $D_{ab}$, with zero diagonal, used in the sensitivity gradients. \\
$\Lambda(T)$ & Maximum cell-only AUC minus $1/2$, for the specified distributions and map. \\
$t^{(j)}_a$ & Cell ratio $\widehat e^{(j)}_a/(\widehat e^{(j)}_a+\widehat c^{(j)}_a)$ fitted on
cross-fitting half $j$, the score whose held-out AUC the cross-fitted value measures
(Appendix~\ref{app:estimation}). \\
$\Gamma_{j\to k}$ & One fitting-to-evaluation direction of that estimate, before averaging over
directions and repetitions. \\
$\varphi,\theta,d$ & Fixed feature vector, fitted parameter vector and their dimension. \\
$Z(\theta),\widehat Z(\theta),\lambda$ & Population normalizer, finite-sample normalizer, nonnegative ridge coefficient. \\
$\overline\varphi_{\mathrm{err}}$ & Weighted average of features on annotated errors used for fitting. \\
$\delta(x),\varepsilon$ & Log-density error $\log(q_\theta/p_{\mathrm{err}})$ and its supremum absolute value. \\
$B,\varepsilon_B$ & Retained subset of the analysis space and local supremum error on it. \\
$n_y,W_y,n_{\mathrm{eff},y}$ & Number, total weight and Kish effective count of observations with label $y$. \\
$R,z$ & Number of repeated cross-fitting splits, multiplier for an analytic sensitivity interval (Appendix~\ref{app:estimation}). \\
$\phi,\chi$ & A randomized test, taking values in $[0,1]$, and its conditional expectation given the posterior quantile $U$. Both are test functions, never divergences. \\
$\chi^2(Q\Vert P)$ & Chi-squared divergence $\int(dQ/dP-1)^2dP$, unrelated to the test function $\chi$ above. \\
$\vartheta$ & A parameter value inside the natural domain $\{\vartheta:Z(\vartheta)<\infty\}$, used where $\theta$ is held fixed. \\
$I_d$ & Identity matrix of dimension $d$. \\
$M,\Delta,\tau$ & Oracle margin $d^*(X^+)-d^*(X^-)$, difference of two log-score perturbations, and a margin threshold. \\
$u_e,u_c$ & Error mass in cells with no correct mass, and correct mass in cells with no error mass. \\
$E_{<j},C_{<j}$ & Prefix sums of $e$ and $c$ over cells preceding $j$ in ratio order. \\
$O(k\log k)$ & Time complexity in the number of cells $k$, not an asymptotic statistical statement. \\
\bottomrule
\end{tabular}
\caption{Core notation. Hats denote sample estimates. Local quantities used only in a derivation
are defined where they enter. All logarithms are natural.}
\end{table}

\paragraph{Density and score conventions.}
The training label $L=1$ denotes a pool draw and $L=0$ an auxiliary draw.
Its prior $\alpha=\Pr(L=1)$ is separate from error prevalence $\pi$.
The canonical anomaly score is $d_q=\log(q/p)$ after removing the training-prior
constant. An observed score $\widetilde d_q=d_q+\zeta$ has the same ordering,
but recovering the normalized density requires the integral in Result~1a.
Ratios at positive-error/zero-correct density have value $+\infty$, while
jointly zero-density sets are ignored. For $A(s,U,V)$, the first law $U$ supplies
the positive draw and $V$ the negative draw. The oracle $A^*(U,V)$ is the
supremum over measurable scores, not the best observed fitted head.

\paragraph{Local notation in the extensions.}
Result~1e uses capital $P,E,C,Q_\pm$ for probability laws and lower-case
$r_\pm=dQ_\pm/dP$ for their density ratios. Its $z=\eta-\pi$ is a centered
posterior and $Z,Z'$ are independent scalar copies under $P$. Neither is the
tilt normalizer $Z(\theta)$ or the sensitivity multiplier $z$.
Result~4b uses $\beta$ for failure probability and $r(k,n_1,n_0,\beta)$ for a
confidence radius. Result~5c uses $\Delta$ for the difference of two log-score
perturbations and $\tau>0$ for a margin threshold. The map-family protocol uses
$m$ maps and $B_{\mathrm{perm}}$ permutations. These quantities are local to the
named results. Result~1f uses $u$ for an inspection probability, $b$ for its
expected pool fraction, $h$ for its cutoff and $\gamma$ for acceptance at a cutoff
tie. Result~5d uses $A(s,U,V)$ for AUC with positive law $U$ and negative law $V$,
$d_{\mathrm{TV}}$ for error-to-auxiliary distance, $d_{\mathcal G}\le d_{\mathrm{TV}}$ for its
ranking-class refinement (the form stated as Theorem~2) and $\epsilon_{\mathrm{ctr}}$
for unrestricted population contrastive AUC shortfall. $\delta(x)$ remains the log-density error throughout the regret analysis.

In Appendix~\ref{app:ragtruth}, $\widehat P,\widehat Q_m,\widehat Q_g$ are
empirical fitting laws, $d(i)$ is a source donor index, $z(x)$ is a standardized
feature vector, and $\lambda$ is the auxiliary dilution fraction, not the ridge
penalty. The ridge coefficient is written explicitly as $0.01$ there.

The finite-pool remark after Result~1f uses $N$ for the number of items in the pool and
$K$ for an integer inspection count, neither of which is the information constant $K$ of
Result~1g below. Result~1g uses $D_\sigma$ for the two joint item/label laws, $a$ for their
posterior separation, $\kappa$ for the oracle AUC advantage, $K$ for one-label
KL divergence and $n$ for the number of i.i.d. annotated pairs.
Its adaptive form uses $H^\sigma_n$ for the law of the complete query history and
$K_{\mathrm{ad}}$ for the largest single-observation divergence. The atomless form of
Result~1d uses $F_\eta$ for the distribution function of $\eta$, $L_k$ for its
level sets of positive mass, $W$ for the within-level tie breaker, $U$ for the
resulting uniform variable and $g$ for the quantile function of a likelihood-ratio law. Results~5e--5f
use $G,g,p_g,\pi_g$ for a stratum, its value, mass and error prevalence,
$\omega_g$ for conditional comparison weights, and $P_0$ for a training pool
that can differ from target pool $P$. These quantities are local to those results.

The finite form of Result~1d uses $m_i$ for item masses, $L_\ell$ for equal-posterior
item sets, $M_\ell$ for their masses and $S_\ell$ for cumulative masses.
$\mathcal B$ contains those cumulative boundaries and their reflections,
$t_j$ are its sorted cut points, $\omega_j$ the intervening masses, and
$\mathcal J_\ell$ the interval indices inside level $\ell$.
$L_{\ell j}$ are the item subsets required by the mass-partition criterion and
$v_j$ the constructed ratio values. These symbols are local to that criterion.

The corollary to Result~1d uses $\mathcal T(P,Q)$ for the binary testing region
and $F$ for a criterion determined by that region. In Appendix~\ref{app:qa-refit},
$G_f,G_t$ count fitting and evaluation source components, $b$ indexes bootstrap
replicates, and $M^f_{bg},M^t_{bg}$ are their sampled component multiplicities.
The refitted score is $s_b$, $g(i)$ maps a row to its source component, $h_i$
is its generator/source stratum, and $w_{bi}$ is its evaluation multiplicity.
These bootstrap quantities are separate from the population inspection budget $b$
and the theoretical stratum $G$ used elsewhere.

\paragraph{Operators, functions and abbreviations.}
EMMA (Error-Model Matched Auditing) is the name we give the label-informed correction of
Appendix~\ref{sec:method}, and ``EMMA-corrected'' marks a score to which it has been added.
PMI is pointwise mutual information, used as a partial-input feature in the benchmark survey.
$\mathrm{TV}(U,V)$ is total variation distance and $d_{\mathrm{TV}}$ its value for a stated
pair. $\mathrm{KL}$ is Kullback--Leibler divergence, $\mathrm{kl}(u,v)$ its Bernoulli special
case $u\log(u/v)+(1-u)\log[(1-u)/(1-v)]$, and $\chi^2$ the chi-squared divergence.
$A(s,U,V)$ is AUC, the area under the receiver-operating-characteristic (ROC) curve, with
positive law $U$ and negative law $V$. We write $\mathrm{AUC}(s)$ for the same quantity
whenever the pair of laws is the one the surrounding text fixes, which for an audit is the
error and correct-claim pair. $A^*$ is its supremum over measurable scores, and
$\mathcal R$ the resulting regret. $d_{\mathcal G}(E,Q)=\sup_v|A(v,E,P)-A(v,Q,P)|$ is the ranking discrepancy of
Theorem~2, with $\tfrac12\mathrm{TV}(E,Q)\le d_{\mathcal G}(E,Q)\le\mathrm{TV}(E,Q)$. $\operatorname{Prec}_b(u)$ is the
precision of an inspection rule $u$ spending pool-mass budget $b$. $\operatorname{Var}$ is
variance and $\operatorname{sign}$ the sign function. $C_{\mathrm{FP}},C_{\mathrm{FN}}$ are
false-positive and false-negative costs in a testing risk. $\mathrm{SE}$ is a standard error,
$\mathrm{MDE}_{80}$ the effect a design can detect with $80\%$ power, and $z_u$ the
standard-normal $u$ quantile. Subscripts name the object rather than an index in
$\widehat\Lambda_{\mathrm{cf}}$ (cross-fitted), $\widehat Q_{\mathrm{bal,perm}}$ (balanced
permutation) and $\epsilon_{\mathrm{ctr}}$ (contrastive). Hats denote sample estimates,
$\mathbb E$ expectation with its law in the subscript, and $\Pr$ probability. All logarithms
are natural.

\paragraph{Resolution.}
A cell is a group of items sharing a selected feature value. A relation map is coarser
than a head-type--relation--tail-type signature. Lexical maps may use selected content.
``Cell-only'' means that the score uses only the retained feature, not that the feature
is content-free. A distribution of $\psi(X)$, sometimes called a push-forward, assigns
probability to the feature values induced by drawing $X$. A theorem about that distribution
applies to scores measurable on those feature values. For pool recovery, support coverage means $P\ll Q$, or $q>0$ $P$-almost
surely. In contrast, $Q\ll P$ excludes auxiliary mass outside the pool and
appears in the positive regret theorem. These are different directions of
absolute continuity. The ratio $q/p$ is defined on the pool even if it can be zero. Finite log-fidelity bounds
additionally require compatible support of $q_\theta$ and $p_{\mathrm{err}}$ and finite
log ratios on the evaluated support. These are population assumptions. Coverage alone
is not a complete statistical consistency theorem for a fitted neural model.

\paragraph{The four $\Lambda$ quantities and their interpretation.}
We distinguish the population functional, plug-in maximum, cross-fitted statistic and
confidence bound. The table states which can be interpreted as ceilings.

\begin{center}\small
\begin{tabular}{>{\raggedright\arraybackslash}p{.20\textwidth}%
>{\raggedright\arraybackslash}p{.45\textwidth}%
>{\raggedright\arraybackslash}p{.26\textwidth}}
\toprule
Term & Meaning & May be called a ceiling? \\
\midrule
Population $\Lambda(e,c)$ & the identity of Result~4, on the stated map &
yes, this is the theoretical ceiling \\
\addlinespace
Plug-in $\widehat\Lambda_{\mathrm{plug}}$ & $\Lambda(\widehat e,\widehat c)$, exact
for the supplied rows & yes, but only for those rows \\
\addlinespace
Cross-fitted $\widehat\Lambda_{\mathrm{cf}}$ & a pairwise sensitivity statistic:
out-of-fold, attenuated by uncertain pair signs, and a held-out AUC only under the
fitting-coverage condition of Appendix~\ref{app:estimation} & \textbf{no} \\
\addlinespace
Result~4b interval & population confidence statement under its i.i.d.\ assumptions &
yes, when those assumptions hold \\
\bottomrule
\end{tabular}
\end{center}

\noindent A cross-fitted value is a sensitivity estimate, and adding $\tfrac12$ to it gives
neither an empirical nor a population maximum. Where the splits cover every evaluated cell, it
gives the mean held-out AUC of a fitted cell prior. A reported row carries that interpretation
only when fitting coverage is established, and it lists the covered and total direction counts
and a flag for any display truncation. Wherever this paper writes ``ceiling'' the quantity beside it is the
population identity or the plug-in, never the cross-fitted estimate.

\paragraph{Metrics and uncertainty.}
AUC includes half credit for ties. P@5\% is precision among the highest-scored items
at the stated budget. CAGED/ADKGD and their priors use five percent of the pre-injection
graph size, while CCA uses five percent of its full ranked pool
(Appendix~\ref{app:matched-negatives}). Other studies state their own budget and tie convention.
AUC regret is the oracle's AUC minus the evaluated score's AUC. Our human-labelled sheets
use nominal stratum calibration weights because their realized sampling probabilities
are unavailable. Their bootstrap ranges and alternative-weight analyses are sensitivity
summaries, not confidence intervals with established design coverage. Kish's effective
count summarizes concentration of weights. Equal precision to an unweighted sample would
require additional assumptions about outcomes and sampling.

\paragraph{Experimental language.}
``Published'' denotes the upstream corruption configuration. ``Within-type'' denotes
replacements observed in the same relation slot. These are synthetic, slot-attested errors, rather than human-observed extraction errors. \textbf{The two names denote constructions, not properties shared by every row.}
Our re-implementation of the within-type construction skips an anchor with no acceptable
replacement, so $\WithinAttestedFb\%$ of its injected FB15k-237 rows are slot-attested. The
detectors' patched generator instead falls back to the published generator after 30 rejected
draws, at a rate estimated only by the diagnostic replay of Appendix~\ref{app:matched-negatives}. The published configuration replaces a uniformly drawn slot with a uniformly
drawn filler, and half its anomalies are wholly random triples. It therefore inserts a
slot-attested argument in only $\PubAttestedFb\%$ of rows on FB15k-237 and $\PubAttestedWn\%$
on WN18RR. Read as a \emph{schema} property rather than an attestation property, the
distinction is weaker still. The published arm's heads carry a type the relation is never
observed with in $\PubSchemaViolFb\%$ of rows on FB15k-237, and WN18RR's relation names carry
no schema for the notion to refer to. A crossed $2\times2$ separates the corruption used to train a detector from the
error process used to evaluate it. Compare columns within the same evaluation row.
A partial-input baseline is a model using a restricted input, whereas a $\Lambda$ ceiling
refers to all scores on one specified finite map, which may retain less information.

\subsection{Interpretation of the displayed equations}
\label{app:equations-in-words}

The numbered equations are explained below in the order of the main argument, followed
by the theoretical extensions, correction and estimators.

\paragraph{Main text.}
\begin{itemize}
\setlength{\itemsep}{2pt}\setlength{\parsep}{0pt}\setlength{\topsep}{3pt}\setlength{\parskip}{0pt}
\item \eqref{eq:two-rankings} contrasts the two rankings the paper is about. A contrastive
model trained to separate the pool from a corruption ranks items by $q/p$, the corruption
density over the pool density. An audit wants items ranked by
$p_{\mathrm{err}}/p_{\mathrm{pos}}$, the error density over the correct-claim density. The
corruption $q$ appears in the first and not in the second, and this asymmetry is the central difficulty.
\item \eqref{eq:target} fixes the generative picture. The pool $p$ is the mixture of correct
claims and errors in proportion $1-\pi$ to $\pi$, the ratio $\rho$ compares the two
class-conditional densities at an item, and the last equality says the posterior odds of
error are $\rho$ rescaled by the prior odds. Ranking by $\rho$ and ranking by the posterior
are therefore the same ranking.
\item \eqref{eq:same-hardness} is the central theorem. The first equality says the two
corruptions pose the same binary testing problem against the pool, in the strongest sense
that every achievable pair of error probabilities is shared. The next two say their induced
audit rankings achieve the best and the worst possible AUC against the same fixed errors,
$A^*$ and $1-A^*$.
\item \eqref{eq:tv-regret-main} is the positive counterpart. Audit regret $\mathcal R(s)$,
the AUC an oracle attains minus the AUC of the evaluated score, is bounded by two terms
divided by the correct-claim proportion $1-\pi$. The first, $2d_{\mathcal G}(E,Q)$, at most
$2\mathrm{TV}(E,Q)$, is infidelity: how far the corruption is from the real error law, as seen
by rankings against the pool. The second,
$\epsilon_{\mathrm{ctr}}(s)$, is contrastive shortfall: how far the score is from solving its
own training problem. Small values of both, relative to $1-\pi$, therefore \emph{suffice}
for small regret. Neither is necessary: by Result~1 any $q\propto p\,h(\rho)$ with $h$
positive and strictly increasing induces the oracle ordering, however far it lies from $E$.
\item \eqref{eq:lambda} defines the diagnostic. $D_{ab}$ is the signed asymmetry of a pair of
cells, positive when errors favour cell $a$ relative to correct items. $\Lambda$ is half the
total absolute asymmetry, and it equals the largest advantage over chance that any score
using only the cell can achieve.
\end{itemize}

\paragraph{Theory appendix.}
\begin{itemize}
\setlength{\itemsep}{2pt}\setlength{\parsep}{0pt}\setlength{\topsep}{3pt}\setlength{\parskip}{0pt}
\item \eqref{eq:finite-tie-partition} is the finite feasibility criterion. Reading it as an
instruction: the cut points split the unit interval into pieces of mass $\omega_j$, and each
posterior level must be able to hand out its items into groups whose masses match exactly the
pieces lying inside it. Items cannot be divided, which is what makes the problem
combinatorial and, already with two posterior levels, NP-complete in the weak sense.
\item \eqref{eq:arbitrary-hardness-construction} builds the explicit pair on an arbitrary
pool: both corruptions have density ratio one plus or minus a small multiple $t$ of the
centered posterior $z=\eta-\pi$, so they are mirror images around the pool itself.
\item \eqref{eq:arbitrary-hardness-auc} and \eqref{eq:arbitrary-hardness-distances} verify
that the pair is indeed matched on the summaries most often used to describe difficulty.
Both corruptions give the same optimal contrastive AUC, the same total variation distance to
the pool and the same chi-squared divergence, with $Z$ and $Z'$ independent copies of $z$.
These are specified summaries only, which is why the atomless construction is needed for the
complete testing region.
\item \eqref{eq:budget-precision} converts a ranking into an inspection policy. For a rule
$u$ that inspects each item with some probability and spends a budget $b$ of pool mass, the
precision of the inspected set is the posterior-weighted mass it captures divided by the
budget. Maximizing precision at a fixed budget therefore means concentrating $u$ where $\eta$
is largest.
\item \eqref{eq:annotation-lower-tv} and \eqref{eq:annotation-lower} are the two lines of
the finite-annotation lower bound. The first states it in total-variation form and the
second converts that to the information $K$ by Pinsker's inequality. It is a lower bound,
not a guarantee, and its quantifiers matter. Two worlds indexed by $\sigma$ differ only in the direction of the
posterior separation $a$. Whatever score $\widehat s$ an auditor produces from $n$ annotated
pairs, \emph{at least one} of the two worlds leaves its \emph{expected} audit regret at or
above $\kappa\max\{0,1-\sqrt{nK/2}\}$. Here $\kappa$ is the oracle advantage over chance, and
$K$ is the information one annotated pair carries about which world is in force. The expectation is over
the annotations and any randomness in $\widehat s$. The bound is vacuous once $n$ exceeds
about $2/K$, which marks where this argument stops forcing regret rather than a sample size
at which any particular method succeeds.
The first line shows the source: the auditor must effectively distinguish the two worlds, so
its regret is controlled by the total variation between the two $n$-sample laws.
\item \eqref{eq:cell-auc} writes the AUC of a cell-only score as a double sum over ordered
cell pairs, weighted by $e_ac_b$, with $h_{ab}$ giving full credit for a correctly ordered pair and
half for a tie. The identity $h_{ab}+h_{ba}=1$ is what makes reversing a score send AUC $A$ to $1-A$.
\item \eqref{eq:lambda-prefix} is the computational form of $\Lambda$. After sorting cells by
their ratio, prefix sums $E_{<j}$ and $C_{<j}$ turn the double sum into one pass, which is
why the cost is $O(k\log k)$ and dominated by the sort.
\item \eqref{eq:lambda-lipschitz} bounds the change in $\Lambda$ by the sum of the total
variation changes in its two class distributions. This stability yields the finite-sample bound.
\item \eqref{eq:lambda-radius-b}, \eqref{eq:lambda-radius} and
\eqref{eq:lambda-certificate} give that bound. The first defines the per-class radius
$b(k,n,\beta)$, which comes from a uniform deviation inequality for a $k$-cell distribution
estimated from $n$ draws with failure probability at most $\beta/2$ per class. The second adds the two class
radii. The third is the coverage statement the sum yields for the plug-in estimate.
\item \eqref{eq:support-floor} is the support floor. If a fraction $u_e$ of the error mass
lies in cells that contain no correct items, then the indicator of those cells alone already
achieves $u_e/2$ above chance, so $\Lambda$ is at least that. The same holds with the classes
exchanged, hence the maximum.
\item \eqref{eq:regret-full} is the margin bound. $M$ is the oracle's margin between a random
error and a random correct item, and $\varepsilon$ bounds the log-fidelity error. Comparison
credit can be lost only for oracle margins from zero to twice that error, including both endpoints.
\item \eqref{eq:local-regret} restricts the same argument to a retained region $B$, paying
the mass of each class outside it, which is what allows a bound when the error is large only
on a rare set.
\item \eqref{eq:diagonal-regret} removes same-cell pairs when both the oracle and surrogate
scores are constant within every cell. Both scores then award these pairs half credit.
\item \eqref{eq:average-regret} and \eqref{eq:l1-regret} replace the supremum error by an
average one. Pairs are split at a margin threshold $\tau$, and Markov's inequality converts
the remaining probability into mean absolute log error divided by $\tau$.
\item \eqref{eq:tv-regret} gives the total-variation form of Theorem~2. The following discussion
refines it to the ranking discrepancy $d_{\mathcal G}$ used in the main text.
\item \eqref{eq:mixture-auc} is the identity on which the bound rests. Scoring errors against the
entire pool, rather than against correct items only, shrinks the advantage over chance by the
factor $1-\pi$. The reason is that an error drawn against another independent error receives
mean comparison credit $1/2$ by exchangeability, whether or not individual scores tie.
\item \eqref{eq:conditional-fidelity} applies the bound within each stratum $g$, with auxiliary
and pool stratum masses matched, then averages with weights $\omega_g$. Fidelity is assessed
within strata rather than across them.
\item \eqref{eq:pool-shift-regret} adds the price of a shifted pool. When the score was fitted
against a training pool $P_0$ and is applied to a target pool $P$, the distance between the
two pools enters the bound exactly like infidelity does.
\item \eqref{eq:optimal-boundary} characterizes optimal cell scores: a score is AUC-optimal
exactly when it orders each pair the way the pair masses $w_{ab}=e_ac_b$ do, and pairs with
equal masses may be ordered freely. This freedom is what Result~7a exploits.
\end{itemize}

\paragraph{Derived correction.}
\begin{itemize}
\item \eqref{eq:correction} says what fitting a tilt changes about the ranking. The corrected
anomaly score is the original log density ratio $d_0$ plus a linear term in the features,
$\theta^\top\varphi$, minus a constant $\log Z(\theta)$. Because the constant does not depend
on the item, ranking with the correction only requires adding $\theta^\top\varphi(x)$.
\end{itemize}

\paragraph{Estimation appendix.}
\begin{itemize}
\setlength{\itemsep}{2pt}\setlength{\parsep}{0pt}\setlength{\topsep}{3pt}\setlength{\parskip}{0pt}
\item \eqref{eq:lambda-crossfit} is the cross-fitted estimator. Each pair's sign is taken
from one half of each class and its magnitude from the other half, the two roles are
exchanged, and the result is averaged over $R$ repeated splits. This avoids using the same noise to choose and evaluate a pair's sign. Incorrect signs
can attenuate the estimate, and the procedure is not generally unbiased.
\item \eqref{eq:crossfit-coverage} is sufficient to interpret
$\tfrac12+\widehat\Lambda_{\mathrm{cf}}$ as a mean held-out AUC: every cell with evaluation mass
also has fitting mass, so its fitted ratio is defined. Only the total fitting mass matters,
not its split between classes.
\item \eqref{eq:lambda-variance} is the delta-method variance used for the diagnostic
interval. Each class contributes the variance of its own influence terms $g_{e,a}$ and
$g_{c,a}$ divided by its sample size, which is why a class with few labelled items dominates
the width.
\end{itemize}

\section{Reproducibility scope}
\label{app:reproducibility}

\textbf{Verification from the paper.} Appendix~\ref{app:proofs} gives the original
proofs and their exact or exhaustive checks (Table~\ref{tab:proof-map}). Appendix~\ref{app:discussion}
gives the new proofs and checks. Appendix~\ref{app:estimation} specifies the
estimators and their intervals, and Appendix~\ref{app:freeze} documents the model-selection
chronology. Prospectively specified designs, the protocol amendments, the failed criteria and the
withdrawn analyses are identified where they occur rather than collected in a separate section. Reported empirical values in text, tables and figures are generated from committed artifacts
and checked against the manuscript. The verification pipeline fails on disagreement. Seeds,
splits and settings are recorded in each artifact and in the appendix that reports it, and a reproduction gate re-derives every artifact on its registered submission list and
compares it byte for byte. The nine experiments the gate declares as development are outside
that list and are not reproduced by it.

\textbf{Independent recomputation.} The standalone $\Lambda$ tool and its documentation
are attached to this arXiv paper as ancillary files, and
Appendix~\ref{app:datasheet} reproduces its datasheet output. The supplement holds nine
self-contained packages, each with a verifier that exits non-zero on any disagreement.
\begin{itemize}
\setlength{\itemsep}{2pt}\setlength{\parsep}{0pt}\setlength{\topsep}{3pt}\setlength{\parskip}{0pt}
\item \emph{Proof checks} runs every check in Table~\ref{tab:proof-map} and reports them per result.
\item \emph{Detectors} recomputes every CAGED, ADKGD and CCA cell from per-seed P@5\%, the CCA
interaction and its exact sign test, the CAGED--ADKGD reversal, the schema-type prior's
paired differences from both detectors on their own FB15k-237 pools (with a canonical
checksum of each seed's pool, so a pool rebuilt with the upstream loader can be compared),
and the fitting-disjoint correction result from pseudonymous frozen scores. It also includes executable
CAGED/ADKGD and CCA intervention patches, the paired CCA benchmark builder, its pinned
anomaly draw, public-source revisions and setup instructions. These expose the training
interventions without distributing upstream models or the CCA pretraining checkpoint.
\item \emph{Provenance} holds the CCA protocol and benchmark checksums and both frozen error
models, and recomputes the models' content hashes.
\item The \emph{Summary}, \emph{QA} and \emph{Data2txt} packages recompute frozen-score
statistics from source-pair matrices, including all controls, primary intervals and
development planning gates, without checkpoints or raw text.
\item A seventh package replays every post-hoc \emph{QA refit}, with independent pair
calculations and selected checks under a second optimizer.
\item An eighth package, \emph{FRANK}, replays all bootstrap statistics from numeric features
and saved heads, checks AUC by independent pair enumeration, and refits the original heads and
a subset of bootstrap heads by default, with an option to refit them all. It has a new
anonymous release manifest, distinct from the unchanged original chronology records. This
verifies feature-to-result computation, not raw-text preparation or feature extraction.
\item A ninth package runs the theory checks for
Appendix~\ref{app:discussion}, holds the analysis protocol with its dated deviations and each analysis's
result file, and checks every number that appendix reports against those files. It recomputes reported
summaries, not fits, which require features and data absent from the package.
\end{itemize}

\textbf{Material that is not redistributed.} The private corpus and the raw annotation
sheets are not released, for the reasons given in the Ethics Statement, and the packages
carry pseudonymous rows with no post text and no source identifiers. No package retrains the
upstream detectors without their own data, so those comparisons are auditable as
calculations rather than re-executable end to end. We state this limit rather than describe
the packages as a full reproduction of every experiment.

\section{Additional theoretical and empirical analyses}
\label{app:discussion}

This appendix states and proves Propositions~2 and~3 and Results~5g, 5h and~9, and reports the additional measurements
in full. These measurements are post hoc. They use previously analysed data, their protocols were written after the
primary results were known, and deviations are dated. Known outcomes and post-outcome sensitivity analyses are disclosed. They are not prospective
confirmatory studies. Their results are marked $^{\ddagger}$ throughout the paper.

\subsection{Using scarce target labels: statements and proofs}
\label{app:validation}

Throughout, $P=\pi E+(1-\pi)C$ with $0<\pi<1$ and scores are real and measurable. The identity
in part (a) below is the standard positive-unlabelled correction of AUC
\citep{jain2017pu,menon2015corrupted}, and is Eq.~\eqref{eq:mixture-auc} of the proof of
Theorem~2. We claim no new evaluation identity. The contribution here is its use as a corruption
validation rule and the class-relative form of Theorem~2.

\paragraph{Result 8: validating a fixed menu of fitted auditors (Proposition 2).}
Let $K,m,n\ge1$, $0<\delta<1$, and let $s_1,\ldots,s_K$ be scores fixed independently of the validation samples below.
\begin{enumerate}
\setlength{\itemsep}{1pt}
\item[(a)] For every $j$, $A(s_j,E,P)=(1-\pi)A(s_j,E,C)+\pi/2$. Hence the error-versus-pool AUC orders
the menu exactly as the audit AUC does, at every prevalence, without $\pi$ or a density estimate.
\item[(b)] Let $e_1,\ldots,e_m$ be i.i.d.\ from $E$ and $u_1,\ldots,u_n$ i.i.d.\ from $P$, the two
samples independent, and let $\widehat H_j$ be the half-tie pair average of $s_j$ over all $mn$ pairs. Put
$\epsilon_\delta=\{\tfrac12(\tfrac1m+\tfrac1n)\log(2K/\delta)\}^{1/2}$. With probability at least
$1-\delta$, $\max_j|\widehat H_j-A(s_j,E,P)|\le\epsilon_\delta$, and the empirical maximizer
$s_{\widehat\jmath}$ satisfies
\[
 \max_jA(s_j,E,C)-A(s_{\widehat\jmath},E,C)\le\min\{1,\ 2\epsilon_\delta/(1-\pi)\}.
\]
\end{enumerate}

\emph{Proof.} (a) is the mixture identity. (b) $\widehat H_j$ is unbiased. Replacing one $e_a$ moves it by at most
$1/m$ and one $u_b$ by at most $1/n$, so the squared bounded differences sum to $1/m+1/n$, and
McDiarmid's inequality \citep{mcdiarmid1989} gives failure probability at most
$2\exp\{-2t^2/(1/m+1/n)\}$ for one candidate. A union bound over $K$ gives $\epsilon_\delta$. On that event, for a population-best $j^*$,
$A(s_{j^*},E,P)-A(s_{\widehat\jmath},E,P)\le2\epsilon_\delta$:
the empirical maximizer scores at least as high as $j^*$ on validation.
Dividing by $1-\pi$ through (a) gives the claim.

\emph{Scope.} This menu-relative worst-case bound is loose for small samples: with $K=4$, $\delta=0.05$,
$n=2000$, $\pi=0.1$, it is $0.36$ at $m=100$. Finding $m$ errors costs about $m/\pi$ random reviews.
Selection needs no $\pi$, but numerical audit-regret bounds require it or a valid upper bound below one.
If that upper bound is estimated, its uncertainty must be included in the coverage guarantee.
Errors must represent $E$, unlike one auditor's top-ranked discoveries. The pool must be the $E/C$ mixture:
an exact check shows that a third process can reverse the proxy ordering. Candidates must be independent of validation.
Grouped data require group-aware analysis beyond this i.i.d. guarantee.

\paragraph{Result 5g: Theorem 2 relative to a class of scores.}
Let $\mathcal V$ be any set of scores with $s\in\mathcal V$, and $Q\ll P$. Put
\[
 d_{\mathcal V}(E,Q)=\sup_{v\in\mathcal V}|A(v,E,P)-A(v,Q,P)|,\qquad
 \epsilon_{\mathcal V}(s)=\sup_{v\in\mathcal V}A(v,Q,P)-A(s,Q,P),
\]
and $\mathcal R_{\mathcal V}(s)=\sup_{v\in\mathcal V}A(v,E,C)-A(s,E,C)$. Then
\[
 \mathcal R_{\mathcal V}(s)\le\min\{1,\ (2d_{\mathcal V}(E,Q)+\epsilon_{\mathcal V}(s))/(1-\pi)\},
\]
and $d_{\mathcal V}\le d_{\mathcal G}\le\mathrm{TV}(E,Q)$.

\emph{Proof.} Apply Result~5d's three-term decomposition with every supremum restricted to
$\mathcal V$. The mixture identity converts error-versus-pool regret to audit regret.

\emph{Scope.} On a finite $\mathcal V$ fixed independently of evaluation, $\epsilon_{\mathcal V}$ needs
samples from $P$ and $Q$ and no labels. Estimating $d_{\mathcal V}$ additionally needs representative verified errors.
Independent samples permit uniform AUC bounds as in Result~8, with a union bound over the estimated terms.
The target is the best score in $\mathcal V$, not the unrestricted oracle.

\paragraph{Result 5h: a measured gap refutes fidelity and cannot certify it.}
For every score $v$, $|A(v,Q,P)-A(v,E,P)|\le d_{\mathcal G}(E,Q)$. In particular a head fitted on $Q$, scored on a
sample of verified errors, auxiliary draws and pool draws, estimates a lower bound on the discrepancy. Sampling
uncertainty must cover both AUC terms, by a union bound as in Result~8. Moreover
$|\sup_vA(v,Q,P)-\{\tfrac12+(1-\pi)(A^*-\tfrac12)\}|\le d_{\mathcal G}(E,Q)$, so a corruption's optimal
hardness can only refute fidelity, relative to a target level that itself needs target information.

\emph{Proof.} The first claim follows from the definition of $d_{\mathcal G}$. For the second,
use $\sup_vA(v,E,P)=(1-\pi)A^*+\pi/2$ and bound the difference of suprema by the supremum of absolute differences. Section~\ref{sec:nonid} has $Q_+=E$ and $Q_-=C\ne E$ at equal hardness, so equality does not certify fidelity.

These head-specific lower bounds need not be equally tight. Their ordering does not establish comparative fidelity.

\paragraph{A procedure for scarce target labels.}
\begin{enumerate}
\setlength{\itemsep}{1pt}
\item Fix candidate auditors independently of validation. Randomly review pool rows for representative errors.
\item Select by error-versus-pool AUC using independent pool draws (Result~8), or directly by error-versus-correct AUC
when correct labels are available.
\item Include a same-label supervised control. Separate fitting and validation retain Result~8's guarantee.
Section~\ref{sec:exp-select} instead conserves labels through two-fold cross-fitting and refits a selected control
on all reviewed rows. Result~8 does not bound this adaptive extension or final refit.
\item Report $|A(s,Q,P)-A(s,E,P)|$ with sampling uncertainty (Result~5h), and a same-cell prior defined without
evaluated labels (\S\ref{sec:exp-lambda}).
\end{enumerate}

\subsection{Restricted corruption families: statements and proofs}
\label{app:restricted}

Theorem~1 fixes the target and leaves the corruptions unconstrained. The next result does the reverse.

\paragraph{Result 1h: restricting the corruptions does not restore identification (Proposition 3).}
Fix $P$ and $\pi\in(0,1)$. Let $Q_1,Q_2\ll P$ have ratios $r_1,r_2$, finite $P$-almost surely, that
strictly disagree on a set of pairs of positive $P\otimes P$ mass:
$(r_1(X)-r_1(X'))(r_2(X)-r_2(X'))<0$. Then there are decompositions $P=\pi E_i+(1-\pi)C_i$ with
\begin{gather*}
 A(r_1,E_1,C_1)=\sup_sA(s,E_1,C_1)>A(r_2,E_1,C_1),\\
 A(r_2,E_2,C_2)=\sup_sA(s,E_2,C_2)>A(r_1,E_2,C_2).
\end{gather*}
Any deterministic rule that chooses between $Q_1$ and $Q_2$ from $(P,Q_1,Q_2,\pi)$, in particular any comparison of their
hardness, therefore selects the strictly worse auditor in at least one of the two worlds. Randomization cannot
guarantee the better choice in both worlds either. This holds for
\emph{every} family containing such a pair, including local or semantically constrained edits.

\emph{Proof.} Apply Result~1c to $r_i$. The resulting $dE_i/dC_i$ has exactly $r_i$'s comparisons and both densities
are positive $P$-almost surely, so $r_i$ attains the supremum. On a pair where $r_1(x)>r_1(x')$ and
$r_2(x)<r_2(x')$, the unordered pair contributes its larger mass under $r_1$ and its strictly smaller mass under
$r_2$, and no pair contributes more under $r_2$ than under $r_1$. Integrating over the positive-mass
conflict set gives the strict inequality in world 1, and symmetrically in world 2.

\emph{Scope.} Any positive justification must come from target-linking assumptions. Strictly increasing functions of $\rho$
are all optimal (Proposition~1). In a one-parameter family with strictly monotone optimal contrastive AUC and $E$
as a member, fidelity corresponds to hardness $\tfrac12+(1-\pi)(A^*-\tfrac12)$, requiring $A^*$ and $\pi$.

\paragraph{Families where hardness has no population effect.}
Let $h$ be fixed, $g_b$ nonnegative and strictly increasing for each strength $b$, and
$dQ_b/dP\propto g_b(h)$. All $b$ share one score order, hence one audit AUC, while hardness can vary with $b$.
This covers tempered hard-negative tilts of the pool by a frozen plausibility score. Pool dilution
$Q_\lambda=(1-\lambda)P+\lambda Q$, $\lambda\in(0,1]$, is the case where
$dQ_\lambda/dP=(1-\lambda)+\lambda\,dQ/dP$, and then
$A(s,Q_\lambda,P)=\tfrac12+\lambda[A(s,Q,P)-\tfrac12]$ for every fixed $s$. Within such a family hardness can neither
reverse an audit nor repair one, whereas a tilt of a base $q_0\ne p$ can change the order, the case swept by the
simulation of Appendix~\ref{app:sim}.

\paragraph{A local, within-type reversal.}
Locality and type preservation alone do not exclude a Theorem~1 pair. Let $x_1,x_2,x_3$ be retained cells for three
tails of one head and relation, all of one declared type. Take $P=(\tfrac13,\tfrac13,\tfrac13)$,
$E=(\tfrac12,\tfrac13,\tfrac16)$, $C=(\tfrac16,\tfrac13,\tfrac12)$, $\pi=\tfrac12$, and replacement kernels
\[
 K_+=\begin{pmatrix}0&\tfrac34&\tfrac14\\[1pt]\tfrac34&0&\tfrac14\\[1pt]\tfrac34&\tfrac14&0\end{pmatrix},\qquad
 K_-=\begin{pmatrix}0&\tfrac14&\tfrac34\\[1pt]\tfrac14&0&\tfrac34\\[1pt]\tfrac14&\tfrac34&0\end{pmatrix}.
\]
Every draw changes the tail. $PK_+=E$ and $PK_-=C$, the swap of $x_1$ and $x_3$ preserves $P$ and exchanges
them, so their testing regions coincide, with optimal contrastive AUC $\tfrac{11}{18}$, while their ratio scores have
audit AUCs $\tfrac{13}{18}$ and $\tfrac{5}{18}$. The kernels are source-dependent and chosen for this witness, are not uniform
replacement, and do not model CAGED or CCA.

\paragraph{Item-level rejection.}
A generator that rejects every observed item has $Q\perp P$ at item resolution: the ratio vanishes on the pool, so its
population audit is constant there and the results above are vacuous at that resolution. They apply to the
representation $\psi$ a score retains, where the push-forward of $Q$ overlaps that of $P$. This is why the cells above are
retained cells, and why a fitted score is not identified with a raw-item density ratio. We do not classify rejection-aware
samplers at a fixed representation, which remains open.

\subsection{Prevalence: statements and proofs}
\label{app:prevalence-theory}

\paragraph{Result 9: roles of prevalence.}
Fix $E,C,Q$ and write $P_\pi=\pi E+(1-\pi)C$.
\begin{enumerate}
\setlength{\itemsep}{1pt}
\item[(a)] For a fixed score, $A(s,E,C)$ does not depend on $\pi$. Precision at inspected fraction $0<\alpha\le1$ does: it is at most
$\min(1,\pi/\alpha)$, and a random order has precision $\pi$.
\item[(b)] On finite cells, the order of cells $i,j$ under $q/p_\pi$ is the sign of
$q_ic_j-q_jc_i+\pi[q_i(e_j-c_j)-q_j(e_i-c_i)]$, which is affine in $\pi$, so each pair changes order at most once
unless tied throughout. Every such change, as $\pi$ rises, moves the cell with the larger error posterior below the
other. The audit AUC of the optimal contrastive score is therefore non-increasing in $\pi$, piecewise constant with at
most $\binom k2$ breakpoints, and it falls at every change between cells of different posterior.
\item[(c)] If $Q=E$, then $q/p_\pi$ is strictly increasing in $\rho$ at every $\pi$, so a faithful corruption's audit is
prevalence-free. For any other $Q$, errors enter the denominator of the score and, by (b), raising $\pi$ never raises
its audit, which falls whenever errors the auxiliary does not resemble are masked. The advantage of a faithful corruption over any
other is therefore non-decreasing in $\pi$.
\item[(d)] The factor $1/(1-\pi)$ of Theorem~2 is a worst-case transfer constant, and (b) gives the exact direction of
the optimal contrastive score's regret.
\end{enumerate}

\emph{Proof.} (a) holds since $A(s,E,C)$ involves no $\pi$, and the number of errors inspected is at most both the inspected
mass and $\pi$. (b) Expanding gives $D(\pi)=q_ip_{\pi,j}-q_jp_{\pi,i}$ in the displayed affine form. A change of order in
$(0,1)$ needs $D(0)$ and $D(1)$ of opposite signs. A crossing implies $q_i,q_j>0$. If
$D(0)>0>D(1)$, then $c_i/q_i<c_j/q_j$ and $e_i/q_i>e_j/q_j$, implying
$e_ic_j-e_jc_i>0$ even when some class masses vanish. Thus the higher-posterior cell $i$ moves below $j$.
The opposite signs give $e_ic_j-e_jc_i<0$, and $j$ moves below $i$.
The audit AUC is a sum over unordered pairs of $e_ic_j$, $e_jc_i$ or their average, according to the
pair's order, so each change lowers its own pair's term by $|e_ic_j-e_jc_i|$ and leaves every other term unchanged.
The argument never uses finiteness: for densities, every pair of points changes order at most once and only in this
direction, so the audit AUC of $q/p_\pi$ is non-increasing in $\pi$ in general. (c) The first claim is Proposition~1, and
the rest follows from (b) because a faithful corruption's audit is constant. (d) follows from (b).

This fixes $E,C,Q$. It does not order the difference between two unfaithful auxiliaries as prevalence changes,
nor guarantee monotonicity after fitting, changing a generator, or changing the class laws. The empirical interactions
in \S\ref{sec:exp-prev} are separate measured results.

\subsection{Additional measurements}
\label{app:discussion-results}

The checks of Appendices~\ref{app:validation} to~\ref{app:prevalence-theory} are $\DscTheoryChecks$ tests, separate from the
proofs. All are rational or exhaustive except one, a simulation of Proposition~2's probability statement. All measurements below read fixed features and earlier splits.

\paragraph{Theorem~1 under fitting.}
On frozen features, a supervised fitting head estimates the posterior ranking. Its pool quantile $U$ defines
$dQ_\pm/dP=g(U),g(1-U)$, with $g(u)=1+\delta(2u-1)$ or $4u^3$. Identical contrastive heads fit each auxiliary.
Table~\ref{tab:dsc-inst} reports held-out hardness $H_\pm=A(s_\pm,Q_\pm,P)$ and audit AUCs $A_\pm$, with
$\DscInstDraws$ source-group or image bootstrap draws. The paired $90\%$ hardness interval lies within
$\pm\OodTolerance$ in $\DscInstPassed$ of $\DscInstTotal$ rows. The two failures are Summary and FRANK at
$4u^3$, the smallest held-out sets. Labels enter by construction. This demonstrates fitting behaviour, not a selection
method. Complete testing-region equality is proved for the population construction, not established for fitted heads.

\begin{table}[!htbp]
\centering\small\setlength{\tabcolsep}{2pt}
\caption{Theorem~1's construction under fitting. Pop.\ $H$ is the population hardness, $H_\pm$ the held-out measured
hardness, $A_\pm$ the audit AUCs, and Ref.\ the supervised ranking's AUC. FRANK has one interval per fold.}
\label{tab:dsc-inst}
\vspace{2pt}
\discussiontable{\TableDscInstantiate}
\end{table}

\paragraph{Hardness and measured infidelity on FRANK.}
The $\DscFrankReps$ stored article-bootstrap replicates include refitted heads. The within-article head is harder
in every replicate ($\DscFrankDeltaHSigned$ $\DscFrankDeltaHCI$), jointly with the cross-article head's lead on
out-of-article errors in $\DscFrankJointShare\%$. Corruptions, spans and donors stay fixed. Each head's measured gap
is smaller on its intended error type (Table~\ref{tab:dsc-gaps}). These discrepancy lower bounds do not establish
comparative fidelity. The within-article head scores out-of-article errors below the pool.

\begin{table}[!htbp]
\centering\footnotesize
\caption{FRANK: $|A(s,Q,P)-A(s,E,P)|\le d_{\mathcal G}(E,Q)$ for each fitted head, fold-averaged, with its article
bootstrap interval, and $A(s,E,P)$ beside it.}
\label{tab:dsc-gaps}
\vspace{2pt}
\begin{tabular}{@{}lllll@{}}
\toprule
Head & Gap to entity errors & $A(s,E,P)$ & Gap to out-of-article errors & $A(s,E,P)$ \\
\midrule
Within-article & $\DscGapWithinEnt$ $\DscGapWithinEntCI$ & $\DscOnErrorsWithinEnt$ & $\DscGapWithinOut$ $\DscGapWithinOutCI$ & $\DscOnErrorsWithinOut$ \\
Cross-article & $\DscGapCrossEnt$ $\DscGapCrossEntCI$ & $\DscOnErrorsCrossEnt$ & $\DscGapCrossOut$ $\DscGapCrossOutCI$ & $\DscOnErrorsCrossOut$ \\
\bottomrule
\end{tabular}
\end{table}

\paragraph{Hardness and audit on Re-DocRED.}
The splits, ridge and negative draws of Appendix~\ref{app:human} are unchanged. Each refit reproduces audit AUC to
$10^{-12}$. Hardness uses each arm's exact generator law on evaluation documents without evaluation labels,
matching $\DscRedocDraws$ draws within $\DscRedocDrawGap$. Intervals use $\DscRedocBoot$ coupled document draws,
heads and splits fixed. Type-preserving replacements are harder in $\DscRedocSeedsHarder$ of $\DscRedocSeeds$ splits
and worse in $\DscRedocSeedsWorse$, with both upper limits below zero. Label-informed matching is easiest
($\DscRedocHMatched$) and audits best among these auxiliaries ($\DscRedocAMatched$), below the relation prior
($\HumanRelPrior$).

\begin{figure}[ht]
\centering
\includegraphics[width=0.62\linewidth]{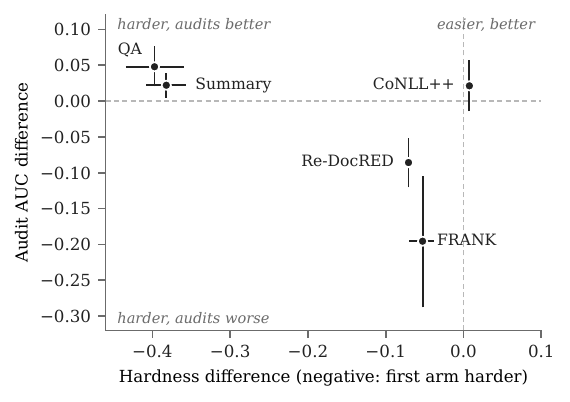}
\caption{Hardness beside audit in five human-error contrasts, first arm minus second, with $95\%$ intervals (QA's audit
interval is its prespecified Bonferroni $97.5\%$). Re-DocRED and FRANK compare the type-preserving or within-article swap
with the uniform or cross-article one, FRANK on out-of-article errors. CoNLL++, Summary and QA compare the label-informed
arm with the label-free one. Harder arms audit worse in some studies and better in others, so hardness does not fix the
direction of the audit.}
\label{fig:dsc-hardness-across}
\end{figure}

\paragraph{Other label-informed comparisons.}
Summary's selection AUCs and confirmation bootstrap reproduce exactly and QA's development scores to $10^{-12}$.
Their hardness uses independent confirmation and development roles respectively, with $5{,}000$ source-component
bootstrap draws and heads fixed. CoNLL++ reuses $\DscConllSplits$ document splits and each refit reproduces audit AUC
to $10^{-12}$. Table~\ref{tab:dsc-hardness-across} and Figure~\ref{fig:dsc-hardness-across} compare hardness and audit.
The fitted label-informed arm has a higher audit point estimate in all four studies. Its hardness differences are
$\DscSumDH$ $\DscSumDHCI$ and $\DscQaDH$ $\DscQaDHCI$ on Summary and QA. It is easier on Re-DocRED
($\DscRedocHMatchedCI$ versus $\DscRedocHRandomCI$) and every CoNLL++ split ($\DscConllDH$ $\DscConllDHCI$).
CoNLL++'s point gain $\DscConllDA$ reproduces the original. Its new interval $\DscConllDACI$ also spans zero.
The prespecified opposite-sign criterion holds: harder-and-worse on Re-DocRED and harder-and-better on Summary,
with both intervals excluding zero in each comparison. QA's primary fixed-head result agrees, but its audit
contrast becomes unresolved under refitting.

\begin{table}[!htbp]
\centering\small\setlength{\tabcolsep}{2pt}
\caption{Hardness beside audit in the human-error studies. Arm 1 is the first-named arm and $H$ is its held-out
pool-versus-auxiliary AUC, smaller meaning harder. Intervals are $95\%$, except QA's prespecified Bonferroni $97.5\%$ audit
interval. Type denotes type-preserving replacements. The Re-DocRED matched interval appears in \S\ref{sec:exp-label}.}
\label{tab:dsc-hardness-across}
\vspace{2pt}
\discussiontable{\TableDscHardnessAcross}
\end{table}

\paragraph{Image prevalence sweep.}
The pool weights are $(1-\pi)$ CIFAR-10 and $\pi/2$ each CIFAR-100 and SVHN over $\DscPrevGrid$ prevalences.
Features, replicates, standardizer and auxiliary mixtures stay fixed. Refit coefficients at $\pi=0.10$ reproduce within
$\DscPrevIdentityGap$. Only that prevalence is difficulty-matched here. Table~\ref{tab:dsc-prev} retains every point.
Natural-error effects remain positive. ResNet-18 digit effects are negative at the three lowest prevalences in every
replicate, reaching $+\DscPrevDDResHi$ at the endpoint. WRN-28-10 effects are positive at $\DscPrevWrnPositive$ of
$\DscPrevGrid$ points. The whole-grid Bonferroni criterion fails. Precision is reported beside its ceiling
$\min(1,\pi/0.05)$.

\begin{table}[!htbp]
\centering\small\setlength{\tabcolsep}{2pt}
\caption{Image prevalence sweep. $D_N$ and $D_D$ are the matched-minus-other effects on natural and digit errors with $95\%$
fixed-head bootstrap intervals. $A^{\mathrm{nat}}_{D}$ and $A^{\mathrm{let}}_{D}$ are audit AUCs on digit errors,
$H^{\mathrm{nat}}$ and $H^{\mathrm{let}}$ the measured pool-versus-auxiliary AUCs, and the last columns give P@5\% on any error
with its ceiling.}
\label{tab:dsc-prev}
\vspace{2pt}
\discussiontable{\TableDscPrevalence}
\end{table}

\paragraph{Image prevalence sweep at re-matched difficulty.}
The original matching rule is reapplied unchanged at every prevalence across $\DscMatchedLambdaCount$ mixture weights.
Eligibility and selection use the selection role, equivalence the confirmation role, and evaluation the previous
bootstrap and Bonferroni family. At $\pi=0.10$, selection AUCs reproduce within $\DscMatchedIdentityAuc$, the original
pair is selected and both effects reproduce. A coefficient gate stopped at $\DscMatchedIdentityCoef$ and was replaced
before outcomes, as disclosed in the protocol. Eligible pairs exist everywhere, but only $\DscMatchedPassed$ of
$\DscMatchedTotal$ confirm: the other intervals cross $-\OodTolerance$ while meeting both hardness floors.
Interactions increase at every step, $+\DscMatchedInterResLo$ to $+\DscMatchedInterResHi$ on ResNet-18 and
$+\DscMatchedInterWrnLo$ to $+\DscMatchedInterWrnHi$ on WRN-28-10. All natural-error and WRN digit Bonferroni
bounds exceed zero. At confirmed ResNet points, digit effects are negative through $\DscMatchedResNegHi$ and positive
from $\DscMatchedResPosLo$ in every replicate, near zero at unmatched $\pi=0.05$. This is a fitted observation,
not a consequence guaranteed by Result~9.

\begin{table}[!htbp]
\centering\small\setlength{\tabcolsep}{2pt}
\caption{Image prevalence sweep at re-matched difficulty. $\lambda$ gives the selected mixture weights, $H^{\mathrm{nat}}$ and
$H^{\mathrm{let}}$ the confirmation-role pool-versus-auxiliary AUCs, and $H$ difference the $90\%$ interval of their difference,
which must lie within $\pm\OodTolerance$. $D_N$ and $D_D$ are as in Table~\ref{tab:dsc-prev}, and $D_D>0$ counts positive
replicates of ten.}
\label{tab:dsc-prev-matched}
\vspace{2pt}
\discussiontable{\TableDscPrevMatched}
\end{table}

\paragraph{Sensitivity to the tie-break.}
This post-outcome sensitivity uses the same eligible cached heads and takes the pair closest in difficulty.
All $\DscTieTotal$ points confirm, every $90\%$ interval within $\pm\DscTieWidest$. Interactions increase at every step:
$+\DscTieInterResLo$ to $+\DscTieInterResHi$ and $+\DscTieInterWrnLo$ to $+\DscTieInterWrnHi$ on the two backbones.
All natural-error and WRN digit Bonferroni bounds remain positive. ResNet digit effects are negative through
$\DscTieResNegHi$ and positive from $\DscTieResPosLo$, with every replicate and interval agreeing.
This sensitivity supplements the original rule and its failed confirmations.

\begin{table}[!htbp]
\centering\small\setlength{\tabcolsep}{2pt}
\caption{Re-matched image sweep with the pair closest in difficulty. Columns as in Table~\ref{tab:dsc-prev-matched}.}
\label{tab:dsc-tiebreak}
\vspace{2pt}
\discussiontable{\TableDscTiebreak}
\end{table}

\paragraph{Detector prevalence sweep.}
The crossed CAGED/ADKGD sweep uses pinned revisions, unchanged settings and four seeds at
$r\in\{0.01,0.10,0.20\}$, alongside the recorded $r=0.05$ runs: $\DscKgRuns$ new runs including two controls,
which reproduce exactly. Prevalence is $\pi=r/(1+r)$. At $K=rN_0$ (precision ceiling one) and fixed $K=0.01N_0$, every
within-row effect has the predicted sign in every seed (Table~\ref{tab:dsc-kg}). The system ordering reverses at
$\DscKgReversals$ of $\DscKgRatios$ ratios at $K=rN_0$. CAGED's within-type margin at $r=0.10$ is not unanimous.
At the fixed cutoff ADKGD leads both rows once $r\ge0.05$ (Table~\ref{tab:dsc-kg-margin}). Graph contamination also
changes degrees and sampling, so this measures fitted-pipeline sensitivity, not an isolated mixture effect.

\begin{table}[!htbp]
\centering\small\setlength{\tabcolsep}{2pt}
\caption{Detector prevalence sweep on FB15k-237: mean precision at $K=rN_0$ over four seeds for each injected construction (row
pair) and training negative, the two within-row effects, the interaction, and the interaction at $K=0.01N_0$.}
\label{tab:dsc-kg}
\vspace{2pt}
\discussiontable{\TableDscKg}
\end{table}

\begin{table}[!htbp]
\centering\footnotesize
\caption{CAGED minus ADKGD with published training negatives, on published and within-type injected errors, at two cutoffs.
$^{*}$Not of one sign across the four seeds.}
\label{tab:dsc-kg-margin}
\vspace{2pt}
\TableDscKgMargin
\end{table}

\paragraph{Selection under a review budget.}
Frozen candidates use no evaluated labels: two image heads in $0.95C+0.05E$ worlds, two FRANK heads,
Re-DocRED uniform/type-preserving heads, and QA's generic head/raw NLI. Each of $\DscSelReps$ repetitions splits
sources in half, reviews a random prefix of one half, and evaluates on the other. Budgets count reviewed rows and
errors discovered. \emph{Selected} maximizes reviewed-row AUC. \emph{Proxy} compares reviewed errors with
$\DscSelProxyPool$ unlabelled draws, omitted on FRANK's row targets because their pool includes a third process.
\emph{Lower $H$} uses nominal hardness, expressing no real preference on difficulty-matched images.
\emph{Control} is supervised ridge logistic regression, or Re-DocRED's relation prior, on the same reviewed rows,
using $\DscSelControlReps$ repetitions for supervised heads and all repetitions for the prior. \emph{Menu} compares
candidates and the control by two-fold label-stratified cross-fitting, refitting the control on all reviewed rows
if it wins. Comparisons use the control's repetitions. FRANK uses pooled within-fold AUC and QA pooled AUC, unlike
its original conditional study. Repetitions overlap: these are algorithmic mean summaries, not population intervals.

Selection improves with larger candidate differences. Proxy and direct selection differ by at most $\DscSelProxyGap$.
The control leads at every budget in $\DscSelCtrlAll$ of $\DscSelSettings$ settings, candidates in $\DscSelCandAll$.
Proposition~2 does not bound the adaptive menu or final refit. At the largest budget the menu's mean AUC is within
$\DscMenuShortLast$ of the better comparator in every setting and exceeds selection by up to $\DscMenuGainMax$.
Across tested budgets it is at most $\DscMenuUnderMax$ below the weaker mean. Its largest shortfall,
$\DscMenuShortFirst$, occurs on Re-DocRED at about $\DscMenuShortFirstErrors$ errors. With $\DscMenuFrankOutRows$
rows it matches the FRANK control at $\DscMenuFrankOutMenu$. On WRN natural images it gives $\DscMenuWrnNatMenu$
versus selection $\DscMenuWrnNatSel$ and control $\DscMenuWrnNatFit$.

\begin{table}[p]
\centering\scriptsize\setlength{\tabcolsep}{2pt}
\caption{Selecting among frozen candidates with a review budget. P(best) is the share of repetitions selecting the candidate that is
better on the final half. Selected, Proxy, Hindsight, Lower $H$, Control and Menu are mean final-half AUCs. Menu is averaged over
the control's repetitions, the others over all of theirs.}
\label{tab:dsc-sel}
\vspace{2pt}
\discussiontable{\TableDscSelection}
\end{table}

\section{Related work, extended}
\label{app:related}

\paragraph{Recent objective-misalignment and auxiliary-shift work.}
\citet{li2025wrongquestions} study supervised uncertainty and feature objectives that differ from OOD detection.
\citet[Theorem~1]{wang2025wdoe} bound auxiliary-shift OOD risk through Wasserstein discrepancy and statistical
complexity, and synthesize broader auxiliary coverage. C-WOE reweights mixed ID/OOD auxiliaries
\citep{lan2026cwoe}. We instead fix the representation and ask which latent error rankings a contaminated pool
identifies. Theorem~2 is not the first fidelity-risk bound: it transfers tie-aware population AUC regret within a
fixed mixture through ranking discrepancy and unrestricted contrastive shortfall. It does not replace finite-sample
guarantees or imply adjacent methods cannot handle contamination.

\paragraph{Clean references, identifiability and learnability.}
\citet{blanchard2010ssnd} contrast a contaminated unlabelled sample with clean nominal data, obtain optimal novelty
detectors, and identify the decomposition under a minimal-proportion condition (their Proposition~5). Here contrasting
against clean correct items ranks by $p/p_{\mathrm{pos}}=(1-\pi)+\pi\rho$, hence optimally. Synthetic corruptions
replace that clean reference, and Theorem~1 shows that testing difficulty does not certify their audit alignment.
\citet{fang2022oodlearnable} study finite-sample learnability limits. Our obstruction is population identification,
with the target fixed, even with unlimited data.

\paragraph{Limits of accurate density models.}
\citet{lelan2021perfect} show that likelihood is not invariant under reparametrization and perfect density estimation
need not detect anomalies. \citet{clemencon2014anomaly} identify ranking against a uniform reference on compact support
with bipartite ranking. These concern reference-dependent anomaly rankings, not our fixed-representation,
fixed-target reversal at equal testing regions. Even exact pool recovery and known prevalence do not identify the
pool's error/correct split (Results~1a--1b).

\paragraph{Choice of auxiliary negatives.}
Auxiliary choice already matters in Outlier Exposure \citep{hendrycks2019oe}, informative-outlier mining
\citep{chen2021atom}, guarantees based on resemblance to test unknowns \citep{choi2024dcm}, auxiliary-to-test shift
\citep{yao2024diversemix}, and exposure bias motivating outlier-free CRAFT \citep{karunanayake2025craft}.
Hard-negative sampling and mixing address representation learning \citep{robinson2021hard,kalantidis2020mochi},
while optimization, mining and false-negative mitigation concern negative-sampling objectives
\citep{yang2020negsampling,negsampling_survey2026}. We claim none of these observations or a new classification
identity. PU non-identifiability motivates varying the unknown target (Results~1b--1c). Theorem~1 instead fixes the
target and equates complete testing regions while reversing audits. The image study equates only a fitted learner's
measured AUC. Confident Learning identifies likely label errors \citep{northcutt2021}. Adaptive-submodularity
acquisition \citep{golovin2011} and distribution-free risk control \citep{bates2021,angelopoulos2024} have guarantees
under assumptions we do not establish here (Appendix~\ref{app:curve}).

\paragraph{Benchmark artifacts.}
Partial-input and heuristic baselines illustrate shortcut learning and benchmark dependence
\citep{geirhos2020shortcut,dehghani2021lottery}. The stated-partition diagnostic asks what any score using that
partition can achieve. It does not certify fidelity of a synthetic error process.

\paragraph{Density-ratio estimation and the estimand distinction.}
With known, support-covering $q$, NCE can recover $p$ consistently from discrimination \citep{gutmann2010}.
An audit instead deploys $q/p$ directly to rank errors, whose target is $p_{\mathrm{err}}/p_{\mathrm{pos}}$.
Knowing $q$ permits reconstruction of $p$, but ranking the learned ratio does not perform that reconstruction or
identify the error split. Result~1a shows that changing $q$ changes the optimal audit even when pool recovery is exact.
Thus consistency for density estimation does not establish consistency for the auditing interpretation.

\paragraph{Role of each experiment.}
The controlled density-ratio construction holds the pool and real error process fixed.
Changing $q$ changes the optimal score's audit AUC in all 300 instances, illustrating
the difference between density recovery and audit ranking. Where the error process is
known, the matched corruption recovers oracle ordering (Appendix~\ref{app:sim}). These
numerical checks illustrate the proved statements rather than replace their assumptions.
The benchmark pairs test whether selected maps retain label information after artifact
removal. HANS \citep{mccoy2019} gives a constant-feature zero, FEVER-Symmetric
\citep{schuster2019} gives a measured collapse, and ANLI \citep{nie2020anli} fails the prespecified monotonicity prediction (Appendix~\ref{app:diagnostic-survey}).
The detector interventions test sensitivity to synthetic error construction. The
human-label experiments instead test fitted score corrections: gains over the base
persist on fitting-disjoint rows, but prior controls match them, and a smoothed prior
has higher mean AUC on Re-DocRED. The fitting-disjoint split was not blind in model-selection
chronology (Appendix~\ref{app:freeze}). These experiments support different claims.

\paragraph{Dependence on the private corpus.}
The cross-benchmark diagnostic and survey use published labels. The crossed detector
comparisons, ranking inversion and prespecified CCA experiment use public graphs
and injected errors, without the human sheets' nominal weights. Re-DocRED, CoNLL++ and
FRANK also use external labels. Claims about the human-annotated correction and frozen
cross-extractor transfer rely on our private corpus. Independence from that corpus
does not remove each experiment's own support, construction or generalization limits.

\paragraph{Per-seed detail of the ranking reversal.} The shared lineage that makes CAGED and ADKGD weak
as \emph{independent} evidence about corruption design is what makes this comparison well controlled.
Because ADKGD forks CAGED's corruption code, both detectors receive the same injected anomalies at
a given seed. The pairing is therefore exact, and no matching assumption is needed. Beyond
the unanimity reported in \S\ref{sec:exp-e8}, every seed's paired margin on within-type errors is
positive, ranging from $\InvAdkgdRealSeedLo$ to $\InvAdkgdRealSeedHi$, around a mean of
$\InvAdkgdReal$. This is consistency across the four observed runs, with limited evidence
about stability beyond them. On WN18RR the order does not
reverse and ADKGD leads on both error processes.

\subsection{Contribution boundaries and evidence requirements}
\label{app:claim-boundaries}

The central result concerns what contrastive observations identify about a
latent error ranking. It is not a claim that auxiliary choice, objective
misalignment, likelihood-ratio ranking or distribution-shift bounds are new.
The following table distinguishes the mathematical witnesses from their
classical ingredients and from the experimental claims.

\begin{table}[htbp]
\centering\small
\begin{tabular}{>{\raggedright\arraybackslash}p{.20\textwidth}%
>{\raggedright\arraybackslash}p{.35\textwidth}%
>{\raggedright\arraybackslash}p{.36\textwidth}}
\toprule
Claim & Contribution in this paper & Boundary \\
\midrule
Identification & Fixed pool and prevalence admit every measurable score ordering
(1b--1c), with a finite-label bound for separated worlds under i.i.d. or adaptive annotation (1g). & Mixture non-identifiability and two-point testing are inherited. Ordering is modulo null sets
and represented by a measurable real score. \\
Equal hardness & A fixed latent target permits opposite audit orders at identical
complete testing difficulty on any atomless pool, at any continuous difficulty level (1d),
or three specified summaries on arbitrary pools (1e). & Reindexing and the distributional
transform are classical. Finite feasibility has an exact mass-partition criterion, reducing to symmetric
profiles for distinct posteriors. With ties, rational-input feasibility is NP-complete.
Result~1e equates summaries only. \\
Inspection budget & The same witnesses maximize and minimize precision at every
fixed pool-mass budget (1f). & Posterior threshold optimality is classical.
Atomic ties require randomized inspection. \\
Positive guarantee & Error-to-auxiliary ranking discrepancy $d_{\mathcal G}$ (at most TV)
and unrestricted contrastive AUC shortfall control audit regret, with conditional and pool-shift extensions (5d--5f). & Bounded-loss
transfer is inherited. Unknown population terms do not certify fitted detectors. \\
Diagnostic & A stated-map population ceiling, support witness and reporting protocol
expose construction dependence. & The categorical maximum AUC is inherited
from \citet{chen2021featurecross}. \\
Generalization & Crossed detector interventions and separate human-error and image
evaluations test consequences. FRANK's two human error processes give a positive interaction with refitted heads. QA passes its fixed-head strong criterion, with the generic contrast unresolved after refitting. Unchanged-head Data2txt transfer fails. & CoNLL++ is unresolved. FRANK's full crossover fails, one row carrying the effect. Image and Summary miss their strong criteria. QA does not outperform supervision or test new generator families. \\
\bottomrule
\end{tabular}
\caption{Claim boundaries. Mathematical existence results do not supply a
label-free auxiliary-selection algorithm or a universal empirical advantage.}
\end{table}

\paragraph{Scope of each line of evidence.}
The theory and the experiments answer different questions. Section~\ref{sec:exp-inst} fits the construction of
Result~1d, but no experiment establishes its complete testing-region equality. Equalizing a measured discrimination
proxy does not equalize the population testing region. Table~\ref{tab:evidence-scope} states,
for each line of evidence, what is held fixed, what varies, where the uncertainty comes
from, and the claim it supports.

\begin{table}[htbp]
\centering\small
\begin{tabular}{>{\raggedright\arraybackslash}p{.12\textwidth}%
>{\raggedright\arraybackslash}p{.12\textwidth}%
>{\raggedright\arraybackslash}p{.16\textwidth}%
>{\raggedright\arraybackslash}p{.15\textwidth}%
>{\raggedright\arraybackslash}p{.29\textwidth}}
\toprule
Evidence & Target & What varies & Uncertainty & Supports \\
\midrule
Result~1d & fixed latent target & the auxiliary $Q$ & theorem &
hardness does not identify audit fidelity \\
\addlinespace
CAGED (\S\ref{sec:exp-e8}) & synthetic errors & corruption & \MatchedSeedsFb{} seeds &
corruption-dependent fitted conclusions \\
\addlinespace
CCA (\S\ref{sec:exp-e8}) & synthetic errors & joint matched intervention & \CcaNSeeds{} seeds &
independent architectural replication \\
\addlinespace
Re-DocRED (App.~\ref{app:human}) & human removals & corruption reweighting & document
bootstrap & matching can help on a real error process \\
\addlinespace
FRANK (App.~\ref{app:frank}) & two human error types & label-free auxiliary & refit
bootstrap & asymmetric corruption--error interaction \\
\addlinespace
QA and Data2txt (App.~\ref{app:qa-conditional},~\ref{app:data2txt-transfer}) & human-annotated
hallucinations & matched against generic & source bootstrap & limited positive
generalization, failed transfer \\
\bottomrule
\end{tabular}
\caption{Evidence scope. Each row names the claim its line of evidence supports. The
theorem's testing-region equality is not established experimentally, and the experimental rows are about fitted
detectors under a stated intervention, not about population testing regions.}
\label{tab:evidence-scope}
\end{table}

\paragraph{Estimands of the interventions.}
The detector comparisons change training-corruption procedures at fixed evaluation errors. They neither identify fitted neural scores with density ratios nor separate changes in
features, difficulty and semantic content. QA fixes auxiliary
composition and uses within-stratum pairs, but does not establish equal hardness or isolate semantic fidelity.
Its fixed-head generic contrast passes and its refitted contrast is unresolved. Transfer fails separately.

\paragraph{Annotation and comparison budgets.}
Matched auxiliaries and supervised controls use the same fitting labels. The generic auxiliary is selected without those labels, although development uses annotations. Matched-versus-generic gains therefore establish neither label-free auditing
nor annotation savings over supervision. Stronger same-label controls qualify those gains.

\paragraph{Practical implications of the guarantees.}
Unrestricted population mismatch and contrastive shortfall are not certified by fitting loss, sample AUC or
raw empirical-support distances. State the target, compare corruptions on common held-out target errors and include
same-label controls. Calculation audits verify arithmetic and implementation, not annotation or independence of
sources, generators and pretraining data. Section~\ref{sec:validation} gives the separate finite-menu guarantee.

\section{VitaminC: label balance and the measured contrast}
\label{app:vitc}

VitaminC \citep{schuster2021vitaminc} pairs claims with near-identical supporting
and refuting evidence. In the analysed data, $\VitCBothShare\%$ of claims have both
\emph{supports} and \emph{refutes} rows, and $\VitCBalancedShare\%$ have equal
counts of those labels. Our reported $\widehat\Lambda_{\mathrm{cf}}=\PairVitaminC$, however, uses
\emph{not enough information} (NEI) versus the remaining labels. Balancing
\emph{supports} against \emph{refutes} does not balance their union against
NEI. The paired benchmark comparison fixes the feature scheme but uses
each benchmark's maximizing label contrast, so it does not hold the binary task fixed.

For claim-only cells, exact per-claim balance in the measured binary contrast
would imply equal class marginals and zero $\Lambda$. Balance in a different
contrast does not imply this. Claims with only one of the support/refute labels
illustrate another source of unequal cell marginals, but we do not quantify their
contribution to the reported NEI-versus-rest value. The residual diagnostic
therefore does not by itself establish failure of VitaminC's paired-evidence design.

\section{Complete statements and proofs}
\label{app:proofs}

This appendix states the population identities, finite-cell diagnostic and regret bounds. In the main text, Result~1 is Proposition~1, Result~1d is Theorem~1, Result~5d is
Theorem~2, and Results~3 and~4 are Propositions~4 and~5. Propositions~2 and~3 are Results~8 and~1h and are proved in Appendix~\ref{app:discussion}. Every other result is stated only
in an appendix and keeps its identifier.
Numerical evaluations are separate from the proofs. Densities are taken relative to a common
reference measure $\mu$ at the chosen resolution, with the support conditions in
Appendix~\ref{app:notation}. Zero-mass cells may be omitted. Log-ratio bounds are used only
where their values are finite.

Table~\ref{tab:proof-map} lists every result in this appendix with its proof idea, the
classical ingredient it uses and the machine checks that exercise it. Each check is an
exact rational, symbolic or exhaustive computation written independently of the proof
steps, and all run in every reproduction gate and in the supplement's proof-check package. They test the stated identities,
inequalities and constructions on concrete instances, including ties, zero class mass,
boundary cases and every counterexample quoted in the text. A universal statement still
rests on its written proof, since no finite check establishes it. A generator verifies
that every result heading here has an entry and that every listed check exists.

\begin{table}[htbp]
\centering\scriptsize
\TableProofMap
\caption{Proof map. The count in parentheses is the number of independent checks
registered for the result. Each runs in the reproduction gate, and the supplement's
proof-check package runs all of them per result.}
\label{tab:proof-map}
\end{table}

\subsection{Contrastive estimation and audit identification}

\paragraph{Result 1: population score.}
Let $L=1$ indicate a sample from $p$, $L=0$ a sample from $q$, and
$\alpha=\Pr(L=1)\in(0,1)$ be the training class proportion, distinct from error prevalence
$\pi$. Bayes' rule gives
\[
 \log\frac{\Pr(L=1\mid x)}{\Pr(L=0\mid x)}
 =\log\frac{p(x)}{q(x)}+\log\frac{\alpha}{1-\alpha}.
\]
The second term is constant and has no ranking effect. Reversing the logit gives
$d_q=\log(q/p)$ up to a constant. Also
\[
 \eta(x)=\frac{\pi p_{\mathrm{err}}(x)}{p(x)}
 =\frac{\pi\rho(x)}{(1-\pi)+\pi\rho(x)}.
\]
For $q=p_{\mathrm{err}}$, $q/p=\eta/\pi$ has the target order. More generally,
$q=p\,h(\rho)/C_h$, with $C_h=\int p(x)h(\rho(x))\,d\mu(x)\in(0,\infty)$ and
positive strictly increasing $h$ defined on the range of $\rho$, yields
$q/p=h(\rho)/C_h$ and the same conclusion. If $\rho=+\infty$ occurs on positive
pool mass, $h$ must be defined there and still satisfy $C_h<\infty$.

\emph{Scope.} This is the population density-ratio identity underlying NCE \citep{gutmann2010}.

\paragraph{Result 1a: recovering the pool does not recover the audit target.}
Assume $q>0$ $P$-almost surely, so the corruption covers the pool support.
For a known corruption and its exact optimal anomaly score,
\[
 p(x)=q(x)e^{-d_q(x)}.
\]
For an observed score $\widetilde d_q=d_q+\zeta$ with unknown finite constant $\zeta$,
the scale-free recovery formula is
\[
 p(x)=\frac{q(x)e^{-\widetilde d_q(x)}}
 {\int q(u)e^{-\widetilde d_q(u)}\,d\mu(u)}.
\]
Here $\mu$ is the common reference measure and the denominator is $e^{-\zeta}$.
Thus an additive constant is irrelevant to ordering but must be normalized away
to recover density values. Without coverage, an infinite logit on $q=0$ does not identify
the pool density there, so this recovery statement does not apply. Thus the pool is recoverable although ranking by $d_q$ still depends
on $q$. \emph{The pool denominator matters.} If
$q\propto p_{\mathrm{pos}}\sqrt{\rho}$, then
\[
 \frac{q}{p}\propto\frac{\sqrt\rho}{(1-\pi)+\pi\rho}.
\]
The derivative has the sign of $(1-\pi)-\pi\rho$, so the expression increases and then
decreases, turning at $\rho=(1-\pi)/\pi$. Its decontaminated counterpart
$q/p_{\mathrm{pos}}\propto\sqrt\rho$ is increasing throughout. Normalizing constants
are suppressed only because they do not affect either ordering.

\paragraph{Result 1b: every strict finite-cell ordering is compatible with one pool.}
Fix $p_i>0$ with $\sum_i p_i=1$ and a known $\pi\in(0,1)$. Choose distinct real values
$z_i$ in any desired order and center them so $\sum_i p_i z_i=0$. For sufficiently
small $t>0$, let $a_i=1+t z_i$ satisfy $0<a_i<1/\pi$, and define
\[
 p_{\mathrm{err}}(i)=p_i a_i,\qquad
 p_{\mathrm{pos}}(i)=\frac{p_i(1-\pi a_i)}{1-\pi}.
\]
Both are positive probability distributions because $\sum_i p_i a_i=1$. Their mixture
is $p$, and
\[
 \rho_i=\frac{(1-\pi)a_i}{1-\pi a_i}
\]
is strictly increasing in $a_i$. The observable $(p,q,\pi)$ therefore admits every strict
cell ordering. For example, at $\pi=1/2$, the pool $(0.65,0.35)$ arises from correct and error
laws $(0.5,0.5)$ and $(0.8,0.2)$, or from these components exchanged. The audit
orders are opposite in the two decompositions.

\emph{Checks.} Numerical checks cover $\IdentConstructions$ constructions with $\IdentFailures$ failures.
Random alternative decompositions reverse an order in $\PctReversed\%$ of draws.
These checks corroborate the construction, rather than establish it. Once
$p_{\mathrm{err}}$ is known, $a_i=p_{\mathrm{err}}(i)/p_i$ is fixed and the displayed
formula preserves its order for every compatible prevalence. Finite annotations estimate
this additional distribution. They do not supply population knowledge exactly.

\paragraph{Result 1c: every measurable population ordering is compatible with one pool.}
Let $P$ be a probability measure, $\pi\in(0,1)$, and $r$ a measurable real-valued score,
finite $P$-almost surely. Put $h(u)=u/(1+|u|)$, bounded and strictly increasing, and
$z=h(r)-\mathbb{E}_P[h(r)]$. This expectation exists even when $r$ has no finite mean. If
$B=\lVert z\rVert_\infty>0$, choose $0<t<\min(1,\pi^{-1}-1)/B$ and $a=1+tz$, so that
$\mathbb{E}_P[a]=1$ and $0<a<1/\pi$ almost surely. Define $dE/dP=a$ and
$dC/dP=(1-\pi a)/(1-\pi)$. Both are positive normalized densities with
$P=\pi E+(1-\pi)C$, and
\[
 \frac{dE}{dC}=\frac{(1-\pi)a}{1-\pi a},
\]
whose derivative in $a$ is $(1-\pi)/(1-\pi a)^2>0$. Since $t>0$ and $h$ is strictly
increasing, this ratio has exactly $r$'s strict comparisons and ties. If $B=0$ then $r$ is
almost surely constant and $E=C=P$ preserves its ties. 

\emph{Scope.} Statements hold up to $P$-null sets for discrete, continuous and mixed $P$,
without assuming a Lebesgue density or atomlessness. They concern orderings represented by
measurable scores, rather than arbitrary order relations. The proof extends Result~1b by replacing
finite sums with expectations and using a bounded monotone transform, without a new proof technique.

\paragraph{Result 1d: identical training difficulty, opposite audit orderings.}
Fix $n\ge 2$, $p_i=1/n$, $\pi\in(0,1)$, and a strictly positive decomposition $e,c$ of $p$
whose ratios $e_i/c_i$ are all distinct. Let $v$ be any strictly positive probability vector
with distinct coordinates, and for a permutation $\sigma$ set $q_\sigma(i)=v_{\sigma(i)}$
with score $s_\sigma=q_\sigma/p$. Then the binary testing region for $(p,q_\sigma)$ does not
depend on $\sigma$, the scores $s_\sigma$ realize all $n!$ strict orderings, and their audit
AUCs include both $\mathrm{AUC}^\ast=\mathrm{AUC}(e/c,e,c)>1/2$ and $1-\mathrm{AUC}^\ast$.
The decomposition is held fixed while $q$ varies. This is a different operation from
Result~1b, which varies the decomposition.

\emph{Training equivalence.} For a randomized test $\phi_i\in[0,1]$ accepting the auxiliary class with that
probability in cell $i$, the two class-conditional acceptance probabilities are
$(\sum_i p_i\phi_i,\ \sum_i q_\sigma(i)\phi_i)$. Setting $\psi_j=\phi_{\sigma^{-1}(j)}$ and
using uniformity of $p$ makes this $(\sum_j p_j\psi_j,\ \sum_j v_j\psi_j)$, and the map is a
bijection between tests. The entire achievable region is identical, not merely its upper
envelope, so any optimal decision risk depending only on training class and action agrees at
every prior and cost. Explicitly, for auxiliary-class prior $\nu\in(0,1)$ and
nonnegative false-positive and false-negative costs $C_{\mathrm{FP}},C_{\mathrm{FN}}$,
$\sum_i\min\{(1-\nu)C_{\mathrm{FP}}p_i,\,\nu
C_{\mathrm{FN}}q_\sigma(i)\}$ is permutation invariant. Likewise
$D_f(q_\sigma\Vert p)=\sum_i p_i f(q_\sigma(i)/p_i)$ is unchanged for every $f$-divergence
for which it is defined.

\emph{Audit claim.} Distinct coordinates of $v$ realize every strict ordering. Ordering by
$e_i/c_i$ maximizes pairwise AUC, since each unordered pair contributes
$\max(e_ic_j,e_jc_i)$, and reversing it minimizes every pair. As the two tie-aware ranking
kernels sum to one, $\mathrm{AUC}(s)+\mathrm{AUC}(-s)=1$. Distinct target ratios and
positive masses give $\mathrm{AUC}^\ast>1/2$. A suitable decomposition exists for any $\pi$
by the finite case of Result~1c.

\emph{Scope.} Reindexing equivalent binary experiments is
classical, and the correspondence among ROC curves, Bayes risks and divergences is standard
\citep{reid2011information}. The derivation above is an explicit bijection and asserts none
of those equivalences as new. The consequence here is their insufficiency for ordering a
fixed latent error component inside the observed pool. The $q_\sigma$ are
different observable distributions: the claim is not that training samples are identically distributed
in fixed coordinates, but that training-discrimination summaries invariant under the
reindexing carry no information about alignment with the audit target. The construction does
not preserve feature-dependent losses, geometric hardness definitions, optimization
trajectories, or risk within a hypothesis class not closed under the permutation, and it
requires $p$ uniform. For non-uniform $p$, arbitrary permutations need not preserve the
training problem, which a test verifies. The atomless form below removes uniformity.
Exact-arithmetic checks cover all permutations
through five cells for the testing-region identity, with independent pairwise AUC
recomputation.

\paragraph{Corollary to Result 1d: testing-region criteria cannot certify alignment.}
\label{cor:hardness-certificate}
Let $\mathcal T(P,Q)$ denote the achievable binary testing region defined above,
and let $F$ be any function of that region. In either fixed-target construction of
Result~1d, finite uniform or atomless, choose $Q_+$ and $Q_-$ whose density-ratio scores respectively attain
the oracle and reversed audit orderings. Then
\begin{gather*}
 F(\mathcal T(P,Q_+))=F(\mathcal T(P,Q_-)),\\
 A(dQ_+/dP,E,C)=A^*>\tfrac12,\qquad
 A(dQ_-/dP,E,C)=1-A^*<\tfrac12.
\end{gather*}
Thus $F$ cannot determine even the sign of advantage over chance on this pair.
In particular, a certificate determined only by the testing region cannot
validly certify positive alignment for the first member without making the same,
false certification for the second. It may always abstain, but it cannot resolve
this pair. The proof is immediate from equality of the regions and the two audit
AUCs in Result~1d. Optimal ROC curves, binary Bayes discrimination risks and the
specified divergence summaries all agree on the pair.

\emph{Scope.} This is a consequence of the existing witness, not an additional impossibility
assumption or a claim that $Q_+$ and $Q_-$ are indistinguishable as distributions
in fixed coordinates. Criteria using semantic structure or additional target
information need not be functions of $\mathcal T$ and are outside the corollary.

\paragraph{Result 1d on atomless pools: every continuous difficulty level.}
\label{res:atomless}
Let the item space be standard Borel and let $P=\pi E+(1-\pi)C$ be atomless, with
$0<\pi<1$, posterior $\eta=\pi\,dE/dP$ not $P$-almost surely constant, and
$A^*=\sup_sA(s,E,C)$. Let $g:(0,1)\to(0,\infty)$ be strictly increasing with
$\int_0^1g=1$. There is a measurable $U$, uniform on $(0,1)$ under $P$ and
nondecreasing in $\eta$, such that the auxiliaries
\[
 \frac{dQ_+}{dP}=g(U),\qquad \frac{dQ_-}{dP}=g(1-U)
\]
satisfy (i) $\mathcal T(P,Q_+)=\mathcal T(P,Q_-)$, both equal to the testing region
of Lebesgue measure against $g\,du$ on $(0,1)$, (ii)
$A(dQ_+/dP,E,C)=A^*>\tfrac12$ and $A(dQ_-/dP,E,C)=1-A^*$, and (iii) at every
inspection budget $b\in(0,1)$, inspecting the top $b$ of the pool under
$dQ_+/dP$ maximizes the precision of Result~1f and under $dQ_-/dP$ minimizes it.
Every binary experiment $(P',Q')$ with $Q'\ll P'$ whose likelihood ratio has an
atomless law under $P'$ has the same region as (i) with $g$ its quantile function,
because a dominated region is determined by the law of its likelihood ratio (see the
finite condition below). Equal complete difficulty at any such level therefore leaves
the audit sign unidentified.

\emph{Construction of $U$.} Let $F_\eta$ be the distribution function of $\eta$ under $P$
and $F_\eta(t-)$ its left limit. The level sets $L_k=\{\eta=c_k\}$ of positive mass are
countable. Each normalized restriction of $P$ to $L_k$ is an atomless Borel
probability on a standard Borel space, so by the measure isomorphism theorem
\citep[Theorem~17.41]{kechris1995} there is a Borel $W_k:L_k\to[0,1]$ pushing it
to Lebesgue measure. Put $W=W_k$ on $L_k$, $W=0$ elsewhere, and
\[
 U=F_\eta(\eta-)+W\,\{F_\eta(\eta)-F_\eta(\eta-)\}.
\]
Given $\eta$, $W$ is uniform on each $L_k$ and irrelevant elsewhere, so $U$ has the
law of the distributional transform and is uniform
\citep{rueschendorf2009distributional}. If $\eta(x)<\eta(x')$ then
$U(x)\le F_\eta(\eta(x))\le F_\eta(\eta(x')-)\le U(x')$.

\emph{Proof.} (i) For a randomized test $\phi$ let $\chi=\mathbb E_P[\phi\mid U]$,
a measurable function of $U$ with values in $[0,1]$. Its class probabilities under
$(P,Q_+)$ are $(\int_0^1\chi,\int_0^1\chi g)$, and every measurable
$\chi:(0,1)\to[0,1]$ arises from the test $\chi(U)$. Under $(P,Q_-)$ the pair is
$(\int_0^1\chi,\int_0^1\chi(u)g(1-u)\,du)$, and $v=1-u$ maps one set of test
functions bijectively onto the other. (ii) $U$ is atomless under $P$, hence under
$E,C\ll P$, so independent $X^+\sim E$ and $X^-\sim C$ tie in $U$ with probability
zero. When $\eta(X^+)\ne\eta(X^-)$, $U$ orders the pair as $\eta$ does, and $\eta$ is
an optimal score. When both lie in one $L_k$, $dE/dP$ and $dC/dP$ are constant there,
so the pair is conditionally i.i.d. from $P$ restricted to $L_k$ and
$U(X^+)>U(X^-)$ with probability $\tfrac12$, matching the tie credit. Common
values of $\eta$ carrying no mass have probability zero. Hence
$A(g(U),E,C)=A(\eta,E,C)=A^*$. As $g$ is strictly increasing, $g(1-U)$ is a
strictly decreasing function of $g(U)$, and tie-aware AUCs of reversed scores sum
to one. $A^*>\tfrac12$ because $\eta$ is not constant. (iii) $\{U>1-b\}$ has pool
mass $b$, contains $\{\eta>h\}$ and lies in $\{\eta\ge h\}$ for the cutoff level $h$.
The optimality argument of Result~1f needs only this, not how the tied level is split,
because $\eta$ is constant there. $\{U<b\}$ is the corresponding minimizer.

\paragraph{Result 1d on finite pools: an exact criterion including posterior ties.}
\label{res:finite-ties}
Let the pool put mass $m_i>0$ on item $i\in\{1,\ldots,k\}$, with
$\sum_i m_i=1$, posterior error probabilities $\eta_i\in[0,1]$, and
$\pi=\sum_i m_i\eta_i\in(0,1)$. The error and correct laws have masses
$e_i=m_i\eta_i/\pi$ and $c_i=m_i(1-\eta_i)/(1-\pi)$.
Let $L_1,\ldots,L_r$ be the sets of items at the distinct posterior levels,
listed in increasing order. Put
\[
 M_\ell=\sum_{i\in L_\ell}m_i,\qquad
 S_0=0,\quad S_\ell=\sum_{h=1}^{\ell}M_h,\qquad
 \mathcal B=\{S_\ell,1-S_\ell:0\le\ell\le r\}.
\]
Write the distinct elements of $\mathcal B$ in increasing order as
$t_0,\ldots,t_J$, where $t_0=0$ and $t_J=1$, and define interval masses
$\omega_j=t_j-t_{j-1}>0$. These cut points refine both the increasing and
decreasing posterior-level mass intervals. Let
$\mathcal J_\ell=\{j:S_{\ell-1}\le t_{j-1}<t_j\le S_\ell\}$.

There exist auxiliaries $Q_+,Q_-\ll P$ with identical complete testing regions
whose density-ratio scores attain $A^*$ and $1-A^*$ if and only if, for every
$\ell$, the items in $L_\ell$ admit a partition into sets
$(L_{\ell j})_{j\in\mathcal J_\ell}$ such that
\begin{equation}
 \sum_{i\in L_{\ell j}}m_i=\omega_j
 \quad\text{for every }j\in\mathcal J_\ell.
 \label{eq:finite-tie-partition}
\end{equation}
Items are indivisible: this condition permits grouping items with the same
posterior, but not splitting their pool masses. For $r=1$ the target is constant,
the condition holds trivially and both audit AUCs equal $1/2$.

\emph{Necessity.} A dominated binary testing region determines, and is determined by,
the distribution of its likelihood ratio under the pool \citep{reid2011information}. On a finite
pool its upper boundary is the Neyman--Pearson curve, with slopes equal to ratio
values and horizontal extents equal to their pool masses. Let the two ratio
scores have the same such law. By \eqref{eq:optimal-boundary}, an optimal score
strictly orders items with unequal posteriors and may order a posterior tie
arbitrarily. Reversing a score maps its AUC $a$ to $1-a$, so a score attaining
$1-A^*$ is exactly the reversal of such a score and strictly reverses unequal
posteriors. Thus every $S_\ell$ is a cumulative mass boundary of the increasing
score's law. Every $1-S_\ell$ is a boundary of the decreasing score's law, hence
also of their common law. Grouping consecutive ratio levels between the cut
points in $\mathcal B$ produces sets of mass $\omega_j$. No item is split and
no set crosses a posterior-level boundary, yielding
\eqref{eq:finite-tie-partition}.

\emph{Sufficiency and construction.} Reflection preserves $\mathcal B$, so
$\omega_j=\omega_{J+1-j}$. Choose positive, strictly increasing values $v_1,\ldots,v_J$ satisfying
$\sum_j\omega_jv_j=1$, for example
$v_j=j/\sum_{h=1}^J h\omega_h$. For $i\in L_{\ell j}$ set
\[
 \frac{dQ_+}{dP}(i)=v_j,\qquad
 \frac{dQ_-}{dP}(i)=v_{J+1-j}.
\]
Both ratios have the same distribution under $P$, assigning mass $\omega_j$ to $v_j$, and
both integrate to one. Across unequal posterior levels they strictly increase
and strictly decrease, respectively. They therefore attain the oracle and
reversed audit AUCs. Their score ties stay inside posterior levels, so randomized
inspection at a cutoff also attains the maximum and minimum precision of
Result~1f at every pool-mass budget.

\emph{Distinct-posterior corollary.} If every $L_\ell$ is a singleton, no
additional cut can split its mass. The criterion reduces to
$\{S_\ell\}_\ell=\{1-S_\ell\}_\ell$, equivalently
$m_i=m_{k+1-i}$ for all $i$ when items are listed by increasing posterior.
This recovers the symmetric-profile criterion and its uniform-pool special case.
With ties the criterion is strictly more general. For masses $(1/4,1/4,1/2)$
and posteriors $(1/4,1/4,3/4)$, the ratios $(2/3,2/3,4/3)$ and
$(4/3,4/3,2/3)$ share a testing region and have audit AUCs $3/4$ and $1/4$.
The individual mass profile is not symmetric in any posterior-respecting order.
Conversely, masses $(2/5,3/10,3/10)$ with a lower posterior on the first item
require splitting the two higher-posterior items into masses $1/5$ and $2/5$,
which is impossible. Posterior ties alone do not ensure feasibility.

\paragraph{Computational corollary: exact finite feasibility is NP-complete.}
\label{cor:finite-complexity}
Given positive rational masses and rational posteriors in binary encoding,
deciding whether the pair in Result~1d exists is NP-complete, even with two
posterior levels. Membership in NP follows from
\eqref{eq:finite-tie-partition}: a certificate assigns each item to one of at
most $2r-1$ intervals, and its level membership and rational mass sums can be
checked in polynomial time. To prove NP-hardness, take positive integers
$a_1,\ldots,a_n$ from \textsc{Partition}, with $W=\sum_i a_i$.
Create one item with mass $1/3$ and posterior $1/4$, and $n$ items with masses
$2a_i/(3W)$ and posterior $3/4$. The prevalence is $7/12$, so this is an
admissible fixed target. The cut set is $\{0,1/3,2/3,1\}$. The lower-posterior
item fills one interval, while the higher-posterior items must split into two
sets of mass $1/3$. This is equivalent to a subset of the integers summing to
$W/2$. The construction has polynomial encoding length, completing the reduction
from the classical NP-complete problem \citep{karp1972}.
This concerns exact auxiliary-pair existence with the target supplied. It is
not a hardness result for neural training, approximation, or label acquisition.
The reduction establishes NP-hardness in the ordinary sense only. With two
posterior levels, after scaling to integer masses, feasibility is a subset-sum
instance, so it admits a pseudo-polynomial dynamic program and is not strongly
NP-hard unless $\mathrm{P}=\mathrm{NP}$. Whether feasibility is strongly NP-hard
when the number of posterior levels is unrestricted is left open.

\emph{Scope.} The distributional transform and measure isomorphism theorem are cited above.
Increasing and decreasing rearrangements are also classical \citep{puccetti2015extremal}. The contribution is the consequence for latent audits: complete binary
testing information does not identify alignment with the error ranking on any
atomless pool, at any continuous difficulty level. The construction uses $\eta$,
so it is an existence result and not a label-free selection rule. It does not
preserve feature geometry, optimization or a restricted model class. Exact symbolic
checks use a non-uniform pool whose posterior has two tied levels and a continuous
region and is not monotone in the item. They verify uniformity of $U$, equal
Neyman--Pearson curves at two difficulty levels, audit AUCs $A^*$ and $1-A^*$ and the
budget extremes, with an independent grid integration. Finite checks compare the mass-partition criterion with every score weak order
on small rational pools, including ties. They independently verify the convex
hulls of deterministic tests, audit AUCs and budget extrema. Integer subset
enumeration checks the computational reduction. These checks exercise the proofs
and do not establish their universal claims. The earlier special case
$g(u)=1+\delta(2u-1)$ with $p(x)=2x$, $dE/dP=1+\eta(2x^2-1)$ and $\pi=\tfrac12$,
where $U=x^2$, is checked separately by independent integration.

\paragraph{Result 1e: equal AUC, total variation and Pearson divergence for any pool.}
\label{res:arbitrary-hardness}
Fix a probability law $P=\pi E+(1-\pi)C$, with $0<\pi<1$. $E$ and $C$ are
respectively the error and correct-item laws and are held fixed. No uniformity,
continuity or finite-support assumption is needed. Write $a=dE/dP$, which exists
because $E\ll P$, and choose the version satisfying $0\le a\le1/\pi$.
The posterior error probability is $\eta=\pi a$. Define
\[
 z(x)=\eta(x)-\pi,\qquad Z=z(X),\quad Z'=z(X'),\qquad X,X'\overset{\mathrm{iid}}\sim P.
\]
Thus $Z,Z'$ are scalar transformed scores, not items sampled from the pool.
They satisfy $\mathbb E Z=0$ and $|Z|\le\max(\pi,1-\pi)$.
For $0<t<1/\max(\pi,1-\pi)$ define probability laws $Q_+,Q_-$ by
\begin{equation}
 r_\pm(x):=\frac{dQ_\pm}{dP}(x)=1\pm t z(x).
 \label{eq:arbitrary-hardness-construction}
\end{equation}
Both derivatives are strictly positive and integrate to one. On a common density
space this says $q_\pm=p(1\pm tz)$. Since $\eta$ is strictly increasing in the
extended likelihood ratio $a/(dC/dP)$, with ratio $+\infty$ and posterior
$\eta=1$ where only $E$ has mass,
$r_+$ has the oracle comparisons and ties, and $r_-$ reverses every strict comparison.
Consequently their audit AUCs are $A^*$ and $1-A^*$, where
$A^*=\sup_s\mathrm{AUC}(s,E,C)$. If $E=C$, both scores are constant and $A^*=1/2$.

Define $\mathrm{AUC}_{\mathrm{ctr}}^*(P,Q)=\sup_s\mathrm{AUC}(s,Q,P)$:
auxiliary draws are the positive class in this training comparison, whereas errors
are the positive class in the audit comparison. Then
\begin{align}
 \mathrm{AUC}_{\mathrm{ctr}}^*(P,Q_\pm)
 &=\tfrac12+\tfrac{t}{4}\mathbb E|Z-Z'|,\label{eq:arbitrary-hardness-auc}\\
 \mathrm{TV}(Q_\pm,P)&=\tfrac{t}{2}\mathbb E|Z|,\qquad
 \chi^2(Q_\pm\Vert P)=t^2\mathbb E Z^2.\label{eq:arbitrary-hardness-distances}
\end{align}
Here $\mathrm{TV}(Q,P)=\tfrac12\int|dQ/dP-1|\,dP$ and
$\chi^2(Q\Vert P)=\int(dQ/dP-1)^2\,dP$ for $Q\ll P$.
Equal-prior optimal classification accuracy is
$[1+\mathrm{TV}(Q,P)]/2$, so it also agrees for the two auxiliaries.

\emph{Proof of the training AUC identity, including ties.}
For any density ratio $r=dQ/dP$, put
$H(u,v)=\mathbf1[u>v]+\tfrac12\mathbf1[u=v]$. Likelihood-ratio optimality gives
$A=\mathbb E[r(X)H(r(X),r(X'))]$, with expectation under $P\otimes P$.
Exchange $X,X'$ and use $H(u,v)+H(v,u)=1$ to obtain
\[
 2A=\mathbb E\max\{r(X),r(X')\}
 =1+\tfrac12\mathbb E|r(X)-r(X')|.
\]
Substitute $r=r_\pm$ to prove \eqref{eq:arbitrary-hardness-auc}.
The two distance identities follow directly by substitution, and the audit reversal
follows because the two comparison kernels sum to one even at ties.

\emph{Scope.} This is an existence result using the latent posterior, not an
implementable way to select auxiliaries without error information. It covers pools with
atoms, where the complete-region form of Result~1d can fail. It equates the
three specified population summaries, not the complete testing region, other
$f$-divergences, finite-model performance or optimization. For example, unequal
third moments of $Z$ can separate other divergence summaries. Result~1d retains the
stronger testing-region equivalence under its own assumptions.

\paragraph{Result 1f: equal hardness and opposite inspection-budget optima.}
\label{res:budget-optima}
Retain $P=\pi E+(1-\pi)C$ and the auxiliaries of Result~1e. An inspection rule
$u:\mathcal X\to[0,1]$ gives the probability of inspecting each item. For an
expected pool fraction $b\in(0,1)$, require $\mathbb E_P u=b$ and define
\begin{equation}
 \operatorname{Prec}_b(u)=\frac{\pi\mathbb E_E u}{b}
 =\frac{\mathbb E_P[\eta u]}{b},\qquad \eta=\pi\frac{dE}{dP}.
 \label{eq:budget-precision}
\end{equation}
This is the error probability conditional on inspection, not an assertion about
the expected ratio from a finite random number of inspections.

\emph{Proof.} Choose a threshold $h$ satisfying $P(\eta>h)\le b\le P(\eta\ge h)$ and put
\[
 u^*(x)=\mathbf1[\eta(x)>h]+\gamma\mathbf1[\eta(x)=h],\qquad
 \gamma=\frac{b-P(\eta>h)}{P(\eta=h)}
\]
when $P(\eta=h)>0$. When that mass is zero, set $\gamma=0$.
Such a threshold exists because $\eta\in[0,1]$. For any feasible $u$,
\[
 b\{\operatorname{Prec}_b(u^*)-\operatorname{Prec}_b(u)\}
 =\mathbb E_P[(\eta-h)(u^*-u)]\ge0.
\]
The constant term cancels because both rules have budget $b$. The integrand is
nonnegative both above and below the threshold and zero on its boundary.
Thresholding the smallest posterior values instead gives the minimum by the same
argument with the sign reversed. Thus thresholding $r_+=dQ_+/dP$ from the top
maximizes precision and thresholding $r_-=dQ_-/dP$ from the top minimizes it, for
every budget $b$, while their training-hardness summaries agree. Ties need not
produce a strict performance gap. The maximum and minimum precision do not in
general sum to one, unlike reversed-score AUCs.

\emph{Finite pools.} For the uniform law on a fixed pool of $N$ items and an integer inspection
count $K$, take $b=K/N$ and select exactly $K$ items, randomizing uniformly within
a cutoff tie if necessary. Formula~\eqref{eq:budget-precision} then equals expected
precision at that fixed count. A reported P@5\% additionally uses its declared
rounding and tie convention. This connects the population ordering to budgeted
auditing without identifying a fitted neural score with the population ratio.

\paragraph{Minimax consequence of non-identification.}
For fixed $P$, $Q$ and known $0<\pi<1$, let
$\mathcal D(P,\pi)=\{(E,C):P=\pi E+(1-\pi)C\}$.
An auditor $\mathcal A$ using only these observables and independent randomness
outputs a measurable score. Then
\[
 \sup_{\mathcal A}\inf_{(E,C)\in\mathcal D(P,\pi)}
 \mathbb E_{\mathcal A} A(\mathcal A(P,Q,\pi),E,C)=\tfrac12.
\]
A constant score guarantees one half. Conversely, the admissible decomposition
$E=C=P$ gives one half to every score, including randomized scores, by exchanging
the independent pair and crediting ties by one half. This elementary minimax statement permits an uninformative target.
The next result excludes that case with two separated worlds and quantifies finite-label regret.

\paragraph{Result 1g: a separated ambiguity and a finite-annotation lower bound.}
\label{res:annotation-lower}
The identification obstruction need not rely on error and correct laws becoming
identical. Fix $0<\pi<1$ and $0<a<\min(\pi,1-\pi)$. Let the pool $P$ be uniform
on $\{-1,+1\}$, and define two joint laws $D_\sigma$ for an item $X$ and its error
indicator $Y$, indexed by $\sigma\in\{-1,+1\}$, through
\[
 \Pr_{D_\sigma}(Y=1\mid X=x)=\eta_\sigma(x)=\pi+\sigma ax.
\]
Both laws have pool $P$ and prevalence $\pi$. Their class-conditional masses are
\[
 E_\sigma(x)=\frac{\pi+\sigma ax}{2\pi},\qquad
 C_\sigma(x)=\frac{1-\pi-\sigma ax}{2(1-\pi)}.
\]
These are strictly positive probability laws. Write
$\kappa=a/[4\pi(1-\pi)]>0$. The oracle AUC is $1/2+\kappa$ in both worlds,
but its strict ordering reverses between them.
Suppose an auditor receives $n\ge0$ i.i.d. annotated pairs from $D_\sigma$ and
outputs an arbitrary, possibly randomized score $\widehat s$. It may additionally
know $P,\pi$, a fixed auxiliary $Q$, and unlimited independent samples from $P$
and $Q$, whose laws are the same in both worlds. Define expected audit regret
using fresh independent class draws after fitting. Then
\begin{align}
 \max_{\sigma\in\{-1,+1\}}\mathbb E_{D_\sigma^n}\mathcal R_\sigma(\widehat s)
 &\ge\kappa\{1-\mathrm{TV}(D_+^n,D_-^n)\}\label{eq:annotation-lower-tv}\\
 &\ge\kappa\max\{0,1-\sqrt{nK/2}\},\qquad
 K=a\log\frac{(\pi+a)(1-\pi+a)}{(\pi-a)(1-\pi-a)}.
 \label{eq:annotation-lower}
\end{align}
For $n=0$, the minimax regret over these two separated worlds is exactly
$\kappa$, attained by a constant score. Thus unlimited contrastive observations
cannot eliminate this positive ambiguity without target-label information.

\emph{Proof.} Let $v=\operatorname{sign}(s(+1)-s(-1))\in\{-1,0,1\}$.
Direct half-tie AUC evaluation gives
$A(s,E_\sigma,C_\sigma)=1/2+\sigma\kappa v$, so
$\mathcal R_\sigma(s)=\kappa(1-\sigma v)$.
Map the fitted score to a randomized test choosing world $+$ with probability
$(1+v)/2$, conditional also on any fitting randomness. Its two error probabilities
sum to at least $1-\mathrm{TV}(D_+^n,D_-^n)$: integrating the smaller of the two
sample likelihoods gives that minimum. The sum of the two expected regrets is
$2\kappa$ times that testing-error sum. Their maximum is at least their average,
which proves the first inequality. Independent observations having identical
laws in the two worlds do not change the total variation distance.
For the second inequality, the KL divergence of one annotated pair is
\[
 \mathrm{KL}(D_+\Vert D_-)
 =\tfrac12\{\mathrm{kl}(\pi+a,\pi-a)+\mathrm{kl}(\pi-a,\pi+a)\}=K,
\]
where $\mathrm{kl}(u,v)=u\log(u/v)+(1-u)\log[(1-u)/(1-v)]$ is Bernoulli KL.
Independence gives product KL $nK$. For completeness, the finite-space log-sum
inequality reduces KL to the Bernoulli KL of an event attaining total variation.
For fixed $v$, the second derivative of $\mathrm{kl}(u,v)$ with respect to $u$
is $1/[u(1-u)]\ge4$. Its value and first derivative at $u=v$ are zero, so
$\mathrm{kl}(u,v)\ge2(u-v)^2$. Hence TV is at most $\sqrt{nK/2}$.
The constant score has AUC $1/2$ in both worlds, proving attainment when $n=0$.

\emph{Adaptive annotation.} The bound extends to active label acquisition. At each
of $n$ steps the auditor may, as a function of all earlier observations and
independent randomness, reveal the label of a chosen item, reveal the label of a
fresh pool draw, or receive a fresh draw from the error class or from the correct
class. Let $H^\sigma_n$ be the law of the complete history. The query rule is the
same in both worlds, so by the chain rule for KL divergence
$\mathrm{KL}(H^+_n\Vert H^-_n)\le nK_{\mathrm{ad}}$, where
\[
 K_{\mathrm{ad}}=\max\left\{\mathrm{kl}(\pi+a,\pi-a),\ \mathrm{kl}(\pi-a,\pi+a),\
 \frac a\pi\log\frac{\pi+a}{\pi-a},\ \frac a{1-\pi}\log\frac{1-\pi+a}{1-\pi-a}\right\}
\]
bounds the conditional divergence of any single observation: the labels of the two
items and the item drawn from each class. A fresh pool label contributes their
average $K$. Replacing $D^n_\sigma$ by $H^\sigma_n$ in the testing argument gives
\[
 \max_{\sigma}\mathbb E_{H^\sigma_n}\mathcal R_\sigma(\widehat s)
 \ge\kappa\{1-\mathrm{TV}(H^+_n,H^-_n)\}
 \ge\kappa\max\{0,1-\sqrt{nK_{\mathrm{ad}}/2}\}.
\]
Adaptive and class-conditional queries can separate the worlds faster than
i.i.d. labels, but no query rule exceeds this information budget. An exact dynamic
program over every deterministic adaptive policy with $n\le6$, at four settings of
$(\pi,a)$, confirms the bound and shows the gain over i.i.d. annotation.

This is an explicit audit-regret specialization of classical two-point testing
lower bounds \citep{tsybakov2009}, not a new testing inequality. It supplies a
nonzero separation and a finite-label dependence to the identification witness,
under i.i.d. or adaptive annotation, and is not a numerical sample-size certificate
for EMMA.

\subsection{Cell-only AUC and the support witness}

\paragraph{Results 2 and 3: ties and balance.}
For a cell-only score, put
$h_{ab}=\mathbf1[s_a>s_b]+\tfrac12\mathbf1[s_a=s_b]$. Conditioning on both cells gives
\begin{equation}
 \mathrm{AUC}(s)=\sum_{a,b}e_a c_b h_{ab},\qquad h_{ab}+h_{ba}=1.
 \label{eq:cell-auc}
\end{equation}
This includes $h_{aa}=1/2$. If $e=c$, exchanging $a$ and $b$ and adding the two
expressions yields $2\mathrm{AUC}=\sum_{a,b}e_a e_b=1$.

\paragraph{Result 4: exact maximum and efficient computation.}
Using $D_{ab}=e_a c_b-e_b c_a$,
\[
 \mathrm{AUC}(s)-\tfrac12
 =\tfrac12\sum_{a<b}D_{ab}(h_{ab}-h_{ba})
 \le\tfrac12\sum_{a<b}|D_{ab}|=\Lambda.
\]
Ordering by $e_a/c_a$ makes every unequal pair contribute positively and attains the
bound. For zero denominators, use the equivalent score $e_a/(e_a+c_a)$. Cells with
both masses zero are irrelevant. Reversing the order attains $1/2-\Lambda$.
Consequently $0\le\Lambda\le1/2$ and $\Lambda=0$ if and only if $e=c$.
The converse follows by summing $D_{ab}=0$ over $b$, which gives $e_a-c_a=0$.
With $\mathrm{TV}(P,Q)=\frac12\sum_i|P_i-Q_i|$,
\[
 \Lambda=\tfrac12\mathrm{TV}(e\otimes c,c\otimes e),
 \qquad (e\otimes c)_{ab}=e_a c_b.
\]
This is the categorical maximum of \citet[Observation~3]{chen2021featurecross}.

\emph{Computation.} Sort cells in ascending order of $e_a/(e_a+c_a)$ and define prefix
masses $E_{<j}=\sum_{i<j}e_i$ and $C_{<j}=\sum_{i<j}c_i$. Then
\begin{equation}
 \Lambda=\tfrac12\sum_{j=1}^k(e_j C_{<j}-c_j E_{<j}).
 \label{eq:lambda-prefix}
\end{equation}
Sorting costs $O(k\log k)$ and the prefix pass costs $O(k)$.

\paragraph{Result 4a: refinement.}
If $T=f(T')$ for some function $f$, every score based on $T$ is also based on $T'$.
Taking the maximum AUC over these nested score classes proves
$\Lambda(T')\ge\Lambda(T)$. A bound on a fine map bounds its coarsenings. A bound on
bins of a continuous score bounds only scores constant on those bins unless the
partition preserves the original score exactly.

\paragraph{Result 4b: stability and a finite-sample population certificate.}
\label{res:lambda-certificate}
For probability vectors $e,c,e',c'$ on the same $k$ cells,
\begin{equation}
 |\Lambda(e,c)-\Lambda(e',c')|
 \le\mathrm{TV}(e,e')+\mathrm{TV}(c,c').
 \label{eq:lambda-lipschitz}
\end{equation}
Indeed, the reverse triangle inequality applied to
$2\Lambda(e,c)=\mathrm{TV}(e\otimes c,c\otimes e)$ bounds its change by
$\mathrm{TV}(e\otimes c,e'\otimes c')+
\mathrm{TV}(c\otimes e,c'\otimes e')$.
Each product distance is at most
$\mathrm{TV}(e,e')+\mathrm{TV}(c,c')$, by inserting an intermediate product
and using $\mathrm{TV}(u\otimes v,u'\otimes v)=\mathrm{TV}(u,u')$.
Dividing by two proves the claim, including boundary cells with zero mass.

\emph{Finite-sample certificate.} Now fix the cell map before observing the evaluation sample. Suppose each class
supplies $n_y\ge1$ independent, identically distributed, unweighted observations,
with cell laws $e$ for $y=1$ and $c$ for $y=0$. Let $\widehat e,\widehat c$ be
relative counts, $0<\beta<1$ the desired failure probability, and define
\begin{align}
 b(k,n,\beta)&=\min\left\{1,
 \sqrt{\frac{k\log 2+\log(2/\beta)}{2n}}\right\},\label{eq:lambda-radius-b}\\
 r(k,n_1,n_0,\beta)&=\min\{\tfrac12,
 b(k,n_1,\beta)+b(k,n_0,\beta)\}.
 \label{eq:lambda-radius}
\end{align}
Then, with $\widehat\Lambda=\Lambda(\widehat e,\widehat c)$,
\begin{equation}
 \Pr\{|\widehat\Lambda-\Lambda(e,c)|\le r(k,n_1,n_0,\beta)\}\ge1-\beta.
 \label{eq:lambda-certificate}
\end{equation}
The confidence set is
$[\widehat\Lambda-r,\widehat\Lambda+r]\cap[0,1/2]$.

\emph{Concentration proof.} For any class law $u$ on $k$ cells,
$\mathrm{TV}(\widehat u,u)=\max_{A\subseteq\{1,\ldots,k\}}
[\widehat u(A)-u(A)]$. For a fixed subset $A$, the empirical mass is an average
of independent indicators. The bounded-variable exponential moment inequality
$\mathbb E e^{v(B-\mathbb EB)}\le e^{v^2/8}$ for $0\le B\le1$, followed by
exponential Markov and minimization in $v$, gives
$\Pr(\widehat u(A)-u(A)>s)\le e^{-2ns^2}$.
A union bound over $2^k$ subsets gives $2^k e^{-2ns^2}$.
Allocate failure probability $\beta/2$ to each class, then apply
\eqref{eq:lambda-lipschitz}. Clipping uses $\mathrm{TV}\le1$ and
$|\widehat\Lambda-\Lambda|\le1/2$. For $k=1$, both diagnostics are identically
zero and radius zero is available.

\emph{Scope.} This certificate can be vacuous for many cells or small classes. It applies to
the plug-in statistic, not the cross-fit estimator. Random class counts may be
conditioned on when sampling is i.i.d. from the mixture. A map learned on independent
training data may likewise be conditioned on. Nominal calibration weights, effective
sample counts, document dependence and maps chosen using the same evaluation labels
do not satisfy this statement without additional arguments.

\paragraph{Result 3a: an empirical support floor.}
This bounds $\Lambda$ from below, so it is stated after Result~4, which defines $\Lambda$.
Let $u_e=\sum_{a:c_a=0}e_a$ and $u_c=\sum_{a:e_a=0}c_a$. The score
$s_a=\mathbf1[c_a=0]$ ranks error-only cells above every correct item, while all remaining
comparisons tie. Its AUC is $u_e+(1-u_e)/2=1/2+u_e/2$. The score
$-\mathbf1[e_a=0]$ supplies the other witness. Hence
\begin{equation}
 \Lambda(e,c)\ge\tfrac12\max(u_e,u_c).
 \label{eq:support-floor}
\end{equation}

\emph{Scope.} Applied to empirical counts, this statement concerns the empirical distributions.
Sampling zeros need not be population zeros. On the CAGED FB15k-237 signature map,
$u=\RepairU$ yields an indicator AUC of $\RepairIndicatorAuc$, beside the type prior's
$\PriorAucPublished$ measured at its own resolution.

\emph{Selected sets.} For a finite candidate pool, let $A$ candidates lie on signatures attested in the
correct class and require a selected set of $N$ distinct anomalies. Any such set contains
at least $\max(0,N-A)$ unattested candidates, giving
\[
 \Lambda_{\mathrm{selected}}\ge\tfrac12\max(0,1-A/N).
\]
This is a restriction on that candidate pool and required count. It does not rule out
generating more candidates. Here $\RepairAttested\%$ are attested, so replenishing
attested candidates costs approximately thirteen times as many draws. That estimate alone
does not guarantee matching every cell marginal.

\subsection{Fidelity and ranking regret}

\paragraph{Result 5: global bound.}
Assume $p_{\mathrm{err}}$ and $q_\theta$ are strictly positive $P$-almost surely,
so the following scores and their differences are finite on both audit classes.
Let $d^*=\log(p_{\mathrm{err}}/p)$, $d_\theta=\log(q_\theta/p)$ and
$\delta= d_\theta-d^*=\log(q_\theta/p_{\mathrm{err}})$, with
$\varepsilon=\sup_x|\delta(x)|<\infty$. Then
\begin{equation}
 0\le\mathcal R_\theta:=\mathrm{AUC}(d^*)-\mathrm{AUC}(d_\theta)
 \le\Pr(0\le M\le2\varepsilon),\qquad
 M=d^*(X^+)-d^*(X^-).
 \label{eq:regret-full}
\end{equation}
Here and below $X^+$ and $X^-$ are independent draws from the error and correct
classes. \emph{Proof.} The lower bound is likelihood-ratio optimality. For the upper bound,
$|\delta(X^+)-\delta(X^-)|\le2\varepsilon$, so a strictly positive oracle margin can
lose comparison credit only inside the stated band. A negative oracle margin cannot
lose credit. An oracle tie is included by the closed lower endpoint. Each pair loses
at most one unit of credit. Integrating proves the bound. At $\varepsilon=0$ the two
scores coincide and regret is zero, although the displayed band may contain oracle ties.

\paragraph{Result 5a: local bound.}
For any measurable set $B$, set $\varepsilon_B=\sup_{x\in B}|\delta(x)|$. Charging
pairs with an endpoint outside $B$ in full and using the previous argument inside it gives
\begin{equation}
 \mathcal R_\theta\le P_{\mathrm{err}}(B^c)+P_{\mathrm{pos}}(B^c)
 +\Pr(X^+,X^-\in B,\ 0\le M\le2\varepsilon_B).
 \label{eq:local-regret}
\end{equation}
The first two terms use a union bound. Every choice of $B$ is valid, so an infimum over
candidate sets remains a population bound. Replacing unknown masses and margins by
estimates does not itself provide a confidence guarantee.

\paragraph{Result 5b: removing guaranteed within-cell ties.}
Assume \emph{both} $d^*$ and $d_\theta$ are constant on every cell of $T$. All diagonal
pairs then receive half credit under both scores, while the band in
\eqref{eq:regret-full} counts them. Therefore
\begin{equation}
 \mathcal R_\theta\le\Pr(0\le M\le2\varepsilon)-\sum_a e_a c_a.
 \label{eq:diagonal-regret}
\end{equation}
For the local version, if $B$ is a union of cells, subtract only
$\sum_{a:\,T^{-1}(a)\subseteq B}e_a c_a$ from \eqref{eq:local-regret}.
A cell-constant \emph{tilt} is insufficient: take one coarse cell containing two items,
$p_{\mathrm{pos}}=(0.8,0.2)$, $p_{\mathrm{err}}=(0.2,0.8)$, $\pi=1/2$, and
$q_\theta=q_0=(0.8,0.2)$. The correction is constant, but the oracle is not.
Regret is $0.60$, the global band is $0.96$, and subtracting the coarse diagonal
$1$ gives the invalid value $-0.04$. Singleton cells have diagonal $0.32$ and restore
validity. Our measured bound concerns the cell-only surrogate where the hypothesis
holds. In a $\AttainTrials$-instance search, the largest ratio of regret to the valid
tightened bound is $\AttainOffdiag\%$, versus $\AttainPlain\%$ for the original band.

\paragraph{Result 5c: average perturbation and pair margins.}
\label{res:average-regret}
Retain the independent audit draws and finite scores of Result~5, but do not assume
a finite supremum error. Define $\Delta=\delta(X^+)-\delta(X^-)$ and
$M=d^*(X^+)-d^*(X^-)$. For every threshold $\tau>0$,
\begin{align}
 0\le\mathcal R_\theta
 &\le\Pr(0\le M\le\tau)+\Pr(|\Delta|>\tau)\label{eq:average-regret}\\
 &\le\Pr(0\le M\le\tau)
 +\frac{\mathbb E_E|\delta(X)|+\mathbb E_C|\delta(X)|}{\tau}.
 \label{eq:l1-regret}
\end{align}
Here $\mathbb E_E$ and $\mathbb E_C$ denote expectations under the error and
correct-item laws. The second bound is useful when both first moments are finite.
If both second moments are finite, an alternative tail term is
\[
 \Pr(|\Delta|>\tau)\le\frac{\mathbb E\Delta^2}{\tau^2},\qquad
 \mathbb E\Delta^2=\operatorname{Var}_E(\delta)+\operatorname{Var}_C(\delta)
 +(\mathbb E_E\delta-\mathbb E_C\delta)^2.
\]
The variance identity uses independence of the two class draws. It is invariant
to adding a common constant to the perturbation, unlike the looser sum of absolute moments.

\emph{Proof.} The fitted margin is $M+\Delta$. If $M>\tau$ and
$|\Delta|\le\tau$, the oracle and fitted comparisons both earn full credit.
If $M<0$, oracle credit is zero and cannot decrease. All possible positive credit
loss is therefore contained in $\{0\le M\le\tau\}\cup\{|\Delta|>\tau\}$,
and each pair loses at most one. Integrate and apply the first- or second-moment
Markov inequality to the tail. The closed margin band includes oracle ties, so the
bound remains valid for discrete distributions. Each upper bound may be clipped
at one and minimized over $\tau>0$. These are population inequalities involving
unknown target margins and perturbations. No new empirical certificate is claimed.
When $|\delta|\le\varepsilon$, taking $\tau=2\varepsilon>0$ recovers Result~5.
At $\varepsilon=0$, the scores coincide and regret is zero directly.

\paragraph{Result 5d: total-variation fidelity and contrastive fitting error.}
\label{res:tv-regret}
Fix $P=\pi E+(1-\pi)C$ with $0<\pi<1$, and any auxiliary probability law $Q\ll P$.
The latter condition means $Q$ assigns no mass to $P$-null sets. It does not require
$Q$ to be a possible mixture component at prevalence $\pi$. Let
\[
 A(s,U,V)=\mathbb E_{X\sim U,\,X'\sim V}
 \left[\mathbf1[s(X)>s(X')]+\tfrac12\mathbf1[s(X)=s(X')]\right]
\]
for independent draws, with $U$ positive and $V$ negative. Scores are measurable,
real-valued and otherwise unrestricted. Set $A^*(U,V)=\sup_v A(v,U,V)$ and define
\[
 d_{\mathrm{TV}}=\mathrm{TV}(E,Q),\qquad
 \epsilon_{\mathrm{ctr}}(s)=A^*(Q,P)-A(s,Q,P)\ge0.
\]
Then the true audit regret of any such score satisfies
\begin{equation}
 0\le\mathcal R(s):=A^*(E,C)-A(s,E,C)
 \le\min\left\{1,\frac{2d_{\mathrm{TV}}+\epsilon_{\mathrm{ctr}}(s)}{1-\pi}\right\}.
 \label{eq:tv-regret}
\end{equation}
In particular, $s_Q=dQ/dP$ attains $A^*(Q,P)$ and has zero contrastive shortfall,
even when $Q$ has zeros. An integrable density ratio is finite $P$-almost surely
and may be assigned any finite value on the remaining null set. Using the ratio
itself avoids requiring finite log scores.

\emph{Proof.} Symmetry with half credit for ties gives $A(s,E,E)=1/2$. By the
mixture identity, for every score,
\begin{equation}
 A(s,E,P)=(1-\pi)A(s,E,C)+\pi/2.
 \label{eq:mixture-auc}
\end{equation}
Taking suprema preserves this affine identity. For fixed $s$, define
\[
 g_s(x)=\mathbb E_{X'\sim P}\left[\mathbf1[s(x)>s(X')]+\tfrac12\mathbf1[s(x)=s(X')]\right].
\]
Since $0\le g_s\le1$, the variational bound for total variation gives
$|A(s,E,P)-A(s,Q,P)|=|\mathbb E_E g_s-\mathbb E_Q g_s|\le d_{\mathrm{TV}}$.
The same bound holds between the two suprema. Consequently
\begin{align*}
 (1-\pi)\mathcal R(s)
 &=A^*(E,P)-A(s,E,P)\\
 &=[A^*(E,P)-A^*(Q,P)]+\epsilon_{\mathrm{ctr}}(s)
   +[A(s,Q,P)-A(s,E,P)]\\
 &\le2d_{\mathrm{TV}}+\epsilon_{\mathrm{ctr}}(s).
\end{align*}
The range of AUC supplies clipping at one. Likelihood-ratio optimality for the
binary problem $(Q,P)$ proves the statement about $s_Q$.

\emph{Interpretation and scope.} Closeness to the true error law and successful
contrastive ranking jointly control audit regret. The shortfall is relative to
the unrestricted population optimum, so it includes representation or model-class
limitations at the stated resolution as well as fitting error. Neither empirical
training AUC nor logistic training loss is that shortfall. Apply all distributions
at a common fixed representation if the score retains only that information.
The bound is conditional on a realized fitted score and does not estimate its
unknown terms, certify the deployed detectors, or require $P-\pi Q$ to be
nonnegative. Its proof is a bounded-loss transfer argument and the mixture AUC
identity, not a claim that total-variation stability is new. Small TV is sufficient,
not necessary: substantially different auxiliaries can preserve the same audit ordering.
The proof uses $E$ and $Q$ only through the bounded comparison functions $g_v$ of measurable
scores $v$. Hence $\mathrm{TV}(E,Q)$ may be replaced throughout by
$d_{\mathcal G}(E,Q)=\sup_v|\mathbb E_E g_v-\mathbb E_Q g_v|=\sup_v|A(v,E,P)-A(v,Q,P)|$, an
integral probability metric over this class with $d_{\mathcal G}\le\mathrm{TV}$. The
fixed-score step is bounded by $d_{\mathcal G}$ directly, and the difference of the two
suprema by the supremum of the differences. This is the form stated as Theorem~2. The
refinement is at most a factor of two: for $v=\mathbf 1_B$, $g_v=1-P(B)/2$ on $B$ and
$(1-P(B))/2$ off it, so $\mathbb E_Eg_v-\mathbb E_Qg_v=\tfrac12[E(B)-Q(B)]$ and
$d_{\mathcal G}\ge\tfrac12\mathrm{TV}(E,Q)$.

\paragraph{Result 5e: conditional fidelity under matched stratum marginals.}
\label{res:conditional-fidelity}
Let $G$ be a finite observed stratum, with $p_g=P(G=g)>0$ and
$0<\pi_g=\Pr(Y=1\mid G=g)<1$. Write $P_g,E_g,C_g$ for the conditional
item laws within stratum $g$, so $P_g=\pi_gE_g+(1-\pi_g)C_g$.
Let $Q_g\ll P_g$ be an auxiliary law within that stratum, and define joint laws
$P(g,dx)=p_gP_g(dx)$ and $Q(g,dx)=p_gQ_g(dx)$ on the disjoint union of strata.
For any measurable real score $s(g,x)$ and fixed weights $\omega_g\ge0$ summing
to one, define conditional audit regret and contrastive shortfall by
\[
 \mathcal R_\omega(s)=\sum_g\omega_g\{A^*(E_g,C_g)-A(s_g,E_g,C_g)\},\qquad
 \epsilon_g(s)=A^*(Q_g,P_g)-A(s_g,Q_g,P_g),
\]
where $s_g(x)=s(g,x)$ and $A$ gives half credit to ties. Then
\begin{equation}
 \mathcal R_\omega(s)\le\sum_g\omega_g
 \min\left\{1,\frac{2\mathrm{TV}(E_g,Q_g)+\epsilon_g(s)}{1-\pi_g}\right\}.
 \label{eq:conditional-fidelity}
\end{equation}
Moreover, $dQ/dP(g,x)=dQ_g/dP_g(x)$. If $Q_g=E_g$ for every stratum, this ratio
is $\eta_g(x)/\pi_g$, where $\eta_g(x)=\Pr(Y=1\mid G=g,X=x)$, and is optimal
for every within-stratum audit simultaneously. This need not be the pooled
oracle ordering because the factors $1/\pi_g$ differ across strata.

\emph{Proof.} Apply Result~5d to each conditional mixture and sum with the
nonnegative weights. Matching joint stratum masses cancels $p_g$ in the density
ratio. Bayes' rule gives $dE_g/dP_g=\eta_g/\pi_g$, proving the ordering claim.
Since strata form disjoint measurable sets, their oracle scores can be combined
into one joint score, so the sum of their optimal AUCs is jointly attainable.
For AUC conditioned on an independent error/correct pair sharing a stratum,
\[
 \omega_g=\frac{E(G=g)C(G=g)}{\sum_hE(G=h)C(G=h)}
 =\frac{p_g^2\pi_g(1-\pi_g)}{\sum_hp_h^2\pi_h(1-\pi_h)}.
\]
This follows by conditioning the independent pair's group probabilities.
The QA experiment uses the empirical analogue, not uniform weights over generators.

\emph{Representation and estimation boundary.} The oracle statement allows the
score to use the stratum. A fitted feature-only head can discard that information
or be misspecified, and its $\epsilon_g$ need not vanish. The inequality still
applies to that head. Neither matching group masses nor high training AUC measures
the unknown conditional fidelity terms. This is a corollary for a specified
conditional target, not a guarantee of unconditional improvement.

\paragraph{Balanced-permutation control.}
In a finite fitting sample of $n$ rows, let stratum $g$ have $n_g$ rows and $e_g>0$
errors. Assign each error auxiliary mass $(n_g/n)/e_g$, and uniformly permute the
labels within each stratum, preserving $e_g$. Row $i$ in stratum $g$ is then
selected with probability $e_g/n_g$. Its expected auxiliary mass is exactly
$(e_g/n_g)(n_g/n)/e_g=1/n$. Consequently
$\mathbb E_{\mathrm{perm}}\widehat Q_{\mathrm{bal,perm}}=\widehat P$ as a
row-indexed empirical law. Applying any fixed feature map preserves this equality.
Unlike unbalanced stratified permutation, this control removes stratum-rate
information in expectation. A single permutation may deviate from that expectation,
and fitting is nonlinear, so no equality of fitted-score expectations is asserted.

\paragraph{Result 5f: transferring an audit across a change of pool.}
\label{res:pool-shift}
Let $P=\pi E+(1-\pi)C$ be the target pool, $0<\pi<1$, and let $P_0$ be the
training-pool law on the same measurable representation. For a training auxiliary
$Q\ll P_0$ and real measurable score $s$, define
$\epsilon_0(s)=A^*(Q,P_0)-A(s,Q,P_0)$. Then
\begin{equation}
 \mathcal R_{\mathrm{target}}(s)\le
 \min\left\{1,\frac{2\mathrm{TV}(E,Q)+2\mathrm{TV}(P,P_0)+\epsilon_0(s)}{1-\pi}\right\}.
 \label{eq:pool-shift-regret}
\end{equation}

\emph{Proof.} The bounded half-tie comparison kernel gives, for every score $v$,
\[
 |A(v,E,P)-A(v,Q,P_0)|
 \le\mathrm{TV}(E,Q)+\mathrm{TV}(P,P_0).
\]
Insert $A(v,Q,P)$ and apply the variational TV bound once to each independent
argument. The bound also holds for the suprema over $v$. Substituting it into
the three-term decomposition in Result~5d and using the target mixture identity
proves \eqref{eq:pool-shift-regret}. Applying the argument within each stratum and
summing proves the corresponding shifted-pool version of Result~5e.

\emph{The pool term is necessary.} Take $\pi=1/2$,
$E=Q=(0.8,0.2)$, $C=(0.2,0.8)$, $P=(0.5,0.5)$ and $P_0=(0.9,0.1)$.
The optimal training score $Q/P_0=(8/9,2)$ reverses the target ordering,
with target AUC $0.2$ against oracle $0.8$, despite perfect error-law fidelity
and zero training contrastive shortfall. Thus a cross-task transfer claim cannot
silently identify its training pool with its target pool. The inequality is a
population transfer statement with unknown discrepancies, not a certificate
obtained by plugging in empirical distributions or training loss.

\subsection{Fitting the tilt and characterizing optimal orderings}

\paragraph{Result 6: fitting objective, derivatives and score identity.}
Let $(x_i,w_i)_{i=1}^m$ be annotated errors with nonnegative weights and positive total
weight, and let $(z_j,v_j)_{j=1}^M$ represent a corruption sample with
$v_j\ge0$ and $\sum_j v_j=1$. For a ridge parameter $\lambda\ge0$, define
\[
 \overline\varphi_{\mathrm{err}}=\frac{\sum_i w_i\varphi(x_i)}{\sum_i w_i},
 \qquad \widehat Z(\theta)=\sum_{j=1}^M v_j e^{\theta^\top\varphi(z_j)},
 \qquad J(\theta)=\log\widehat Z(\theta)
 -\theta^\top\overline\varphi_{\mathrm{err}}+\frac\lambda2\|\theta\|^2.
\]

\emph{Derivatives.} With tilted sample probabilities
$\widetilde v_j=v_j e^{\theta^\top\varphi(z_j)}/\widehat Z(\theta)$,
\begin{align*}
 \nabla J(\theta)&=\sum_j\widetilde v_j\varphi(z_j)
             -\overline\varphi_{\mathrm{err}}+\lambda\theta,\\
 \nabla^2J(\theta)&=\operatorname{Cov}_{\widetilde v}(\varphi)+\lambda I_d.
\end{align*}
Here $I_d$ is the $d$-dimensional identity matrix and the covariance is the weighted
covariance of the feature vectors. The Hessian is positive semidefinite, and positive
definite when $\lambda>0$. Thus a finite stationary point satisfies the penalized
moment equation. For $\lambda=0$ it matches moments exactly, when such a finite
optimizer exists. The finite-sample derivatives above use finite feature vectors
and nonnegative normalized corruption weights. For population derivatives, take
$\theta$ in the interior of the natural parameter domain
$\{\vartheta:Z(\vartheta)<\infty\}$. Finiteness in a neighborhood justifies the
first two derivatives of the log normalizer and their moment/covariance formulas.
A finite normalizer at a boundary point alone is not such a justification.
Under this condition, replace sample expectations by expectations under $q_\theta$. The ridge penalty absorbs $\Shrinkage\%$ of the log-rate spread in our
fit, below the prespecified $\ShrinkCap\%$ cap.

\emph{Cell features.} For one-hot cell features, an unpenalized fit with positive base and error mass in every
cell has $\theta_a=\log(\widehat e_a/q_{0,a})+C$ for an arbitrary common constant $C$.
This explains why a coarse tilt may induce the same ordering as a simple prior.
It is not a general identity with the conditional error rate of each relation.
Finally,
\[
 \log\frac{q_\theta(x)}{q_0(x)}=\theta^\top\varphi(x)-\log Z(\theta)
\]
proves \eqref{eq:correction}. Only the constant can be omitted without changing rankings.
An arbitrary transformation of the base score does not preserve this additive identity.

\paragraph{Results 7 and 7a: sufficient class and exact finite-cell boundary.}
For a positive strictly increasing function $h$ with finite normalizer, choosing
$q\propto p_{\mathrm{pos}}h(\rho)$ makes $q/p_{\mathrm{pos}}$ a strictly increasing
function of $\rho$ and therefore AUC-optimal. This statement contains no prevalence
parameter when the two class-conditional distributions are fixed. It does not imply
the same result for $q/p$ (Result 1a).

The full discrete characterization is the classical likelihood-ratio result
\citep[Proposition~42]{menon2016bipartite}, restated in pair masses. With $w_{ab}=e_a c_b$,
\begin{equation}
 s\text{ is AUC-optimal}\quad\Longleftrightarrow\quad
 \operatorname{sign}(s_a-s_b)=\operatorname{sign}(w_{ab}-w_{ba})
 \quad\text{whenever }w_{ab}\ne w_{ba}.
 \label{eq:optimal-boundary}
\end{equation}

\emph{Proof.} Each unordered pair contributes its larger weight when ordered correctly, its smaller
weight when reversed, and their average when tied. Maximizing every unequal pair proves
both directions. Equal-weight pairs impose no restriction. For example,
$e=(0.5,0.5,0)$ and $c=(0.25,0.25,0.5)$ have likelihood ratios $(2,2,0)$.
Both scores $(2,2,0)$ and $(2,1,0.5)$ attain AUC $0.75$, although the latter separates
equal-ratio cells and is not a function of the ratio alone. The contribution here is the
corruption-design interpretation and checkability on marginals, not a new characterization.

\emph{Budget illustration.} In the simulation of Appendix~\ref{app:sim}, $100$ errors recover the oracle ordering
in $\OrderRecoveryHundred\%$ of runs and $200$ in $\OrderRecoveryTwoHundred\%$.
At those budgets, the 95th percentile log-density errors remain $\EpsPHundred$ and
$\EpsPTwoHundred$. Reaching $\varepsilon<0.25$ at that percentile takes
$\BudgetEpsQuarter$ errors. This illustrates the distinction between recovering an
ordering and accurately estimating every density, under that simulation's assumptions.

\section{Estimators, uncertainty and reporting conventions}
\label{app:estimation}

\paragraph{Weighted counts and AUC.}
For labelled rows $(x_i,y_i,w_i)$ with finite nonnegative weights, define
$W_y=\sum_{i:y_i=y}w_i>0$ and $n_y=\#\{i:y_i=y\}$. Unresolved labels are excluded,
not counted as correct. The empirical marginals and weighted AUC are
\begin{align*}
 \widehat e_a&=\frac{\sum_{i:y_i=1}w_i\mathbf1[T(x_i)=a]}{W_1},&
 \widehat c_a&=\frac{\sum_{i:y_i=0}w_i\mathbf1[T(x_i)=a]}{W_0}.
\end{align*}
\[
 \widehat{\mathrm{AUC}}_w(s)=
 \frac{\sum_{i:y_i=1}\sum_{j:y_j=0}w_iw_j
 \big(\mathbf1[s_i>s_j]+\tfrac12\mathbf1[s_i=s_j]\big)}{W_1W_0}.
\]
Setting all weights to one recovers the ordinary empirical quantities. For our enriched
sheets the weights are nominal calibration weights. They do not reconstruct a known
probability sampling design. The plug-in diagnostic is
$\widehat\Lambda_{\mathrm{plug}}=\Lambda(\widehat e,\widehat c)$.

\paragraph{Cross-fitting.}
For each repetition $r=1,\ldots,R$, split the observations within each class into two
halves. Normalize class weights within each half to obtain
$\widehat e^{(r,j)},\widehat c^{(r,j)}$, $j\in\{1,2\}$, and form
\[
 \widehat D^{(r,j)}_{ab}=\widehat e^{(r,j)}_a\widehat c^{(r,j)}_b
 -\widehat e^{(r,j)}_b\widehat c^{(r,j)}_a .
\]
The reported cross-fitted sensitivity is
\begin{equation}
 \widehat\Lambda_{\mathrm{cf}}=\frac1{4R}\sum_{r=1}^R\sum_{a<b}
 \left[\operatorname{sign}(\widehat D^{(r,1)}_{ab})\widehat D^{(r,2)}_{ab}
 +\operatorname{sign}(\widehat D^{(r,2)}_{ab})\widehat D^{(r,1)}_{ab}\right],
 \label{eq:lambda-crossfit}
\end{equation}
with $\operatorname{sign}(0)=0$ and $R=20$ by default. A sign learned on one half is
evaluated on the other, reducing the plug-in's reuse of noise to choose and measure
an ordering. Incorrect signs attenuate contributions. Repeating splits reduces splitting
variability, not this attenuation. The estimator can be negative near a null and is not
an unbiased estimator or a generally valid lower bound.

\paragraph{Interpretation of the cross-fitted value.}
Call $\widehat\Lambda_{\mathrm{cf}}$ a \emph{cross-fitted pairwise sensitivity statistic}.
\eqref{eq:lambda-crossfit} is well defined for splits carrying positive total weight in
each class in each half, even when individual cells are absent from a fitting half. A half
holding no member of a class has no normalized marginal at all, which is a stronger failure
than the cell-level condition below. It cannot arise for any row we report, since every
reported row has at least two members of each class.

Interpreting the statistic as the performance of a single score requires an additional condition.
Fix a repetition and direction, suppress the index $r$, and write
$\Gamma_{j\to k}=\tfrac12\sum_{a<b}\operatorname{sign}(\widehat D^{(j)}_{ab})
\widehat D^{(k)}_{ab}$ for fitting on half $j$ and evaluating on half $k$, so that $\widehat\Lambda_{\mathrm{cf}}$ is the average of
$\Gamma_{j\to k}$ over both directions of all $R$ repetitions. Result~4's derivation
already puts any cell-only score's AUC in pairwise form, and since
$h_{ab}-h_{ba}=\operatorname{sign}(s_a-s_b)$ it takes the form
\[
 \mathrm{AUC}(s)-\tfrac12=\tfrac12\sum_{a<b}\operatorname{sign}(s_a-s_b)\,D_{ab}.
\]
The fitted cell ratio $t^{(j)}_a=\widehat e^{(j)}_a/(\widehat e^{(j)}_a+\widehat c^{(j)}_a)$
satisfies
\[
 t^{(j)}_a-t^{(j)}_b
 =\frac{\widehat D^{(j)}_{ab}}
 {(\widehat e^{(j)}_a+\widehat c^{(j)}_a)(\widehat e^{(j)}_b+\widehat c^{(j)}_b)},
\]
so $\operatorname{sign}(t^{(j)}_a-t^{(j)}_b)=\operatorname{sign}(\widehat D^{(j)}_{ab})$
whenever both denominators are positive. A cell holding only errors or only correct items in
the fitting half is not a problem: it scores $1$ or $0$. The requirement is
\begin{equation}
 \widehat e^{(k)}_a+\widehat c^{(k)}_a>0
 \quad\Longrightarrow\quad
 \widehat e^{(j)}_a+\widehat c^{(j)}_a>0 ,
 \label{eq:crossfit-coverage}
\end{equation}
for every cell, in every direction. We call this \emph{fitting coverage}. It is a property
of the splits and is unrelated to the two other senses this paper gives ``coverage'': the
support condition $q>0$ $P$-almost surely of \S\ref{sec:theory}, and the interval coverage of
Table~\ref{tab:coverage}. Under it
$\tfrac12+\Gamma_{j\to k}$ is exactly the held-out AUC of the fitting half's ratio order,
and if it holds in both directions of all $R$ repetitions then
$\tfrac12+\widehat\Lambda_{\mathrm{cf}}$ is the \emph{mean of the directional held-out
AUCs}. That mean is not the AUC obtained by pooling every out-of-fold prediction, because
the directions rank by differently fitted scores.

Three qualifications matter. \textbf{Coverage is sufficient but not necessary.} When a cell carries evaluation mass that is absent from the fitting half,
$\widehat D^{(j)}_{ab}=0$ against every partner, so those pairs abstain, and the abstentions
need not be jointly realizable by any scalar score. Take three cells, a fitting half holding
error counts $(10,0,0)$ against correct counts $(0,10,0)$, and an evaluation half holding
$(4,2,4)$ against $(2,5,3)$. The third cell carries evaluation mass and no fitting mass, and
the direction implies $0.58$, which \emph{no} score on three cells attains.
\textbf{The empirical floor does not detect this case.} Pooling those same counts to
$(14,2,4)$ against $(2,15,3)$ gives floor $0$ and plug-in $0.3675$, so \eqref{eq:support-floor}
and \eqref{eq:crossfit-coverage} are separate conditions and neither is a population
guarantee. \textbf{The identity applies to the raw statistic.} Where a negative estimate is
reported as zero, the interpretation does not survive the truncation: two fully covered halves with
opposite class profiles have mean held-out AUC $0.20$ at a raw statistic of $-0.30$, which
truncation would present as $0.50$. Every row we report therefore carries the raw value, the
plug-in, a flag recording whether any truncation was applied, the covered and total direction
counts, and the held-out-AUC interpretation only where it is established. Where it is not, the pairwise statistic
stands alone and $\tfrac12+\widehat\Lambda_{\mathrm{plug}}$ remains the exact maximum for
the supplied rows. Removing offending folds or cells to make \eqref{eq:crossfit-coverage}
pass would change the statistic, and we do not do it.
The numerical checks verify that identity, the condition, both
counterexamples and the agreement of the production estimator with an independent held-out
AUC calculation. The reproduction gate runs it.

\paragraph{Analytic sensitivity scale.}
Away from $D_{ab}=0$, let $S_{ab}=\operatorname{sign}(D_{ab})$, with zero diagonal.
The gradients of the population functional are
\[
 g_e=\tfrac12 S c,\qquad g_c=-\tfrac12 S e.
\]
For independent multinomial samples of sizes $n_1$ and $n_0$, the first-order variance is
\begin{equation}
 V=\frac{\sum_a e_a g_{e,a}^2-(\sum_a e_a g_{e,a})^2}{n_1}
 +\frac{\sum_a c_a g_{c,a}^2-(\sum_a c_a g_{c,a})^2}{n_0}.
 \label{eq:lambda-variance}
\end{equation}
We plug in empirical marginals and use the interval
\[
 \left[\widehat\Lambda_{\mathrm{cf}}-z\sqrt{\widehat V},\ 
 \widehat\Lambda_{\mathrm{cf}}+z\sqrt{\widehat V}\right],
\]
without clipping its endpoints.
The default multiplier is $z=3$, not the usual normal 95\% multiplier. The absolute-value
terms are not differentiable at zero pair differences, and the interval is centered on a
potentially attenuated cross-fitted estimate. Table~\ref{tab:coverage} reports limited
simulation coverage, including undercoverage. This is an analytic sensitivity interval,
not a general 95\% confidence procedure.
For weighted data, the implementation replaces $n_y$ by
\[
 n_{\mathrm{eff},y}=\frac{W_y^2}{\sum_{i:y_i=y}w_i^2}.
\]
This is a Kish approximation and does not repair unknown inclusion probabilities or
within-cluster dependence.

\paragraph{Support reporting and permutation nulls.}
The empirical floor is $F=\tfrac12\max(\widehat u_e,\widehat u_c)$ from
\eqref{eq:support-floor}. If the cross-fitted value is undefined or below a positive
floor, the point summary is declined. Its reported bracket $[F,\widehat\Lambda_{\mathrm{plug}}]$
compares two empirical summaries. It is not a confidence set for a population value.
When the floor is zero, a negative cross-fit value may instead be reported as zero if
the minority observations per cell are at least $20$, the simulated density threshold.
The density flag is reported separately. Neither clearing this diagnostic nor meeting
that threshold certifies accurate estimation.
For the benchmark survey, labels are permuted and the same feature-family and
binary-contrast selection is repeated on each permutation. The 95th percentile of these
null summaries is compared with the observed summary. This is a conditional diagnostic
for the specified search, not a bound on all partial-input models.

\paragraph{Prespecified map families and selection-adjusted permutations.}
Fix a finite family $\mathcal T=\{T_1,\ldots,T_m\}$ before inspecting evaluation
labels, with $m\ge1$, and report every map and its cell count. The population
quantity and its empirical statistic are, respectively,
\[
 \Lambda_{\max}=\max_{1\le j\le m}\Lambda(T_j),\qquad
 S_{\mathrm{plug}}=\max_{1\le j\le m}\widehat\Lambda_{\mathrm{plug}}(T_j),\qquad
 S_{\mathrm{cf}}=\max_{1\le j\le m}\widehat\Lambda_{\mathrm{cf}}(T_j).
\]
The two empirical maxima are different statistics and are not interchangeable below.
Our survey prespecifies the cross-fitted one, so $S_{\mathrm{obs}}=S_{\mathrm{cf}}$ there.
The permutation argument needs only that the choice is fixed in advance and recomputed
identically inside every permutation.
Under the null that labels are exchangeable conditional on the observed features
and class counts, permute the labels and recompute all maps' statistics and their
maximum on each permutation. For $B_{\mathrm{perm}}$ independent uniform label
permutations, let $S_b$ be the recomputed maximum on permutation $b$. The Monte Carlo
permutation $p$-value is
\[
 p_{\mathrm{perm}}=\frac{1+\sum_{b=1}^{B_{\mathrm{perm}}}
 \mathbf1[S_b\ge S_{\mathrm{obs}}]}{B_{\mathrm{perm}}+1}.
\]
Including equality makes ties conservative. Under exchangeability the observed
statistic and the randomized statistics have exchangeable ranks, so this is a
valid, possibly conservative, test of the family null. Any searched binary
contrasts must be included in the same maximum. Any label-dependent fitting or
selection must be repeated inside each permutation. Holding only the observed
winning map fixed does not adjust for selection. Ordinary row permutations are
not justified by clustered or nonexchangeable sampling.

Separately, Result~4b supplies simultaneous population confidence bounds for a
fixed family by replacing $\beta$ with $\beta/m$ in each map's radius. With
probability at least $1-\beta$, all map bounds hold, and
$|S_{\mathrm{plug}}-\Lambda_{\max}|$ is bounded by their largest radius. Result~4b is a
statement about the plug-in, so this bound is for $S_{\mathrm{plug}}$ and does not transfer
to $S_{\mathrm{cf}}$ merely because both summarise the same family. We do not apply it to
the surveyed cross-fitted values. This
confidence statement requires the i.i.d. sampling assumptions of Result~4b.
A permutation null alone is not a confidence interval for $\Lambda_{\max}$.
These formulas formalize the declared-family protocol. They do not introduce new
maps, change frozen survey results, or bound scores outside the declared family.

\paragraph{Bootstrap comparisons and prospective budgets.}
Paired comparisons resample the same evaluation units for both scores and recompute their
AUC difference. The human-sheet ranges are nominal-weight sensitivity summaries.
Re-DocRED resamples evaluation documents and uses the 2.5th and 97.5th percentiles of
paired differences. Its overlapping splits are not independent replications.
A point difference, the mean of bootstrap differences, and the midpoint of a percentile
interval are distinct summaries. The prospective budget curve resamples with replacement
from the fitting errors at \emph{every} budget. Budgets at or above the original error
count are still bootstrap replicates, not newly observed annotations. The resulting
spread is conditional on that finite error pool and does not measure fresh-annotation
variability in either direction. A log-error ratio at a fixed budget is not a
sample-size multiplier.

\subsection{Diagnostic survey and support examples}
\label{app:diagnostic-survey}

A support conflict makes us decline a point summary, as for the sparse full-signature map
with estimate $\DeclinedCrossfit$ and floor $\DeclinedFloor$. Sample splitting alone supplies
no general unbiasedness or coverage guarantee \citep{chernozhukov2018,andrews2009}.
Result~4b gives a potentially vacuous finite-sample bound for the plug-in on a fixed map
under i.i.d.\ unweighted sampling.

Using existing labels and cell keys, we compute $\Lambda$ across
$\LambdaBenchmarkRows$ construction-and-cell-map rows without new annotation
(Appendix~\ref{app:lambda-measured}). Real error processes carry substantial cell structure:
$\widehat\Lambda_{\mathrm{cf}}=\ConllLambda$ on CoNLL++'s hand-corrected labels,
$\LambdaRedocred$ on Re-DocRED's
human-removed triples and $\CoarsenRelation$ on our own annotated claims. Holding graph,
anomaly ratio and seeds fixed and changing only the corruption takes WN18RR from
$\LambdaCagedWn$ to a negative estimate reported as $\LambdaMatchedWn$, and FB15k-237 from
$\LambdaCagedFb$ into $\LambdaMatchedFbBracket$, where the guard declines to report a point.

\paragraph{Artifact-removal constructions and negative cases.}
For NLI, $\PairMnli$ on MNLI \citep{williams2018mnli} falls to $\PairHans$ on its
lexical-overlap counterpart HANS. For fact verification, FEVER's \citep{thorne2018fever}
$\PairFever$ falls to $\PairFeverSymmetric$ on FEVER-Symmetric. The two differ in evidential
value. The scheme is selected on the original benchmark's $\Lambda$
alone, and on HANS it yields one cell, so that zero follows from a constant feature rather
than from a measurement, leaving FEVER-Symmetric the informative collapse on
$\FeverSymmetricN$ rows. Across ANLI's increasingly adversarial rounds R1--R3
\citep{nie2020anli} the decline is not monotone, contrary to the prespecified prediction.
VitaminC \citep{schuster2021vitaminc}, which pairs claims with near-identical supporting and
refuting evidence, falls only partly because its construction changes the claim--evidence
relation, whereas our diagnostic retains claim features (Appendix~\ref{app:vitc}).

\section{A prospective generalization test on summary grounding errors}
\label{app:ragtruth}

\paragraph{Design and isolation.}
We froze a local protocol before downloading RAGTruth \citep{niu2024ragtruth},
then froze the implementation and fitted heads before evaluating its official test
responses. This is a prospective local protocol, not external preregistration.
We retain Summary responses with upstream quality marked good, across all six
generators. A response is an error if it has any annotated hallucination span,
including spans annotated as unsupported but potentially true. The alternative definition omits
those spans. Neither definition is chosen using test outcomes.
Sources with identical normalized text or token-five-gram Jaccard similarity at
least $0.80$ form transitive components. Training responses connected to a test
component are removed. A deterministic source-component hash partitions the
remaining training data into fitting, selection and independent confirmation
roles in proportions $0.60/0.20/0.20$. There are \RagFitGroups{},
\RagSelectGroups{} and \RagConfirmGroups{} development components, respectively.
Three responses fail the upstream quality filter. The official test contains
\RagTestN{} responses in \RagTestGroups{} components, with \RagErrors{} errors.
Source grouping reduces direct leakage but does not establish independence of
related news events.

\paragraph{Fixed representation.}
For a context--response pair $x=(c,r)$, let $\phi(x)\in\mathbb R^{15}$ be a
fixed feature vector. We split both texts at sentence punctuation followed by
whitespace, or at newlines. For each of the first twelve nonempty response
sentences, we retrieve up to three context sentences by cosine similarity of binary
token sets after removing a fixed function-word list. Ties use source position,
and retrieved sentences are concatenated in source order. Frozen
RoBERTa-large-MNLI \citep{roberta2019} evaluates each pair with at most 384 premise tokens, 124
hypothesis tokens and four special tokens. The minimum, mean and maximum of the contradiction, neutral and entailment
probabilities give nine coordinates.
Three further coordinates are $\log(1+\text{count})$ for response tokens, context tokens
and all response sentences. The last three are the fractions of unique response unigrams,
bigrams and numeric tokens absent from the context. Empty denominators give
zero. Lexical tokens are lower-cased Unicode word sequences, distinct from the
model tokenizer's subword tokens used for the 384/124 limits. Numeric tokens
contain at least one digit. The primary representation contains neither generator identity nor human
labels. The model is not fine-tuned here. Its pretraining data may contain the source news. The source groups are held out from
our fitting procedure, but their text may have appeared in pretraining. The release pins data and checkpoint revisions,
model-file hashes, donor identities and all truncation counts.

\paragraph{Empirical laws and fitted scores.}
Let $n$ be the number of fitting responses, $x_i$ their true context--response
pairs, $y_i\in\{0,1\}$ their error labels and $n_e=\sum_{i=1}^n y_i$.
Writing $\delta_x$ for a unit point mass at $x$, the fitted pool and auxiliaries are
\[
 \widehat P=\frac1n\sum_{i=1}^n\delta_{x_i},\qquad
 \widehat Q_m=\frac1{n_e}\sum_{i=1}^n y_i\delta_{x_i},\qquad
 \widehat Q_g=\frac1n\sum_{i=1}^n\delta_{(c_{d(i)},r_i)}.
\]
Here $d(i)$ is a deterministic donor from another source component in the same
generator/news-source stratum. The matched law uses \RagFitErrors{} observed
fitting errors. The generic law keeps each response and replaces its context.
The pool includes errors, with labels hidden from the pool side of the fit.
For dilution parameter $\lambda\in\{0.05,0.10,\ldots,1\}$, define
\[
 \widehat Q_{g,\lambda}=(1-\lambda)\widehat P+\lambda\widehat Q_g .
\]
Mixture weights are exact, without resampling.
Let $z(x)$ denote $\phi(x)$ standardized using only the fitting pool. For each
auxiliary $Q$, the linear score $s_Q(x)=w_Q^\top z(x)+b_Q$ minimizes
\[
 \frac12\mathbb E_{\widehat P}\log(1+e^{w^\top z(X)+b})
 +\frac12\mathbb E_Q\log(1+e^{-w^\top z(X)-b})
 +\frac{0.01}{2}\lVert w\rVert_2^2.
\]
Thus larger scores indicate auxiliary membership and are used to rank errors.
The intercept $b$ is unpenalized. Fits use float64 arithmetic and require gradient
infinity norm at most $10^{-6}$. Each head is fitted once.

\paragraph{Failed hardness confirmation.}
Selection minimizes the absolute difference between the two fitted heads' own
auxiliary-versus-pool AUCs, requiring both to be at least $0.60$ and their
difference at most $0.03$. For a fixed generic head, dilution AUC equals
$1/2+\lambda\{\operatorname{AUC}(Q_g,P)-1/2\}$.
The selected dilution is $\RagSelectedLambda$. Independent confirmation uses
5,000 coupled source-component bootstrap draws. A generic mismatch receives the
product of donor and recipient multiplicities, while true pairs receive their
own component multiplicity. The paired $90\%$ difference interval
$\RagConfirmCI$ lies within $[-0.03,0.03]$, but the matched arm's one-sided
$95\%$ lower AUC bound is $\RagConfirmMatchedLower$, below the required $0.60$
(generic: $\RagConfirmGenericLower$). The prespecified conjunction therefore fails.
No alternative dilution is tried and no matched-hardness test claim is made.
The protocol explicitly retains the primary undiluted comparison after this failure.

\paragraph{Inference and controls.}
The primary statistic is test AUC of $s_{Q_m}$ minus test AUC of $s_{Q_g}$.
AUC gives half credit to tied scores. Its paired percentile interval uses 5,000
valid source-component bootstrap draws, holding every fitted head fixed.
The positive criterion requires the $95\%$ interval to exclude zero, and the
strong criterion additionally requires a point difference of at least $0.03$.
These thresholds preceded test evaluation. P@5\% inspects exactly five percent
of the response mass, distributing any boundary tie fractionally and uniformly.
The same-label supervised control uses all fifteen features and the same fitting
annotations. The prior control uses three log-length features plus generator and
news-source indicators. Permuted matching shuffles fitting labels within those
strata once using a fixed seed. It is a negative control, not a permutation test.
The training-free NLI score is one minus minimum entailment probability.
Per-generator results appear in Table~\ref{tab:ragtruth-model}.
All control comparisons and per-generator results are descriptive. Intervals
exclude fitting uncertainty, annotation error and residual event dependence.

\begin{table}[t]
\centering\small
\TableRagtruth
\caption{All prespecified RAGTruth Summary test scores. Intervals resample source components
with fitted heads held fixed. P@5\% uses fractional boundary ties.}
\label{tab:ragtruth}
\end{table}
\begin{table}[t]
\centering\small
\TableRagtruthByModel
\caption{Every generator in the held-out RAGTruth Summary split. These subgroup
AUCs are descriptive and do not replace the pooled primary contrast.}
\label{tab:ragtruth-model}
\end{table}

\paragraph{Outcome and scope.}
The sentence cap affects $\RagTruncated$ test responses. Matched P@5\% is slightly lower than generic P@5\% (Table~\ref{tab:ragtruth}).
The primary AUC difference is $\RagDelta$ with $95\%$ interval $\RagDeltaCI$.
It is positive but below the fixed strong-effect threshold. Matched and
same-label supervised AUCs are almost identical. Permuted matching also nearly
ties the matched head, and the pooled prior scores higher. Table~\ref{tab:ragtruth-sensitivity}
shows that the macro within-generator advantage is smaller than the pooled
advantage. The prior's pooled strength does not imply strong discrimination
within each generator. These results do not isolate semantic fidelity from
stratum composition or establish a benefit over supervised learning.
The alternative label definition and every generator are retained without
replacing the primary comparison. The released replay recomputes all statistics
from stored scores. It does not refit the heads or regenerate frozen NLI features.

\begin{table}[t]
\centering\small
\TableRagtruthSensitivity
\caption{Prespecified descriptive sensitivity summaries. Macro AUC averages the
six within-generator AUCs equally. Alternative-label AUC excludes spans marked
unsupported but potentially true from the error definition.}
\label{tab:ragtruth-sensitivity}
\end{table}

\subsection{Exploratory mechanism analysis after the primary evaluation}
\label{app:ragtruth-mechanism}
This subsection was designed after seeing the primary results. It reuses the
frozen scores, fits no new model and is not a confirmatory replication.

\paragraph{Information retained by within-stratum permutation.}
Partition the fitting rows into strata $g$, one for each generator and news source.
Let $n_g$ be a stratum's size, $e_g$ its number of labelled errors,
$\widehat\pi_g=e_g/n_g$, and $\widehat\pi=n_e/n$ the pooled error rate.
Under uniform permutation of labels within each stratum, a row in stratum $g$
has probability $e_g/n_g$ of being selected for the matched auxiliary.
For row-indexed empirical measures, the expected permuted auxiliary therefore has
\[
 \mathbb E_{\mathrm{perm}}\widehat Q_{\mathrm{perm}}
 =\sum_g\frac{e_g}{n_e}\widehat P_g,
 \qquad
 \frac{d\,\mathbb E_{\mathrm{perm}}\widehat Q_{\mathrm{perm}}}{d\widehat P}(i)
 =\frac{\widehat\pi_{g(i)}}{\widehat\pi},
\]
where $\widehat P_g$ is uniform over the fitting rows in stratum $g$, and
$g(i)$ denotes row $i$'s stratum. The total error count $n_e$ is fixed by the
permutation. Thus the control removes the association with error labels
\emph{within} strata but preserves their different prevalences. After mapping
rows to features, its density ratio is the conditional expectation of this
stratum ratio given the retained features. Generator identity need not be an
explicit feature for style or length to carry some of that information.
This is an exact sampling-law identity, not a claim that the expectation of
fitted scores equals the score fitted to the expected law. The actual control
uses one fixed permutation and a restricted regularized linear head.

\paragraph{Separating within- and cross-stratum comparisons.}
For independent error and correct draws $X^+\sim E$, $X^-\sim C$, let
$G^+=g(X^+)$ and $G^-=g(X^-)$, and set
$\omega=\Pr(G^+=G^-)$.
Define $A_{=}(s)$ and $A_{\ne}(s)$ as expected half-tie comparison credit
conditional on equal and unequal strata, respectively. Then
\[
 \operatorname{AUC}(s)=\omega A_{=}(s)+(1-\omega)A_{\ne}(s).
\]
This is the law of total expectation. In the unweighted empirical sample,
$\omega=\sum_g n_{1g}n_{0g}/(n_1n_0)$, where $n_{yg}$ counts label-$y$
rows in stratum $g$ and $n_y=\sum_g n_{yg}$. For a comparison of two fixed
scores, the same weights decompose their AUC difference exactly.
These are pair-mass-weighted conditional AUCs, distinct from the equal-generator
macro AUC in Table~\ref{tab:ragtruth-sensitivity}. A zero-mass conditional term
is undefined and its contribution is zero.
Table~\ref{tab:ragtruth-decomposition} gives the exhaustive decomposition for
both generator and generator/source partitions, across every control.
Most of the matched-versus-generic pooled gain arises across generators: $\RagCrossGain$ compared with a within-generator contribution of $\RagWithinGain$.
Conversely, the prior's pooled advantage comes from cross-generator comparisons,
while matched training has the higher within-generator AUC. Neither observation
alone establishes a causal semantic mechanism or broad transfer.

\begin{table}[t]
\centering\small
\TableRagtruthDecomposition
\caption{Exploratory decomposition of matched-minus-control AUC differences.
Within and cross columns already include their pair-mass weights and sum to
the total, up to rounding. No subgroup selection or refitting is performed.}
\label{tab:ragtruth-decomposition}
\end{table}

\paragraph{Agreement of matched and supervised scores.}
At population level, matched contrastive training with $Q=E$ orders by
$dE/dP=\eta/\pi$, whereas supervised error classification orders by
$\eta/(1-\eta)$, where $\eta=\Pr(Y=1\mid X)$.
Both are increasing functions of $\eta$. Thus agreement of ideal rankings is
expected from the density-ratio identity, not evidence of a new advantage over
supervision. It does not require finite-sample regularized linear fits to agree.

\paragraph{Exploratory uncertainty, not a replacement primary endpoint.}
Conditioning on pairs from the same generator, matched minus generic AUC is
$\RagWithinConditional$, with descriptive $95\%$ interval $\RagWithinConditionalCI$.
Matched minus permuted AUC is $\RagWithinPermuted$ with interval
$\RagWithinPermutedCI$. Thus pooled near-equality does not establish absence of
within-generator label information. These post-outcome intervals use 2,000
source-component bootstrap draws, with all heads fixed and the conditional
pair-mass weights recomputed in each draw. They are unadjusted and exploratory.
Table~\ref{tab:ragtruth-conditional} retains every control and both partitions.
The conditional generic comparison remains unresolved, and these analyses neither replace
the original primary endpoint nor establish a causal semantic effect.

\begin{table}[t]
\centering\small
\TableRagtruthConditional
\caption{Post-outcome conditional AUC differences and descriptive source-component bootstrap
intervals. These conditional differences are not multiplied by the within-stratum
pair fraction, unlike the contributions in Table~\ref{tab:ragtruth-decomposition}.}
\label{tab:ragtruth-conditional}
\end{table}

\section{Prospective QA-domain study with matched stratum marginals}
\label{app:qa-conditional}

The QA protocol was locally frozen before QA development outcomes were inspected.
It fixes a conditional target and equal
auxiliary stratum marginals, rather than selecting a favourable subgroup after
evaluation. This is task/source generalization within RAGTruth, with the same
annotation pipeline and generator families. It is not a new annotation campaign.

\paragraph{Sources, exclusion and isolation.}
We retain all good-quality QA responses across the six generators. The primary
error label is any annotated hallucination span, including statements that are unsupported but potentially true.
The alternative omits that span category. Evidence consists of the retrieved
passages, excluding the question itself. The data revision and frozen NLI checkpoint
are the same as in Appendix~\ref{app:ragtruth}, and all fifteen features, retrieval
rules, sentence/token caps and numerical fitting settings are unchanged.
QA sources are connected by normalized passage identity or five-gram Jaccard similarity at
least $0.80$. Any component connected to a Summary source is excluded. Official
QA test components are reserved, and any linked training responses are removed.
A source-component hash assigns remaining training components to fitting,
development and reserved evaluation in fractions $0.50$, $0.20$ and $0.30$.
All sibling responses stay together. Reserved and official test sources are then
combined for the frozen evaluation. No target label count or feature is used for
fitting or the power decision. Upstream quality filtering removes
\QaRefusalExclusions{} incorrect refusals and \QaTruncatedExclusions{} truncated responses.

There are \QaFitGroups{} fitting components with \QaFitRows{} responses and
\QaFitErrors{} errors, and \QaDevGroups{} development components. Every fitting
stratum contains both classes. The target has \QaTestGroups{} components,
\QaTestRows{} responses and \QaTestErrors{} errors. Source linking screens direct
reuse but does not prove independence of related passages or absence of pretraining
exposure. The NLI checkpoint is not fine-tuned here.

\paragraph{Balanced laws and fitted heads.}
For fitting stratum $g$ (generator plus source corpus), let $n_g$ and $e_g$ denote
its row and error counts, and $n=\sum_gn_g$. The pool is uniform over fitting
rows. Each error in the balanced matched auxiliary receives mass
$(n_g/n)/e_g$, making its stratum marginal exactly $n_g/n$. Generic mismatches
keep each response but pair it with a different component's passages in the same
stratum, preserving the same marginal. Balanced permutation shuffles the labels
within strata once with a fixed seed and uses the same weights. Its expected
auxiliary law equals the pool, as proved after Result~5e.
The three contrastive heads use the balanced logistic objective from
Appendix~\ref{app:ragtruth}, ridge $0.01$, unpenalized intercept and pool-only
standardization. No head is selected using an audit outcome.

Controls use the same fitting annotations: supervised logistic and a
length/stratum prior assign each class the same stratum masses $n_g/n$.
Unbalanced matching, the raw NLI score and two unchanged Summary-trained heads
are also reported. The Summary heads retain their original standardizer and
receive no QA fitting labels. Their evaluation is descriptive cross-task transfer.
The global score cannot be assumed to attain the conditional oracle merely
because group masses agree: the feature-only linear class may be misspecified
(Result~5e). Cross-task claims also require accounting for pool shift (Result~5f).

\paragraph{Power gate and pre-target freeze.}
The fixed feasibility floors require at least 100 fitting, 60 development and
250 evaluation components, at least 40 responses from each class in fitting,
at least 20 from each class in development, and both classes in every fitting stratum.
All floors pass. Before target access, 2,000 development source-component bootstrap
draws estimate the standard deviation $\widehat\sigma_j$ of each of the two
conditional AUC differences. For development and target component counts $G_d,G_t$,
the planning calculation of the target standard error $\mathrm{SE}$ and of the minimum
effect detectable with $80\%$ power, $\mathrm{MDE}_{80}$, is
\[
 \widehat{\mathrm{SE}}_{t,j}=\widehat\sigma_j\sqrt{G_d/G_t},\qquad
 \widehat{\mathrm{MDE}}_{80,j}=(z_{0.9875}+z_{0.8})\widehat{\mathrm{SE}}_{t,j},
\]
where $z_u$ is the standard-normal $u$ quantile. The gate requires both MDEs at
most $0.05$. It uses variability, not the observed effect's sign or magnitude,
and is a planning approximation, not a power guarantee at the $0.03$ strong-effect
threshold. The generic and permutation MDEs are \QaMdeGeneric{} and
\QaMdePermuted{}, so the gate passes. Development matched-minus-generic AUC is
negative (\QaDevDeltaGeneric{}), which does not change any head or decision rule.
The implementation, heads, input/model hashes and power decision were frozen
in a local commit before target feature extraction or label analysis.

\paragraph{Primary metric and inferential rule.}
The primary AUC compares independent error and correct draws conditional on their sharing
a stratum. Empirical conditional AUC divides the total within-stratum half-tie
comparison credit by $\sum_g n_{1g}n_{0g}$, where $n_{yg}$ counts class $y$ in
stratum $g$. It uses the pair-mass weights of Result~5e, not uniform generator
weights or pooled AUC. The two co-primary differences are balanced matched minus
generic and balanced matched minus balanced permutation. Each has a $97.5\%$
percentile interval from 5,000 coupled source-component bootstrap draws, giving
Bonferroni control for the two interval-based directional claims under the
bootstrap approximation. Conditional pair weights are recomputed in every draw.
Positive confirmation requires both lower bounds above zero. Strong confirmation
additionally requires both point effects at least $0.03$. All heads remain fixed.
No hardness equivalence is asserted. Neither control differences nor transfer
results can replace a failed co-primary comparison.

Table~\ref{tab:qa-conditional} gives all scores, Table~\ref{tab:qa-strata}
gives the generator strata, and Table~\ref{tab:qa-sensitivity} reports label and
aggregation sensitivities.

\begin{table}[H]
\centering\small
\TableQaConditional
\caption{Every predeclared QA score. Conditional AUC is the primary metric.
Pooled AUC and P@5\% are descriptive. Intervals condition on the fitted heads.}
\label{tab:qa-conditional}
\end{table}
\begin{table}[H]
\centering\small
\TableQaStrata
\caption{All QA generator strata. These subgroup AUCs do not replace the
prospective conditional comparison.}
\label{tab:qa-strata}
\end{table}
\begin{table}[H]
\centering\small
\TableQaSensitivity
\caption{All QA sensitivity summaries. Alternative labels exclude
unsupported but potentially true spans. Macro AUC weights informative strata equally.}
\label{tab:qa-sensitivity}
\end{table}

\paragraph{Outcome and limitations.}
Both co-primary comparisons pass: matched minus generic is $\QaDeltaGeneric$
with adjusted interval $\QaCiGeneric$, and matched minus balanced permutation is
$\QaDeltaPermuted$ with interval $\QaCiPermuted$. Both point effects exceed
$0.03$, satisfying the fixed strong criterion. This is an advantage over those
two auxiliaries at fixed stratum composition, not a claim of equal hardness or
superiority to all label-matched learning. Supervised conditional AUC is
$\QaSupervised$ and unbalanced matching reaches $\QaUnbalanced$, both higher
than balanced matching's $\QaMatched$. The unchanged Summary heads give
$\QaSummaryMatched$ (matched) and $\QaSummaryGeneric$ (generic), a descriptive
transfer comparison without a new superiority test.

The twelve-sentence cap affects $\QaCapCount$ target responses. Labels cover the
entire answer, so later unsupported content can be missed by the NLI coordinates,
although the length/lexical coordinates use the full response. The cap remained fixed throughout evaluation. The combined reserved/official
target differs from the official-test-only benchmark and should not be compared
to published benchmark results. Related-passage dependence, annotation error,
checkpoint pretraining and fitting uncertainty remain outside the intervals.
The result does not establish generalization to new generator families or an
independent annotation campaign. All sensitivity tables retain the original
primary label definition and decision rule.

\subsection{Post-hoc fitting-sample robustness}
\label{app:qa-refit}

This analysis of fitting uncertainty was specified after the primary outcomes
were known. The original QA protocol, heads, scores,
co-primary intervals and strong-decision rule remain unchanged. This is a
post-hoc robustness analysis, not a new prospective test or replication.
Before examining the new bootstrap outcomes, we fixed the resampling rule,
\QaRefitDraws{} replicates, five fitted arms and all reported interval levels.

Let $G_f$ and $G_t$ denote the numbers of fitting and evaluation source components.
In replicate $b$, independently draw component multiplicities
\begin{align*}
 (M^{f}_{b1},\ldots,M^{f}_{bG_f})&\sim
 \operatorname{Multinomial}\bigl(G_f,(1/G_f,\ldots,1/G_f)\bigr),\\
 (M^{t}_{b1},\ldots,M^{t}_{bG_t})&\sim
 \operatorname{Multinomial}\bigl(G_t,(1/G_t,\ldots,1/G_t)\bigr).
\end{align*}
Every sibling response carries its component's multiplicity. On the replicated
fitting rows, recompute the pool mean and standard deviation, stratum marginals
and balanced auxiliary weights, then refit the matched, generic, permutation,
supervised and unbalanced heads. Features, regularizer, numerical tolerances,
donor assignments and the original permuted labels stay fixed. All five arms
share the same two component draws. No evaluation feature or label enters fitting.
The unresampled implementation reproduces all five original coefficients and
evaluation scores to absolute tolerance $10^{-10}$.

For a refitted score $s_b$ and evaluation row $i$, write $w_{bi}=M^t_{b,g(i)}$,
where $g(i)$ is its source component, $h_i$ its generator/source stratum,
$x_i$ its frozen feature vector, and $y_i\in\{0,1\}$ its error indicator. The joint replicate statistic is
\[
 \widehat A_b(s_b)=
 \frac{\sum_{i:y_i=1}\sum_{j:y_j=0}
 w_{bi}w_{bj}\mathbf1[h_i=h_j]
 \bigl(\mathbf1[s_b(x_i)>s_b(x_j)]+\tfrac12\mathbf1[s_b(x_i)=s_b(x_j)]\bigr)}
 {\sum_{i:y_i=1}\sum_{j:y_j=0}w_{bi}w_{bj}\mathbf1[h_i=h_j]}.
\]
Setting all evaluation weights to one gives the fitting-only sensitivity
statistic. The two contrasts use coupled differences within each replicate.
We report their $1.25$th and $98.75$th percentiles, mirroring the original
two-comparison interval levels, and $95\%$ percentile intervals for each arm.
Original point estimates remain the reported effects. There is one independent
evaluation draw per fitting draw, rather than repeated inner evaluation draws.
All replicates completed without missing-class or convergence failures.

\begin{table}[H]
\centering\small
\TableQaRefit
\caption{Post-hoc QA source-bootstrap robustness. Fitting-only intervals hold the
evaluation sample fixed. Joint intervals resample both source samples. Interval
levels are explicit for each row. All five fitted arms are retained.}
\label{tab:qa-refit}
\end{table}

\paragraph{Outcome and interpretation.}
Table~\ref{tab:qa-refit} reports the fitting-only and joint resampling results.
The joint matched-minus-generic interval is $\QaRefitGenericCI$ and includes zero.
The matched-minus-permutation interval is $\QaRefitPermutedCI$ and remains positive.
Thus the original fixed-head strong result does not establish superiority over generic
mismatches that is stable under refitting. The post-hoc intervals qualify the original result
without replacing its primary endpoint.

The bootstrap propagates fitting-source sampling through standardization,
weighting and head estimation. It conditions on the feature extractor, donor
context bank, mismatch assignments and one permutation. In particular, generic
pairs may share donor contexts, and this analysis does not independently
regenerate corruptions. It also omits protocol-selection, annotation,
representation and new-generator uncertainty. Percentile coverage is approximate.
All refits and statistics replay from anonymous numeric inputs. Independent
pair-credit calculations check every replicate, and a separate Newton solver
checks the original fit and twenty predetermined resamples.

\section{Frozen QA-head transfer to structured-record generation}
\label{app:data2txt-transfer}

\paragraph{Transfer question and protocol status.}
After the QA result, we froze a separate transfer protocol before analysing
Data2txt outcomes. The question is whether the existing balanced-matched QA head
outperforms its generic-mismatch counterpart on a different task and source
corpus without target fitting. This sequential follow-up is locally frozen, not
externally pre-registered or chosen independently of the QA result.  We claim no familywise significance
across all sequential studies.

\paragraph{Data, serialization and isolation.}
We retain all good-quality Data2txt responses in the same pinned RAGTruth revision,
including both upstream splits because neither enters fitting. The six generators
produce business descriptions from structured Yelp records. Every scalar source
field is serialized in lexicographically sorted dictionary-key order, with
dot-separated paths, zero-based list indices, lower-case Boolean values and
\emph{unknown} for null. String values are preserved. No field is selected using
outcomes. Normalized context identity and five-gram Jaccard similarity at least $0.80$ define
transitive source components. Any component connected to a prior Summary or QA
source is excluded. No such exclusions occur. Three upstream truncated responses
are removed. The retained set has \DtRows{} responses from \DtGroups{} components.
The primary error label includes any annotated span, including
unsupported but potentially true statements and misinterpretations of null fields. Alternative labels omit only
unsupported but potentially true statements. There are \DtErrors{} primary errors.

\paragraph{Metadata gate before target access.}
The protocol requires at least 500 components, nonempty responses, valid source
records and all six generators. Planning uses the existing QA-development
standard deviation $\widehat\sigma_{\mathrm{QA}}$ of matched-minus-generic
conditional AUC, development count $G_d=\QaDevGroups$ and the new metadata-only
component count $G_t=\DtGroups$:
\[
 \widehat{\mathrm{SE}}_{\mathrm{transfer}}
 =2\widehat\sigma_{\mathrm{QA}}\sqrt{G_d/G_t},\qquad
 \widehat{\mathrm{MDE}}_{80}
 =(z_{0.975}+z_{0.8})\widehat{\mathrm{SE}}_{\mathrm{transfer}}.
\]
Here $z_u$ is the standard-normal quantile. The fixed factor two is an assumed
inflation for task shift, not a proven variance bound. The MDE is \DtMde{}, below
the fixed $0.05$ ceiling. This is not a guarantee of power at a $0.03$ effect.
Protocol, code, metadata/group hashes and QA-head hashes were committed before
new feature extraction or label summaries. No gate or scoring rule was adapted
after inspecting target outcomes.

\paragraph{Unchanged models and inference.}
All nine QA-stage scores are applied with their existing coefficients and
standardizers, including the two older Summary-trained transfer scores. There is
no target fitting, calibration, label balancing or hyperparameter selection.
The fifteen-feature representation, frozen NLI checkpoint, top-three premise
retrieval, twelve-response-sentence cap and token limits are unchanged. Core
heads receive no generator or source indicator. The prior control's unseen Yelp
indicator is zero under the existing encoding fitted on MS~MARCO \citep{bajaj2016msmarco} sources. This is a
limitation of that descriptive control.

The primary metric is the conditional AUC from Appendix~\ref{app:qa-conditional},
using error/correct pairs from the same generator/source stratum. The only primary
contrast is balanced matched minus generic. We use 5,000 coupled source-component
bootstrap draws, recompute pair-mass weights and give half credit to ties. The fixed random seed is $2020421875$. A two-sided $95\%$
percentile interval determines positive confirmation by a lower bound above zero.
Strong confirmation additionally requires a point difference of at least $0.03$.
All other scores and sensitivity metrics are descriptive and cannot replace this
contrast. Fitting uncertainty is outside these fixed-head intervals.

Table~\ref{tab:data2txt-transfer} reports all scores.
Table~\ref{tab:data2txt-strata} separates generator strata, and
Table~\ref{tab:data2txt-sensitivity} checks alternative labels and aggregation.

\begin{table}[H]
\centering\small
\TableDataTransferConditional
\caption{All unchanged QA-stage scores on Data2txt. Only the conditional
matched-minus-generic contrast is primary. Other scores and metrics are descriptive.}
\label{tab:data2txt-transfer}
\end{table}
\begin{table}[H]
\centering\small
\TableDataTransferStrata
\caption{Every Data2txt generator stratum under the unchanged QA heads.}
\label{tab:data2txt-strata}
\end{table}
\begin{table}[H]
\centering\small
\TableDataTransferSensitivity
\caption{Every Data2txt sensitivity summary, with no replacement of the primary label.}
\label{tab:data2txt-sensitivity}
\end{table}

\paragraph{Outcome.}
The primary comparison is negative: balanced matched conditional AUC is
$\DtMatched$ against generic $\DtGeneric$, giving $\DtDelta$ with interval
$\DtCi$. Neither positive nor strong confirmation passes. The unchanged
supervised head reaches $\DtSupervised$ and unbalanced matching reaches
$\DtUnbalanced$, both above balanced matching. Under the alternative labels, balanced matching still trails generic mismatches.
Higher descriptive control scores do not establish the prespecified transfer hypothesis.
This advantage did not transfer. The result does not show that balancing caused the failure
or that the same ordering holds on every new task.

\paragraph{Scope.}
This is a new task, source corpus and collection of source records, but the
annotation pipeline and generator families remain shared. The feature cap affects
\DtCapCount{} responses. Labels cover the complete response. The fixed source
serialization and premise retrieval can lose semantic information. Pretraining overlap with the sources, annotation error and dependence beyond the screened
components remain possible. Result~5f explains why error-law fidelity alone does
not guarantee transfer across changing pools. Its unknown population discrepancies
are not estimated here. The frozen-score supplement independently recomputes
all metrics, the primary interval and planning gate with source-pair matrices.
This verifies calculations, not reannotation or full model inference.

\section{Crossed interaction on two human error processes (FRANK)}
\label{app:frank}

\paragraph{Question and independence.}
Every other crossed comparison evaluates on constructed errors or on one human error
process. FRANK \citep{pagnoni2021frank} supplies two human error processes in one
benchmark, annotated by its own annotators on summaries from nine pre-LLM systems over
the news summarization datasets CNN/DM \citep{hermann2015cnn,nallapati2016abstractive} and
XSum \citep{narayan2018xsum}, with no link to RAGTruth's annotation
pipeline or generators. The
protocol records a directional prediction specified before feature extraction and
fitting. It was committed together with the features and heads before error-outcome
evaluation. Before specification, only label counts, field semantics and casing
statistics were inspected. A label-free spot-check of corruptions tightened the span
and casing rules before feature extraction.

\paragraph{Error processes.}
Correct summaries have factuality one. The entity row contains summaries with an entity
error and no out-of-article error ($\FrankEntN$), the out-of-article row the reverse
($\FrankOutN$), each against the $\FrankCorrectN$ correct summaries. Other summaries
stay in the pool and enter no evaluation row.

\paragraph{Label-free auxiliaries.}
Both auxiliaries replace one name or number span in a pool summary and differ only in
where the replacement comes from. The within-article swap draws a different span of the
same class from the same article, mimicking FRANK's entity error. The cross-article swap
draws a span from another article of the same dataset and fold that does not occur in
the source article, mimicking an out-of-article error. Spans are digit tokens or capitalized runs with a non-sentence-initial occurrence.
Capitalized runs consisting only of common lower-case WordNet \citep{miller1995wordnet}
words are excluded. Replacements are lower-cased when the replaced occurrence is lower-case and
otherwise retain their source spelling. This prevents inserting a capitalized
span into a lower-case occurrence, without establishing absence of all casing cues. Both auxiliaries are built from the same $\FrankCorrupted$
base summaries and share their stratum marginals exactly. Neither uses an error label.

\paragraph{Heads, folds and estimand.}
Articles are hashed into two folds. Per fold, the pool is every summary of that fold
and two heads separate it from each auxiliary, on the frozen fifteen-feature
representation of Appendix~\ref{app:ragtruth} with the article as context, pool-only
standardization and the same balanced logistic objective. Heads fitted on one fold score only the other fold. The primary interaction is
\[
 I=[A_{\mathrm{ent}}(\mathrm{within})-A_{\mathrm{ent}}(\mathrm{cross})]
 -[A_{\mathrm{out}}(\mathrm{within})-A_{\mathrm{out}}(\mathrm{cross})],
\]
where $A_r(a)$ is the conditional AUC of auxiliary $a$ on error row $r$, over
error/correct pairs sharing fold and generator stratum, weighted by pair mass as in
Result~5e. The prediction is $I>0$.

\paragraph{Inference with refitted heads.}
The $\FrankDraws$ article-level bootstrap replicates refit the standardizers and all four
heads on the replicated fitting rows and recompute the evaluation statistic, so fitting
uncertainty is propagated in the primary interval rather than in a later analysis.
The bootstrap conditions on features, spans, donors and corruptions. A positive interaction
requires the $2.5$th percentile of $I$ to exceed zero. A full crossover additionally
requires both row differences to have $95\%$ intervals above zero.

\paragraph{Outcome.}
The interaction is $\FrankInteraction$ with $95\%$ interval $\FrankInteractionCI$,
so the positive-interaction criterion passes. The full crossover fails. On
out-of-article errors the cross-article auxiliary leads by $\FrankOutDiff$
$\FrankOutDiffCI$. On entity errors the within-article auxiliary leads by only
$\FrankEntDiff$ $\FrankEntDiffCI$, an interval containing zero
(Table~\ref{tab:frank}). The effect is therefore asymmetric, carried by the
out-of-article row. On its label-free difficulty proxy, each head's
pool-versus-auxiliary AUC on the other fold, the within-article auxiliary is the
harder one ($\FrankDifficultyWithin$ against $\FrankDifficultyCross$). The harder
auxiliary has a small point advantage on its intended error type and a larger disadvantage on
the other process.

\begin{table}[H]
\centering\small
\TableFrankCrossed
\caption{FRANK crossed interaction. Conditional AUC over error/correct pairs sharing
fold and generator stratum, with $95\%$ intervals from $\FrankDraws$ article-bootstrap
replicates that refit every head. Rows are the human errors evaluated, as in
Table~\ref{tab:offdiag}.}
\label{tab:frank}
\end{table}

\paragraph{Descriptive checks and limits.}
All descriptive summaries were fixed in the protocol and are reported in the
artifact. Pooled within-fold AUC, precision among the top $5\%$, and alternative
labels counting any entity or out-of-article error agree on the out-of-article row.
The entity row is mixed: pooled within-fold AUC favours the within-article head, but
with any entity error counted the two tie, and the cross-article head has the higher
top-$5\%$ precision. The
auxiliaries are name and number swaps, so they probe one mechanism of each error
type. The systems are pre-LLM summarizers, and the frozen NLI model may have seen their news
sources during pretraining. The intervals condition on fixed corruptions and features.
The result establishes neither equal hardness nor a semantic mechanism.

\section{Complete benchmark diagnostic results}
\label{app:lambda-measured}

From labelled cell counts, $\Lambda$ is computed in $O(k\log k)$ time using the prefix-sum form
\eqref{eq:lambda-prefix}. Table~\ref{tab:lambda-worked} illustrates the computation on
our annotated claims.

\paragraph{Relation to partial-input baselines.}
A partial-input baseline reports the accuracy of one model trained on restricted input. The population $\Lambda$ is the
greatest advantage over chance \emph{any} score measurable on the stated partition can
attain. Its plug-in counterpart is computed from labelled counts without model training,
and Result~3a bounds that empirical quantity from below using cells occupied by only one class. The two quantities
describe fitted performance and the maximum attainable on the stated partition,
respectively. The surveyed benchmarks do not report the latter. We report cross-fitted
sensitivity summaries for these benchmark maps rather than treating the empirical values as
population maxima.

\paragraph{Comparison with published partial-input results.} The surveyed benchmarks are
of two kinds: textual-entailment and natural-language-inference sets (SciTail, GLUE-RTE,
SNLI, MNLI, HANS, ANLI), and fact-verification sets (FEVER and FEVER-Symmetric, VitaminC,
AVeriTeC, Climate-FEVER). In the partial-input survey of Table~\ref{tab:lambda-survey-app}, over
\SurveyN{} benchmarks, each evaluated with its task's published feature family against a permuted-label null, a
shortcut appears in \SurveyShortcut{}. On SciTail \citep{khot2018scitail} it is not a
discovery, since \citet{poliak2018hypothesis} already report a hypothesis-only baseline above
majority. What cross-fitted $\widehat\Lambda_{\mathrm{cf}}=\ScitailLambda$
$\ScitailLambdaCI$ adds, against a null of $\ScitailNull$, is a quantity of the construction
rather than of one model. Its plug-in counterpart is exact on the rows measured: no score
using only those features exceeds AUC $\ScitailPlugAuc$. GLUE-RTE \citep{wang2019glue} falls within its permutation null,
providing no detected shortcut for the tested map. SNLI
\citep{bowman2015snli} gives cross-fitted $\widehat\Lambda_{\mathrm{cf}}=\LambdaSnli$ on a
$\LambdaSnliCells$-cell map. Its plug-in is exact on the test rows: no cell-only score there
exceeds AUC $\LambdaSnliPlugAuc$. A richer hypothesis-only model uses information that map
discards and is not bounded by it (Table~\ref{tab:lambda-survey-app}).

\begin{table}[htbp]
\centering
\footnotesize\TableLambdaWorked
\caption{$\Lambda$ computed once, on this paper's own corpus. Marginals, plug-in and cross-fitted
estimate are all computed from the same $\LambdaGoldRows$ resolved rows of the pooled $600$, the
rest being claims no annotator could settle. Errors concentrate in
\emph{causes} and correct claims in \emph{associated with}, and that single opposition
supplies almost exactly half of $\sum_{a<b}|D_{ab}| = 2\Lambda$. Plug-in and cross-fitted estimates differ for
the reason \S\ref{sec:estimating} gives. On a single sample that gap mixes the bias with
split-to-split variation and is not a measurement of the bias by itself.}
\label{tab:lambda-worked}
\end{table}

\begin{figure}[htbp]
\centering
\includegraphics[width=0.95\textwidth]{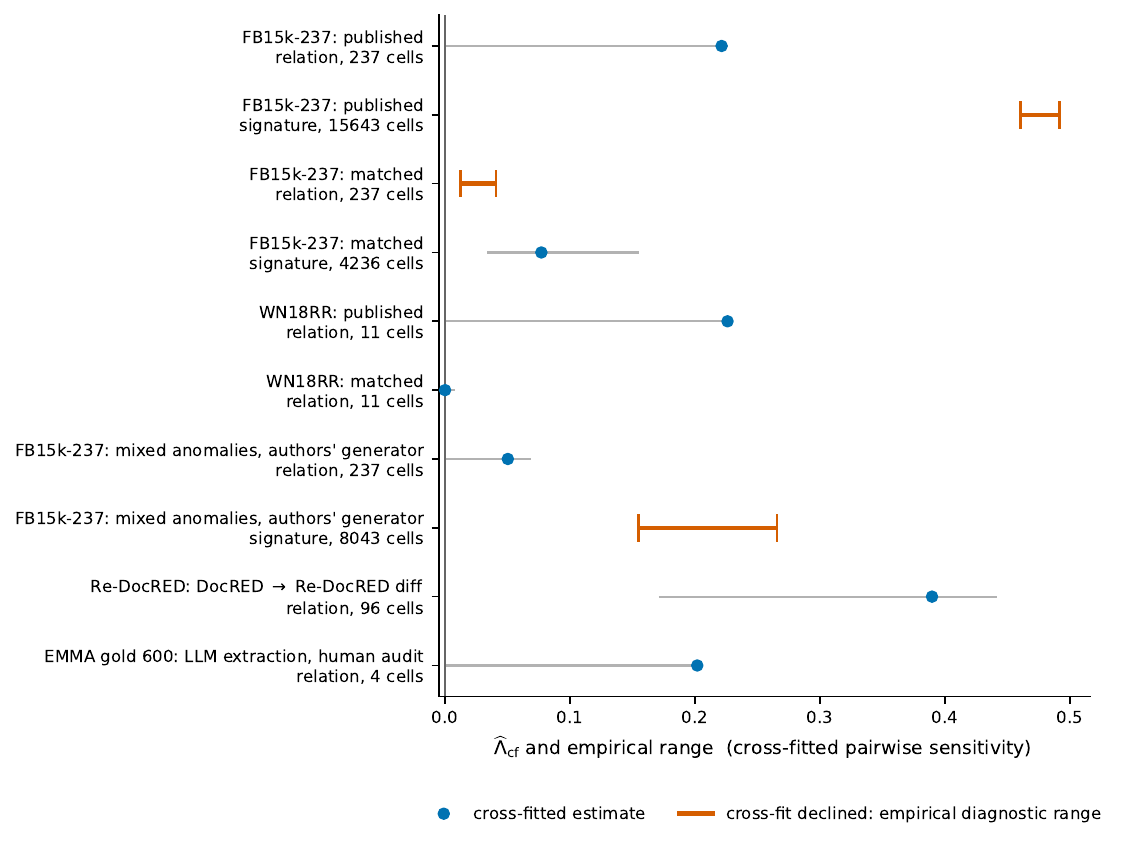}
\caption{Cross-fitted pairwise sensitivity $\widehat\Lambda_{\mathrm{cf}}$ across published
benchmark constructions and stated cell maps. Points are out-of-fold estimates, not ceilings.
What bounds every cell-only score is the population identity of Result~4.
Bars show the \emph{empirical diagnostic range} that the estimator reports for every row, not
the analytic delta-method interval. Where the support diagnostic declines a point estimate,
only this range is shown. Adding $\tfrac12$ gives a mean directional held-out AUC when fitting
coverage holds (Appendix~\ref{app:estimation}). That condition is sufficient but not
necessary, so an uncovered direction does not guarantee the interpretation, and truncating a value
for display invalidates it. Table~\ref{tab:lambda-benchmarks-app} gives the exact values and
the seed averaging.}
\label{fig:lambda-benchmarks}
\end{figure}

\begin{table}[t]
\centering
\caption{Cross-fitted $\widehat\Lambda_{\mathrm{cf}}$ across published benchmarks.
Constructed benchmarks are re-injected at every seed, so the seed determines the benchmark draw.
The average includes \emph{every} seed, including those for which the support floor declines
a point estimate. Excluding them would bias the average upward for the near-zero
constructions central to this comparison.}
\label{tab:lambda-benchmarks-app}
\footnotesize\TableLambdaBenchmarks
\end{table}

\paragraph{CCA benchmark provenance.}
CCA's repository generates an anomaly mixture during its workflow rather than
releasing a fixed benchmark. Its documented generation step does not fix the
random seed and depends on BERT \citep{bert2019} and TransE \citep{transe2013} stages. Two executions of the
unmodified pipeline on different hosts produced different mixtures. The reported
row is one generated instance, identified by checksum in the supplement's provenance package.

\begin{figure}[htbp]
\centering
\includegraphics[width=0.76\textwidth]{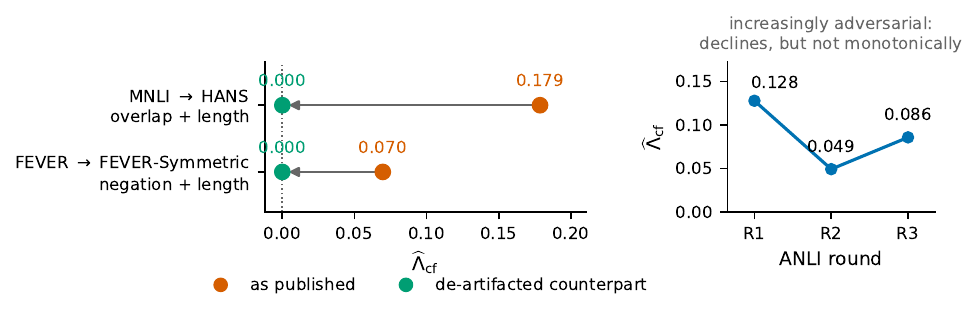}
\caption{Paired artifact-removal comparison with a prespecified directional prediction. \emph{Left}: each published benchmark beside the counterpart built to remove a
known artifact. The cross-fitted estimate collapses to zero on both. Features are the
originating papers'
own, and pairs are evaluated at \emph{matched} resolution. FEVER reaches
$\PairFeverOwnBest$ on its own best partition. \emph{Right}: the ANLI rounds.}
\label{fig:pairs}
\end{figure}

Figure~\ref{fig:pairs} compares construction pairs. Table~\ref{tab:pairs-app}
gives their values and distinguishes weak features from unavailable features.

\begin{table}[t]
\centering
\caption{The paired de-artifacting test. Features are the originating papers' own, and no
feature setting is tuned separately for each benchmark. Pairs are evaluated at \emph{matched} resolution (each arm
scored on a scheme both support, chosen by the original's $\Lambda$ alone). FEVER's two rows
differ for that reason alone: the scheme shared with VitaminC is FEVER's own best partition,
$\PairFeverOwnBest$, whereas the FEVER-Symmetric pair shares only the coarser
joint negation-and-length partition, on which FEVER scores $\PairFever$. WinoGrande \citep{sakaguchi2020winogrande} and adversarial QA were considered and
dropped, the first publishing no artifact feature set and the second having no
bipartite-plus-cells structure. HANS's zero follows from a constant map: every
HANS pair has full lexical overlap by construction, so the feature is constant and its maximum AUC is one half. The module separates that from a feature that is merely \emph{absent},
where almost everything falls into the residual vocabulary category because the vocabulary does not apply, and only
the second is ineligible.}
\label{tab:pairs-app}
\footnotesize\setlength{\tabcolsep}{4pt}\TableBenchmarkPairs
\end{table}

\begin{table}[t]
\centering
\caption{Empirical coverage of the analytic diagnostic interval over
$\CoverageScenarios$ scenarios, including zero and near-zero $\Lambda$ and sparse
cells with four samples each. Coverage exceeds the nominal level in seven of eight
scenarios, ranging from $\CoverageSecondWorst$ to $\CoverageMax$. The near-null
two-cell case under-covers at $\CoverageMin$ against nominal $\CoverageNominal$.
This stress test does not establish general confidence coverage.}

\label{tab:coverage}
\footnotesize\setlength{\tabcolsep}{4pt}\TableIntervalCoverage
\end{table}

\begin{table}[t]
\centering
\caption{Survey of four benchmarks, including Climate-FEVER
\citep{diggelmann2020climatefever}, using published partial-input feature families.
All arms passing the prespecified support and permutation-null gates are shown.
The null is the 95th percentile of fifty label permutations, repeating the same
selection procedure used for the observed labels. On GLUE-RTE's 277-row validation
split, the null reaches $\RteValNull$, preventing a positive shortcut finding.
The scientific-exaggeration corpus was excluded because its three-way severity
labels had no published partial-input feature analogue. Every reported
$\widehat\Lambda_{\mathrm{cf}}$ is a cross-fitted estimate, not a ceiling. Fitting coverage
(Appendix~\ref{app:estimation}) is recorded per row in the artifact, and where it fails the
value stands as a pairwise sensitivity statistic without the held-out-AUC interpretation.}

\label{tab:lambda-survey-app}
\footnotesize\setlength{\tabcolsep}{4pt}\TableLambdaSurvey
\end{table}

Table~\ref{tab:lambda-survey-app} requires the following qualifications. \textbf{SciTail}'s primary row is its test split, over $\ScitailN$ rows. The train
arm uses no vocabulary fitted to that split and provides a denser descriptive
sample. It is not an independent held-out validation. \textbf{AVeriTeC}
\citep{schlichtkrull2023averitec} reduces FEVER's claim-only shortcut to $\AveritecLambda$
$\AveritecLambdaCI$ over $\AveritecN$ claims without removing it, under the reported feature maps and contrasts. This comparison does not isolate
claim provenance as a causal explanation. Its own paper reports a
no-evidence pipeline (macro F1 $0.17$ against $0.49$ with gold evidence, their Table~4), so partial input is not
unexamined there, and what $\Lambda$ adds is a property of the construction on the specified
cell map, estimated out of fold, rather than one model's score. Its $427$-row dev arm clears its permutation null but its sensitivity range includes
zero, so only the train arm clears both gates, limiting the evidence for this benchmark. \textbf{GLUE-RTE} clears the permutation null on neither split:
$\RteLambda$ $\RteLambdaCI$ over $\RteN$ hypotheses against a null of $\RteNull$. The narrow margin supports only a finding of no detected shortcut on the tested
maps. Positive $\Lambda$ values in the other benchmarks summarise cell-label sensitivity on the
stated partitions, the plug-in giving the exact attainable maximum on the supplied rows, and do not by themselves make a benchmark unusable.
Published partial-input scores, where available, describe individual models.

A regime map measured at a $\Lambda$ known in closed form puts the collapse below
approximately 5 minority samples per cell, where the floor is triggered on
$\RegimeFloorFiresLo$--$\RegimeFloorFiresHi\%$ of draws. At 5 per cell cross-fitting clears the floor but remains
$\RegimeBiasFiveLo$--$\RegimeBiasFiveHi\%$ below the true value. At 20 per cell it is within
$\RegimeBiasTwentyLo$--$\RegimeBiasTwentyHi\%$,
so the floor detects severe sparsity but does not certify estimation accuracy.
Table~\ref{tab:lambda-measured} reports both gates beside every measured value.

\begin{table}[t]
\centering
\caption{$\Lambda$ measured, with Result~3a's empirical floor as a reporting
diagnostic. Declined rows are those where the cross-fitted estimate falls below the
floor: the lower end of the reported bracket is Result~3a's floor on the empirical $\Lambda$
and the upper end the plug-in, which is upward-biased for the population $\Lambda$. The bracket
is a reporting range on this sample and not a confidence interval. The gold-600 row uses nominal inverse-stratum calibration weights because
the annotation sheets are enriched stratified designs. They do not provide exact inverse-probability
weighting (IPW) under the realized
comment-first sampler. Unweighted, the enrichment
inflates the apparent asymmetry.}
\label{tab:lambda-measured}
\footnotesize\TableLambdaMeasured
\end{table}

\section{Model-selection chronology and freeze audit}
\label{app:freeze}

The supplement's provenance package records the saved model and a content hash for the
fitting-disjoint analysis of Appendix~\ref{sec:method}. The feature map and $\theta$ were
selected on the fitting sheet, with no evaluation row entering the fit. The fit incorporated
corrected annotations and was expanded to the full fitting sheet after evaluation annotation
began. Evaluation summaries were visible when the selection rule and expansion were chosen,
so model selection was not blind. The hash verifies model content. The commit history records
these chronology limits.

An earlier model, recorded there with its own hash, was fixed before the annotators returned their revised sheets and before
the fit was widened to the full fitting sheet, so it embeds neither revision the reported model
carries. Scored on the same fitting-disjoint split by the same code, it reaches corrected AUC
$\EarlyFreezeAucCorrected$ with gain $\EarlyFreezeGain$ $\EarlyFreezeGainCI$, against
$\EmmaAucCorrected$ and $\EmmaGain$ $\EmmaGainCI$ for the reported model. The two disagree
substantially about the magnitudes of $\theta$ and agree exactly about the order $\theta$ induces
over cells, so the correction-only AUC is identical at $\EarlyFreezeAucTypeOnly$ and the observed
gain persists for both saved models. Result~7 predicts that: only the
induced order matters. This is a robustness check on the freeze and not a pre-registration claim.
The evaluation sheets were already in the repository when that earlier model was fixed, both
having entered in the same commit, so what it establishes is stability under refitting and not
blindness. 

\section{Held-out-account probe: design audit and withdrawal}
\label{app:probe}

\emph{Prospectively specified, inferential analysis withdrawn.} The design, success rule and reporting
rule were committed with the sheet and before any verdict was seen. A design
audit identified invalid inclusion weights, preventing the intended population inference.

The original annotation sample covers $47$ of the corpus's $54$ accounts.
The remaining $\ProbeAccounts$ accounts contain $1{,}478$ judgeable claims.
The same three annotators labelled a sample of $145$ claims under the original
protocol, with verdict agreement measured by Fleiss' $\kappa=\KappaProbe$, compared with $\KappaEval$
on the evaluation sheet. Excluding one three-way tie as unresolved leaves
$\ProbeN$ rows. The model was applied without refitting, with its hash checked
against the saved evaluation model. This check verifies model content but does
not establish blind model selection (Appendix~\ref{app:freeze}).

The build first allocated rows within strata and then enforced one claim per provenance comment
across the entire sheet. Because comments can contribute claims to several strata, selections made
in earlier strata changed the candidate pools in later ones. The stored
$n_h/N_h$ values are therefore not first-order inclusion probabilities. Neither the resulting nominally weighted
AUCs nor a bootstrap that treats those weights as fixed supports population inference. We retain
the frozen design record, labels and original artifact, but withdraw the interval and make no
held-out-account transfer claim.

\section{Distribution shift in the held-out split}
\label{app:shift}

\emph{Exploratory analysis.} This split-level comparison was specified during a
reproducibility audit after the outcomes were available. It is descriptive.

The fitting and evaluation sheets are hash-assigned halves of one pool under the
same stratified design. Their nominally calibrated error rates are
$\SplitFitRate\%$ and $\SplitEvalRate\%$, respectively, a difference of
$\SplitGap$ percentage points with bootstrap sensitivity range $\SplitGapCI$.
Standardizing the fitting split's within-relation rates to the evaluation
relation mix accounts for $\SplitComposition$ points, leaving $\SplitLevel$.
All four relations change in the same direction. The same annotators judged both
sheets, with fitting annotation preceding evaluation annotation. This design
cannot isolate annotation order as a cause of the rate difference.

The four relations retain the same error-rate ordering across splits. A random
permutation reproduces that order with probability $\SplitOrderP$.
After removing the common log-odds shift, the residual spread is
$\SplitLogitSpread$. Stable cell ordering can preserve a cell-only AUC ranking
(Result~7), but does not imply that refitting would leave $\theta$ unchanged.

\section{\texorpdfstring{$\Lambda$}{Lambda} as a datasheet field}
\label{app:datasheet}

\paragraph{A prospective map-selection protocol.}
State the suspected shortcut and the intended information restriction before inspecting the
evaluation labels. Select a schema-defined map or a published partial-input feature family.
Record its provenance, bin boundaries, missing-value handling and code version. Use the
same frozen map in the compared benchmark conditions. If development labels guide a
choice among maps, list the complete candidate family and selection rule, freeze the chosen
map before an independent evaluation, and repeat the full selection inside each permutation
used for a null comparison. Retain the results for unselected maps as descriptive analyses.

Report class counts per cell, empty and rare cells, the empirical value and support floor,
and any population sensitivity analysis separately. A constant map is uninformative. A
sparse map does not acquire a reliable population ceiling merely because its empirical
maximum is large. Evaluate a simple prior on held-out labels when interpreting learned
performance, and say how its order was obtained. Never choose the map by the detector whose
score it is supposed to diagnose or describe a coarse map as bounding an unrestricted model.
This protocol reduces researcher discretion. It does not identify a uniquely correct map.
It is guidance for future benchmark audits, not a retrospective registration of our survey.

A benchmark report can state its cell map, empirical maximum AUC, permutation null and
separate population sensitivity summary alongside trained baselines. The following example
is the standalone tool's actual output. It keeps the exact finite-data identity distinct
from the uncertain population interpretation, using only labels, cell keys and optional weights.

{\scriptsize\begin{verbatim}
Type-asymmetry index (Lambda)
  cell key:               relation
  labelled items:         400 (116 positive)
  empirical Lambda:       0.2117 (exact on supplied rows)
  permutation null:       0.0840 (95th pct of 100 label shuffles)
  reading:                a cell-key-only score reaches at most AUC 0.7117 on
                          the supplied rows
  population sensitivity: cross-fit 0.2037
  verdict:                a cell-only shortcut is present. Report any
                          detector's score against a learning-free cell prior.
  method:                 empirical maximum-AUC identity, permutation null,
                          and cross-fit sensitivity
\end{verbatim}}

Three fields determine interpretation. \textbf{The cell key} specifies the
information restriction to which the AUC ceiling applies. \textbf{The permutation
null} measures finite-sample asymmetry under shuffled labels, using the same
map-selection procedure as the observed statistic. Its gate is the $95$th
percentile of the shuffles. \textbf{The verdict} states the conclusion supported
by the diagnostic and its reporting rules.

A large $\Lambda$ motivates comparison with a cell-only prior. Reducing it by
removing unsupported anomalies may substantially reduce the available evaluation
pool: in the tested generator only $\RepairAttested\%$ of candidates have attested
signatures, and the replenishment cost is derived with Result~3a (Appendix~\ref{app:proofs}).
This cost motivates changing the corruption procedure in that setting, without establishing
that resampling is impossible at larger budgets.

\section{Allocating the annotation budget}
\label{app:budget}

The error model is fitted from the mean feature vector of the errors, so the
allocation should account for the number and weights of annotated errors. Under a
stratified design an error found in stratum $h$ carries weight $N_h/n_h$, and an allocation proxy is Kish's effective count
\[
  n_{\mathrm{eff}} \approx \Big(\textstyle\sum_h p_h N_h\Big)^{2}
                     \Big/ \textstyle\sum_h p_h N_h^{2}/n_h .
\]
This substitutes expected error counts into Kish's formula. It is an allocation heuristic,
not an exact precision guarantee. Here $h$ indexes strata, $N_h$ is the stratum size in the pool, $n_h$ the rows annotated in it, and $p_h$
the probability that a claim there is wrong. The numerator does not depend on the
allocation, so maximizing $n_{\mathrm{eff}}$ under a fixed total budget means
minimizing $\sum_h p_h N_h^{2}/n_h$, and a Lagrange multiplier gives $n_h \propto N_h\sqrt{p_h}$. Explicitly, for total budget $n$ and a positive
allocation in each retained stratum,
\[
 \mathcal L=\sum_h\frac{p_hN_h^2}{n_h}+\mu\Big(\sum_h n_h-n\Big),\qquad
 \frac{\partial\mathcal L}{\partial n_h}=-\frac{p_hN_h^2}{n_h^2}+\mu=0,
 \qquad n_h=\frac{nN_h\sqrt{p_h}}{\sum_jN_j\sqrt{p_j}}.
\]
Here $\mu$ enforces the budget constraint. The per-stratum error rates are pilot estimates.
Integer allocations, minimum coverage and strata with no observed pilot errors need
practical safeguards beyond this continuous allocation formula.

\section{Complete matched-negative comparisons}
\label{app:matched-negatives}

\begin{figure}[H]
\centering
\includegraphics[width=\textwidth]{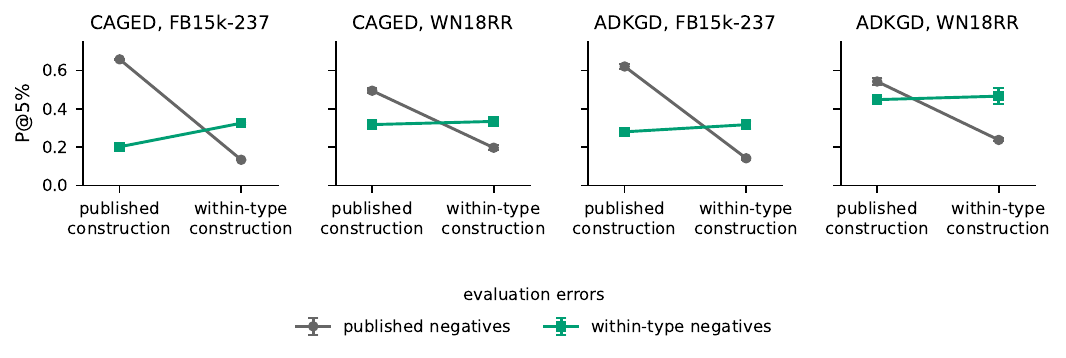}
\caption{All four crossed comparisons inside two published detectors on two knowledge
graphs. P@5\%, mean $\pm$ standard deviation over four seeds. Only the corruption the
detector trains against differs between the two lines. In every panel the lines cross:
within-type negatives perform better on the within-type row and worse on the published row, so
the preferred negatives are decided by which error process is audited.}
\label{fig:matched-negatives}
\end{figure}

Figure~\ref{fig:matched-negatives} shows the crossed comparisons on FB15k-237
\citep{toutanova2015fb237} and WN18RR \citep{dettmers2018conve}. Table~\ref{tab:cca-2x2}
gives the separate CCA intervention.
\paragraph{Inspection budgets.} For CAGED, ADKGD and the corresponding priors, P@5\%
inspects $K=\lfloor0.05N_0\rfloor$ items, where $N_0$ is the original graph size before
anomaly injection. CCA uses $K=\lfloor0.05N\rfloor$, where $N$ is the full ranked pool
including anomalies. We retain these upstream conventions. Crossed comparisons and the
CAGED--ADKGD reversal share a cutoff within each comparison, but the two architectures
do not use identical fractions of their contaminated pools.
\paragraph{Synthetic labels and seeds.} Injected anomalies receive synthetic error labels: a
within-type replacement that happens to be a true but unrecorded fact is still labelled an
error, so these rows measure agreement with benchmark labels rather than factual accuracy.
CAGED/ADKGD reject candidates in the loaded graph. Their within-type generator tries
30 slot-attested replacements, then falls back to the published generator if none is accepted.
The training runs did not log fallbacks, so the fraction realized in their training and
injection streams is unknown. As a diagnostic replay, outside those random streams, we apply
the acceptance rule once from every original graph triple at each of the \MatchedSeedsFb{}
seeds. The replay falls back on $\FallbackFb\%$ of draws on FB15k-237 and $\FallbackWn\%$ on
WN18RR. This estimates how often the rule falls back on these graphs. It is not a measured
property of any original run. Accepted draws are slot-attested by construction.
CCA rejects known triples and duplicate injected candidates, dropping infeasible source pairs
from both evaluation columns. Absence from the graph does not establish factual falsity. CAGED and
ADKGD inject their anomalies at load time from the same random state that seeds training.
Each of their four seeds therefore varies both the injected-error draw and the optimization,
and the two detectors receive identical anomalies at a given seed. CCA's five seeds vary training only, with the
anomaly draw and pretraining checkpoint fixed by its protocol.

\begin{table}[H]
\centering
\small\TableMatchedNegativesFb
\caption{CAGED on FB15k-237, P@5\%, mean $\pm$ standard deviation over four seeds. Rows are the errors audited, columns the negatives
trained against. Compare within a row. The diagonal compares two different benchmarks. The top-left
cell is the published configuration, reproduced exactly by the patch. Bold marks the better
training condition in each row.}
\label{tab:offdiag}
\end{table}

\begin{table}[H]
\centering
\footnotesize\TableCcaTwoByTwo
\caption{The prespecified CCA $2\times2$ on FB15k-237, P@5\%, mean $\pm$ standard deviation over five seeds. Axes are as in
Table~\ref{tab:offdiag}. CCA is architecturally independent of the
CAGED lineage. The protocol, its input checksums and the directional prediction were frozen
before any primary-metric outcome existed. Relative to the control, the matched arm changes
P@5\% by $-\CcaPublishedDrop$ on the published row and $+\CcaWithinGain$ on
the within-type row, and the interaction is the second change minus the first. All
seed-level interactions are reported under the prespecified reporting rule.}
\label{tab:cca-2x2}
\end{table}

\paragraph{CCA's published training negatives.}
Among the replacement anomalies of CCA's benchmark, $\CcaBenchmarkTypePreserving\%$ are
type-preserving: the substituted entity is already observed in that argument slot for that
relation. CCA's training negatives are built differently, by permuting arguments within a
shuffled minibatch, so the substitute comes from a uniformly drawn other triple without
conditioning on the relation. An exact simulation of one pass of that permutation over the
training triples, with nothing trained, tags each argument-replacement negative by the same
rule on the same graph. Only $\CcaTrainingTypePreserving\%$ are type-preserving, and
whole-triple swaps, which carry no type verdict, are excluded. CCA thus evaluates against a
largely type-preserving construction but trains against a largely type-violating one, the
mismatch its crossed intervention tests.

\paragraph{Specification of the CCA intervention.}
CCA has no corruption generator to replace, so the matched arm importance-reweights the
in-batch permutation negatives it already builds. For a tail-replacement negative
$(h,r,t')$ whose donor tail $t'$ comes from the shuffled batch, the weight is
$w=\Pr(t'\mid\text{tail slot},r)/\Pr(t'\mid\text{tail slot})$, and symmetrically for a
head replacement. Both slot tables are counted over the public graph's own triples,
the transductive pool CCA trains and scores on. An unattested donor is assigned $w=0$, so the
type-preserving restriction follows from the weighting rather than being imposed. A permuted
triple that coincides with a real graph edge is also assigned $w=0$. This collision rejection
removes $\CcaCollisionRate\%$ of in-batch negatives at batch size $\CcaBatch$.
Weights are self-normalized within the batch, so the loss keeps its scale and the two arms
stay comparable. The control arm uses the same draw count, so only the weighting differs.
At batch size $\CcaBatch$ with $\CcaDraws$ permutation draws per slot, reweighting moves
the negatives from $\CcaTypeBefore\%$ type-preserving to $\CcaTypeAfter\%$ of the weighted
mass, at $\CcaEffectiveNeg$ effective negatives per batch (Kish, $\CcaEffectiveShare\%$ of
the batch). The measured effect is that joint intervention, not the weighting alone.

The weighting has two separate implementations, one standalone and one integrated into
CCA, and their weight tables agree exactly on $\CcaPatchSamples$ sampled triples. The protocol, the five
input checksums, the build seed $\CcaBuildSeed$, the four cells, the primary metric
(\CcaProtocolMetric), the directional prediction and the reporting rule were frozen before any primary-metric
outcome existed. The protocol record in the supplement's provenance package holds these
checksums and the content checksums of the selected triples and both paired evaluation
anomaly sets.

For CAGED's control, both injected anomalies and training negatives use the published configuration. In this setting, the patch reproduces CAGED's committed
four-seed aggregate to full float precision on both graphs. The crossed runs retain the
remaining detector settings while changing the designated corruptions. ADKGD's unmodified runs were not re-aggregated, so equivalent control reproduction
is unverified for that system. The artifacts record this distinction. All four crossed tables show the same direction: within-type training negatives improve
P@5\% on the within-type row and reduce it on the published row. On CAGED's
within-type rows, the improvement factors range from $\MatchedRatioWn\times$ to
$\MatchedRatioFb\times$.

\begin{table}[H]
\centering
\small\TableMatchedNegativesWn
\caption{CAGED on WN18RR, P@5\%, four seeds.}
\end{table}

\begin{table}[H]
\centering
\small\TableAdkgdNegativesFb
\caption{ADKGD on FB15k-237, P@5\%, four seeds.}
\end{table}

\begin{table}[H]
\centering
\small\TableAdkgdNegativesWn
\caption{ADKGD on WN18RR, P@5\%, four seeds.}
\end{table}

\section{Comparison with prior controls}
\label{app:baseline-fig}

\begin{figure}[H]
\centering
\includegraphics[width=0.86\textwidth]{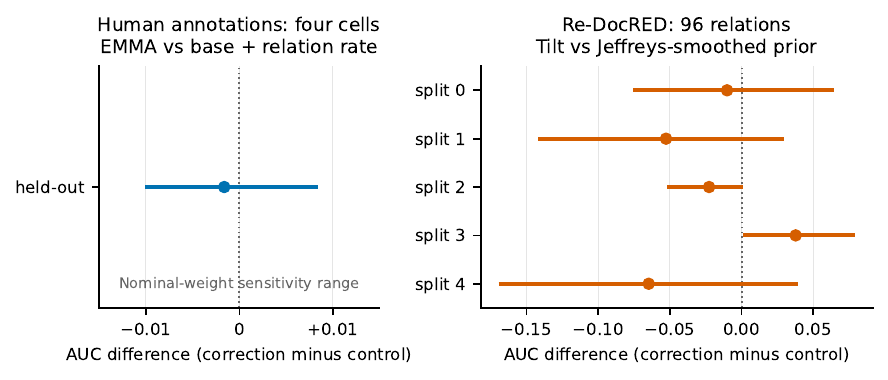}
\caption{Comparison with prior controls. Dots are differences of the reported point AUCs,
not bootstrap means. Left: EMMA minus base plus relation rate on the fitting-disjoint
evaluation sheet.
The nominal-weight sensitivity range spans zero. Right: tilt minus a Jeffreys-smoothed
relation prior in each Re-DocRED split, with 95\% document-bootstrap percentile intervals.
The splits overlap and are not independent replications. The panels use different horizontal
scales and uncertainty conventions. Neither supports predictive superiority over its control.}
\label{fig:baseline-comparison}
\end{figure}

Figure~\ref{fig:baseline-comparison} compares each correction with its prior control
on the same evaluation sample.

\section{The fitting-disjoint evaluation result, per score}
\label{app:matched-eval}

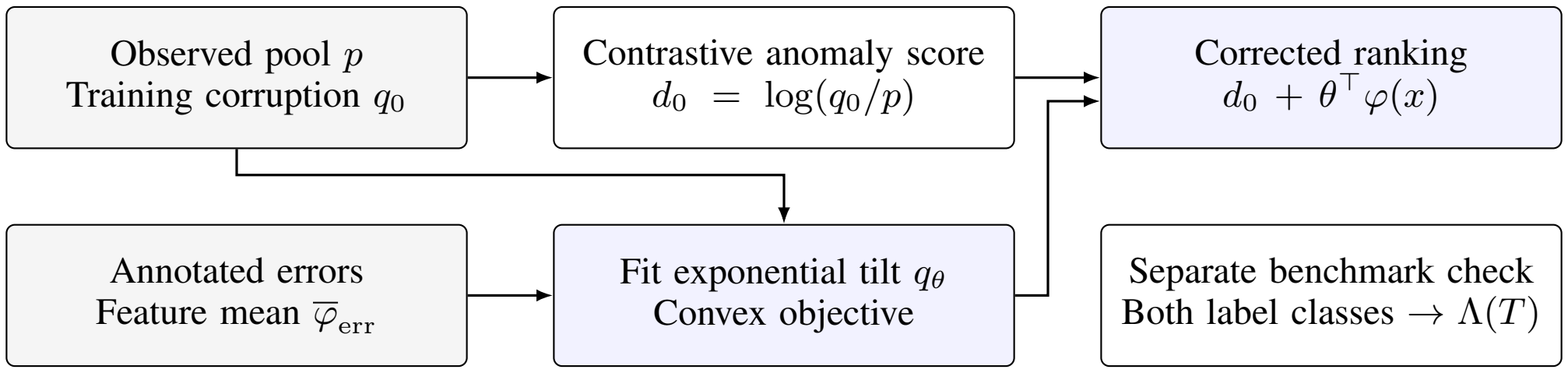
\begin{figure}[H]
\centering
\begin{tikzpicture}[
  box/.style={draw, rounded corners=2pt, align=center, text width=37mm,
              minimum height=12mm, inner sep=3pt, font=\footnotesize},
  arr/.style={-{Latex[length=4pt]}, semithick}]
\node[box,fill=black!4] (inputs) at (0,0) {Observed pool $p$\\Training corruption $q_0$};
\node[box] (base) at (4.65,0) {Contrastive anomaly score\\$d_0=\log(q_0/p)$};
\node[box,fill=blue!5] (score) at (9.3,0) {Corrected ranking\\$d_0+\theta^\top\varphi(x)$};
\node[box,fill=black!4] (errors) at (0,-1.85) {Annotated errors\\Feature mean $\overline\varphi_{\mathrm{err}}$};
\node[box,fill=blue!5] (fit) at (4.65,-1.85) {Fit exponential tilt $q_\theta$\\Convex objective};
\node[box] (diagnostic) at (9.3,-1.85) {Separate benchmark check\\Both label classes $\to\Lambda(T)$};
\draw[arr] (inputs) -- (base);
\draw[arr] (base) -- (score);
\draw[arr] (errors) -- (fit);
\draw[arr] (inputs.south) -- ++(0,-.22) -| (fit.north);
\draw[arr] (fit.east) -- ++(.28,0) |- ([yshift=-2mm]score.west);
\end{tikzpicture}
\caption{EMMA's information flow. The ranking identity holds for a contrastive log-density-ratio score.
Adding the correction to other scores requires empirical validation. The fit uses annotated
errors and samples from $q_0$. The separate $\Lambda$ diagnostic uses both class marginals
on a stated cell map $T$. It bounds scores on that map, not the unrestricted detector.}
\label{fig:method}
\end{figure}

Figure~\ref{fig:method} summarizes the correction, whose score-level results appear
in Table~\ref{tab:matched-eval-app}.

\subsection{A derived correction and its limits}
\label{sec:method}

The theory in \S\ref{sec:theory} motivates moving the corruption toward labelled errors.
For a feature map $\varphi$, the exponential tilt $q_\theta\propto
q_0\exp(\theta^\top\varphi)$ is fitted by a convex moment-matching objective in which only
annotated errors enter the fitting term (Result~6). It changes the contrastive score by
\begin{equation}
 d_\theta=\log(q_\theta/p)=d_0+\theta^\top\varphi-\log Z(\theta),\qquad d_0=\log(q_0/p),
 \label{eq:correction}
\end{equation}
where $Z(\theta)$ is the normalizer, so ranking only requires adding $\theta^\top\varphi(x)$
to the base log-ratio (Appendix~\ref{app:proofs}). The identity is exact for a base
log-density-ratio score. The structural auditor below is not calibrated to that scale, so
the implemented sum is an empirical score combination (see the scale sensitivity below). On $\EmmaNEval$ fitting-disjoint evaluation
rows (model selection was not blind, Appendix~\ref{app:freeze}),
the correction raises weighted AUC from $\EmmaAucBase$ to $\EmmaAucCorrected$, but adding
the raw relation rate gives $\BaseRelRate$, with paired difference $\EmmaMinusControl$ and
sensitivity range $\EmmaMinusControlCI$. A smoothed prior also outperforms the tilt on Re-DocRED
(Table~\ref{tab:matched-eval-app} and Appendices~\ref{app:baselines} and~\ref{app:baseline-fig}). The
correction is a principled response to the theory, not an improvement over label-matched
priors, and the population margin bounds do not certify it
(Appendices~\ref{app:curve} and~\ref{app:generality}).

\paragraph{The extractors.} Both extractors are local Ollama models processing the same
comments through the same prompt and the same fixed output schema. Both decode greedily at
temperature $0$ with a $1500$-token cap and no thinking trace, so the model is the only
difference between them. The claims audited here, and the gold sheets drawn from them, come
from Qwen3-32B. The second extractor of Appendix~\ref{app:generality} is
Qwen3-8B, re-run over the same comments. Parses that fail the schema are dropped
rather than repaired.

\paragraph{The base auditor.} The structural reliability score is a weighted mean of the
components available for an edge,
$r=\sum_i w_ic_i/\sum_i w_i$ with each $c_i\in[0,1]$, so $r\in[0,1]$ and the anomaly
score is $1-r$. The label-free components are balance consistency $(w=0.25)$, co-occurrence
coherence $(0.20)$ and sign margin $(0.15)$. The simple priors are extractor confidence
$(0.15)$, schema validity $(0.10)$ and evidence-span containment $(0.15)$. Counts enter through $x\mapsto x/(x+m)$, with $m$ the median positive count.
An unavailable component is dropped from both sums rather than imputed. $r$ uses no error labels.
The components are defined as follows. Balance consistency is the fraction of signed triangles to which an edge contributes
that are balanced, and co-occurrence coherence is the saturated co-occurrence weight of
its endpoints. Sign margin is the mean agree-minus-disagree margin of the co-stance ties
to which it contributes, and extractor confidence is the extractor's own confidence.
Schema validity records whether both endpoints carry types the edge permits, and evidence-span
containment whether the quoted evidence span occurs in the source comment.
The first three are label-free and the last three are simple priors. A relation edge has no
balance or margin component, since relations do not enter the signed graph.

Three annotators independently labelled two sheets of 300 rows each, with verdict
agreement measured by Fleiss' $\kappa$ of $\KappaFit$ and $\KappaEval$ on the fitting and
evaluation sheets, respectively. Six unresolved fitting labels were excluded,
leaving $\LambdaGoldRows$ resolved rows including all $\EmmaNEval$ evaluation rows, and no
evaluation row entered the fit or the feature map. In this instance $q_0$ is the nominally
weighted fitting sheet itself: all $300$ fitting rows enter the normalizer with their labels
unused. With relation indicators, differences in $\theta$ therefore equal log ratios of
weighted relation error rates, up to $\Shrinkage\%$ ridge shrinkage of their spread. The
correction is thus a log relation-rate prior by construction, which is why the rate controls
of Appendix~\ref{app:baselines} match it. The correction alone reaches
$\EmmaAucTypeOnly$ against $\EmmaAucCorrected$ for the combined score. These are separate
measurements rather than an additive decomposition. Dropping the nominal weights entirely
gives $\EmmaAucBaseUnw \to \EmmaAucCorrectedUnw$, so the gain does not depend on the
weighting whose design defect Appendix~\ref{app:probe} records.

\begin{table}[t]
\centering
\caption{The frozen error model on $\EmmaNEval$ fitting-disjoint annotated rows, joined to the
structural reliability score already computed on the same graph. Nominal calibration weighting
is used for the enriched design. Ranges are intended-design sensitivity summaries. Gain sensitivity is assessed with $\EmmaBootstrapN$ paired-bootstrap draws.}
\label{tab:matched-eval-app}
\footnotesize\TableMatchedEval
\end{table}

\paragraph{Scale sensitivity of the combination.} The base auditor is not calibrated to
the log-density-ratio scale. Adding $\theta^\top\varphi$ to it is therefore a score combination
rather than the exact identity of \eqref{eq:correction}, and the combined ranking depends on the
base's scale in a way its own AUC does not. Rescaling the base by $k$ leaves its AUC unchanged
and moves the gain over $[\ScaleGainLo,\ScaleGainHi]$ for $k\in[0.01,2]$, reaching
$\ScaleGainAtTen$ at $k=10$. The gain persists over the tested scales, but its magnitude depends on scale: at a large enough $k$ the base dominates and the
correction survives only by breaking its ties. A discrete base with many ties can retain a gain
for that reason alone.

\section{Language-model and NLI baselines}
\label{app:baselines}

A language-model judge supplies a stronger base score. On the same frozen
$\EmmaNEval$-row evaluation split, Qwen3-32B \citep{qwen3} with $\LlmVotes$-vote
self-consistency reaches weighted AUC $\LlmAuc$ $\LlmAucCI$. Adding the frozen correction raises
it to $\LlmAucCorrected$. The paired gain has sensitivity range $\LlmGainCI$.
That comparison establishes a gain over the judge alone, not an advantage over
other corrections using the same fitting labels.

\paragraph{Relation-prior controls on the same judge.}
An exploratory follow-up uses all three cached votes for each evaluation row,
without new model calls or row exclusions. Every prior uses only the same
$\BaseNFitRows$ resolved fitting rows. For relation $r$, let
\[
 W_r=\sum_{i\in\mathrm{fit}:r_i=r}w_i,\qquad
 E_r=\sum_{i\in\mathrm{fit}:r_i=r}w_i y_i,\qquad
 \widehat p_{r,\alpha}=\frac{E_r+\alpha}{W_r+2\alpha}.
\]
Here $w_i$ is the nominal calibration weight, $y_i$ the error indicator, and
$r_i$ the relation. We use $\alpha=0$ and $\alpha=1/2$, retaining the weight scale
of the existing same-budget control. The half-count is smoothing of weighted
counts, not a posterior uncertainty statement. The fixed controls add either
$\widehat p_{r,\alpha}$ or its log-odds to the judge's fraction-of-wrong-votes
score. Probabilities are clipped to $[10^{-6},1-10^{-6}]$ before taking log-odds.
All additive coefficients are one in Table~\ref{tab:qwen-priors}, as for the
reported EMMA score.

\begin{table}[H]
\centering
\footnotesize\setlength{\tabcolsep}{4pt}\TableQwenPriorControls
\caption{Cached Qwen judge and fitting-set prior controls. AUCs and differences
are point estimates. The third column is Qwen-plus-EMMA minus the row's score. The final column
is its paired 5,000-draw intended-design sensitivity range conditional on the
fitted scores. It is not confidence coverage for the realized sampler.
All four controls are reported.}
\label{tab:qwen-priors}
\end{table}

The raw-rate and smoothed-rate controls both reach $\LlmPriorRate$, versus
$\LlmAucCorrected$ for EMMA. Their difference is $\LlmMinusPrior$
$\LlmMinusPriorCI$: these corrections are not separated. Both log-odds controls
are also reported. The Qwen result therefore shows that fitting-set relation
information can help a strong judge. It does not distinguish the exponential
tilt from the tested relation-prior alternatives. Table~\ref{tab:qwen-scale} varies the
coefficient on the correction to show how much of that comparison depends on its scale.

\begin{table}[H]
\centering
\footnotesize\TableQwenScaleSensitivity
\caption{Descriptive scale sensitivity: AUC of the Qwen score plus the column's
coefficient times the row's correction. No coefficient was selected on these
evaluation results. This grid is not a fitted fusion model or an additional
confirmatory test.}
\label{tab:qwen-scale}
\end{table}

The control comparison was motivated after the original evaluation had been
examined, so it is exploratory. A learned joint Qwen-and-relation model would
require Qwen scores on the fitting rows and is not tested here. The judge received
the same underlying evidence as the extractor. It is not an independent source
of truth. Joint weighted regression coefficients are descriptive: treating
nominal weights as frequency weights would mistake weighted corpus mass for
replicated observations. A zero-shot multilingual NLI comparator,
mDeBERTa-v3-base fine-tuned on XNLI and multilingual NLI data,\footnote{Checkpoint training data and evaluation are documented in the
\href{https://huggingface.co/MoritzLaurer/mDeBERTa-v3-base-xnli-multilingual-nli-2mil7}{original model card}.}
reaches $\NliAuc$. The same frozen correction raises its AUC by $\NliGain$ $\NliGainCI$,
and the corrected structural auditor exceeds it by $\EmmaMinusNli$
$\EmmaMinusNliCI$. That NLI comparison does not supply the missing prior control
for its own base score.

\section{Schema-type prior controls}
\label{app:dose}

\begin{figure}[t]
\centering
\includegraphics[width=0.5\textwidth]{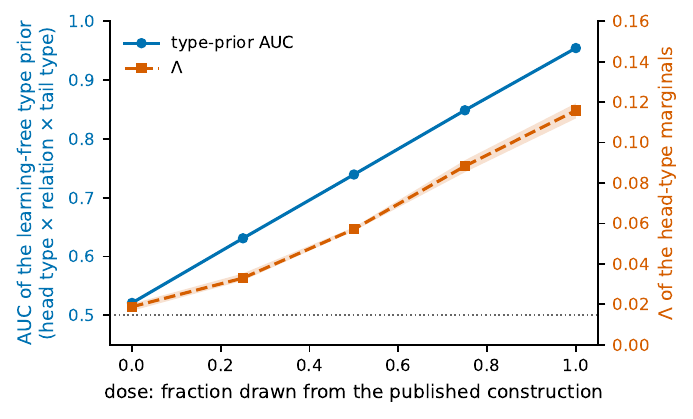}
\caption{Dose-response. Sweeping the fraction of injected anomalies drawn from the
published construction moves a learning-free schema-type prior's AUC monotonically, with
$\Lambda$ measured on the same pools beside it. Nothing is trained. The prior's AUC exceeds $\tfrac12 + \Lambda$ at every dose. This is consistent with
Result~4, which bounds a score only by the index of its own cell map
(\S\ref{sec:exp-lambda}): the score keys on both head-type--relation and relation--tail-type
features, while the $\Lambda$ plotted beside it indexes head-type marginals alone.}
\label{fig:dose}
\end{figure}

Figure~\ref{fig:dose} compares schema-type priors with the published detectors
under each anomaly construction.

\paragraph{Definition of the prior.} Give each entity the Freebase type it most often heads, the
first two components of the relation path (\texttt{/people/person} for
\texttt{/people/person/nationality}, the subject's path for a mediated relation), with ties
broken lexicographically, and write $\tau(e)$ for that type. The type map is derived either
from the contaminated graph the detectors train on (the equal-information prior of
\S\ref{sec:exp-lambda}) or from the original graph \emph{before anomaly injection}, which is
additional benchmark information. Counting support over the contaminated graph available to
the auditor, the score of a triple $(h,r,t)$ is
\[
 -\log\bigl(1+[N(\tau(h),r)-1]_+\bigr)-\log\bigl(1+[N(r,\tau(t))-1]_+\bigr),
\]
higher being more anomalous, where $N(\tau,r)$ counts triples whose head has type $\tau$
under relation $r$ and $N(r,\tau)$ the same for tails. Subtracting one removes the scored
triple's support for itself. No detector is trained, and injected-error labels are not
used by the scoring function. WN18RR's relation names carry no schema, so only the
argument-identity variant applies there.

\paragraph{Information access.} CAGED and ADKGD train and score on the contaminated pool,
use no injected-error labels and load no pretrained embeddings. Their negative generators
do reject candidates that occur in the pre-injection graph, and the within-type generator of
Appendix~\ref{app:matched-negatives} also draws replacements from pre-injection slot pools.
The contaminated-graph type map, a post-hoc control, gives the prior no information beyond
the contaminated pool, with the score and the cutoff unchanged.

\paragraph{Paired comparison on the detectors' pools.} CAGED and ADKGD inject their anomalies
when their loader reads the graph, from the random state their training scripts seed. We
rebuild each seed's pool by running the detectors' own loader under that seeding, with the
pinned input files, and check that CAGED and ADKGD produce the same multiset of (triple,
label) pairs at every seed, and that our port of the construction produces it too. All
\PriorExactNSeeds{} seeds agree triple for triple, so the prior is scored on the pools the
detectors were evaluated on and each seed can be paired with the detectors' logged P@5\% on
the published configuration. The detectors' \MatchedSeedsFb{}-seed means recovered this way are the
published $\CagedPublishedFb\pm\CagedPublishedFbSd$ and $\AdkgdPublishedFb\pm\AdkgdPublishedFbSd$
exactly. The equal-information prior
reaches $\PriorExactCont\pm\PriorExactContSd$ (AUC $\PriorExactContAuc$). Paired by seed, it
exceeds CAGED by $\PriorExactMinusCaged$ on average (at least $\PriorExactMinusCagedMin$) and
ADKGD by $\PriorExactMinusAdkgd$ (at least $\PriorExactMinusAdkgdMin$), in every seed. With the
pre-injection map it reaches $\PriorExactOrig\pm\PriorExactOrigSd$. On these pools the
prior's lead over both detectors therefore does not require the pre-injection map. A sign
consistent over \PriorExactNSeeds{} paired seeds is not a population-level interval.

Increasing the fraction of injected anomalies drawn from the published construction from $0$ to $1$
raises a schema-type prior's AUC monotonically from $\DoseAucLo$ to $\DoseAucHi$.
On the same pools, $\Lambda$ on the coarser head-type map rises from
$\DoseLambdaLo$ to $\DoseLambdaHi$. Neither calculation requires training.
On WN18RR, by contrast, CAGED reaches
$\CagedPublishedWn\pm\CagedPublishedWnSd$, exceeding the argument-identity
prior's $\PriorArgIdWn$ on \PriorNSeedsWn{} pools drawn by our port of the construction. Thus prior
superiority is benchmark-specific.
Matched training negatives still improve auditing on WN18RR
(\S\ref{sec:exp-e8}), so that intervention's benefit does not require a prior
to outperform the detector.

\section{Additional transfer and human-label analyses}
\label{app:generality}

Refitted on Re-DocRED, the correction reaches AUC $\TransferCorpusAuc$ over
$\TransferCorpusErrors$ held-out errors, compared with an in-sample reference of
$\TransferCorpusRef$.

\paragraph{Across languages.} Models fitted separately on English-only and
non-English-only fitting subsets give mean gains $\TransferCross$ across languages
and $\TransferWithin$ within languages, with all sensitivity ranges excluding zero.
The four-cell relation map contains no language-specific features, and its fitted
$\theta$ closely tracks relation error rates (Spearman $\SpearmanTiltNaive$).
These comparisons assess transfer of this coarse correction. They do not establish
noninferiority to within-language fitting without a prespecified margin.

\paragraph{Transfer of cell ordering across extractors.} The frozen
$\theta$ reaches AUC $\CrossAuc$ on the second extractor's claims, which is exactly what a prior
fitted on those labels directly attains. Over a four-cell map every score is constant within a cell, so the AUC depends only on the order
the score puts the cells in, and any two scores agreeing on that order tie by construction. The
substantive result is the order itself: \emph{causes} $>$ \emph{role of} $>$
\emph{part of} $>$ \emph{associated with} on both extractors, while the underlying error rates
change substantially, \emph{associated with} from $\CrossRateAssocFit$ to $\CrossRateAssocNew$ and
\emph{part of} likewise. This measures stability of the correction's cell ordering across an extractor on which
it was not fitted. It does not by itself verify the density-ratio assumptions of Result~7. Six rows lacked an initial majority decision: four were split three ways and two had a tied
channel. After the independent round closed, the three annotators jointly resolved these
rows using the schema rule. All $\CrossN$ rows carry a verdict.

\paragraph{Errors in human-authored entity labels.} CoNLL++ tests whether
type-dependent error rates also occur in human-authored labels. The CoNLL-2003 test set \citep{tjongkimsang2003conll} was re-annotated by hand in CoNLL++ \citep{wang2019crossweigh},
which corrected label mistakes in $\ConllSentChanged\%$ of its sentences. Diffing the two by entity span gives
$\ConllErrors$ real errors over $\ConllAsserted$ asserted entities, identified by human revision of human-authored labels.

The error rates vary substantially by entity type. $\ConllRateHi\%$ of miscellaneous entities are wrong,
compared with $\ConllRateLo\%$ of person entities, a sevenfold spread over four cells, and the estimated
cross-fitted $\widehat\Lambda_{\mathrm{cf}}=\ConllLambda$ $\ConllLambdaCI$ puts an
out-of-fold cell prior at AUC $\ConllCellAuc$ on this map and label contrast. Fitting
coverage passes in every direction here, which is what licenses that interpretation: the estimator
emits this field only when the condition of Appendix~\ref{app:estimation} holds, and
reports the raw statistic alone otherwise. It stands beside our own
corpus at $\CoarsenRelation$ and Re-DocRED at $\LambdaRedocred$, showing type-dependent rates in three independently annotated
error processes, including human-authored labels.

The rates also transfer. A sentence-level split keeps entities from the same annotation context together. Rates fitted
on one half reach AUC $\ConllTransferAuc$ on the other against an in-sample reference of
$\ConllTransferRef$ that uses the held-out labels directly. The gap is smaller than the corresponding Re-DocRED gap.

The implementation verifies identical token sequences between releases before
matching entities by span. It also verifies zero differences on the training and
development splits, which CoNLL++ did not revise.

Re-DocRED supplies real errors with no new annotation: the triples human
annotators removed from DocRED. Its relation marginals give
$\widehat\Lambda_{\mathrm{cf}} = \LambdaRedocred$, the highest in Figure~\ref{fig:lambda-benchmarks}, and a
learning-free relation prior reaches $\RedocredPriorAuc$ AUC there. Two limitations apply: Re-DocRED is \emph{predominantly a completeness revision}
($\RedocredAdded$ triples added against $\RedocredRemoved$ removed), so it supplies
real false positives at a low rate, and $\RedocredConcentration\%$ of its
errors lie in 2 of 96 relations.

\section{Residual error against review budget}
\label{app:curve}

Reviewing the top $30\%$ of nominally weighted corpus mass and repairing what is found leaves
$\AuditCorrThirty\%$ of the corpus wrong under the corrected ordering against
$\AuditBaseThirty\%$ under the base. This is a retrospective sensitivity calculation and
supplies no accept-set guarantee.

\paragraph{Residual-error calculation.}
Group equal scores and order groups from highest to lowest. Let $W_g$ and $E_g$ be
the total nominal weight and error weight in group $g$, and put $W=\sum_g W_g$.
For review budget $b\in[0,1]$, the fraction reviewed in group $g$ and residual error are
\[
 a_g(b)=\min\!\left(1,\max\!\left(0,
 \frac{bW-\sum_{j<g}W_j}{W_g}\right)\right),\qquad
 R_s(b)=\frac{\sum_g E_g[1-a_g(b)]}{W}.
\]
Here $s$ denotes the ranking. Fractional review at a tied score spends exactly the
same budget under each ranking and averages within that tied group. The denominator
is the original total weight, not the weight of unreviewed items. The calculation
assumes perfect repair of errors found. The random comparator is one seeded random
ordering, and the oracle orders errors first. The gap column in
Table~\ref{tab:audit-curve} reports the mean paired-bootstrap difference rather than
the difference of the adjacent point estimates.

\paragraph{Interpretation and inferential limits.}
This descriptive sensitivity analysis uses a paired Rao--Wu rescaled bootstrap within strata
under the intended enriched design. All $\EmmaNEval$ evaluation rows come from distinct
comments, as checked by the implementation. Claims sharing a comment would require an
additional cluster level. The earlier certificate is withdrawn because its threshold search selected
and tested on the same sample. We also withdraw an earlier numerical sample-size projection: it
held the number of searched thresholds fixed as the sample grew and plugged in a residual from
the invalidly selected threshold. No valid replacement certificate or label requirement is
claimed here.

At each reported budget below full review in Table~\ref{tab:audit-curve}, the pointwise $95\%$ sensitivity interval
excludes zero. At full review both residuals are zero. The bootstrap constructs no simultaneous band, so the intervals do not support a joint
claim over all budgets. Selection
enforced one claim per comment across strata in iteration order, so the weights are
nominal inverse-stratum calibration weights rather than exact inverse inclusion probabilities.
The intervals therefore describe sensitivity rather than exact design inference. The budget axis inherits the same caveat, being
calibrated rather than design-unbiased corpus mass.

\begin{table}[H]
\centering
\footnotesize\TableAuditCurve
\caption{Share of the corpus still wrong after reviewing the top $b$ of corpus mass under each
ranking and fixing what is found. Budget is corpus mass rather than rows, since the sheet is an
enriched stratified sample and each reviewed row carries its nominal stratum weight. The oracle reviews
true errors first and is the best any ranking could do. The random comparator uses a seeded random ordering.
For starred gaps, paired-bootstrap sensitivity intervals from $\EmmaBootstrapN$ draws exclude zero. The model assumes
review is perfect and introduces no new errors.}
\label{tab:audit-curve}
\end{table}

\section{Re-DocRED corruption comparison: design and amendment}
\label{app:human}

The design, the single confirmatory statistic and the reporting rules were committed
before the first run. One corrective amendment followed the first result. It fixed the
tie convention and added the coupled interval described below. No split, draw or fitted
model changed, and all ten seeds were rerun.

\textbf{Data.} DocRED assertions, keyed by entity name and de-duplicated because the two
releases index their entity sets independently. $Y=1$ is an assertion the Re-DocRED
revision removed, $Y=0$ one it retained. The revision's added triples are excluded: they
are omissions, a different error mechanism, and mixing them would change the task.

\textbf{Design.} Documents are partitioned before their triples are assigned to
fitting and evaluation, with document disjointness checked by the implementation. One contrastive auditor, identical in every arm
in features, optimizer, iterations, ridge and accepted-negative count, separates the
fitting half's assertions from negatives drawn from that arm's corruption. Its anomaly
score is the negated logit. Only the corruption differs. $q_{\mathrm{matched}}$ is
$q_{\mathrm{random}}$ reweighted by the smoothed cell marginal of the fitting half's
removed triples, so its support equals $q_{\mathrm{random}}$'s and it uses no evaluation
label. We verified this by recomputing its weights from the fitting half alone and confirming
they differ from the full-pool version.

\textbf{Auditor specification.} Relation, head-entity type and tail-entity type are
one-hot encoded using a vocabulary fitted on the training pool. The scalar features
are head and tail degree, head and tail mention count, evidence count and a
same-sentence indicator. Each count is transformed as $\log(1+x)$. The design is
standardized on the training pool, then augmented with an intercept.
Fitting is ridge-penalized logistic regression by Newton steps: ridge
$\HumanRidge$, at most $\HumanIters$ iterations, stopping at a maximum step of
$10^{-10}$ and logits clipped to $\pm30$. It separates $\HumanNNeg$ positives drawn from
the fitting half from $\HumanNNeg$ negatives drawn from that arm's corruption, over
$\HumanSeeds$ document-disjoint splits, with score ties taken at $12$ decimals.
The matched corruption's cell is the triple
of relation, head-entity type and tail-entity type, and its weight on a
candidate in cell $c$ is $(n_c+\alpha)/[(N+\alpha C)\,r_c]$, normalized to a
distribution, where $n_c$ counts the fitting half's removed triples in $c$, $N$ their
total, $C$ the number of occupied candidate cells, $r_c$ the candidate count in $c$, and
$\alpha=\HumanAlpha$ is the Jeffreys smoothing constant. A candidate cell with no fitting errors still receives positive weight through $\alpha$,
preserving $q_{\mathrm{random}}$'s support. The reproduction checks rerun this procedure with the recorded settings.

\textbf{Analysis.} The confirmatory statistic is the seed-averaged paired difference
$\mathbb{E}_s[\mathrm{AUC}_s(q_{\mathrm{matched}})-\mathrm{AUC}_s(q_{\mathrm{random}})]$,
with each of $\HumanBoot$ bootstrap replicates resampling that seed's own evaluation
documents, giving the prespecified interval $\HumanDeltaCIRegistered$. Because the ten splits share documents, the
interval reported in Table~\ref{tab:evidence}, $\HumanDeltaCI$, instead couples a document's
multiplicity across every split in which it appears, and is wider. AUC was fixed as the primary metric in advance because the retained-to-removed
ratio is a property of the corpus rather than of a deployment. An integrity check verifies
the construction and is deliberately unable to compute the primary metric, so that
confirming the design is sound cannot reveal how it performs.

\textbf{Scope.} The permutation and smoothing-only baselines were added after the primary
outcome, as falsification checks rather than confirmatory tests, and are reported as such.
They do not alter the prespecified statistic. They assess the contribution of fitting-label information relative to these controls.
The pseudo-count $\alpha=\HumanAlpha$ per cell carries $\HumanSmoothMass$ of the matched weight,
and pseudo-counts alone, using no labels, give a gain of $\HumanSmoothOnly$. Permuting the
fitting half's labels gives a gain of $\HumanPermuted$ on average over $\HumanPermN$ permutations, at most
$\HumanPermMax$, so the gain the labels add beyond permutation is $\HumanLabelGain$.
The relation-prior control belongs to the same post-hoc group: each relation's smoothed removal
rate in the fitting half reaches $\HumanRelPrior$ on the same splits, ahead of the matched arm
by $\HumanMatchedMinusPrior$.

\section{A second human error process: the CoNLL++ null result}
\label{app:conllnull}

CoNLL++ \citep{wang2019crossweigh} provides a second human error process in
named-entity annotation. The matched-versus-random contrast is unresolved on this task.

\textbf{Design.} The design follows Appendix~\ref{app:human} and was specified before the
first run. A logistic auditor with the same feature map, ridge and accepted-negative budget
in every arm uses document-disjoint fitting and evaluation halves over $\ConllInterSeeds$
seeds of the $\ConllInterDocs$ revised CoNLL-2003 test documents. Of
$\ConllInterAsserted$ entity assertions, the $\ConllInterErrors$ deleted or retyped by
CoNLL++ have $Y=1$. Retained assertions have $Y=0$. Only the training corruption differs
across arms. Appendix~\ref{app:generality} uses the same annotation differences to measure
$\Lambda$. Here they supply the evaluation errors.

Candidates combine same-length spans from each assertion's source sentence with entity types,
excluding the unchanged assertion. The random arm samples uniformly over candidates. The type arm preserves
the asserted type, and the matched arm reweights candidate types by their smoothed frequencies among fitting errors.

\begin{table}[H]
\centering
\caption{Held-out AUC by training corruption on CoNLL++, seed-averaged over
$\ConllInterSeeds$ document-disjoint splits. The matched-versus-random difference is the
prespecified confirmatory statistic. The type arm is descriptive and does not enter the confirmatory decision.}
\label{tab:conllnull}
\begin{tabular}{lcl}
\toprule
Training corruption & Mean held-out AUC & Role \\
\midrule
$q_{\mathrm{random}}$  & $\ConllInterQrandom$  & Primary comparator \\
$q_{\mathrm{matched}}$ & $\ConllInterQmatched$ & Primary matched arm \\
$q_{\mathrm{type}}$    & $\ConllInterQtype$    & Descriptive only \\
\bottomrule
\end{tabular}
\end{table}

Table~\ref{tab:conllnull} gives the three arms. The primary paired difference is
$\ConllInterDelta$, with a coupled-document $95\%$
bootstrap interval of $\ConllInterDeltaCI$ over $\ConllInterDraws$ replicates, and
$\ConllInterPositive$ of $\ConllInterSeeds$ seeds positive. The interval contains zero and does not establish a positive matched-versus-random effect.

\textbf{Interpretation.} The interval does not distinguish a small effect from
insufficient precision. CoNLL++ provides $\ConllInterErrors$ errors, with approximately
half available for fitting in each split, fewer than in Re-DocRED. This sample-size
difference does not establish the cause of the unresolved contrast. The intervals
also condition on fitted scores and splits, omitting fitting uncertainty.
Result~1 permits corruption-dependent rankings without requiring a detectable
finite-model effect on every task. This study tests a second human error process
within structured extraction, not a second crossed $2\times2$ interaction.

\textbf{Protocol amendment before outcome evaluation.} The first fit under the frozen
protocol (seed~0, $q_{\mathrm{random}}$) reached its iteration cap without converging. No
arm returned scores and no AUC was computed. The producer-generated failure artifact is
preserved in the repository history. A dated protocol addition then raised the maximum
iterations to $\ConllInterMaxiter$ (committed after that attempt and \emph{before any AUC
existed}) and all $\ConllInterSeeds$ seeds were restarted from scratch. All other settings and tolerances remained unchanged, and all fits then converged. No setting was altered
and no seed was added after the AUCs were seen.

\section{Image intervention: design and protocol amendment}
\label{app:ood}

\textbf{Design.} The observed pool is $P = 0.90\,C + 0.05\,E_N + 0.05\,E_D$, with $C$
CIFAR-10, $E_N$ CIFAR-100 \citep{cifar2009} and $E_D$ SVHN cropped digits
\citep{svhn2011}. The
component labels construct the pool and are withheld from every fit. Both error families
occur unlabelled inside $P$, so this is not an unseen-family experiment. Two auxiliaries
are used: Tiny ImageNet-200 objects \citep{tinyimagenet2015}, reduced by re-applying the published CIFAR-relevance
exclusion so no retained class is a CIFAR-10/100 synset or one of their ancestors or
descendants, and EMNIST Letters \citep{emnist2017}. Two backbones, ResNet-18
\citep{resnet2016} and WRN-28-10, a wide residual network \citep{wideresnet2016}, are
trained from
scratch on $\OodPretrain$ CIFAR-10 images and frozen, so no third-party checkpoint can
overlap a source. The head is a linear logistic classifier on those frozen features,
auxiliary against pool, standardized on the fitting pool alone and identical across arms.

\textbf{Difficulty matching.} Each auxiliary is diluted into the pool,
$Q_{j,\lambda} = (1-\lambda)P + \lambda Q_j$, and $\lambda$ is chosen so the two arms agree
within the stated tolerance in pool-versus-auxiliary discrimination AUC. Matching uses only pool and auxiliary
data. No evaluation record is accessed. Selection and confirmation use disjoint data. The criterion, fixed in advance, requires the
paired $90\%$ interval to lie wholly inside $\pm0.02$ and each arm's one-sided $95\%$
lower bound to exceed $0.60$. Both backbones passed, with paired $90\%$ intervals
$\OodConfResCI$ and $\OodConfWrnCI$ wholly inside $\pm\OodTolerance$.

\textbf{Development-informed amendment.} The originally specified grid,
$\lambda \in \{0.25, 0.50, 0.75, 1.00\}$, produced no pair qualifying on
\emph{both} backbones, which the prespecified rule required. ResNet-18 had no eligible pair at
all, its closest differing by $0.0239$ against the $0.02$ tolerance. WRN-28-10 had one, at
$\lambda_N = \lambda_L = 0.25$, which ResNet-18 did not share. The original matching criterion therefore failed. For any fixed score $s$, write $\mathrm{AUC}(s,Q,P)$ with auxiliary
draws positive and pool draws negative. With $Q_\lambda=(1-\lambda)P+\lambda Q$,
\[
 \mathrm{AUC}(s,Q_\lambda,P)=\tfrac12+\lambda\left[\mathrm{AUC}(s,Q,P)-\tfrac12\right].
\]
Thus
arms with different separation ceilings are matchable inside their overlapping ranges, and
the failure was grid resolution rather than a limit on dilution. The amended protocol,
written before target access, refined the grid to a step of $0.05$, and
matching was asserted per backbone rather than through a single shared mixture, because the
two representations require different ratios ($0.798$ and $0.905$). Matched difficulty is
a property of the representation, not of the sources alone. This amendment relaxed the original requirement that one mixture serve both
backbones. It used observed development matching curves before target access
and was not part of the initial specification. The tolerance, the floor, the
confirmation procedure and every strong criterion were carried over unchanged.
Appendix~\ref{app:ood-controls} reports the complete refined grid.

\textbf{Full results.} Targets were opened once, after confirmation passed, and
Table~\ref{tab:ood-full} reports every target effect.

\begin{table}[H]
\centering
\caption{Target effects with $95\%$ intervals and one-sided $98.75\%$ Bonferroni lower
bounds, over $\OodDraws$ bootstrap draws resampling each target component separately with
the clean set shared across both comparisons.}
\label{tab:ood-full}
\begin{tabular}{llccc}
\toprule
Backbone & Effect & Point & $95\%$ CI & Bonferroni lower \\
\midrule
ResNet-18 & $D_N$ & $+\OodDnRes$ & $\OodDnResCI$ & $+\OodDnResLo$ \\
ResNet-18 & $D_D$ & $+\OodDdRes$ & $\OodDdResCI$ & $+\OodDdResLo$ \\
WRN-28-10 & $D_N$ & $+\OodDnWrn$ & $\OodDnWrnCI$ & $+\OodDnWrnLo$ \\
WRN-28-10 & $D_D$ & $+\OodDdWrn$ & $\OodDdWrnCI$ & $+\OodDdWrnLo$ \\
\bottomrule
\end{tabular}
\end{table}

On both backbones the preferred auxiliary reverses between the two error types, with all
four effects and their Bonferroni lower bounds positive. The protocol's crossover category
additionally requires every effect to reach $\OodMinEffect$. WRN-28-10 meets every
criterion, but ResNet-18's digit advantage is $\OodDdRes$, so the frozen protocol records
a \emph{positive interaction without a crossover}, the label reported in
Table~\ref{tab:evidence}.

\textbf{Uncertainty and replay scope.} The intervals hold the ten fitted heads fixed and resample
evaluation records, so they describe uncertainty in the evaluation sample, not variability
over newly trained backbones. Cluster identifiers do not exist for any of these sources, so
resampling is at the image level and inference is restricted accordingly. Matching equalizes
a specified model-and-validation proxy, not population total variation or Bayes difficulty.
The study does not test equality of the full population testing regions. The inference was replayed from the frozen features and fitted heads: confirmation and
target artifacts were byte-identical, including the bootstrap draws. The full-grid controls
also replay from these inputs. This does not constitute a fresh reproduction of backbone
training or head fitting. Archive and checkpoint hashes, stage commands and a replay record
state those boundaries explicitly. The large input files are not committed to the repository.

\subsection{Descriptive controls across the complete dilution grid}
\label{app:ood-controls}
The protocol specified within-source dilution controls. Table~\ref{tab:ood-dilution} reports all
fitted values from the revised grid, including every original value, without selecting a
new primary comparison. It gives absolute target AUCs, averaged over the same ten
fitted heads per cell, rather than only the selected differences. These are descriptive
results on the already-opened evaluation data. No additional significance claim is made.

For a fixed score, dilution only rescales the auxiliary AUC toward $\tfrac12$, by the
identity displayed above. At the population optimum,
$Q_\lambda/P=(1-\lambda)+\lambda Q/P$ preserves the ranking for positive $\lambda$.
Neither identity asserts that refitted, regularized linear heads preserve rankings.
Across the full grid and fitting replicates, changing dilution within a source changes a
target AUC by as much as $\OodDilutionMaxShift$ relative to that source's undiluted head.
The minimum Spearman correlation to that head is $\OodDilutionMinRank$, computed on the
combined clean and corresponding target records, with average ranks for ties. The rank
summary was specified after the primary outcomes and is descriptive. It measures changes
among these fitted scores, not variation over newly trained backbones or an invariant
ordering. Source style, semantic affinity and finite-model effects remain entangled.
The selected contrasts recomputed here agree with every committed primary point estimate.
These descriptive results do not alter the failed primary strong criterion.

\begin{table}[htbp]
\centering
\begin{minipage}[t]{0.49\textwidth}
\centering\footnotesize\setlength{\tabcolsep}{3pt}
\textbf{ResNet-18}\par\smallskip
\TableOodDilutionRes
\end{minipage}\hfill
\begin{minipage}[t]{0.49\textwidth}
\centering\footnotesize\setlength{\tabcolsep}{3pt}
\textbf{WRN-28-10}\par\smallskip
\TableOodDilutionWrn
\end{minipage}
\caption{Complete revised dilution grids for both backbones. Columns give absolute
target AUCs for natural and letter auxiliary heads. Each row uses a common dilution
for display. The primary comparison uses separately selected mixtures, and no row
constitutes a new confirmatory test.}
\label{tab:ood-dilution}
\end{table}

\section{Simulation details}
\label{app:sim}

\begin{figure}[!htbp]
\centering
\includegraphics[width=0.55\textwidth]{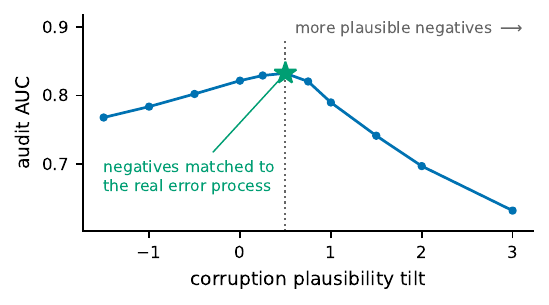}
\caption{Audit AUC as the corruption plausibility tilt increases, with its signature profile
held fixed. AUC peaks where the corruption matches the real error process and falls from
$\SweepAtMatch$ to $\SweepAtHardest$ at the highest-tilt setting, over $\SweepTrials$ trials per
point. A controlled construction, not a universal claim.}
\label{fig:sweep}
\end{figure}

\paragraph{Simulation design.} Each claim occupies one of $6\times5$ cells, indexed by
signature $s\in\{0,\ldots,5\}$ (the type pattern of Results~2--4) and plausibility
bin $\ell\in\{0,\ldots,4\}$. Let $\alpha_{\mathrm{pos}}$ and
$\alpha_{\mathrm{err}}$ denote correct-claim and error signature profiles. The latter
interpolates in log space between the former and an independent Dirichlet draw.
Each instance draws the $\beta$ coefficients uniformly and sets
\[
 p_{\mathrm{pos}}\propto\alpha_{\mathrm{pos}}(s)e^{\beta_{\mathrm{pos}}\ell},\quad
 q_0\propto e^{\beta_0\ell},\quad
 p_{\mathrm{err}}\propto\alpha_{\mathrm{err}}(s)e^{\beta_{\mathrm{err}}\ell},\quad
 q_{\mathrm{hard}}\propto\alpha_{\mathrm{pos}}(s)e^{\beta_{\mathrm{hard}}\ell},
\]
with $\beta_{\mathrm{pos}}\in(0.5,1.2)$, $\beta_0\in(-1.2,-0.5)$,
$\beta_{\mathrm{err}}\in(0.2,0.8)$ and $\beta_{\mathrm{hard}}\in(0.8,1.5)$.
This models plausible extraction errors: $q_0$ favours implausible claims, whereas
$q_{\mathrm{hard}}$ emphasizes plausibility while retaining the correct-claim signature profile.
For the sweep, $\alpha_{\mathrm{pos}}\sim\mathrm{Dirichlet}(2\mathbf 1_6)$ and
independently $\alpha'\sim\mathrm{Dirichlet}(0.4\mathbf 1_6)$. Interpolation coefficient
one sets $\alpha_{\mathrm{err}}=\alpha'$, the endpoint of the specified path.
We vary $q\propto\alpha_{\mathrm{err}}\exp(t\ell)$, with $p_{\mathrm{err}}$ fixed at
$t=0.5$ on the grid. Increasing $t$ shifts mass toward plausible cells by construction.

The simulation fixes $p_{\mathrm{err}}$ by construction and varies the corruption,
so every quantity the theory refers to is observable. Over 200 trials with a
correctly specified model, worst regret is $0.0$ and worst total variation is
$1.0\times10^{-7}$, with no unconverged fits. At ridge $10^{-3}$, the fitted correction recovers a mean
$\SimRecoverTwentyFive\%$ of the base-to-oracle AUC gap at 25 annotated errors,
$\SimRecoverFifty\%$ at 50, and $\SimRecoverHundred\%$ at 100. The corresponding regret falls from
$\SimRegretTwentyFive$ to $\SimRegretHundred$ over the same range.

\begin{figure}[!htbp]
\centering
\includegraphics[width=0.62\textwidth]{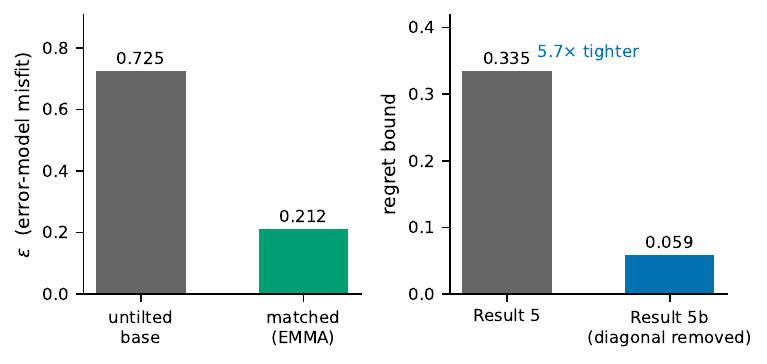}
\caption{Fidelity and regret bounds on the finite-cell surrogate. Left: matching
reduces log-fidelity error $\varepsilon$ from $\EpsilonGeneric$ to $\EpsilonMatched$.
Right: Result~5 gives $\MarginBand$ and Result~5b gives $\MarginBandOffdiag$.
Neither bound certifies the deployed correction, whose scores vary within cells.}
\label{fig:resolution}
\end{figure}

Figure~\ref{fig:resolution} measures fidelity and regret bounds on the held-out
finite-cell surrogate. Matching improves fidelity, but the bounds remain loose.
Result~5b additionally requires both complete scores to be constant within cells,
so it applies to this surrogate and does not certify the deployed correction.

In $\BudgetTrials$ simulations driven by the measured error process
(Table~\ref{tab:budget}), $200$ annotated errors recover the oracle cell ordering in
$\OrderRecoveryTwoHundred\%$ of runs. At the fitting sheet's enriched observed rate of
140 errors in 300 rows, this projects to $\BudgetClaimsTwoHundred$ annotated claims.
This is a projection, not an observed requirement. The denominator is the sheet rate, rather than the
calibrated corpus rate of Appendix~\ref{app:shift}. The $95$th-percentile $\varepsilon$
needs $\BudgetEpsQuarter$ errors to fall below $0.25$ and then improves slowly.
Ordering recovery and log-fidelity accuracy are distinct annotation objectives.

\begin{table}[!htbp]
\centering
\footnotesize\TableBudgetCurve
\caption{Annotation budget and ordering recovery at the measured error process. Order recovery
is the fraction of runs whose fitted tilt induces the oracle ordering over cells.}
\label{tab:budget}
\end{table}

\paragraph{Sensitivity of pool-scored regret to contamination.}
Under Result~7's $\pi$-free rule, the fitted tilt and untilted base both attain
oracle ordering, with regrets $\RegretPiFreeMatched$ and $\RegretPiFreeGeneric$.
Against the contaminated pool, four-cell regret is piecewise constant in $\pi$,
with the measured contamination near a discontinuity. At $\pi=\RegretStepPi$,
the untilted base has regret $\RegretStepGeneric$ and the tilt has zero regret.
At $\pi=\RegretStepPiHi$, the tilt's regret is $\RegretStepMatchedHi$.
Across the tested sweep, the tilt's pool-scored regret never exceeds the base's.
The continuous, held-out log-fidelity error $\varepsilon$ reported above avoids relying
on a single regret value near the discontinuity.

\end{document}